%% file: main.tex
\documentclass[10pt,twocolumn,letterpaper]{article}

\PassOptionsToPackage{table}{xcolor}

\usepackage[pagenumbers]{cvpr}

\input{preamble}

\definecolor{cvprblue}{rgb}{0.21,0.49,0.74}

\usepackage[normalem]{ulem}
\usepackage{soul}
\usepackage{cuted}
\usepackage{amsmath,algorithm,algorithmic,amssymb,array,booktabs,multirow,graphicx}
\usepackage[pagebackref,breaklinks,colorlinks,allcolors=cvprblue]{hyperref}
\PassOptionsToPackage{table}{xcolor}
\usepackage{xcolor}
\usepackage{tcolorbox}
\tcbuselibrary{breakable}

\makeatletter
\def\cvprsect#1{\cvprsection[#1]{\texorpdfstring{\hskip -1em.~}{}#1}}
\def\cvprsubsect#1{\cvprsubsection[#1]{\texorpdfstring{\hskip -1em.~}{}#1}}
\def\cvprsubsubsect#1{\cvprsubsubsection[#1]{\texorpdfstring{\hskip -1em.~}{}#1}}
\makeatother

\def\confName{CVPR}
\def\confYear{2027}

\title{Motion Streaming Needs Less History: A Future-Driven Model for Real-Time Responsive Human Motion and Interaction Generation}

\author{Yingzhao Jian \qquad Yize Gu \qquad Hehe Fan\\
College of Artificial Intelligence, Zhejiang University\\
{\small
\href{mailto:hehefan@zju.edu.cn}{\texttt{hehefan@zju.edu.cn}}\quad
\href{https://shadow-dream.github.io/FMS}{\texttt{https://shadow-dream.github.io/FMS}}}
}
\hypersetup{pdftitle={\thetitle},pdfauthor={Yingzhao Jian, Yize Gu, Hehe Fan}}

\begin{document}
\maketitle
\input{sec/0_abstract}   
\input{sec/1_intro}

\input{sec/3_method}

\begingroup
\raggedbottom
\setlength{\textfloatsep}{16pt plus 2pt minus 4pt}
\setlength{\dbltextfloatsep}{16pt plus 2pt minus 4pt}

\makeatletter
\renewcommand{\paragraph}{\@startsection{paragraph}{4}{\z@}{0.5em plus 1pt minus 1pt}{-1em}{\normalfont\normalsize\bfseries}}
\makeatother
\input{sec/4_experiments}

\input{sec/5_conclusion}
\endgroup

{
    \small
    \bibliographystyle{ieeenat_fullname}
    \bibliography{main}
}

\clearpage
\setcounter{page}{1}
\renewcommand{\thepage}{S\arabic{page}}
\maketitlesupplementary
\makeatletter
\renewcommand{\numberline}[1]{\makebox[\@tempdima][l]{#1.}}
\makeatother
\tableofcontents
\clearpage
\newpage

\input{sec/A_preliminaries}

\input{sec/B_relatedworks}

\input{sec/C_datasets}

\input{sec/D_implementation}

\input{sec/E_comparison}

\input{sec/F_experiments}

\clearpage
\raggedbottom
\makeatletter
\global\@colht=\textheight
\global\@colroom=\textheight
\global\vsize=\textheight
\makeatother
\input{sec/G_limitations}

\end{document}

%% file: preamble.tex
\newcommand{\tablelines}[2][c]{\raisebox{\dimexpr(\ht\strutbox-\dp\strutbox-\height+\depth)/2\relax}{\shortstack[#1]{#2}}}

%% file: sec/0_abstract.tex
\begin{abstract}

Motion streaming enables arbitrary-length synthesis by repeatedly extending motion history or refining future predictions. 
Despite this flexibility, existing methods often struggle to balance responsiveness and generation quality. 
Longer generation windows delay responses to changing conditions, whereas shorter windows can destabilize streaming, leading to jerky motion and stagnation. 
We identify overreliance on motion history as the root cause of this instability. 
Our key insight is that streaming needs \textbf{less history but more future}. 
To this end, we propose FMS (Future-driven Motion Streaming), which explicitly models history and future guidance strengths, and modulates them through diffusion noise levels. Based on this design, we develop a future-driven test-time optimization strategy to optimize unexecuted future predictions for precise control. We further represent motion in absolute coordinates to enhance spatial interaction modeling. Together, these designs support high-fidelity, controllable motion across diverse interaction tasks.                                                                                                                   
FMS reduces FID by 36.0\%\footnote{BiBo and FMS with TTO use root position control on HumanML3D.} and sparse-keyframe control error by 73.0\%, while remaining real-time responsive to changing conditions. FMS also reduces position error by 80.5\% in human--scene interaction and improves text alignment by 10.4\% in \mbox{human--human interaction, respectively.}

\end{abstract}

%% file: sec/1_intro.tex
\section{Introduction}
\label{sec:intro}

\begin{figure*}[t]
    \centering
    \includegraphics[width=\linewidth]{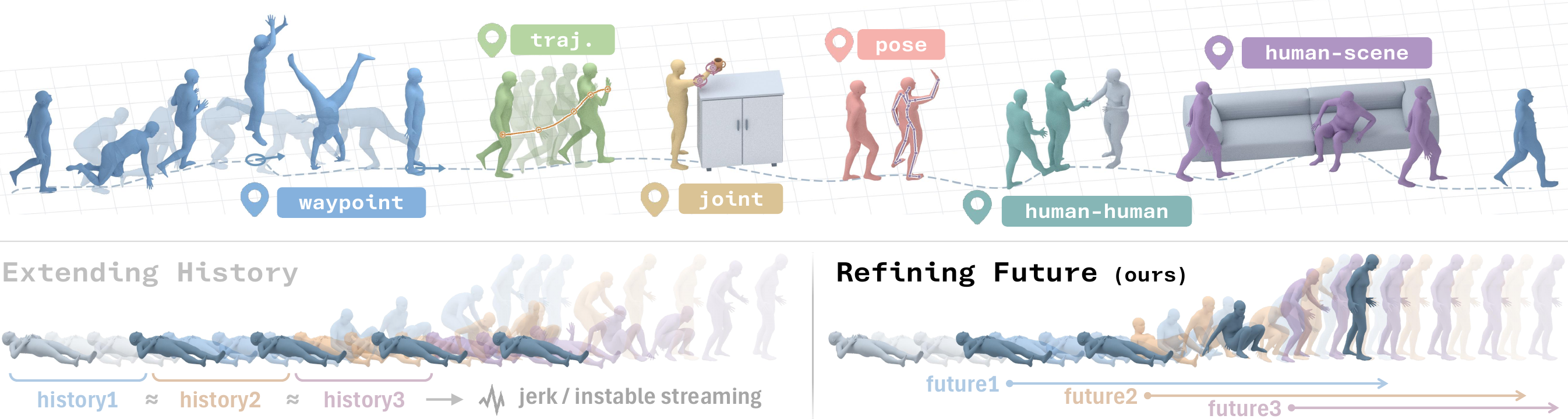}
    \vspace{-2mm}
    \caption{\textbf{Comparison of history extension and future refinement.} (Top) FMS enables stable, real-time responsive motion streaming with diverse control signals and interaction capabilities. (Bottom) History-driven streaming can produce inconsistent future plans, leading to instability. In contrast, future-driven streaming retains and refines unexecuted predictions, maintaining continuous motion progression.}
    \label{fig:1}
    \vspace{-3mm}
\end{figure*}

Motion generation is increasingly moving beyond fixed-length synthesis~\cite{petrovich2022temos,tevet2023human,chen2023executing,guo2024momask} toward streaming~\cite{dai2024motionlcm}, which aims to produce high-quality motion continuously while adapting promptly to changing conditions. Responsive and controllable streaming is essential to applications in video games, digital actors~\cite{zhang2025primal,zhao2026ardy}, and human robots~\cite{jian2026bibo,ji2025towards}. In these scenarios, generators are expected to accommodate evolving instructions~\cite{zhao2025dartcontrol,cai2026flooddiffusion} and spatial constraints~\cite{wan2024tlcontrol,cohan2024flexible} while maintaining temporal coherence~\cite{athanasiou2022teach,barquero2024flowmdm}. Beyond these applications, motion streaming also lays the groundwork for downstream human interaction research~\cite{ye2026remogen,interact2ar2026}, ranging from scene perception~\cite{starke2019nsm,jiang2024trumans} to multi-agent collaboration.

Pioneering efforts in motion streaming follow a history-extension paradigm. Block-based methods~\cite{zhao2025dartcontrol,tevet2025closd,jian2026bibo,zhao2026ardy} extend motion in chunks, while autoregressive token predictors~\cite{zhang2023t2mgpt,jiang2023motiongpt,xiao2025motionstreamer} predict the next motion token. More recent approaches~\cite{yu2026causal,cai2026flooddiffusion,cai2026flooddiffusion2} adopt Diffusion Forcing~\cite{chen2024diffusionforcing} to retain partially denoised future motion and distribute denoising across streaming steps. This reduces the computational cost of continuous generation. Despite these advances, existing methods still face a fundamental trade-off between responsiveness and motion quality~\cite{ye2026remogen}. Longer generation windows delay responses to changing conditions, whereas shorter windows can destabilize streaming, leading to jerky motion and stagnation.

We attribute this instability to the overreliance on motion history. As the sliding window advances, historical context constantly changes. Excessive reliance on this changing context can repeatedly shift future predictions, leading to incoherent future trajectories across updates. In contrast, retaining and refining unexecuted future motion provides a more consistent basis for subsequent generation. This motivates our key insight: \textbf{motion streaming needs less history, but more future}.

To this end, we propose FMS, a \textbf{F}uture-driven \textbf{M}otion \textbf{S}treaming framework that prioritizes future guidance for high-fidelity, controllable, and responsive motion generation. FMS retains future motion plans across streaming updates and reduces their dependence on historical context through noise-level modulation and variable-length conditioning. This allows retained future predictions to provide more consistent guidance for continuous generation. Future-driven control TTO optimizes unexecuted motion under spatial constraints to improve control precision while preserving motion naturalness.

FMS further employs an absolute-coordinate motion representation to preserve explicit global spatial relationships, facilitating spatial control and interaction modeling. Building on this design, FMS extends responsive motion generation to interactions with static scenes and dynamic actors by incorporating continuously updated observations as streaming conditions.

Experiments across seven datasets demonstrate that FMS maintains high motion quality and real-time responsiveness under continuously changing conditions. On a common HumanML3D spatial control task, FMS achieves 36.0\% lower FID than a streaming comparison method, and it reduces the next-best sparse-keyframe control error by 73.0\%. We further adapt FMS to downstream tasks, improving both human--scene and human--human interaction.

In summary, our contributions are threefold:
\begin{itemize}
    \item We identify excessive historical dependence as a source of streaming instability. This motivates the principle of less history and more future for stable motion streaming.

    \item We propose FMS (\textbf{F}uture-driven \textbf{M}otion \textbf{S}treaming) with future-driven control TTO for stable, high-quality streaming with precise and responsive control.

    \item FMS achieves state-of-the-art performance in streaming synthesis and downstream interaction tasks.
\end{itemize}

%% file: sec/3_method.tex
\begin{figure*}[t]
    \centering
    \includegraphics[width=\linewidth]{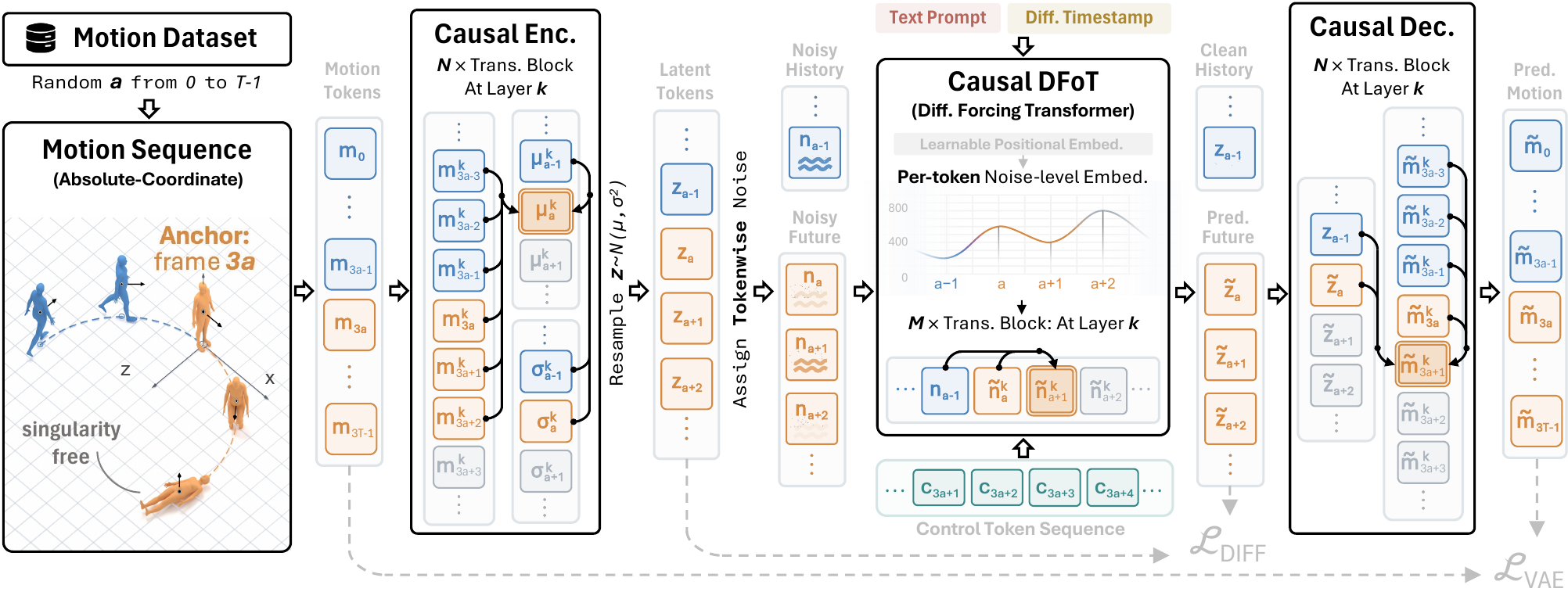}
    \caption{\textbf{Overview of FMS.} FMS combines $A^3$VAE with a controllable causal Diffusion Forcing Transformer (DFoT)~\cite{song2025history}. $A^3$VAE encodes randomly aligned absolute-coordinate motion into latent tokens, each representing three frames. The DFoT uses token-wise noise scheduling and causal attention to denoise future latents conditioned on text, spatial controls, and history. The VAE decoder jointly reconstructs motion from clean historical and predicted future latents. Blue, orange, and gray indicate historical, future, and causally masked tokens, respectively.}
    \label{fig:2}
\end{figure*}

\section{Method}
\label{sec:method}
FMS is a \textbf{F}uture-driven \textbf{M}otion \textbf{S}treaming framework for stable, real-time responsive motion generation.
As shown in Figure~\ref{fig:2}, FMS is based on a latent diffusion model~\cite{rombach2022high,chen2023executing} comprising an Alignment-Augmented Absolute-Coordinate VAE ($A^3$VAE) and a controllable causal Diffusion Forcing Transformer (DFoT)~\cite{song2025history}. It applies future-driven control TTO for precise spatial control and uses Transfer VAE Training (TVT)~\cite{yi2025tvt} to adapt to downstream interaction tasks. Appendix~\ref{app:implementation} gives the implementation details.

\subsection{\texorpdfstring{$A^3$VAE}{A3VAE}}
\label{sec:a3vae}
Our causal Transformer VAE~\cite{vaswani2017attention}, $A^3$VAE, encodes motion sequences $\{m_t\}_{t=0}^{3T-1}$ (30\,fps, 22-joint SMPL~\cite{loper2015smpl}) into latent tokens $\{z_i\}_{i=0}^{T-1}$, where $T$ is the latent sequence length. Training uses randomly aligned motions and the VAE objective $\mathcal{L}_{\mathrm{VAE}}$. Decoding uses position--velocity interpolation to improve reconstruction accuracy.

\paragraph{Motion Representation.} Prior methods for absolute-coordinate motion generation~\cite{hernandez2019inpainting,meng2025absolute} typically use position-only representations. These representations can lead to unstable bone lengths~\cite{pavllo2018quaternet} during streaming and provide insufficient information for reconstructing body surfaces in spatial interactions. We introduce a 268-dimensional representation:
\begin{equation}
    m_t
    =
    \left[
        p_t,\,
        v_t,\,
        r_t,\,
        \theta_t,\,
        f_t
    \right]
    \in \mathbb{R}^{268}.
    \label{eq:motion_representation}
\end{equation}
Here, $p_t,v_t\in\mathbb{R}^{66}$ denote joint positions and velocities, respectively. $r_t\in\mathbb{R}^{6}$ encodes root orientation in the window coordinate system, while $\theta_t\in\mathbb{R}^{126}$ represents parent-relative joint rotations. All rotations use a 6D representation~\cite{zhou2019continuity}. Finally, $f_t\in\mathbb{R}^{4}$ encodes foot-contact indicators~\cite{guo2022tm2t}.

\paragraph{Alignment-Augmented Training.} We randomly select an anchor index $a\in\{0,\ldots,T-1\}$ from each motion window. The root heading of frame $3a$ determines a yaw rotation $Q_a$, while its pelvis position defines a horizontal translation $b_a$. We apply the transformation to all frames:
\begin{equation}
    \begin{aligned}
        p_{t,j}' = Q_a(p_{t,j}-b_a),\quad
        v_{t,j}' = Q_a v_{t,j}.
    \end{aligned}
    \label{eq:random_alignment}
\end{equation}
Here, $p_{t,j}$ and $v_{t,j}$ denote the position and velocity of joint $j$, respectively. $r_t$ is also rotated by $Q_a$ before conversion to its 6D representation.

\paragraph{Position--velocity Interpolation.}
We fuse decoded joint positions $\hat p_t$ with a velocity-based update from the preceding output positions:
\begin{equation}
    \begin{aligned}
        \tilde p_t = \tfrac{1}{2}\hat p_t
        + \tfrac{1}{2}(\tilde p_{t-1}+\hat v_t), \quad
        \tilde v_t = \tilde p_t-\tilde p_{t-1}.
    \end{aligned}
    \label{eq:position_velocity_interpolation}
\end{equation}
Here, $\hat v_t$ denotes decoded per-frame displacements. During streaming, the recursion is initialized from the last executed frame. This maintains position--velocity consistency while limiting accumulated integration drift.

\subsection{Controllable DFoT}
\label{sec:controllable_ldm}
The denoiser $\mathcal{D}_{\phi}$ uses a causal Transformer~\cite{vaswani2017attention} with learnable parameters $\phi$. Given the latent sequence $\{z_i\}_{i=0}^{T-1}$ of the $A^3$VAE, we divide it into history $\{z_i\}_{i<a}$ and future $\{z_i\}_{i\geq a}$, where $a$ denotes the latent index corresponding to the anchor frame.

\paragraph{Diffusion Forcing.}
During training with Diffusion Forcing~\cite{chen2024diffusionforcing}, each latent token $z_i$ is independently perturbed by Gaussian noise $\epsilon_i$ at a randomly sampled diffusion timestep $\tau_i$, yielding a noisy token $n_i$. The denoiser predicts the added noise for future tokens:
\[
\{\widehat{\epsilon}_i\}_{i\geq a}
=
\mathcal{D}_{\phi}
\left(
\{n_i,\tau_i\}_{i\geq a}
\mid
c,\mathcal{C},\{n_i,\tau_i\}_{i<a}
\right),
\]
where $\widehat{\epsilon}_i$ denotes the predicted noise for $n_i$, $c$ is the text prompt, and $\mathcal{C}$ represents spatial controls. The denoiser $\mathcal{D}_{\phi}$ is optimized using the diffusion noise-prediction loss $\mathcal{L}_{\mathrm{diff}}$~\cite{ho2020denoising}.

\paragraph{Spatial Control.} We support four types of spatial controls: XZ navigation waypoints with facing directions, sparse joint targets, continuous joint trajectories~\cite{xie2024omnicontrol,wan2024tlcontrol}, and full-body keyframes~\cite{rempe2026kimodo,zhao2026ardy}. During training, spatial controls are randomly sampled with a progressively increasing probability.

\subsection{Streaming with Future-driven control TTO}
\label{sec:streaming}

\begin{algorithm}[t]
\caption{Streaming with future-driven control TTO.}
\label{alg:df-tto}
\renewcommand{\algorithmicrequire}{\textbf{Input}}
\renewcommand{\algorithmicensure}{\textbf{Output}}
\renewcommand{\algorithmiccomment}[1]{\hfill{\footnotesize\sffamily\itshape #1}}
\footnotesize
\begin{algorithmic}[1]
\REQUIRE Control target $\mathcal{C}$,
    streaming steps $T$ and block size $\beta$, TTO steps $K$ and step size $\eta$
\ENSURE Generated motion $X$
\STATE $X\gets[\,]; H, U\gets\operatorname{InitMotion}()$
\FOR[Streaming]{$t=1,\ldots,T$}
    \STATE $h,u\gets\operatorname{Encoder}(H,U)$
    \STATE $\hat{u}\gets\operatorname{DiffusionForcing}(h,u,\mathcal{C}[t])$
    \FOR[TTO]{$k=1,\ldots,K$}
        \STATE $\rule[-0.2ex]{0.8em}{0.4pt}, \hat{U}\gets\operatorname{Decoder}(h,\hat{u})$
        \STATE $\hat{u}\gets \hat{u} -\eta\nabla_{\hat{u}} \operatorname{ControlLoss}(\mathcal{C}[t],\hat{U})$
    \ENDFOR
    \STATE $\rule[-0.2ex]{0.8em}{0.4pt}, \hat{U}\gets\operatorname{Decoder}(h,\hat{u})$
    \STATE $B, H, U \gets \hat{U}[:\beta],H[\beta:], \hat{U}[\beta:]$
    \STATE $X, H \gets [X,B], [H,B]$
\ENDFOR
\STATE \textbf{return} $X$
\end{algorithmic}
\parbox{\linewidth}{\footnotesize
* Coordinate transforms omitted for clarity.
}

\end{algorithm}
\vspace{-5mm}

\paragraph{Streaming Inference.}
We concatenate the $3a$-frame history with retained future motion, align the sequence to the current anchor, and encode it into latent tokens. Historical tokens are assigned noise to modulate influence~\cite{song2025history}, while future tokens generally receive progressively increasing noise levels to enable flexible refinement. DFoT iteratively denoises the resulting tokens to generate clean future motion. Details are given in Appendix~\ref{app:impl-profiles}.

For future-only inference, we set $a=0$ or feed the denoiser pure noise $\epsilon_i$ in all history slots (Appendix~\ref{app:impl-profiles}).

\paragraph{Future-driven control TTO.}
As shown in Algorithm~\ref{alg:df-tto}, at each streaming step, future-driven control TTO updates the unexecuted motion latents to reduce deviations from spatial targets. Optimizing the latents preserves pose plausibility, while diffusion refinement in the next update maintains motion continuity. Related work uses test-time optimization~\cite{karunratanakul2024optimizing,wan2024tlcontrol,zhao2025dartcontrol} for spatial control. FMS distributes this optimization across streaming updates for precise control with low latency.

\begin{figure}[t]
  \centering
  \includegraphics[width=0.95\linewidth]{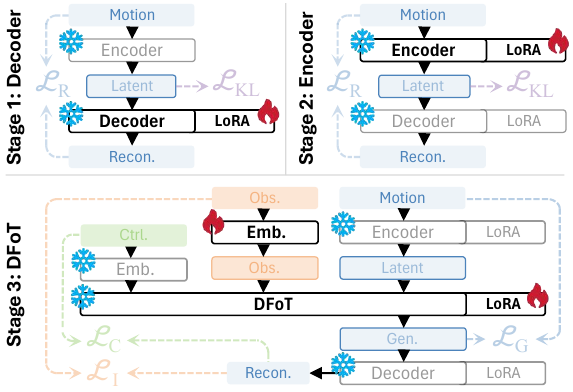}
    \caption{\textbf{3-stage interaction fine-tuning with TVT.} The first two stages adapt the VAE through Transfer VAE Training (TVT)~\cite{yi2025tvt}, while the third stage introduces interaction conditioning into the diffusion model. Snowflakes mark frozen modules and flames mark trainable modules. LoRA~\cite{hu2022lora} adapts pretrained layers.}
  \label{fig:single-column}
\end{figure}

\subsection{Interaction Fine-Tuning}
\label{sec:interaction_finetuning}

We extend FMS to human--scene interaction (HSI)~\cite{wang2022humanise,cen2024generating,huang2023scenediffuser} and human--human interaction (HHI)~\cite{wang2025timotion,interact2ar2026} by incorporating scene and partner motion observations as additional conditions.

Specifically, for HSI, scene geometry is encoded as voxel embeddings~\cite{jiang2024trumans,ye2026remogen}, while HHI directly encodes the partner's absolute-coordinate motion sequence~\cite{liang2024intergen}. These observations are incorporated through cross-attention~\cite{ye2026remogen}, with additional causal attention for HHI.

We use Transfer VAE Training (TVT)~\cite{yi2025tvt} to adapt FMS to interactions (Figure~\ref{fig:single-column}). The first two stages sequentially adapt the VAE decoder and encoder using reconstruction loss $\mathcal{L}_R$ and KL regularization $\mathcal{L}_{KL}$. The third stage introduces interaction conditioning into the diffusion model with control loss $\mathcal{L}_C$, interaction loss $\mathcal{L}_I$, and generation loss $\mathcal{L}_G$. This preserves the pretrained latent space and maintains compatibility with the diffusion model during interaction-specific adaptation. Details are given in Appendix~\ref{app:impl-interaction}.

%% file: sec/4_experiments.tex
\begin{figure*}[t]
\centering
\begin{minipage}[c]{0.38\textwidth}
    \centering
    \captionsetup{skip=6.3pt}
    \captionof{table}{\textbf{Impact of historical conditioning and future refinement
    on long-horizon motion generation with FMS.} History denotes executed motion.
    Future denotes retained predictions.
    $\downarrow$ means lower is better and $\uparrow$ means higher is better.
    \textbf{Bold} marks the best score and \underline{underlining} the second best.}
    \label{tab:history_future_carry}
    \setlength{\tabcolsep}{1.5pt}
    \scriptsize
    \begin{tabular}{lccccc}
    \toprule
    \textbf{Method} & \textbf{FID} $\downarrow$ & \textbf{MM} $\downarrow$ &
    \textbf{R@1} $\uparrow$ & \textbf{R@2} $\uparrow$ & \textbf{R@3} $\uparrow$ \\
    \midrule
    History only & 149.350 & 19.273 & 32.20 & 42.37 & 50.00 \\
    Clean history + future & \underline{117.788} & 18.259 & 37.29 & 50.00 & 58.47 \\
    Future only & 124.549 & \underline{17.635} & \underline{39.83} & \underline{56.78} & \underline{62.71} \\
    Noisy history + future & \textbf{112.503} & \textbf{17.596} &
    \textbf{41.10} & \textbf{58.05} & \textbf{63.98} \\
    \bottomrule
    \end{tabular}
\end{minipage}\hfill
\begin{minipage}[c]{0.60\textwidth}
    \centering
    \includegraphics[width=\linewidth]{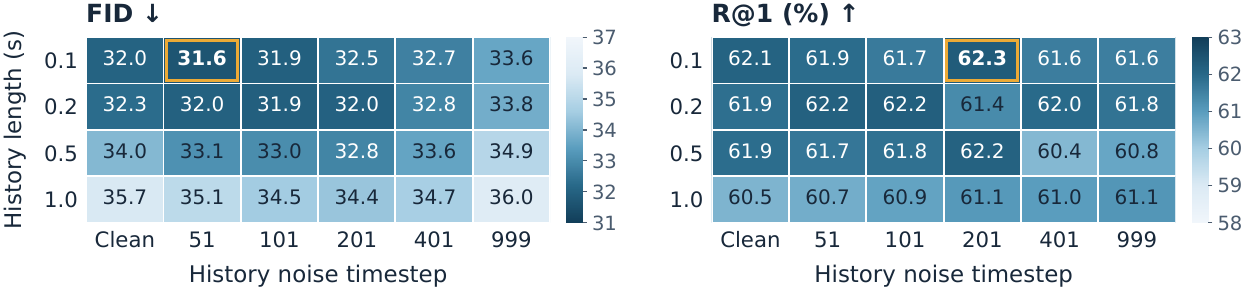}
    \caption{\textbf{Impact of history length and noise on motion quality.} Rows give
    history length (s) and columns give noise timesteps.
    ``Clean'' uses unperturbed history. Outlines mark the best scores.
    Results show that appropriately reducing the strength of historical guidance
    benefits motion generation.}
    \label{fig:history_length}
\end{minipage}
\end{figure*}

\begin{figure*}[t]
    \centering
    \includegraphics[width=\textwidth]{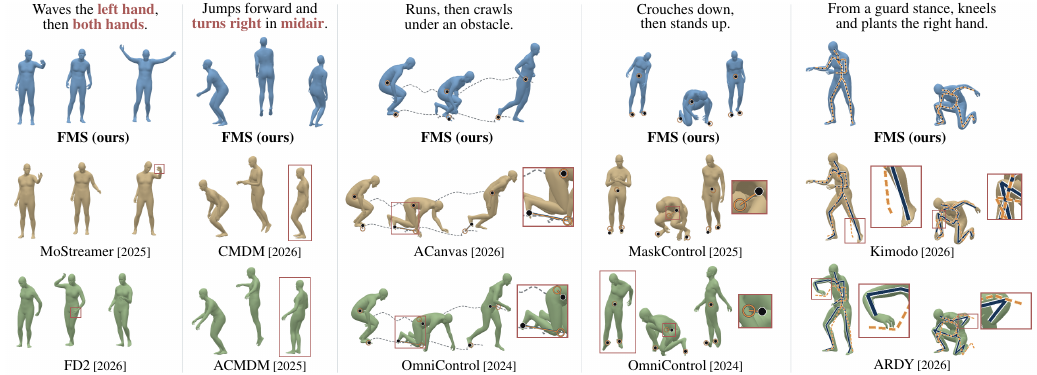}
    \caption{\textbf{Qualitative comparison of motion generation and spatial control.}
    The first two panels show text-only motion generation, while the remaining three illustrate joint trajectory control and sparse joint keyframe control alongside full-body keyframe control. Orange circles and dark dots indicate target and generated joint positions, respectively, with connecting lines marking their deviations. Dashed curves trace target joint trajectories, and red boxes highlight local control differences.}
    \label{fig:qualitative_comparison}
\end{figure*}

\section{Experiments}

We pretrain FMS on HumanML3D~\cite{guo2022generating}, following the SMPL-based motion processing of~\citet{xiao2025motionstreamer}. Our experiments first examine the roles of historical conditioning and future trajectory refinement in continuous motion streaming. We also compare FMS with existing methods on motion generation quality and spatial control accuracy and evaluate it on human--scene and human--human interaction tasks.

\subsection{History Extension vs.\ Future Refinement}
\label{sec:history_future}

\paragraph{Setting.}
To investigate the impact of historical conditioning
and retained future prediction on long-horizon motion streaming, we evaluate the synthesis performance of FMS on four configurations: \textbf{(1) History only} relies on executed history without future reuse. \textbf{(2) Clean history + future} adds future refinement to examine whether the two forms of guidance are complementary. \textbf{(3) Future only} removes historical conditions from the denoiser. \textbf{(4) Noisy history + future} attenuates them via noise scheduling. We measure motion fidelity across history lengths and noise levels. This comparison characterizes the trade-off between history extension and future refinement. These experiments use HumanML3D~\cite{guo2022generating}. More details are provided in Appendices~\ref{app:datasets}--~\ref{app:comparisons}.

\paragraph{Metrics.}
Following established text-to-motion evaluation protocols~\cite{xiao2025motionstreamer}, we use
Fréchet Inception Distance (FID)~\cite{heusel2017gans} to measure distribution similarity with ground-truth motions. We measure text--motion alignment with multimodal matching distance (MM)~\cite{guo2022tm2t} and top-$k$ R-precision (R@$k$)~\cite{guo2022generating,jian2026bibo}. The results use the TMR~\cite{petrovich2023tmr}.

\paragraph{Main Results.}

The results in Table~\ref{tab:history_future_carry} demonstrate the importance of future trajectory reuse in long-horizon motion generation. Compared with History only, Clean history + future reduces FID from 149.350 to 117.788, demonstrating the benefit of combining historical conditioning with future refinement. However, Future only achieves higher R-precision than Clean history + future, despite having a higher FID. Noisy history + future achieves the best performance across all reported metrics, with an FID of 112.503 and R@1 of 41.10\%. These results reveal the complementary roles of historical information and retained future predictions, while indicating that excessive historical conditioning can limit generation quality.

The results in Figure~\ref{fig:history_length} further illustrate the effects of history length and noise level. A shorter history of 0.1 seconds achieves the best FID and R@1, at noise levels 51 and 201, respectively. Notably, longer or cleaner history fails to consistently improve generation quality, highlighting the importance of balancing historical conditioning and future trajectory guidance. Together, these findings support our central insight that motion streaming benefits from less reliance on history and greater emphasis on future refinement.

\subsection{Motion Generation}
\label{motion generation}

\paragraph{Setting.}
We conduct experiments on HumanML3D~\cite{guo2022generating} to evaluate motion synthesis quality and spatial control accuracy, while long-horizon streaming performance under changing text prompts~\citep[e.g.][]{shafir2024priormdm,barquero2024flowmdm} is assessed on BABEL~\cite{punnakkal2021babel}. We also compare the visual quality of generated motions with existing methods. 
Details on datasets, implementation and comparison method are provided in Appendices~\ref{app:datasets}--~\ref{app:comparisons}.

\paragraph{Metrics.}
We use the FID and R-precision metrics introduced in Section~\ref{sec:history_future}, alongside MM and Diversity~\cite{guo2022tm2t}. Spatial control is evaluated using MPJPE~\cite{zhao2026ardy} and strict success rates (SR5 and SR10). For BABEL, we additionally report Motion FID (M.FID) and Transition FID (T.FID)~\cite{barquero2024flowmdm,xiao2025motionstreamer} to assess long-horizon motion quality and transitions, together with mean control error (C. mean)~\cite{zhao2026ardy} and PCK20~\cite{aksan2019structured} for spatial accuracy.

\paragraph{Comparison Methods.}
On HumanML3D, we compare FMS with fixed-length~\cite{tevet2023human,karunratanakul2023guided,xie2024omnicontrol,pinyoanuntapong2025maskcontrol,rempe2026kimodo}, block-based~\cite{meng2025absolute,zhao2025dartcontrol,jian2026bibo,yu2026causal,zhao2026ardy,ling2026animatecanvas}, and token-streaming generators~\cite{xiao2025motionstreamer,cai2026flooddiffusion2}. On BABEL, we compare FMS with CMDM~\cite{yu2026causal}, ACanvas~\cite{ling2026animatecanvas}, ARDY~\cite{zhao2026ardy}, FloodDiffusion 2 (FD2)~\cite{cai2026flooddiffusion2}, and ACMDM~\cite{meng2025absolute} under changing text prompts. On both datasets, we measure generation quality for all methods and control accuracy on the tasks each method supports.

\begin{table*}[t]
\centering
\caption{\textbf{Comparison with state-of-the-art methods for motion generation and spatial control on the HumanML3D test set.} We evaluate motion quality and control accuracy. Mode reports fixed for fixed-length generation and block or token for the two streaming modes. MM, Div., and SR denote Multimodal Distance, Diversity, and success rate, respectively; MPJPE is reported in cm, and SR5/SR10 are success rates at 5/10 cm. TTO denotes test-time optimization. $\uparrow$, $\downarrow$, and $\rightarrow$ indicate that larger, smaller, and closer-to-ground-truth values are preferred, respectively. Values marked $^{a}$ are directly set coordinates and excluded from ranking. \textbf{Bold} and \underline{underline} represent the best and second-best performance, excluding ground truth. FMS achieves high control precision while preserving motion naturalness in streaming.}
\label{tab:motion_generation_protocol_c}
\label{tab:control-main}
\scriptsize
\setlength{\tabcolsep}{2pt}
\renewcommand{\arraystretch}{1.12}
\begin{tabular}{llccccccccccccc}
\toprule
 & & \multicolumn{4}{c}{\textbf{Motion Quality}} & \multicolumn{2}{c}{\textbf{Root XYZ}} & \multicolumn{2}{c}{\textbf{Dense trajectories}} & \multicolumn{2}{c}{\textbf{Sparse keyframes}} & \multicolumn{2}{c}{\textbf{Full-body pose}} & \textbf{Root XZ} \\
\cmidrule(lr){3-6}\cmidrule(lr){7-8}\cmidrule(lr){9-10}\cmidrule(lr){11-12}\cmidrule(lr){13-14}\cmidrule(lr){15-15}
\textbf{Method} & \textbf{Mode} & \textbf{FID $\downarrow$} & \textbf{R@1 / 2 / 3 $\uparrow$} & \textbf{MM $\downarrow$} & \textbf{Div. $\rightarrow$} & \textbf{MPJPE $\downarrow$} & \textbf{SR5 $\uparrow$} & \textbf{MPJPE $\downarrow$} & \textbf{SR5 $\uparrow$} & \textbf{MPJPE $\downarrow$} & \textbf{SR5 $\uparrow$} & \textbf{MPJPE $\downarrow$} & \textbf{SR5 $\uparrow$} & \textbf{SR10 $\uparrow$} \\
\midrule
\textit{Ground truth} & & \textit{0.000} & \textit{68.88 / 84.14 / 90.33} & \textit{14.574} & \textit{24.930} & \textit{0.00} & \textit{100.00} & \textit{0.00} & \textit{100.00} & \textit{0.00} & \textit{100.00} & \textit{0.00} & \textit{100.00} & \textit{100.00} \\
\midrule
MoStreamer~\cite{xiao2025motionstreamer} & token & 43.677 & 51.79 / 69.28 / 78.27 & 17.212 & \underline{24.848} & -- & -- & -- & -- & -- & -- & -- & -- & -- \\
ACMDM~\cite{meng2025absolute} & block & 107.822 & 46.83 / 61.98 / 69.86 & 18.385 & 23.986 & 2.61 & 60.8 & 74.38 & 6.3 & 34.55 & 4.0 & 105.98 & 0.1 & 6.0 \\
DartControl~\cite{zhao2025dartcontrol} & block & 55.048 & 49.97 / 67.32 / 76.33 & 17.803 & 24.741 & 2.57 & \underline{60.9} & 5.80 & 11.6 & \underline{3.00} & \underline{60.4} & 5.58 & 13.5 & 83.0 \\
BiBo~\cite{jian2026bibo} & block & 54.529 & 60.02 / \textbf{78.12} / \textbf{85.80} & 16.397 & 24.701 & 17.75 & 4.5 & -- & -- & 31.96 & 2.4 & -- & -- & 20.6 \\
CMDM~\cite{yu2026causal} & block & 68.691 & \underline{60.65} / 76.38 / 83.89 & 16.675 & 24.120 & -- & -- & -- & -- & -- & -- & -- & -- & -- \\
ARDY~\cite{zhao2026ardy} & block & 122.736 & 35.50 / 51.46 / 60.27 & 19.977 & 22.741 & 3.77 & 8.3 & 14.41 & 1.0 & 10.00 & 6.0 & 9.62 & 0.0 & \underline{86.0} \\
FD2~\cite{cai2026flooddiffusion2} & token & 51.382 & 53.47 / 68.93 / 77.22 & 17.304 & 24.632 & -- & -- & -- & -- & -- & -- & -- & -- & 100.0$^a$ \\
ACanvas~\cite{ling2026animatecanvas} & block & 85.660 & 55.84 / 72.51 / 80.26 & 17.491 & 23.888 & 0.00$^{a}$ & 100.0$^{a}$ & 4.70 & 11.6 & 11.12 & 11.4 & 4.80 & 0.0 & 100.0$^{a}$ \\
\midrule
MDM~\cite{tevet2023human} & fixed & 60.449 & 48.89 / 67.72 / 76.74 & 17.709 & 24.531 & -- & -- & -- & -- & -- & -- & -- & -- & -- \\
GMD~\cite{karunratanakul2023guided} & fixed & 103.120 & 45.62 / 63.39 / 72.56 & 18.825 & 23.919 & -- & -- & -- & -- & 69.94 & 2.2 & -- & -- & 33.3 \\
OmniControl~\cite{xie2024omnicontrol} & fixed & 56.527 & 51.06 / 68.28 / 77.62 & 17.698 & 24.561 & 6.32 & 27.0 & 14.74 & 3.7 & 4.29 & 47.8 & 7.47 & \underline{28.5} & -- \\
MaskControl~\cite{pinyoanuntapong2025maskcontrol} & fixed & 46.575 & 56.87 / 74.90 / 82.65 & 16.851 & 24.719 & \underline{2.35} & 56.2 & \underline{1.52} & \underline{61.5} & 4.44 & 26.9 & \underline{3.47} & 15.3 & -- \\
Kimodo~\cite{rempe2026kimodo} & fixed & 68.952 & 41.99 / 57.91 / 66.39 & 19.053 & 24.623 & 10.76 & 1.8 & 13.32 & 0.2 & 18.32 & 2.3 & 5.16 & 2.2 & 100.0$^a$ \\
\midrule
\textbf{FMS (ours)} & token & \textbf{29.925} & 60.55 / \underline{77.42} / 85.73 & \textbf{16.131} & 25.072 & \textbf{0.91} & \textbf{77.2} & \textbf{0.90} & \textbf{71.8} & \textbf{0.81} & \textbf{93.1} & \textbf{1.79} & \textbf{77.0} & \textbf{94.8} \\
FMS (ours, w/o TTO) & token & \underline{31.412} & \textbf{60.90} / 77.37 / \underline{85.78} & \underline{16.144} & \textbf{24.997} & 4.14 & 27.2 & 8.34 & 4.6 & 9.58 & 13.4 & 6.54 & 10.9 & 45.1 \\
\bottomrule
\end{tabular}
\end{table*}

\begin{table}[t]
\centering
\caption{\textbf{Comparison with existing leading methods for long-sequence motion generation and control on BABEL.} We evaluate long-sequence motion quality and spatial control accuracy. M.FID assesses quality over complete streams, as in Table~\ref{tab:history_future_carry}. T.FID assesses transitions. C. mean is the mean control error in cm, and PCK20 is the percentage of control points within 20 cm. $\uparrow$ and $\downarrow$ indicate that larger and smaller values are preferred, respectively. Values marked $^{a}$ are directly set coordinates and excluded from ranking. \textbf{Bold} and \underline{underline} represent the best and second-best performance, excluding ground truth.}
\label{tab:babel_long_sequence}
\scriptsize
\setlength{\tabcolsep}{1.5pt}
\renewcommand{\arraystretch}{1.12}
\begin{tabular}{lccccc}
\toprule
\textbf{Method} & \textbf{M.FID $\downarrow$} & \textbf{T.FID $\downarrow$} & \textbf{R@1 / 2 / 3 $\uparrow$} & \textbf{C. mean $\downarrow$} & \textbf{PCK20 $\uparrow$} \\
\midrule
\textit{Ground truth} & \textit{0.000} & \textit{0.000} & \textit{44.00 / 61.54 / 73.30} & \textit{0.00} & \textit{100.00} \\
\midrule
CMDM~\cite{yu2026causal} & 113.163 & \underline{69.685} & 36.20 / 53.05 / 62.44 & -- & -- \\
ACanvas~\cite{ling2026animatecanvas} & \underline{98.695} & 73.780 & \underline{40.05} / \underline{57.01} / \underline{66.74} & 6.121 & 96.409 \\
FD2~\cite{cai2026flooddiffusion2} & 159.345 & 134.866 & 21.27 / 33.60 / 39.59 & 0$^{a}$ & 100.000$^{a}$ \\
ARDY~\cite{zhao2026ardy} & 154.348 & 131.616 & 26.81 / 40.84 / 48.98 & 16.736 & 71.958 \\
ACMDM~\cite{meng2025absolute} & 126.463 & 88.669 & 35.86 / 51.92 / 61.99 & \underline{2.366} & \underline{99.731} \\
\midrule
\textbf{FMS (ours)} & \textbf{80.646} & \textbf{52.687} & \textbf{42.42} / \textbf{61.09} / \textbf{71.61} & \textbf{0.139} & \textbf{100.000} \\
\bottomrule
\end{tabular}
\end{table}

\paragraph{Main Results.}
FMS, a full-body controllable streaming method, achieves 36.0\% lower FID than BiBo~\cite{jian2026bibo} on the common spatial control task in Table~\ref{app:tab-hml-spatial-targets}. In Table~\ref{tab:motion_generation_protocol_c}, it reduces MPJPE by 73.0\% for sparse keyframes and 40.8\% for dense trajectories relative to the next-best method on each task. Future-driven TTO effectively improves spatial accuracy across all control tasks.

As shown in Table~\ref{tab:babel_long_sequence}, FMS achieves an M.FID of 80.646 and a T.FID of 52.687. These scores improve upon the existing leading methods ACanvas~\cite{ling2026animatecanvas} and CMDM~\cite{yu2026causal} by 18.3\% and 24.4\%, respectively. Relative to ACanvas, FMS improves R-precision from 40.05/57.01/66.74\% to 42.42/61.09/71.61\% and reduces mean spatial control error from 6.121 to 0.139\,cm. These results demonstrate the effectiveness of future-driven streaming in maintaining motion quality and continuity across changing text prompts.

\paragraph{Qualitative Results.}

As shown in Figure~\ref{fig:qualitative_comparison}, FMS captures both the transition from one-handed to two-handed waving and a jump with a mid-air turn, whereas approaches such as MoStreamer~\cite{xiao2025motionstreamer} and CMDM~\cite{yu2026causal} fail to follow these dynamic changes. For spatial control, FMS with TTO closely tracks the specified trajectories and keyframe targets during crawling and bending motions alongside kicking actions, while models including OmniControl~\cite{xie2024omnicontrol} and Kimodo~\cite{rempe2026kimodo} exhibit visible deviations. Overall, these results demonstrate the effectiveness of FMS in generating coherent motions and achieving accurate spatial control.

\paragraph{Ablation Study.}
We conduct ablation studies to evaluate the reconstruction performance of $A^3$VAE, along with the contributions of motion representations, random anchor alignment (AA), and position--velocity interpolation (PVI). We compare our model with prior approaches utilizing skeleton-temporal convolutions (SALAD)~\cite{hong2025salad}, causal temporal convolutions (Causal TAE)~\cite{xiao2025motionstreamer}, and residual vector quantization designs (RVQ-VAE)~\cite{guo2024momask}. We evaluate them with different variants of $A^3$VAE on the HumanML3D test set. Reconstruction accuracy is evaluated by Global Mean Per Joint Position Error (Global MPJPE) and Root-Relative Mean Per Joint Position Error (RR-MPJPE)~\cite{cong2023physical} over 22 joints, which measure joint errors in global coordinates and relative to the root joint, respectively.

As shown in Table~\ref{tab:vae_reconstruction}, our complete $A^3$VAE achieves the best Global MPJPE of 7.915 mm, reducing the error by 71.1\% compared with MoStreamer’s causal temporal autoencoder (Causal TAE)~\cite{xiao2025motionstreamer}, the best competing method. Among different motion representations, Global-268 substantially outperforms Global-66~\cite{meng2025absolute} and achieves competitive root-relative reconstruction accuracy compared with relative representations. Incorporating AA improves global reconstruction accuracy, while PVI provides further improvements in both metrics. Together, AA and PVI reduce Global MPJPE by 32.0\% compared with the original Global-268 variant, while maintaining root-relative accuracy comparable to Relative-272~\cite{xiao2025motionstreamer}. These results demonstrate the effectiveness of the proposed designs in improving absolute-coordinate motion reconstruction.

\begin{table}[t]
\centering
\caption{\textbf{Comparison of motion reconstruction quality between $A^3$VAE variants and prior VAEs on HumanML3D.} We compare reconstruction accuracy and model size. G.JE and R.JE denote global and root-relative MPJPE in mm, respectively; AA and PVI denote random anchor alignment and position--velocity interpolation. $\downarrow$ indicates that smaller values are preferred. \textbf{Bold} and \underline{underline} represent the best and second-best performance. The results demonstrate the effectiveness of the proposed motion representation, AA, and PVI.}
\label{tab:vae_reconstruction}
\setlength{\tabcolsep}{5pt}
\renewcommand{\arraystretch}{1.15}
\scriptsize
\begin{tabular}{lcccc}
\toprule
\textbf{Method} & \textbf{Params (M)} & \textbf{Latent (3\,s)}
& \textbf{G.JE $\downarrow$}
& \textbf{R.JE $\downarrow$} \\
\midrule
SALAD~\cite{hong2025salad}
& 0.163 & $30\times7\times32$ & 31.142 & 32.380 \\
Causal TAE~\cite{xiao2025motionstreamer} 
& 76.203 & $23\times16$ & 27.426 & 24.343 \\
RVQ-VAE~\cite{guo2024momask} 
& 21.010 & $15\times512$ & 40.905 & 32.087 \\
\midrule
\rowcolor{gray!30} \multicolumn{5}{l}{\textbf{FMS (ours, $A^3$VAE)}} \\
w/ Relative-272~\cite{xiao2025motionstreamer}
& 17.890 & $30\times64$ & 11.749 & \textbf{6.106} \\
w/ Global-66~\cite{meng2025absolute}
& 17.784 & $30\times64$ & 17.384 & 11.529 \\
w/ Global-268
& 17.888 & $30\times64$ & 11.640 & 6.324 \\
\quad + AA
& 17.888 & $30\times64$ & \underline{8.258} & 6.414 \\
\quad + AA \& PVI
& 17.888 & $30\times64$ & \textbf{7.915} & \underline{6.152} \\
\bottomrule
\end{tabular}\end{table}

\subsection{Interaction Streaming}
\label{sec:interaction_streaming}

We also study how FMS uses scene geometry to update future motion in human--scene interaction. In human--human interaction, the update relies on past partner observations.

\subsubsection{Human--Scene Interaction}
\label{sec:hsi}

\paragraph{Setting.}
Human--scene interaction requires natural motion generation and accurate spatial control under environmental constraints. To evaluate these capabilities of FMS in continuous interaction generation, we conduct experiments on three datasets: LINGO~\cite{jiang2024lingo}, TRUMANS~\cite{jiang2024trumans}, and SAMP~\cite{hassan2021samp}. We also visualize generated motions to examine their interactions with scene geometry. More details are provided in Appendices~\ref{app:datasets}--~\ref{app:comparisons}.

\paragraph{Metrics.}
We follow the FID and R-precision metrics introduced in Section~\ref{sec:history_future}. For spatial control, we report the mean and 95th-percentile control errors (C. mean and C. P95), computed as the Euclidean distances between generated joints and specified targets along constrained axes. Together, these two metrics capture both overall tracking accuracy and extreme deviations from target trajectories.

\paragraph{Comparison Methods.}
We compare FMS with state-of-the-art human--scene interaction methods covering scene-conditioned generation, interaction-guided optimization, and online interaction generation, represented by LINGO~\cite{jiang2024lingo}, DIP~\cite{gong2026diffusion}, and ReMoGen~\cite{ye2026remogen}, respectively.

\begin{figure}[t]
    \centering
    \includegraphics[width=\linewidth]{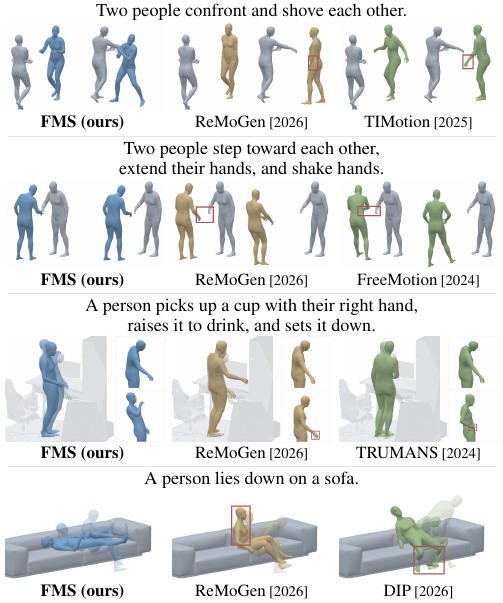}
    \caption{\textbf{Qualitative comparisons of human--human and human--scene interactions.}
    The upper panels show human--human interactions involving confrontation and handshaking. The lower panels illustrate human--scene interactions, including picking up a cup to drink and lying down on a sofa. Overlaid poses illustrate motion progression over time while red boxes highlight interaction errors in competing methods.}
    \label{fig:interaction-comparison}
\end{figure}

\paragraph{Main Results.}
As shown in Table~\ref{tab:hsi_full_control}, FMS consistently achieves the best generation quality and spatial control accuracy across all three datasets. Compared with ReMoGen~\cite{ye2026remogen}, FMS obtains lower FID on all three datasets while improving both mean and 95th-percentile control errors. On TRUMANS, FMS reduces mean position error by 80.5\%, from 63.112\,mm for HOSIG~\cite{yao2026hosig} to 12.314\,mm, and the 95th-percentile error from 309.573 to 48.573\,mm. On SAMP, FMS also achieves an FID of 49.579, improving upon ReMoGen by 9.1\%, together with the highest R-precision. These results demonstrate that FMS enables high-quality motion generation in continuous human--scene interactions, while TTO provides accurate spatial control.

\paragraph{Qualitative Results.}

As shown in Figure~\ref{fig:interaction-comparison}, FMS generates coherent human--scene interactions, including picking up a cup to drink and lying down on a sofa. Compared with competing methods including ReMoGen~\cite{ye2026remogen}, TRUMANS~\cite{jiang2024trumans}, and DIP~\cite{gong2026diffusion}, our model more faithfully executes the described actions while preserving smooth motion transitions and spatial consistency with surrounding objects.

\begin{table}[t]
\centering
\small
\setlength{\tabcolsep}{4pt}
\caption{\textbf{Comparison with state-of-the-art human--scene interaction methods on LINGO, TRUMANS, and SAMP.} We evaluate motion quality, text--motion alignment, and spatial control accuracy. C. mean and C. P95 denote the mean and 95th-percentile control error in mm, respectively. $\uparrow$ and $\downarrow$ indicate that larger and smaller values are preferred, respectively. \textbf{Bold} and \underline{underline} represent the best and second-best performance within each dataset, excluding ground truth.}
\label{tab:hsi_full_control}
\scriptsize
\begin{tabular}{lcccc}
\toprule
\textbf{Method} & \textbf{FID $\downarrow$} & \textbf{R@1 / 2 / 3 $\uparrow$} & \textbf{C. mean $\downarrow$} & \textbf{C. P95 $\downarrow$} \\
\midrule
\rowcolor{gray!30} \multicolumn{5}{l}{\textbf{LINGO}} \\
\textit{Ground truth} & \textit{0.000} & \textit{23.98 / 39.40 / 51.16} & \textit{0.00} & \textit{0.00} \\
\midrule
LINGO~\cite{jiang2024lingo} & 19.788 & 23.30 / 39.84 / 50.28 & 103.271 & 334.022  \\
ReMoGen~\cite{ye2026remogen} & \underline{2.412} & \underline{24.42 / 41.03 / 52.94} & \underline{23.340} & \underline{70.631}  \\
\midrule
\textbf{FMS (ours)} & \textbf{1.540} & \textbf{24.98 / 41.59 / 53.44} & \textbf{11.281} & \textbf{33.961}  \\
\midrule
\rowcolor{gray!30} \multicolumn{5}{l}{\textbf{TRUMANS}} \\
\textit{Ground truth} & \textit{0.000} & \textit{66.20 / 83.12 / 89.52} & \textit{0.00} & \textit{0.00} \\
\midrule
TRUMANS~\cite{jiang2024trumans} & 23.273 & 40.74 / 54.92 / 62.51 & 264.145 & 1145.152  \\
HOSIG~\cite{yao2026hosig} & 37.784 & 39.12 / 54.88 / 63.81 & \underline{63.112} & \underline{309.573}  \\
ReMoGen~\cite{ye2026remogen} & \underline{11.491} & \underline{42.99 / 58.53 / 68.26} & 100.814 & 425.478  \\
\midrule
\textbf{FMS (ours)} & \textbf{7.734} & \textbf{53.94 / 70.54 / 79.83} & \textbf{12.314} & \textbf{48.573} \\
\midrule
\rowcolor{gray!30} \multicolumn{5}{l}{\textbf{SAMP}} \\
\textit{Ground truth} & \textit{0.000} & \textit{28.67 / 45.33 / 57.33} & \textit{0.00} & \textit{0.00} \\
\midrule
SAMP~\cite{hassan2021samp} & 195.074 & 14.67 / 24.00 / 34.67 & 646.920 & 2429.660  \\
HGHOI~\cite{pi2023hierarchical} & 143.567 & 16.00 / 31.33 / 45.33 & 565.330 & 1873.100  \\
DIMOS~\cite{zhao2023synthesizing} & 122.706 & 20.67 / 39.33 / 48.00 & 500.000 & 2382.250  \\
TeSMo~\cite{yi2024tesmo} & 139.057 & 16.00 / 32.00 / 42.00 & 459.400 & 2147.970  \\
DIP~\cite{gong2026diffusion} & 91.804 & \underline{22.00 / 42.00 / 52.67} & 87.220 & 224.670  \\
ReMoGen~\cite{ye2026remogen} & \underline{54.561} & 16.00 / 35.33 / \underline{52.67} & \underline{36.640} & \underline{93.670}  \\
\midrule
\textbf{FMS (ours)} & \textbf{49.579} & \textbf{32.67 / 48.00 / 58.67} & \textbf{31.920} & \textbf{73.980}  \\
\bottomrule
\end{tabular}\par

\end{table}

\subsubsection{Human--Human Interaction}

\paragraph{Setting.}
Human--human interaction requires responding to an evolving partner. We evaluate FMS on Inter-X~\cite{xu2024interx} and InterHuman~\cite{liang2024intergen} in an actor--reactor setting~\cite{xu2024regennet,ye2026remogen}. At each update, FMS refines the reactor's future using only actor observations before the execution boundary. We visualize the resulting interactions to examine actor--reactor coordination.
For more details, please refer to \mbox{Appendices~\ref{app:datasets}--\ref{app:comparisons}}.

\paragraph{Metrics.}
Alongside the generation metrics, we compute Contact F1 (C.F1)~\cite{subramanian2025posepriors} following the protocol of ReMoGen~\cite{ye2026remogen}. This measures agreement between the generated and ground-truth actor--reactor contact states.

\paragraph{Comparison Methods.}
We compare FMS with state-of-the-art human--human interaction methods covering reaction synthesis and two-person motion generation, represented by ReGenNet~\cite{xu2024regennet} and ReMoGen~\cite{ye2026remogen} for the former and InterGen~\cite{liang2024intergen} for the latter.

\begin{table}[t]
\centering
\caption{\textbf{Comparison with state-of-the-art human--human interaction generation methods on Inter-X and InterHuman.} We evaluate motion quality, text--motion alignment, diversity, and contact consistency. MM, Div., and C.F1 denote Multimodal Distance, Diversity, and contact F1, respectively; R@k and C.F1 are reported in \%. $\uparrow$, $\downarrow$, and $\rightarrow$ indicate that larger, smaller, and closer-to-ground-truth values are preferred, respectively. Bold and underline represent the best and second-best performance within each dataset, excluding ground truth.}
\label{tab:interx_reactor}
\label{tab:interhuman_reactor}
\scriptsize
\setlength{\tabcolsep}{2pt}
\renewcommand{\arraystretch}{1.12}
\begin{tabular}{lccccc}
\toprule
\textbf{Method} & \textbf{FID} $\downarrow$ & \textbf{R@1 / 2 / 3} $\uparrow$ & \textbf{MM} $\downarrow$ & \textbf{Div.} $\rightarrow$ & \textbf{C.F1} $\uparrow$ \\
\midrule
\rowcolor{gray!30} \multicolumn{6}{l}{\textbf{Inter-X}} \\
\textit{Ground truth} & \textit{0.000} & \textit{56.17 / 71.50 / 76.93} & \textit{1.84} & \textit{3.27} & \textit{100.00} \\
\midrule
ReMoGen~\cite{ye2026remogen} & \underline{19.040} & \underline{51.59 / 65.90 / 71.15} & \textbf{1.99} & \textbf{3.27} & \underline{55.34} \\
ReGenNet~\cite{xu2024regennet} & 53.202 & 40.68 / 53.63 / 59.23 & 2.31 & 3.25 & 45.39 \\
FreeMotion~\cite{fan2024freemotion} & 53.678 & 44.93 / 59.35 / 64.87 & \underline{2.17} & \underline{3.26} & 47.26 \\
\midrule
\textbf{FMS (ours)} & \textbf{12.400} & \textbf{51.68 / 66.31 / 72.39} & \textbf{1.99} & \underline{3.28} & \textbf{56.94} \\
\midrule
\rowcolor{gray!30} \multicolumn{6}{l}{\textbf{InterHuman}} \\
\textit{Ground truth} & \textit{0.000} & \textit{46.57 / 62.91 / 73.20} & \textit{26.61} & \textit{42.31} & \textit{100.00} \\
\midrule
InterGen~\cite{liang2024intergen} & 90.082 & 34.72 / 50.08 / 61.11 & 30.53 & 40.67 & 40.93 \\
TIMotion~\cite{wang2025timotion} & 54.158 & 39.62 / 55.23 / 64.95 & 28.78 & 41.12 & 46.73 \\
InterMoE~\cite{wang2026intermoe} & 75.460 & \underline{43.30 / 60.70 / 70.83} & \underline{27.43} & 41.09 & 44.06 \\
PINO~\cite{ota2025pino} & 91.079 & 32.84 / 50.00 / 60.05 & 30.60 & 40.67 & 39.37 \\
Text2Interact~\cite{wu2026text2interact} & 40.288 & 38.89 / 56.86 / 66.50 & 28.71 & 41.43 & 44.83 \\
ReMoGen~\cite{ye2026remogen} & \underline{31.811} & 41.01 / 58.66 / 70.42 & 27.93 & \underline{41.60} & \underline{53.03} \\
\midrule
\textbf{FMS (ours)} & \textbf{12.344} & \textbf{47.79 / 65.11 / 75.49} & \textbf{26.53} & \textbf{41.81} & \textbf{54.94} \\
\bottomrule
\end{tabular}
\end{table}

\paragraph{Main Results.}
As shown in Table~\ref{tab:interx_reactor}, FMS achieves the best FID, R-precision, and Contact F1 on both datasets. On Inter-X, FMS obtains an FID of 12.400, outperforming ReGenNet~\cite{xu2024regennet} and FreeMotion~\cite{fan2024freemotion} while reducing FID by 34.9\% compared with ReMoGen~\cite{ye2026remogen}. The advantage extends to InterHuman, where FMS achieves an FID of 12.344, substantially outperforming existing methods such as TIMotion~\cite{wang2025timotion} and Text2Interact~\cite{wu2026text2interact}. FMS also surpasses InterMoE~\cite{wang2026intermoe}, the strongest competing method in R-precision on InterHuman, by 4.49 percentage points in R@1, from 43.30\% to 47.79\%, giving a 10.4\% relative increase. Furthermore, FMS maintains Diversity close to ground truth and achieves the highest Contact F1 across both datasets. These results demonstrate that continuous future trajectory refinement enables high-quality and coherent human--human interaction generation.

\paragraph{Qualitative Results.}

Figure~\ref{fig:interaction-comparison} compares human--human interactions involving confrontation and handshaking. In the confrontation, the reactor leans back and raises its forearms as the actor shoves. During the handshake, the reactor follows the actor's reach and brings the two hands into contact. Compared with existing methods, FMS generates more coordinated responses to partner movements and better captures the intended interactions.

%% file: sec/5_conclusion.tex
\section{Conclusion}

We present FMS, a future-driven framework for continuous and responsive human motion streaming and interaction. Our key insight is that streaming needs less history but more future.
By retaining and refining unexecuted motion, FMS maintains temporal continuity across streaming updates while adapting to changing conditions. 
FMS explicitly modulates the guidance strengths of history and future and uses future-driven control TTO for precise control. Its absolute-coordinate motion representation further improves spatial relationship modeling, facilitating downstream interaction tasks. Experiments demonstrate the effectiveness of FMS in controllable motion and interaction streaming.

%% file: sec/A_preliminaries.tex
\section{Preliminaries}
\label{app:preliminaries}

To our best knowledge, this is \textbf{the first work} to formulate future-driven motion streaming both conceptually and formally. We establish history extension and future refinement as two views of updating the motion predicted beyond the current time. FMS makes this future prediction an explicit state, retaining and refining it across updates to preserve motion progression and geometric control. Note that before us, works like FD2~\cite{cai2026flooddiffusion2} use the term \emph{future}, but only to label motion that has yet to be fully denoised. FMS treats refinement of a fully denoised future as a formulation of streaming on equal footing with history extension.

Specifically, FMS is the first method to simultaneously adjust the strengths of history and future guidance, thereby shifting the balance of guidance from executed history toward the retained future. Its accompanying future-driven control TTO optimizes the clean prediction for full-body joint control. The unexecuted portion then guides the next update.
FD2~\cite{cai2026flooddiffusion2} and CMDM~\cite{yu2026causal} retain only partially denoised futures on rolling schedules. Their samplers lack clean future guidance, freely adjustable future guidance schedules, and history noising. MotionStreamer~\cite{xiao2025motionstreamer} generates one token per update and carries no future prediction for guidance. Covering a longer window therefore requires more autoregressive steps and more computation.
All three methods lack full-body joint control. Spatial control is available in ARDY~\cite{zhao2026ardy} and BiBo~\cite{jian2026bibo}, whose samplers still lack guidance from a retained future and adjustable history noise.

\input{sec/A_preliminaries/1_motion_streaming}\input{sec/A_preliminaries/2_latent_diffusion_models}\input{sec/A_preliminaries/3_diffusion_forcing}\input{sec/A_preliminaries/4_causal_attention_and_known_controls}\input{sec/A_preliminaries/5_test_time_optimization}

%% file: sec/A_preliminaries/1_motion_streaming.tex
\subsection{Motion Streaming}
\label{app:prelim-streaming}

Streaming can be viewed as either history extension or future refinement. Both views describe the same evolving prediction of unexecuted motion.

\paragraph{History extension.}
$m_t$ denotes a motion frame and $p_t$ its joint positions. At time $t$, $m_{<t}$ is the executed history. A prediction made at time $t$ is denoted by $\hat m^{(t)}$, with $\hat m_{\geq t}^{(t)}$ covering the unexecuted future. Text $c_t$, spatial targets $\mathcal C_t$, and interaction observations $o_t$ form the current conditions $\kappa_t=(c_t,\mathcal C_t,o_t)$. Future trajectories are expressed in world coordinates. History extension predicts the future from the history under these conditions,
\begin{equation}
 \hat m_{\geq t}^{(t)}
 =\mathcal G_{\mathrm{hist}}(m_{<t}\mid\kappa_t),
 \label{app:eq-history-extension}
\end{equation}
where $\mathcal G_{\mathrm{hist}}$ is the history-conditioned generator.

\paragraph{Future refinement.}
Let $\hat m_{\geq t}^{\mathrm{old}}$ denote the unexecuted portion of the immediately preceding prediction. Motion intervals $m_{s:e}$ include frame $s$ and exclude frame $e$. Future refinement revises this existing forecast of motion at and after $t$ under the current conditions,
\begin{equation}
 \hat m_{\geq t}^{(t)}
 =\mathcal G_{\mathrm{fut}}
 (\hat m_{\geq t}^{\mathrm{old}}\mid\kappa_t).
 \label{app:eq-future-refinement}
\end{equation}
Here $\mathcal G_{\mathrm{fut}}$ is the future-conditioned generator. Its input $\hat m_{\geq t}^{\mathrm{old}}$ and output $\hat m_{\geq t}^{(t)}$ cover the same future times $s\geq t$. The retained prediction supplies the temporal reference for the update. Finite rolling predictions share an unexecuted overlap, which becomes the temporal domain of refinement.

\paragraph{Finite prediction and history windows.}
A streaming implementation predicts $L$ frames and executes $0<\beta\leq L$ frames per update. After the leading $\beta$ frames are executed, $t$ advances to $t+\beta$. Historical conditioning uses up to $\alpha$ executed frames. Once the history is full ($t>\alpha$), it is truncated to $m_{t-\alpha:t}$. 

Earlier history-extension methods~\cite{xiao2025motionstreamer,tevet2025closd} use $\beta=L$ and initialize a new future window after each update. 
Recent rolling-denoising methods~\cite{yu2026causal,cai2026flooddiffusion2} adopt Diffusion Forcing~\cite{chen2024diffusionforcing} to denoise the $L$-frame sequence, with the current $\beta$ frames denoised to clean motion, while the remaining $L-\beta$ future denoised only to intermediate noise levels.
In contrast, our future-refinement strategy uses $\beta<L$, and denoises the entire window $[t,t+L)$ to a clean sample. At the next update, the retained interval $[t+\beta,t+L)$ is refined again, while a new tail $[t+L,t+\beta+L)$ is generated.

The prediction horizon $L$, historical context length $\alpha$, and execution interval $\beta$ are engineering choices built on the two modeling views.

\paragraph{Unifying the two views of the prediction update.} We unify history extension and future refinement by expressing each history-based prediction update as a correction to the previously predicted, unexecuted future.

Consider consecutive updates separated by the execution of the $\beta$ frames. Executing the leading frames of $\hat m^{(t)}$ extends the history to
\[
 m_{<t+\beta}=[m_{<t};\hat m_{t:t+\beta}^{(t)}].
\]
The semicolon joins motion segments in temporal order.
History extension then predicts the next continuation under the updated conditions,
\begin{equation}
 \hat m_{\geq t+\beta}^{(t+\beta)}
 =\mathcal G_{\mathrm{hist}}
 (m_{<t+\beta}\mid\kappa_{t+\beta}).
 \label{app:eq-next-history-prediction}
\end{equation}
The retained forecast on the same future times is
$\hat m_{\geq t+\beta}^{(t)}
=[\mathcal G_{\mathrm{hist}}(m_{<t}\mid\kappa_t)]_{\geq t+\beta}$,
where $[\,\cdot\,]_{\geq u}$ keeps predicted frames at and after $u$.
The change between the two history-based forecasts gives an explicit refinement of this retained future,
\begin{equation}
\begin{aligned}
 \mathcal G_{\mathrm{fut}}
 (\hat m_{\geq t+\beta}^{(t)}\mid\kappa_{t+\beta})
 ={}&\hat m_{\geq t+\beta}^{(t)}\\
 &-[\mathcal G_{\mathrm{hist}}
 (m_{<t}\mid\kappa_t)]_{\geq t+\beta}\\
 &+\mathcal G_{\mathrm{hist}}
 (m_{<t+\beta}\mid\kappa_{t+\beta}).
\end{aligned}
\label{app:eq-future-prediction-update}
\end{equation}
The two $\mathcal G_{\mathrm{hist}}$ terms are the forecasts produced at the consecutive updates. Substituting the retained forecast cancels the first two terms, leaving exactly
\[
\hat m_{\geq t+\beta}^{(t+\beta)} = \mathcal G_{\mathrm{fut}}
 (\hat m_{\geq t+\beta}^{(t)}\mid\kappa_{t+\beta})
\]
from Eq.~\eqref{app:eq-next-history-prediction}. History extension thus updates the retained future by the difference between its previous and current predictions on the same unexecuted times.

FMS models this refinement by retaining the unexecuted prediction as an input to the next update, while also allowing conditioning on committed motion history. FMS supports history-only, future-only, and joint conditioning, with independently controlled guidance strengths for history and future.

\paragraph{Why streaming uses a bounded window.}
First, computation grows with the context length. Recomputing dense self-attention over $N$ tokens of width $d$ requires $O(N^2d)$ work per layer~\cite{vaswani2017attention}. Key--value caching retains $O(Nd)$ state, and each new query requires $O(Nd)$ attention work over the growing prefix.

Second, training requires long continuous motion with correspondingly detailed temporal supervision. Continuous, hours-long recordings with fine-grained, temporally aligned labels are scarce. Current motion collections predominantly supply short clips and action intervals. Bounded windows provide a practical setting for learning and continuously updating a motion stream.

A sliding window holds the history length fixed by removing its oldest frames as new frames are executed. Removing those frames changes the temporal context from which the history-conditioned generator constructs its future prediction.

\paragraph{Incoherent future prediction in history extension.}
The history-extension paradigm can lead to unstable streaming, especially under a bounded context window. For example,                                  a locally persistent historical state may cause the model to repeatedly generate the same motion, which in turn perpetuates the historical state and leads to stagnation. Meanwhile, independently resampling from a diverse motion distribution can produce temporally inconsistent motion trajectories, resulting in unnatural transitions. 

\textbf{\emph{Example (1): Repetition from local history.}}
We take the initial history $m_{0:\alpha}$ as a fixed local reference, with $\beta\leq\alpha$. Let $\varepsilon$ denote the history-similarity threshold and $\delta$ the maximum deviation of the leading prediction from the reference's recent motion. We assume local consistency of near-term generation, such that
\begin{equation}
\begin{aligned}
 &\|m_{t-\alpha:t}-m_{0:\alpha}\|_\infty\leq\varepsilon\\
 &\quad\Longrightarrow\quad
 \big\|
 [\mathcal G_{\mathrm{hist}}(m_{t-\alpha:t})]_{t:t+\beta}
 -m_{\alpha-\beta:\alpha}
 \big\|_\infty\leq\delta.
\end{aligned}
\label{app:eq-history-local-consistency}
\end{equation}
We further assume that the history update preserves this neighborhood, namely,
\begin{equation}
\left\|
 \left[
 m_{t+\beta-\alpha:t};
 [\mathcal G_{\mathrm{hist}}(m_{t-\alpha:t})]_{t:t+\beta}
 \right]
 -m_{0:\alpha}
\right\|_\infty
\leq\varepsilon.
\label{app:eq-history-invariant-neighborhood}
\end{equation}
Under these assumptions, the streaming process becomes trapped in an absorbing state.

Specifically, at the first update $t=\alpha$, the history coincides with the reference $m_{0:\alpha}$. Equation~\eqref{app:eq-history-invariant-neighborhood} ensures that the updated history remains within the reference neighborhood. By induction, this holds at every subsequent update. Consequently, Equation~\eqref{app:eq-history-local-consistency} guarantees that every committed segment remains within $\delta$ of the same reference segment $m_{\alpha-\beta:\alpha}$. Thus, the model repeatedly generates nearly identical local motion, with consecutive committed segments differing by at most $2\delta$. 

Such locally persistent patterns are common in motion streaming, as models learn strong temporal coherence. This problem can also arise in periodic motions, such as sit-ups, where repeated cycles naturally reinforce similar historical states.

\textbf{\emph{Example (2): Jerk from independent resampling.}}
Assume that nearby histories induce the same local distribution of motion segments and that each update independently samples a new segment. In this case, let the position at the end of each committed segment be an independent draw from a common distribution with finite, nonzero covariance. Denote four consecutive sampled positions by $p_t$, $p_{t+\beta}$, $p_{t+2\beta}$, and $p_{t+3\beta}$.

At 30 fps, these samples are separated by $\beta/30$ seconds. Their third finite difference gives the jerk at this sampling interval, whose expected squared magnitude is
\begin{equation}
\begin{aligned}
 &\mathbb E\left\|
 \frac{
 p_{t+3\beta}-3p_{t+2\beta}+3p_{t+\beta}-p_t
 }{(\beta/30)^3}
 \right\|_2^2\\
 &\qquad=
 \frac{20\,\operatorname{tr}\operatorname{Cov}(p_t)}
      {(\beta/30)^6}>0.
\end{aligned}
\label{app:eq-independent-resampling-jerk}
\end{equation}
The coefficients sum to zero, canceling the common mean. Independence removes the cross-covariance terms, leaving the squared-coefficient sum $1+9+9+1=20$. 

The expected jerk energy therefore grows linearly with the diversity of the sampled position distribution. At a fixed frame rate, this energy scales as $\beta^{-6}$, so reducing the execution interval from blocks to individual tokens sharply amplifies jitter. This partially explains the suboptimal performance of existing block generation methods when applied to token-level streaming.

\paragraph{Preserving the future across window shifts.}
FMS carries the unexecuted trajectory across changes in the historical window. Its next update therefore receives an explicit continuation containing the action progress and spatial destination already established by the preceding prediction. Re-encoding and refining that continuation preserves a temporal reference as old historical frames leave the window. Independent control of history noise and future noise lets FMS preserve this reference while responding to new instructions and spatial targets.

%% file: sec/A_preliminaries/2_latent_diffusion_models.tex
\subsection{Latent Diffusion Models}
\label{app:prelim-ldm}

\paragraph{Formulation.} A variational autoencoder (VAE)~\cite{kingma2014auto} compresses the motion frames $\{m_t\}_{t=0}^{3T-1}$ into latent tokens $\{z_i\}_{i=0}^{T-1}$ and reconstructs motion from those tokens. FMS uses three frames per token. Within a streaming window, the execution boundary separates historical motion from the future to be generated. Let $a$ be the first future-token index. Tokens $i<a$ represent history and tokens $i\geq a$ represent the future. A latent diffusion model (LDM)~\cite{rombach2022high,chen2023executing} learns the distribution of the tokens through denoising.

For token $i$, $z_i$ is the clean latent, $\epsilon_i$ is standard Gaussian noise, and $n_i$ is the noisy latent. The diffusion timestep $\tau_i\in\{0,\ldots,999\}$ indexes the noise schedule. DDIM selects levels from this schedule for its denoising rounds. Forward noising is
\begin{equation}
 n_i=\sqrt{\bar\alpha_{\tau_i}}z_i
       +\sqrt{1-\bar\alpha_{\tau_i}}\epsilon_i,
 \label{app:eq-prelim-noise}
\end{equation}
where $\bar\alpha_{\tau_i}$ is defined in Eq.~\eqref{app:eq-beta-schedule}. For clean history, the denoiser receives $z_i$ directly. Under this schedule, $\tau_i=0$ applies a Gaussian coefficient of about $0.02915$, and $\tau_i=999$ retains an original-signal coefficient of about $0.06826$. Full-noise initialization draws the latent directly from a standard Gaussian and assigns its starting timestep for denoising. The denoiser $\mathcal D_\phi$ predicts $\widehat\epsilon_i$ conditioned on text $c$, spatial controls $\mathcal C$, and historical motion. Its corresponding clean estimate is
\begin{equation}
 \widehat z_i=
 \frac{n_i-\sqrt{1-\bar\alpha_{\tau_i}}\widehat\epsilon_i}
      {\sqrt{\bar\alpha_{\tau_i}}}.
 \label{app:eq-prelim-clean}
\end{equation}

\paragraph{Few-Step LDM Inference.} Denoising diffusion implicit models (DDIM)~\cite{song2021denoising} accelerate inference by sampling over a reduced set of diffusion timesteps. Progressive distillation~\cite{salimans2022progressive} trains a sampler to replace multiple denoising steps with fewer ones. Consistency models~\cite{song2023consistency} map different points along a denoising trajectory to its clean endpoint. Latent consistency models~\cite{luo2023latent} extend this approach to pretrained LDMs. Flow matching~\cite{lipman2023flow} learns a velocity field along probability paths.

These few-step approaches typically require additional training, complicating their adaptation to downstream tasks. \citet{jian2026bibo} empirically demonstrated that a standard motion LDM can support few-step DDIM inference for streaming generation \textbf{\emph{without consistency distillation or conversion to flow matching}}. Following this practice, FMS retains the standard noise-prediction objective when adapting to general motion and downstream interaction tasks. We use 5-step DDIM inference for both general-motion and scene-interaction profiles, allowing downstream adaptation directly from the pretrained motion prior without additional distillation.

The few-step LDM limits denoising evaluations per update. Prior rolling-denoising methods~\cite{yu2026causal,cai2026flooddiffusion2} use Diffusion Forcing to distribute inference across updates. FMS applies Diffusion Forcing to model retained future motion.

%% file: sec/A_preliminaries/3_diffusion_forcing.tex
\subsection{Diffusion Forcing}
\label{app:prelim-df}

Diffusion Forcing (DF)~\cite{chen2024diffusionforcing} assigns an independent diffusion timestep $\tau_i$ to each token in a sequence. Unlike conventional diffusion models that apply a shared timestep to the entire sequence, DF allows different tokens to undergo different levels of corruption within the same sequence. 

A denoiser predicts the added noise for each token based on the entire noisy sequence. The training objective is the average noise prediction error across all tokens:
\begin{equation}
\mathcal L_{\mathrm{DF}}
=
\frac{1}{T}
\sum_{i=0}^{T-1}
\left\|
\epsilon_i-\widehat{\epsilon}_i
\right\|_2^2,
\label{app:eq-df-loss}
\end{equation}
where $\widehat{\epsilon}_i$ is the predicted noise for token $i$. By independently sampling diffusion timesteps across tokens, DF learns to denoise sequences under diverse configurations of token-wise noise levels.

In our application, for $i<a$, this timestep controls the strength of historical conditioning. For $i\geq a$, it controls how much of the retained future prediction is refined during the next update. Noise is added using Eq.~\eqref{app:eq-prelim-noise}.

%% file: sec/A_preliminaries/4_causal_attention_and_known_controls.tex
\subsection{Causal Attention and Known Controls}
\label{app:prelim-causal}

Causal attention restricts each motion token to attending only to preceding and current motion tokens. For a sequence of $T$ tokens, the attention mask is defined as
\begin{equation}
M_{ij} =
\begin{cases}
0, & j\leq i,\\
-\infty, & j>i.
\end{cases}
\end{equation}
This ensures that future motion generation does not depend on subsequent motion tokens.

Known control signals follow a different visibility rule. Given control tokens $\mathcal C=\{c_k\}_{k=0}^{K-1}$, every motion query can access the entire supplied control sequence through cross-attention:
\begin{equation}
\operatorname{CrossAttn}(Q,\mathcal C)
=
\operatorname{Softmax}
\left(
\frac{QK_{\mathcal C}^{\top}}{\sqrt d}
\right)V_{\mathcal C}.
\end{equation}
This allows motion queries to access control targets at arbitrary future timestamps, including those beyond the generation horizon.

In FMS, text and spatial controls are encoded as condition tokens and injected into motion generation through cross-attention. Interaction observations are provided through the same conditioning pathway but follow their own temporal constraints. In particular, HHI observations at inference contain only the partner motion available before the current execution boundary, preventing access to unobserved future states.

%% file: sec/A_preliminaries/5_test_time_optimization.tex
\subsection{Test-Time Optimization}
\label{app:prelim-tto}

Test-time optimization (TTO)~\cite{xie2024omnicontrol,karunratanakul2024optimizing} refines an inference result by minimizing a task-specific objective. In motion generation, a common formulation updates motion variables, latent codes, or diffusion noise while keeping the pretrained model fixed. Let $u$ denote the optimization variables and $g(u)$ the corresponding motion under the fixed model. Given control targets $\mathcal C$, the objective is
\begin{equation}
u^\star
=
\arg\min_u
\mathcal L_{\mathrm{task}}\bigl(g(u),\mathcal C\bigr).
\label{app:eq-tto-objective}
\end{equation}
At each iteration, the candidate motion is evaluated against the targets, and gradients of the objective guide the update of $u$.

Existing motion-control methods commonly apply such optimization offline, refining a complete sequence under predefined constraints before execution. FMS applies TTO at each streaming update to optimize unexecuted future predictions under the latest controls. Retained predictions undergo further refinement across subsequent updates before they are committed.

%% file: sec/B_relatedworks.tex
\begin{figure}[t]
    \centering
    \includegraphics[width=\linewidth]{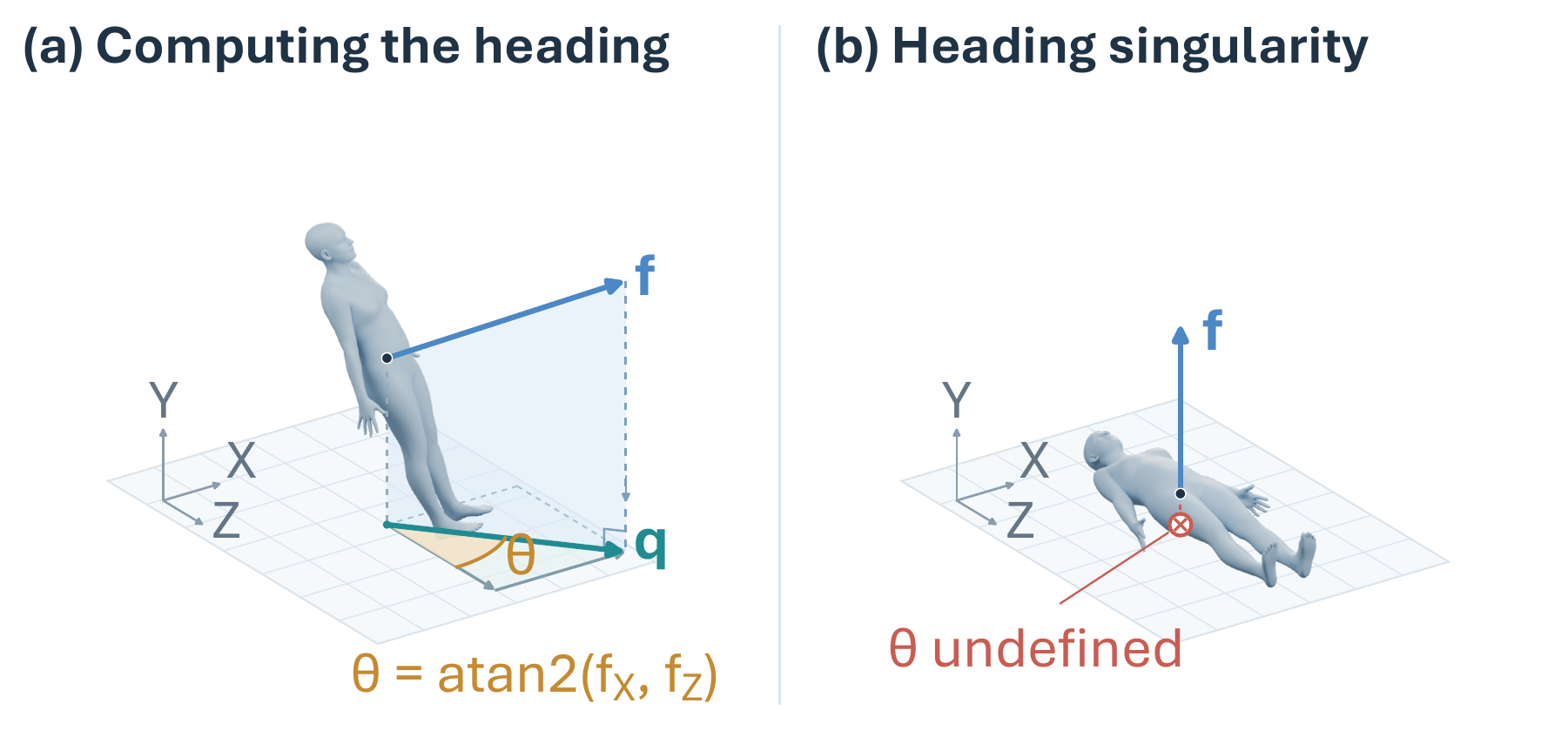}
    \caption{\textbf{Heading computation and its singularity in root-relative motion representations.} (a) Projecting the root forward direction $\mathbf f$ onto the $XZ$ plane gives $\mathbf q$, with heading $\theta=\operatorname{atan2}(f_X,f_Z)$. (b) When $\mathbf f$ is vertical, its horizontal projection vanishes ($\mathbf q=\mathbf 0$), leaving the heading undefined.}
    \label{fig:heading_singularity}
\end{figure}

\section{Related Work}
\label{app:related_work}

\input{sec/B_relatedworks/1_motion_representation}\input{sec/B_relatedworks/2_model_architecture_for_motion_generation}\input{sec/B_relatedworks/3_streaming_motion_generation}\input{sec/B_relatedworks/4_controllable_motion_generation}\input{sec/B_relatedworks/5_human_interaction_generation}

%% file: sec/B_relatedworks/1_motion_representation.tex
\subsection{Motion Representation}
\label{app:rw-coordinates}

\paragraph{Body models and compatibility.}
A body model defines the skeleton and how its pose deforms a surface. A motion representation defines the quantities predicted over time. SMPL~\cite{loper2015smpl} provides a common parametric body with a differentiable surface governed by pose and shape. AMASS~\cite{mahmood2019amass} provides SMPL-based motion capture and body reconstruction. HumanML3D~\cite{guo2022generating} supplies motion--language annotations and evaluation tools. Newer body frameworks address compatibility across different identities and skeletons. SOMA~\cite{saito2026soma} unifies multiple body-model backends through a common topology and pose interface, and is used by BONES-SEED~\cite{rempe2026kimodo}.

SMPL has the most extensive ecosystem among widely used parametric human body models, which facilitates comparisons with other methods and ensures broad applicability. Therefore, FMS uses the shared 22-body-joint subtree and parent chain of SMPL and SMPL-X~\cite{pavlakos2019smplx} to connect the AMASS/HumanML3D motion prior with scene and two-person interaction data.

\begin{table*}[t]
\centering
\caption{\textbf{Feature structure and coordinate systems of SMPL-based motion representations, using 22 joints.} $g_t$, $p_t$, $v_t$, $r_t$, $\theta_t$, and $f_t$ denote root motion, joint positions, joint displacements, root orientation, body rotations, and foot contacts, respectively. Underbraces give channel counts. Body rotations are parent-relative; SMPL~\cite{loper2015smpl} and IK identify their sources.}
\label{app:tab-representation}
\scriptsize
\renewcommand{\arraystretch}{1.1}
\setlength{\tabcolsep}{3pt}
\begin{tabular}{llcccc}
\toprule
\textbf{Representation} & \textbf{Motion features $\boldsymbol{m}_t$} & \textbf{Coordinate system} & \textbf{Stored rotations} & \textbf{FPS} & \textbf{Dim.} \\
\midrule
HumanML3D~\cite{guo2022generating} & $[\underbrace{g_t}_{4},\underbrace{p_t}_{63},\underbrace{\theta_t}_{126},\underbrace{v_t}_{66},\underbrace{f_t}_{4}]$ & \tablelines[l]{Root-centered XZ\\ Heading-aligned} & \tablelines[l]{Root: yaw increment\\ Body: IK (6D)} & 20 & 263 \\
\midrule
MoStreamer~\cite{xiao2025motionstreamer} & $[\underbrace{g_t}_{8},\underbrace{p_t}_{66},\underbrace{v_t}_{66},\underbrace{r_t}_{6},\underbrace{\theta_t}_{126}]$ & \tablelines[l]{Root-centered XZ\\ Heading-aligned} & \tablelines[l]{Root: heading-aligned (6D)\\ Body: SMPL~\cite{loper2015smpl} (6D)} & 30 & 272 \\
\midrule
Global-66~\cite{meng2025absolute} & $[\underbrace{p_t}_{66}]$ & Global (sequence) & None (XYZ only) & 20 & 66 \\
\midrule
InterGen~\cite{liang2024intergen} & $[\underbrace{p_t}_{66},\underbrace{v_t}_{66},\underbrace{\theta_t}_{126},\underbrace{f_t}_{4}]$ & Global (shared) & \tablelines[l]{Root: none\\ Body: SMPL~\cite{loper2015smpl} (6D)} & 30 & 262 \\
\midrule
FMS (ours, Global-268) & $[\underbrace{p_t}_{66},\underbrace{v_t}_{66},\underbrace{r_t}_{6},\underbrace{\theta_t}_{126},\underbrace{f_t}_{4}]$ & Global (window) & \tablelines[l]{Root: 6D\\ Body: SMPL~\cite{loper2015smpl} (6D)} & 30 & 268 \\
\bottomrule
\end{tabular}
\end{table*}

\begin{table*}[t]
\centering
\caption{\textbf{Comparison of motion representations.} $\checkmark$ indicates that the representation or its reconstruction procedure provides the property; $\times$ indicates that it does not. Surface-mesh reconstruction requires stored SMPL~\cite{loper2015smpl} rotation parameters.}
\label{app:tab-representation-geometry}
\scriptsize
\renewcommand{\arraystretch}{1.3}
\setlength{\tabcolsep}{3pt}
\begin{tabular}{llcccccc}
\toprule
\textbf{Representation} & \textbf{Base model} & \textbf{\tablelines{Direct spatial\\relations}} & \textbf{\tablelines{No heading\\singularities}} & \textbf{\tablelines{Body rotations\\stored}} & \textbf{\tablelines{Reconstruct\\surface mesh}} & \textbf{\tablelines{Joint velocities\\stored}} & \textbf{\tablelines{Position--velocity\\interpolation}} \\
\midrule
HumanML3D~\cite{guo2022generating} & SMPL~\cite{loper2015smpl} & $\times$ & $\times$ & $\checkmark$ & $\times$ & $\checkmark$ & $\times$ \\
MoStreamer~\cite{xiao2025motionstreamer} & SMPL~\cite{loper2015smpl} & $\times$ & $\times$ & $\checkmark$ & $\checkmark$ & $\checkmark$ & $\times$ \\
Global-66~\cite{meng2025absolute} & SMPL~\cite{loper2015smpl} & $\checkmark$ & $\checkmark$ & $\times$ & $\times$ & $\times$ & $\times$ \\
InterGen~\cite{liang2024intergen} & SMPL~\cite{loper2015smpl} & $\checkmark$ & $\checkmark$ & $\checkmark$ & $\checkmark$ & $\checkmark$ & $\times$ \\
FMS (ours, Global-268) & SMPL~\cite{loper2015smpl} & $\checkmark$ & $\checkmark$ & $\checkmark$ & $\checkmark$ & $\checkmark$ & $\checkmark$ \\
\bottomrule
\end{tabular}
\end{table*}

\paragraph{Root-relative motion.}
The 263-dimensional HumanML3D representation~\cite{guo2022generating} combines root motion with root-relative joint positions, local velocities, rotations, and foot contacts.
\begin{equation}
 m_t=[g_t,p_t,\theta_t,v_t,f_t]\in\mathbb R^{263}.
\label{app:rw-eq-hml263}
\end{equation}
Here $g_t\in\mathbb R^4$ groups the root heading increment, horizontal displacement, and height. $p_t$ contains the 21 root-relative non-root joint positions, $v_t$ the local joint displacements, $\theta_t$ the 21 parent-relative body rotations, and $f_t$ the four foot-contact indicators. Table~\ref{app:tab-representation} summarizes their channel counts, coordinate systems, and frame rates.
These additional attributes enhance motion modeling. Similar representations underlie MDM~\cite{tevet2023human} and MoMask~\cite{guo2024momask}, as well as controllable methods such as OmniControl~\cite{xie2024omnicontrol}. However, HumanML3D derives its joint-rotation features from joint positions through inverse kinematics (IK). This prevents direct recovery of the original SMPL pose parameters.

MoStreamer~\cite{xiao2025motionstreamer} uses a 272-dimensional representation that removes per-frame horizontal placement and heading while retaining local positions, velocities, and 6-dimensional SMPL joint rotations.
\begin{equation}
 m_t=[g_t,p_t,v_t,r_t,\theta_t]\in\mathbb R^{272}.
\label{app:rw-eq-ms272}
\end{equation}
Here $g_t\in\mathbb R^8$ groups horizontal root displacement and a 6-dimensional heading increment. $p_t$ and $v_t$ contain local positions and displacements for all 22 joints, while $r_t\in\mathbb R^6$ stores root orientation after heading removal. Together with the 21 parent-relative rotations in $\theta_t$, it preserves the original SMPL articulation. Go to Zero~\cite{fan2025zerozeroshotmotiongeneration} likewise retains explicit joint rotations to recover SMPL poses directly. Table~\ref{app:tab-representation} compares the feature dimensions and frame rates of HumanML3D and MoStreamer alongside absolute-coordinate representations.
 These representations reduce variations in global position and orientation, facilitating the learning of reusable motion patterns.

However, removing explicit global coordinates complicates spatial control and interaction modeling. Recovering world-space joint positions requires integrating root translations and rotations, where accumulated errors can propagate across frames. Moreover, world-space constraints, such as hand targets, cannot be directly compared with joint positions in a changing local coordinate system. 

Relative representations also introduce heading-projection singularities when the defining body direction becomes vertical, making its horizontal projection undefined. Recomputing this heading at every frame further exposes the representation to such singularities throughout a motion sequence.

\paragraph{Absolute-coordinate motion.}

Absolute-coordinate representations preserve explicit global spatial relationships, which are important for spatial control and interaction modeling.

In single-person motion generation, ACMDM~\cite{meng2025absolute} proposes using an absolute-coordinate representation instead of the root-relative one. It replaces redundant root-relative features with absolute joint positions to simplify diffusion modeling and align generated motion with spatial targets. Its feature vector is $m_t=p_t\in\mathbb R^{66}$. Subsequent methods retain this absolute XYZ representation for spatial control in ProjFlow~\cite{watanabe2026projflow} and direct motion generation in MotionSpaceFlow~\cite{yu2026msflow}. CoAMD~\cite{kuang2026marrying} augments this representation with bone vectors and temporal displacements derived from joint positions. These coordinate-derived features still omit explicit skeletal rotations, leaving both SMPL pose and body-surface reconstruction underdetermined.

For human--human interaction, InterGen~\cite{liang2024intergen} and in2IN~\cite{ruizponce2024in2in} use shared global positions with velocities and local rotations to preserve inter-person geometry. InterMask~\cite{javed2025intermask} also preserves per-joint features in its discrete representation of the two participants.
InterGen represents each person as
\begin{equation}
 m_t=[p_t,v_t,\theta_t,f_t]\in\mathbb R^{262}.
 \label{app:rw-eq-intergen262}
\end{equation}
 However, retaining these channels alone does not ensure that the position-, velocity-, and rotation-based motion descriptions remain mutually consistent~\cite{yao2025physiinter}.

FMS uses the motion representation described in Section~\ref{sec:a3vae}. Alignment augmentation during training and position--velocity interpolation during inference improve both reconstruction accuracy and temporal continuity (Table~\ref{app:tab-representation-geometry}).

%% file: sec/B_relatedworks/2_model_architecture_for_motion_generation.tex
\subsection{Model Architecture for Motion Generation}
\label{app:rw-architecture}

\paragraph{VAE- and GAN-based generation.}
Early generative models introduce latent variables to produce different motions from the same action or observed poses. Variational autoencoders (VAEs)~\cite{kingma2014auto} learn a motion decoder together with a probabilistic encoder, using reconstruction losses and latent regularization. Recurrent motion VAEs~\cite{habibie2017recurrent,yan2018mtvae,guo2020action2motion} model poses and transitions through latent variables. Transformer VAEs~\cite{petrovich2021actor} generate a complete sequence from a motion-level latent. Conditional VAEs~\cite{cai2021unified} also support prediction, completion, and interpolation by treating the observed motion as a masked input. Text-conditioned VAEs~\cite{guo2022generating,petrovich2022temos} further associate latent variation with natural-language descriptions, allowing different performances of the same instruction.

Generative adversarial networks (GANs)~\cite{goodfellow2014generative} learn a motion generator through a discriminator that distinguishes synthesized motion from captured motion. Recurrent adversarial generators~\cite{barsoum2018hpgan} and spatiotemporal convolutional generators~\cite{yan2019csgn,hernandez2019inpainting} use this feedback to produce future continuations or complete skeleton sequences. These models establish latent sampling and learned temporal dynamics as central ingredients of motion synthesis before the adoption of diffusion.

\paragraph{Normalizing flows.}
Normalizing flows~\cite{dinh2017realnvp} learn an invertible mapping between motion and a simple noise distribution, supporting both sampling and exact likelihood training. Recurrently conditioned flows~\cite{henter2020moglow} yield autoregressive generators that respond to motion history and control signals. Graph-based flow models~\cite{yin2021graph} incorporate skeletal structure into this mapping. Speech-conditioned flows~\cite{alexanderson2020style} generate gestures with controllable style.

\paragraph{Discrete motion tokens.}
Motion tokenization separates learning to reconstruct motion from learning how motion segments follow one another. A quantized autoencoder~\cite{oord2017discrete} compresses short segments into codebook entries. A motion token sequence model~\cite{guo2022tm2t,zhang2023t2mgpt} predicts their indices from language and motion context. Autoregressive prediction~\cite{zhang2023t2mgpt,jiang2023motiongpt} extends a sequence one code at a time, while masked prediction~\cite{guo2024momask,pinyoanuntapong2024mmm} fills in missing codes using the visible context. The learned decoder then converts these discrete sequences back into continuous motion. The tokenizer supplies reusable motion units, while the sequence model learns their composition and temporal relationships.

\paragraph{Diffusion in motion and latent space.}
Diffusion models~\cite{ho2020denoising} generate motion by progressively denoising continuous variables. Motion-space diffusion~\cite{tevet2023human,zhang2024motiondiffuse,kim2023flame,dabral2023mofusion} applies this process directly to motion features, with language or action conditions guiding the denoiser. Retrieval-augmented denoisers~\cite{zhang2023remodiffuse} additionally attend to relevant motion examples. Motion Mamba~\cite{zhang2024motionmamba} models spatial and temporal dependencies through Mamba~\cite{gu2024mamba} blocks. Latent diffusion~\cite{rombach2022high,chen2023executing,barquero2023belfusion,chen2026clusterstyle} learns the generative distribution over the compressed codes of a motion VAE. The decoder learns motion reconstruction, while the denoiser models the distribution of the latent sequence. This separation reduces the number of variables processed at each denoising step. SALAD~\cite{hong2025salad} uses a skeleton-aware VAE to organize the latent representation around articulation.

Consistency objectives~\cite{song2023consistency,luo2023latent} align predictions from different points along a denoising trajectory. MotionLCM~\cite{dai2024motionlcm} and MotionPCM~\cite{jiang2025motionpcm} use this idea across the full trajectory or within shorter phases, enabling one- or few-step motion generation. Flow matching~\cite{lipman2023flow} learns a velocity field along paths from noise to motion. MotionHiFlow~\cite{li2026motionhiflow} applies it to hierarchical latents, while MotionSpaceFlow~\cite{yu2026msflow} operates on full-resolution motion features. BiBo~\cite{jian2026bibo} demonstrates that standard latent diffusion supports few-step streaming inference with 5-step DDIM sampling~\cite{song2021denoising}. FMS retains the standard noise-prediction objective when adapting its motion prior to spatial and interaction conditions.

%% file: sec/B_relatedworks/3_streaming_motion_generation.tex
\subsection{Streaming Motion Generation}
\label{app:rw-history}

Motion streaming methods differ in what drives motion progression across successive updates. The information carried forward shapes both the continuity of an ongoing action and its response to changing conditions.

\paragraph{History extension.}
History extension predicts new motion from the executed prefix and current conditions. This principle underlies recurrent motion controllers~\cite{henter2020moglow} and action-level temporal composition~\cite{athanasiou2022teach}. Autoregressive diffusion~\cite{shi2024amdm,chen2024camdm,li2024aamdm} applies it to frame-wise transitions and short conditioned windows. Text-conditioned systems continue motion using primitives~\cite{zhao2025dartcontrol}, causal tokens~\cite{xiao2025motionstreamer}, or blocks~\cite{jian2026bibo,zhao2026ardy}. Masked-token continuation~\cite{jiang2025motionstream} and consistency-distilled predictors~\cite{dai2024motionlcm} also use preceding motion as context. Flow-based models~\cite{ling2026animatecanvas,ling2026prism} can likewise chain prefix-conditioned segments.

The execution interval determines how often new instructions affect the stream. Longer commitments postpone the next response, whereas shorter commitments repeat generation from historical context more frequently. As a sliding history window advances, earlier frames are discarded even though they record action phase and progress. The next continuation is therefore inferred from a changed prefix, tying motion progression to a context that changes throughout the stream.

\paragraph{Rolling denoising.}
To accelerate streaming inference, rolling denoising distributes denoising computation across updates by retaining an active buffer of partially denoised future motion. Temporally staggered noise schedules~\cite{zhang2024tedi} allow near-term frames to become clean while more distant frames remain under denoising. Diffusion Forcing (DF)~\cite{chen2024diffusionforcing} supports this design by training temporal tokens with independently sampled noise levels. Rolling-denoising methods~\cite{yu2026causal,cai2026flooddiffusion,cai2026flooddiffusion2} advance a frame-wise or latent denoising window. FloodDiffusion 2~\cite{cai2026flooddiffusion2} separates a finalized causal prefix from a bidirectional active window to reuse computations for finalized frames. These mechanisms reduce latency and support frequent updates. The retained future is an intermediate denoising result, while historical motion still supplies the main context for continuing an action. The fully denoised future trajectory is not explicitly maintained as guidance for subsequent generation.

\paragraph{Explicit future guidance.}
ActionPlan~\cite{nazarenus2026actionplan} plans in text. FMS differs by making the motion itself the plan. Carrying this trajectory across updates preserves action progress and lets FMS adjust upcoming poses to new spatial targets. Future work could combine FMS with ActionPlan or a general-purpose vision--language model, using high-level action plans to guide trajectory refinement. FMS unifies history extension and future refinement as two views of updating this trajectory, with executed motion supplying complementary context. Barquero et al.~\cite{barquero2025rolling} refine a rolling pose forecast through bounded corrections in pose space as new tracking observations arrive. FMS re-encodes its fully denoised trajectory and refines the resulting latents with Diffusion Forcing and TTO. Token-wise noise levels let FMS adjust the strengths of history and future guidance independently, shifting guidance from the changing history window toward the retained trajectory (Table~\ref{app:tab-streaming-design}).

\begin{table}[t]
\centering
\caption{\textbf{Comparison of streaming mechanisms between different methods.} Future denotes the unexecuted prediction carried across updates. Adjustable denotes tunable history conditioning; Independent denotes separate history and future noise levels.}
\label{app:tab-streaming-design}
\scriptsize
\renewcommand{\arraystretch}{1.12}
\setlength{\tabcolsep}{2pt}
\begin{tabular}{lccccc}
\toprule
\textbf{Method} & \textbf{\tablelines{Generated\\variables}} & \textbf{\tablelines{Historical\\context}} & \textbf{Future} & \textbf{\tablelines{Noise\\schedule}} & \textbf{Update} \\
\midrule
DartControl~\cite{zhao2025dartcontrol} & Latents & $\checkmark$ & $\times$ & Uniform & Extend \\
MoStreamer~\cite{xiao2025motionstreamer} & Latents & $\checkmark$ & $\times$ & Uniform & Extend \\
BiBo~\cite{jian2026bibo} & Latents & $\checkmark$ & $\times$ & Uniform & Extend \\
ARDY~\cite{zhao2026ardy} & Hybrid & $\checkmark$ & $\times$ & Uniform & Extend \\
CMDM~\cite{yu2026causal} & Latents & $\checkmark$ & Noisy & Staggered & Denoise \\
FloodDiffusion~\cite{cai2026flooddiffusion} & Latents & $\checkmark$ & Noisy & Staggered & Denoise \\
FD2~\cite{cai2026flooddiffusion2} & Motion & $\checkmark$ & Noisy & Staggered & Denoise \\
ACanvas~\cite{ling2026animatecanvas} & Canvas & $\checkmark$ & $\times$ & Flow & Extend \\
PRISM-KT~\cite{ling2026prism} & Latents & $\checkmark$ & $\times$ & Flow & Extend \\
\midrule
\textbf{FMS (ours)} & Latents & Adjustable & Clean & Independent & Refine \\
\bottomrule
\end{tabular}
\end{table}

%% file: sec/B_relatedworks/4_controllable_motion_generation.tex
\subsection{Controllable Motion Generation}
\label{app:rw-control}

Controllable motion generation combines text with spatial constraints, from root paths and sparse joint targets to full-body keyframes. These constraints are incorporated through learned conditioning, test-time optimization, or inpainting.

\paragraph{Condition generation.}
Condition generation trains the motion model to follow spatial targets supplied as inputs. Trajectory conditioning~\cite{henter2020moglow,chen2024camdm} guides the character's global movement. Joint-level and keyframe conditioning~\cite{dai2024motionlcm,wan2024tlcontrol,pinyoanuntapong2025maskcontrol,zhao2026ardy,rempe2026kimodo} allow text to be combined with partial trajectories, sparse positions, or body keyframes. Composing joint-conditioned priors~\cite{shafir2024priormdm} allows several body-part controls to act together. In each case, the model learns to coordinate constrained and unconstrained motion from these inputs. Providing a target therefore guides generation without directly enforcing its exact position in the output, promoting more natural motion. However, learned conditioning does not guarantee accurate target adherence.

\paragraph{Test-time optimization.}
Test-time optimization (TTO) directly refines motion against a geometric objective. A loss on generated joint positions measures target error and supplies gradients for correction. Spatial guidance~\cite{xie2024omnicontrol,karunratanakul2023guided} applies this feedback to the current diffusion state. Optimization of the initial noise or latent codes~\cite{karunratanakul2024optimizing,zhao2025dartcontrol,wan2024tlcontrol} carries the same objective through a differentiable motion prior. For discrete generators, token-logit optimization~\cite{pinyoanuntapong2025maskcontrol} adjusts which motions the decoder produces. This explicit feedback improves target adherence while preserving motion naturalness. However, this refinement requires repeated model evaluations, adding latency before each optimized segment can be executed.

\paragraph{Inpainting.}
Inpainting~\cite{tevet2023human,karunratanakul2023guided,kim2023flame} enforces constraints by fixing selected frames or joint channels while generating the remaining motion. To support flexible completion, mask-aware models~\cite{cohan2024flexible} train on dense or sparse keyframes and partial poses. Composable cue conditioning~\cite{ling2026animatecanvas} extends this idea to specified position and rotation values, while projection sampling~\cite{watanabe2026projflow,yu2026msflow} restores prescribed coordinates during flow integration. These fixed values must still agree with the generated body pose and neighboring frames. Overwriting incompatible predictions introduces discontinuities~\cite{shafir2024priormdm,cohan2024flexible}. However, fixing selected coordinates can compromise motion coherence by disrupting coordination between joints and continuity between frames~\cite{shafir2024priormdm,cohan2024flexible}.

\paragraph{Conditional generation with streaming TTO.}
FMS combines conditional generation with future-driven control TTO (Table~\ref{app:tab-control-design}). The generator produces a coherent full-body continuation from text and spatial targets, which TTO then refines against geometric errors. This refinement covers the entire unexecuted future, shaping both the target poses and the motion leading up to them. The refined trajectory is retained at the next update, so subsequent generation and optimization build on the same evolving plan. Reusing this optimized future amortizes TTO across streaming updates while preserving motion quality and control precision.

\begin{table*}[!t]
\centering
\caption{\textbf{Comparison of spatial controls and inference-time refinement between different methods.} Root XYZ and XZ navi denote 3D root targets and horizontal navigation points. Joint targets and trajectories specify non-root joints in 3D; Body keyframes constrain all joints. TTO denotes test-time optimization. $\dagger$ indicates that constraints are solved using inverse kinematics (IK); $\ddagger$ indicates diffusion noise guidance. Reuse denotes retaining geometrically refined future motion across updates.}
\label{app:tab-control-design}
\scriptsize
\renewcommand{\arraystretch}{1.12}
\setlength{\tabcolsep}{3pt}
\begin{tabular}{lcccccccc}
\toprule
\textbf{Method} & \textbf{Text} & \textbf{Root XYZ} & \textbf{\mbox{XZ navi}} & \textbf{\tablelines{Sparse joint\\target}} & \textbf{\tablelines{Body\\keyframes}} & \textbf{\tablelines{Joint\\trajectory}} & \textbf{Refinement} & \textbf{Reuse} \\
\midrule
CMDM~\cite{yu2026causal} & $\checkmark$ & $\times$ & $\times$ & $\times$ & $\times$ & $\times$ & $\times$ & $\times$ \\
FD2-Path~\cite{cai2026flooddiffusion2} & $\checkmark$ & $\times$ & $\checkmark$ & $\times$ & $\times$ & $\times$ & $\times$ & $\times$ \\
BiBo~\cite{jian2026bibo} & $\checkmark$ & $\checkmark$ & $\checkmark$ & $\checkmark$ & $\times$ & $\times$ & inpaint$^{\dagger}$ & $\times$ \\
DartControl~\cite{zhao2025dartcontrol} & $\checkmark$ & $\checkmark$ & $\checkmark$ & $\checkmark$ & $\checkmark$ & $\checkmark$ & TTO & $\times$ \\
ARDY~\cite{zhao2026ardy} & $\checkmark$ & $\checkmark$ & $\checkmark$ & $\checkmark$ & $\checkmark$ & $\checkmark$ & $\times$ & $\times$ \\
Kimodo~\cite{rempe2026kimodo} & $\checkmark$ & $\checkmark$ & $\checkmark$ & $\checkmark$ & $\checkmark$ & $\checkmark$ & inpaint & $\times$ \\
MaskControl~\cite{pinyoanuntapong2025maskcontrol} & $\checkmark$ & $\checkmark$ & $\checkmark$ & $\checkmark$ & $\checkmark$ & $\checkmark$ & TTO & $\times$ \\
OmniControl~\cite{xie2024omnicontrol} & $\checkmark$ & $\checkmark$ & $\checkmark$ & $\checkmark$ & $\checkmark$ & $\checkmark$ & TTO$^{\ddagger}$ & $\times$ \\
GMD~\cite{karunratanakul2023guided} & $\checkmark$ & $\times$ & $\checkmark$ & $\times$ & $\times$ & $\times$ & TTO$^{\ddagger}$ & $\times$ \\
\midrule
\textbf{FMS (ours)} & $\checkmark$ & $\checkmark$ & $\checkmark$ & $\checkmark$ & $\checkmark$ & $\checkmark$ & TTO & $\checkmark$ \\
\bottomrule
\end{tabular}
\end{table*}

%% file: sec/B_relatedworks/5_human_interaction_generation.tex
\subsection{Human Interaction Generation}
\label{app:rw-interaction}

\paragraph{Human--scene interaction (HSI).}
HSI generation models how a person performs an action within the geometric constraints of a scene. Pose-level methods~\cite{zhang2020place,hassan2021posa,zhao2022coins} learn body--scene proximity, contact, and semantic compatibility to synthesize plausible interaction poses. Generating the motion leading to and from these poses requires coordinating scene navigation with the interaction itself. SAMP~\cite{hassan2021samp} uses scene-aware prediction to connect these phases. HGHOI~\cite{pi2023hierarchical} uses hierarchical planning, while DIMOS~\cite{zhao2023synthesizing} composes motion primitives. HOSIG~\cite{yao2026hosig} encodes geometry through a hierarchical scene representation. DIP~\cite{gong2026diffusion} uses scene-conditioned diffusion policies. Text-conditioned approaches~\cite{yi2024tesmo,cen2024generating,jiang2024lingo} make the intended activity explicit by combining language instructions with scene geometry.

\paragraph{Human--human interaction (HHI).}
HHI generation can synthesize a coordinated pair or generate a response to an observed partner. Joint-generation models~\cite{liang2024intergen,wang2025timotion,javed2025intermask,interact2ar2026} learn the spatial and temporal relationships between two motion sequences. Pretrained motion priors can model this coordination through cross-person communication~\cite{shafir2024priormdm} and learned model composition~\cite{ruizponce2025mixermdm}. in2IN~\cite{ruizponce2024in2in} specifies each participant's actions through individual descriptions. InterControl~\cite{wang2024intercontrol} specifies where participants make contact through joint-contact constraints. DIGHT~\cite{chen2026digital} improves the physical executability and contact fidelity of generated interactions in humanoid simulation. When one participant moves independently, reaction generation takes that person's motion as input and synthesizes the other participant's response. Online reaction policies~\cite{xu2024regennet,cen2025ready,ye2026remogen} incorporate new partner observations during execution, so generated responses adapt to changes in the partner's actions.

\paragraph{Adapting to environmental observations.}
Methods differ in when new observations take effect and how much upcoming motion they revise. Clip-based models~\cite{yi2024tesmo,liang2024intergen,wang2025timotion} generate a complete interaction under fixed scene or partner conditions. Segment-based autoregression~\cite{jiang2024lingo,jiang2024trumans} refreshes these conditions at the next generation boundary. This supports extended interactions, but observations arriving during chunk execution must wait until the next chunk to affect generation. Frame correction~\cite{ye2026remogen} reduces that delay by adjusting the pose immediately before execution using the latest observations. It improves immediate responsiveness, while its correction remains local to the frame about to be executed. FMS refines the entire unexecuted future at every update, so new scene and partner observations shape both the immediate response and the motion that follows. The revised trajectory is carried into subsequent updates, preserving action progression while keeping the upcoming interaction responsive to changing observations.

%% file: sec/C_datasets.tex
\newtcolorbox[auto counter]{datasetpromptpanel}[2]{breakable,
  colback=black!3,
  colframe=black!30,
  colbacktitle=black!7,
  coltitle=black,
  boxrule=0.4pt,
  arc=0pt,
  left=5pt,right=5pt,top=4pt,bottom=4pt,
  before skip=5pt,after skip=5pt,
  fonttitle=\normalfont\bfseries\footnotesize,
  fontupper=\footnotesize\ttfamily,
  before upper={\raggedright},
  title={Prompt~\thetcbcounter. #1},
  title after break={Prompt~\thetcbcounter. #1 continued},
  label={#2}
}
\newcommand{\datasetpromptbox}[3]{\begin{datasetpromptpanel}{#2}{#1}
  #3
  \end{datasetpromptpanel}
}

\section{Datasets}
\label{app:datasets}

We use HumanML3D~\cite{guo2022generating} and BABEL~\cite{punnakkal2021babel} for language-guided motion and action transitions, TRUMANS~\cite{jiang2024trumans}, LINGO~\cite{jiang2024lingo}, and SAMP~\cite{hassan2021samp} for human--scene interaction, and InterHuman~\cite{liang2024intergen} and Inter-X~\cite{xu2024interx} for two-person interaction. Tables~\ref{app:tab-dataset-overview} and~\ref{app:tab-dataset-tasks} summarize the dataset statistics and prepared test sets. We convert motion to Global-268 while preserving source split assignments and the shared coordinates needed for interaction.

We refine motion and annotations to improve data quality and adapt the datasets to text-driven generation with the motion prior learned from HumanML3D. Motion repair corrects articulation errors while preserving the recorded actions. Refining event boundaries and descriptions provides accurate language supervision in the natural-language style of HumanML3D, connecting scene and partner interactions to the pretrained model's language--motion associations. Table~\ref{app:tab-enhancement-cost} summarizes the resources used for these enhancements.

\begin{table}[!t]
\centering
\caption{\textbf{Dataset statistics before and after refinement.} Indented rows report the data after preprocessing. Unit specifies what is counted, and hours sum the durations of those units. Texts counts free-form descriptions and action phrases, while Unique counts distinct strings. HumanML3D includes mirrored clips. TRUMANS reannotations include subinterval descriptions. SAMP originally provides categorical action labels. For BABEL, source statistics follow~\citet{punnakkal2021babel} and the reannotated row covers the test set.}
\label{app:tab-dataset-overview}
\scriptsize
\renewcommand{\arraystretch}{1.12}
\setlength{\tabcolsep}{1.2pt}
\begin{tabular}{llcccccc}
\toprule
\textbf{Dataset} & \textbf{Unit} & \textbf{\tablelines{Text\\type}} & \textbf{Count} & \textbf{Hours} & \textbf{Texts} & \textbf{Unique} & \textbf{FPS} \\
\midrule
HumanML3D~\cite{guo2022generating} & Clip & Sentence & 29,228 & 57.19 & 87,372 & 55,858 & 20 \\
\quad $\llcorner$ Cleaned~\cite{xiao2025motionstreamer} & Clip & Sentence & 26,846 & 55.05 & 77,356 & 49,222 & 30 \\
BABEL~\cite{punnakkal2021babel} & Recording & Phrase & 13,220 & 43.50 & 91,408 & 15,472 & 60--250 \\
\quad $\llcorner$ Reannotated & Segment & Sentence & 884 & 1.21 & 884 & 877 & 30 \\
InterHuman~\cite{liang2024intergen} & Pair & Sentence & 7,779 & 10.47 & 23,331 & 22,911 & 30 \\
Inter-X~\cite{xu2024interx} & Pair & Sentence & 11,388 & 18.75 & 34,158 & 32,313 & 120 \\
TRUMANS~\cite{jiang2024trumans} & Recording & Phrase & 688 & 12.37 & 9,488 & 630 & 30 \\
\quad $\llcorner$ Reannotated & Segment & Sentence & 6,183 & 11.31 & 65,338 & 57,826 & 30 \\
LINGO~\cite{jiang2024lingo,ye2026remogen} & Action & Phrase & 19,450 & 23.19 & 29,632 & 2,485 & 30 \\
\quad $\llcorner$ Cleaned & Action & Phrase & 18,105 & 21.11 & 27,716 & 2,338 & 30 \\
SAMP~\cite{hassan2021samp} & Recording & Label & 166 & 1.44 & 0 & 0 & 120 \\
\quad $\llcorner$ Reannotated & Segment & Sentence & 770 & 1.44 & 4,620 & 3,021 & 30 \\
\bottomrule
\end{tabular}
\end{table}

\begin{table}[!t]
\centering
\caption{\textbf{Prepared test segments and conditioning interfaces.} FMS motion inputs use 30\,fps and 22 body joints. A checkmark denotes a supplied task input and a cross its absence. Control denotes the spatial targets specified by the task.}
\label{app:tab-dataset-tasks}
\scriptsize
\renewcommand{\arraystretch}{1.12}
\setlength{\tabcolsep}{1.7pt}
\begin{tabular}{lcccccc}
\toprule
\textbf{Dataset} & \textbf{Segments} & \textbf{Task} & \textbf{Text} & \textbf{Scene} & \textbf{Partner} & \textbf{Control} \\
\midrule
HumanML3D~\cite{guo2022generating} & 3,972 & Motion~\cite{xiao2025motionstreamer,xie2024omnicontrol} & $\checkmark$ & $\times$ & $\times$ & $\checkmark$ \\
BABEL~\cite{punnakkal2021babel} & 884 & Transitions~\cite{barquero2024flowmdm} & $\checkmark$ & $\times$ & $\times$ & $\checkmark$ \\
InterHuman~\cite{liang2024intergen} & 612 & HHI~\cite{ye2026remogen} & $\checkmark$ & $\times$ & $\checkmark$ & $\times$ \\
Inter-X~\cite{xu2024interx} & 1,695 & HHI~\cite{ye2026remogen} & $\checkmark$ & $\times$ & $\checkmark$ & $\times$ \\
TRUMANS~\cite{jiang2024trumans} & 461 & HSI~\cite{ye2026remogen} & $\checkmark$ & $\checkmark$ & $\times$ & $\checkmark$ \\
LINGO~\cite{jiang2024lingo} & 3,198 & HSI~\cite{ye2026remogen} & $\checkmark$ & $\checkmark$ & $\times$ & $\checkmark$ \\
SAMP~\cite{hassan2021samp} & 25 & HSI~\cite{yi2024tesmo} & $\checkmark$ & $\checkmark$ & $\times$ & $\checkmark$ \\
\bottomrule
\end{tabular}
\end{table}

\begin{table*}[!t]
\centering
\caption{\textbf{Language-model usage recorded in this work for data enhancement, including code development, debugging, visualization, annotation, repair, and review.} M denotes one million tokens. Cached is included in Input.  Output includes reasoning. Workers gives the configured parallel pool. Prompt links to a concise instruction summary for each stage.}
\label{app:tab-enhancement-cost}
\scriptsize
\renewcommand{\arraystretch}{1.12}
\setlength{\tabcolsep}{2pt}
\begin{tabular}{llcccccccc}
\toprule
\textbf{Dataset} & \textbf{Stage} & \textbf{Model} & \textbf{Reasoning} & \textbf{Workers} & \textbf{Batch} & \textbf{Input (M)} & \textbf{Cached (M)} & \textbf{Output (M)} & \textbf{Prompt} \\
\midrule
\multirow{3}{*}{BABEL~\cite{punnakkal2021babel}} & Development & GPT-6.1 Sol\textsuperscript{\ref{fn:gpt-6-1-sol}} & Max & 1 & \textemdash & 45.328 & 44.265 & 0.211 & \ref{app:prompt-babel-preparation} \\
  & Captioning & GPT-6.1 Sol\textsuperscript{\ref{fn:gpt-6-1-sol}} & Max & 1 & 16--32 & 9.528 & 9.288 & 0.069 & \ref{app:prompt-babel} \\
  & Visual review & GPT-6.1 Sol\textsuperscript{\ref{fn:gpt-6-1-sol}} & Max & 1 & \textemdash & 33.879 & 33.438 & 0.062 & \ref{app:prompt-babel-review} \\
\midrule
\multirow{5}{*}{InterHuman~\cite{liang2024intergen}} & Development & GPT-6.1 Sol\textsuperscript{\ref{fn:gpt-6-1-sol}} & Max & 1 & \textemdash & 41.528 & 41.257 & 0.141 & \ref{app:prompt-ih-preparation} \\
  & Pilot review & GPT-6.1 Sol\textsuperscript{\ref{fn:gpt-6-1-sol}} & Medium & 6 & 10 & 1.092 & 0.012 & 0.018 & \ref{app:prompt-ih-pilot} \\
  & Role verification & GPT-6.1 Sol\textsuperscript{\ref{fn:gpt-6-1-sol}} & Medium & 6 & 10 & 52.165 & 7.699 & 1.227 & \ref{app:prompt-interhuman} \\
  & Dense review & GPT-6.1 Sol\textsuperscript{\ref{fn:gpt-6-1-sol}} & Medium & 6 & 4 & 1.964 & 0.397 & 0.030 & \ref{app:prompt-ih-dense} \\
  & Final review & GPT-6.1 Sol\textsuperscript{\ref{fn:gpt-6-1-sol}} & Max & 1 & \textemdash & 2.916 & 2.867 & 0.022 & \ref{app:prompt-ih-final} \\
\midrule
\multirow{6}{*}{TRUMANS~\cite{jiang2024trumans}} & Visual annotation & GPT-6.1 Sol\textsuperscript{\ref{fn:gpt-6-1-sol}} & Low / default & $6+2$ & 1 & 2,232.767 & 2,148.682 & 9.014 & \ref{app:prompt-events-tr},\,\ref{app:prompt-annotation-review-tr} \\
  & Caption expansion & Qwen3.8-27B~\cite{qwen2026qwen38} & Off & 32 & 1 & 3.863 & \textemdash & 2.053 & \ref{app:prompt-trumans-expansion} \\
  & Caption review & GPT-6.1 Sol\textsuperscript{\ref{fn:gpt-6-1-sol}} & Low & 3 & 16 & 564.098 & 558.809 & 0.765 & \ref{app:prompt-trumans-review} \\
  & Coordination & \href{https://openai.com/index/gpt-6-astra/}{GPT-6 Astra} & Medium & 3 & \textemdash & 34.846 & 34.263 & 0.107 & \ref{app:prompt-coordination-tr} \\
  & Motion repair & GPT-6.1 Sol\textsuperscript{\ref{fn:gpt-6-1-sol}} & Max & 1 & \textemdash & 2,527.539 & 2,501.184 & 9.354 & \ref{app:prompt-repair} \\
  & Repair review & GPT-6.1 Sol\textsuperscript{\ref{fn:gpt-6-1-sol}} & Max & 2 & \textemdash & 91.356 & 89.731 & 0.285 & \ref{app:prompt-visual-review-tr} \\
\midrule
\multirow{2}{*}{LINGO~\cite{jiang2024lingo}} & Motion repair & GPT-6.1 Sol\textsuperscript{\ref{fn:gpt-6-1-sol}} & Max & 1 & \textemdash & 704.931 & 693.572 & 4.314 & \ref{app:prompt-lingo-repair} \\
  & Visual review & GPT-6.1 Sol\textsuperscript{\ref{fn:gpt-6-1-sol}} & Max & 1 & \textemdash & 45.467 & 44.435 & 0.148 & \ref{app:prompt-lingo-review} \\
\midrule
\multirow{4}{*}{SAMP~\cite{hassan2021samp}} & Development & GPT-6.1 Sol\textsuperscript{\ref{fn:gpt-6-1-sol}} & Medium & 1 & \textemdash & 42.178 & 41.591 & 0.184 & \ref{app:prompt-samp-preparation} \\
  & Pilot review & GPT-6.1 Sol\textsuperscript{\ref{fn:gpt-6-1-sol}} & Medium & 2 & 1 & 1.591 & 1.407 & 0.019 & \ref{app:prompt-samp-pilot} \\
  & Captioning & GPT-6.1 Sol\textsuperscript{\ref{fn:gpt-6-1-sol}} & Medium & 3 & 1 & 59.414 & 56.946 & 0.181 & \ref{app:prompt-samp} \\
  & Caption review & GPT-6.1 Sol\textsuperscript{\ref{fn:gpt-6-1-sol}} & Medium & 3 & 1 & 55.880 & 52.883 & 0.081 & \ref{app:prompt-samp-review} \\
\bottomrule
\end{tabular}
\end{table*}

\input{sec/C_datasets/1_humanml3d}\input{sec/C_datasets/2_babel}\input{sec/C_datasets/3_interhuman}\input{sec/C_datasets/4_inter_x}\input{sec/C_datasets/5_trumans}\input{sec/C_datasets/6_lingo}\input{sec/C_datasets/7_samp}

%% file: sec/C_datasets/1_humanml3d.tex
\subsection{HumanML3D}
\label{app:data-sources}
\label{app:data-hml}
\label{app:evaluation}
\label{app:data-evaluation}
\label{app:data-denominators}
\label{app:eval-hour}

\paragraph{Source.}
HumanML3D~\cite{guo2022generating} pairs AMASS~\cite{mahmood2019amass} motions with natural-language descriptions of complete clips and timestamped action intervals.\footnote{\raggedright\url{https://github.com/EricGuo5513/HumanML3D}.} The features describe a 22-joint body at 20\,fps. Each motion also has a mirrored counterpart, providing left/right variants of the same action.

\paragraph{Preprocessing.}
To improve motion quality and retain complete body articulation, we follow \citet{xiao2025motionstreamer} and use high-quality HumanML3D motions with complete SMPL parameters~\cite{loper2015smpl} from the original AMASS recordings~\cite{mahmood2019amass}.\footnote{\raggedright\url{https://amass.is.tue.mpg.de/}.} These parameters provide the body articulation needed to reconstruct consistent joint trajectories and surface meshes for spatial control. We resample the motions at 30\,fps and convert them to Global-268, retaining positions, rotations, incoming displacements, and foot contacts. The original text and split assignments are preserved. One rigid transform aligns a whole motion window, preserving its trajectory and vertical motion. The same geometric interface converts comparison-method outputs for scoring.

\paragraph{Statistics.}
Table~\ref{app:tab-dataset-overview} reports the HumanML3D source collection and its cleaned subset. The subset retains 26,846 clips spanning 55.05 hours with 77,356 descriptions, while providing complete SMPL parameters at 30\,fps. The original source split assignments give 21,466 training, 1,338 validation, and 4,042 test clips, totaling 26,846 clips.

\paragraph{Task construction.}
To evaluate motion generation performance, we follow~\citet{xiao2025motionstreamer} and construct motion-synthesis tasks for fixed-length methods and motion-continuation tasks for variable-length methods, both conditioned on an observed motion prefix. The dataset provides 23,498 captioned training intervals from full-motion and timed descriptions. Among 4,042 test clips, 3,972 contain at least two seconds of valid motion and are retained for evaluation. Each method generates a 10-second motion sequence for every test sample. Spatial controls follow~\citet{xie2024omnicontrol} and specify joint targets at their corresponding timestamps.

For history and future ablations in Section~\ref{sec:history_future}, we use a one-hour multi-instruction sequence for Table~\ref{tab:history_future_carry} and the 3,972 test samples for Figure~\ref{fig:history_length}. For the one-hour sequence, a new prompt is selected at random every 15 seconds, giving 240 instruction intervals per stream. Generation proceeds continuously through all 240 intervals. We evaluate the final ten seconds of each interval and discard the first four windows to exclude initialization effects during the first minute, leaving 236 uniformly spaced windows. Retrieval uses the prompt active in each window, and FID pools all 236 motion-window embeddings.

For multi-instruction streaming in Appendix~\ref{app:exp-long}, we follow \citet{barquero2024flowmdm} and assemble 4,658 captioned action intervals from the official test split, each lasting two to ten seconds. These include the first full-motion caption and every eligible timed annotation. A fixed random permutation groups the intervals into 145 compositions of 32 actions and one of 18 actions, giving 146 streams in which each interval appears once.

\paragraph{Evaluation.}
Following \citet{guo2022generating,petrovich2023tmr}, we assess motion quality and language alignment using frozen text--motion retrieval (TMR) models. We evaluate 10-second generated continuations on the 3,972 test motions, conditioned on an observed motion prefix. All methods use the same test set, generation length, and frozen evaluator.

For fair comparison across generators with different frame rates and motion representations, we use only the positions of 22 body joints at 10\,fps as the common evaluation input. Sampling at 10\,fps accommodates generators operating at 10, 20, and 30\,fps and compares their outputs at the same physical timestamps. Using positions provides a common basis for different representations without favoring methods that explicitly model velocities or rotations. We refer to the evaluators using this input as Pos10TMR~\cite{petrovich2023tmr}. All methods use the same evaluator and training-set normalization within each dataset. The HumanML3D evaluator uses 23,204 training intervals and 1,446 validation intervals, each lasting at least two seconds.

Table~\ref{app:tab-evaluator-retrieval} reports ground-truth retrieval across all seven datasets alongside published reference evaluators. We evaluate the HumanML3D evaluator on the same 3,972 AMASS test motions and captions used for our evaluation and use the reference retrieval results reported by \citet{xiao2025motionstreamer}. Our Pos10TMR achieves 68.88\% R@1, preserving strong text--motion alignment with an input shared by all motion representations. The evaluator of \citet{xiao2025motionstreamer} uses denser motion information at 30\,fps. However, its native feature requirements restrict the range of generators it can evaluate. We therefore use our Pos10TMR for fair comparison across frame rates and motion representations.

\begin{table}[t]
\centering
\caption{\textbf{Ground-truth retrieval performance of text--motion evaluators.} R-precision is in percent. FPS and Pool give the input frame rate and retrieval pool size. We re-evaluate \citet{guo2022generating} on our 3,972 AMASS test motions. Other reference results are taken from the corresponding papers. The TRUMANS reference uses TRUMANS+ from \citet{collorone2025monster}. Our 32-candidate rows correspond to generation evaluation. The additional LINGO row uses 64 candidates to match \citet{ye2026remogen}, which reports only R@3. $^{a}$ marks the HumanML3D-trained Pos10TMR. Dashes indicate unreported scores.}
\label{app:tab-evaluator-retrieval}
\scriptsize
\renewcommand{\arraystretch}{1.12}
\setlength{\tabcolsep}{2.2pt}
\begin{tabular}{llccccc}
\toprule
\textbf{Dataset} & \textbf{Evaluator} & \textbf{FPS} & \textbf{Pool} & \textbf{R@1 $\uparrow$} & \textbf{R@2 $\uparrow$} & \textbf{R@3 $\uparrow$} \\
\midrule
\multirow{3}{*}{HumanML3D~\cite{guo2022generating}} & \citet{guo2022generating} & 20 & 32 & 53.22 & 72.05 & 80.99 \\
 & \citet{xiao2025motionstreamer} & 30 & 32 & 70.20 & 86.40 & 91.40 \\
 & Pos10TMR~\cite{petrovich2023tmr} & 10 & 32 & 68.88 & 84.14 & 90.33 \\
\midrule
BABEL~\cite{punnakkal2021babel} & Pos10TMR & 10 & 32 & 44.00 & 61.54 & 73.30 \\
\midrule
\multirow{2}{*}{InterHuman~\cite{liang2024intergen}} & \citet{liang2024intergen} & 30 & 32 & 45.20 & 61.00 & 70.10 \\
 & Pos10TMR & 10 & 32 & 46.57 & 62.91 & 73.20 \\
\midrule
\multirow{2}{*}{Inter-X~\cite{xu2024interx}} & \citet{xu2024interx} & 30 & 32 & 42.90 & 62.60 & 73.60 \\
 & Pos10TMR & 10 & 32 & 56.17 & 71.50 & 76.93 \\
\midrule
\multirow{2}{*}{TRUMANS~\cite{jiang2024trumans}} & \citet{collorone2025monster} & 30 & 32 & 57.31 & 78.12 & 85.06 \\
 & Pos10TMR & 10 & 32 & 66.20 & 83.12 & 89.52 \\
\midrule
\multirow{4}{*}{LINGO~\cite{jiang2024lingo}} & \citet{ye2026remogen} & 10 & 64 & \textemdash & \textemdash & 60.90 \\
 & Pos10TMR & 10 & 64 & 44.25 & 62.35 & 73.11 \\
 & Pos10TMR & 10 & 32 & 57.72 & 77.27 & 86.62 \\
 & Pos10TMR$^{a}$ & 10 & 32 & 23.98 & 39.40 & 51.16 \\
\midrule
SAMP~\cite{hassan2021samp} & Pos10TMR & 10 & 32 & 28.67 & 45.33 & 57.33 \\
\bottomrule
\end{tabular}
\end{table}

For fair comparison, following~\citet{tevet2023human,tevet2025closd}, we generate a 10-second motion sequence for each test sample using every comparison method. Fixed-length generators directly produce the entire sequence, while block-streaming methods generate 2-second segments over five successive iterations. Token-streaming methods generate one token per iteration until the 10-second sequence is complete. All generated sequences are then resampled to 10\,fps for evaluation.

The evaluators embed text and motion in a shared space, producing posterior-mean embeddings $e_n^c,e_n^m\in\mathbb R^d$. We preserve each encoder's output normalization and use Euclidean distances for retrieval and matching. Variable-length inputs retain their valid lengths, and padding is masked during encoding.

\textbf{\emph{(1) Motion naturalness.}} Following \citet{guo2022generating}, we assess motion naturalness using Fréchet Inception Distance (FID)~\cite{heusel2017gans} in the frozen motion-embedding space. For generated and reference motion embeddings, let $(\mu_g,\Sigma_g)$ and $(\mu_r,\Sigma_r)$ be their sample means and \mbox{covariances}. FID is the Fr\'echet distance between these distributions,
\begin{equation}
 \operatorname{FID}=\|\mu_g-\mu_r\|_2^2+
 \operatorname{tr}\!\left(\Sigma_g+\Sigma_r
 -2(\Sigma_r^{1/2}\Sigma_g\Sigma_r^{1/2})^{1/2}\right).
 \label{app:eq-eval-fid}
\end{equation}

\textbf{\emph{(2) Text alignment.}} Following \citet{guo2022generating,jian2026bibo}, we measure text alignment using multimodal matching distance (MM) and R-precision. Matching distance averages the paired caption--motion distances,
\begin{equation}
 \operatorname{MM}=\frac1N\sum_{n=1}^N\|e_n^c-e_n^m\|_2.
 \label{app:eq-eval-matching}
\end{equation}

For R-precision, we evaluate retrieval with 32 motion candidates ranked by their distance to the query text embedding. R@$k$ is the fraction of queries whose paired motion appears among the nearest $k$ candidates, for $k\in\{1,2,3\}$. A fixed random permutation forms candidate groups shared by all methods. The final incomplete group is filled with distinct entries from the same permutation, and only its original queries contribute to the score. Each caption--motion pair contributes one query, including multiple descriptions of the same motion.

\textbf{\emph{(3) Diversity.}} Following \citet{guo2022generating}, diversity is the mean Euclidean distance between randomly sampled pairs of motion embeddings. We use the same sampled pairs for all methods and reference motions.

\textbf{\emph{(4) Reconstruction and spatial accuracy.}} Following \citet{xiao2025motionstreamer}, we report mean per-joint position error (MPJPE), which measures the Euclidean separation of corresponding joints. Reconstruction averages all valid output frames and the 22 joints. Root-relative MPJPE first subtracts each body's own pelvis position from its joints, preserving articulated error independently of translation. Both reconstruction errors are reported in millimeters. Conversions between native frame rates use the same physical timestamps before averaging.

Following \citet{xie2024omnicontrol,karunratanakul2023guided}, we measure spatial accuracy by Euclidean error at the specified joint targets. For spatial-control motion $n$, let $\mathcal Q_n$ contain its specified joint--time targets. Its control error is $E_n=|\mathcal Q_n|^{-1}\sum_{(t,j)\in\mathcal Q_n}\|\hat p_{n,t,j}-g_{n,t,j}\|_2$, and HumanML3D control MPJPE is the mean of $E_n$ over motions. Whole-motion success at radius $r$ requires every specified joint--time error in that motion to be strictly below $r$. SR5 and SR10 use $r=5$\,cm and $r=10$\,cm, respectively, and report success percentages. For full-body keyframes, all 22 joints of a keyframe must pass. Keyframe successes are averaged within a motion and then across motions. Root-XZ controls evaluate only the two declared horizontal coordinates.

\textbf{\emph{(5) Continuous-stream evaluation.}} Instruction-switch times are preserved in seconds when mapping annotation boundaries onto the 30-fps generation timeline. Each new instruction takes effect at the first generation update at or after its scheduled boundary. We compute FID over 10-second windows with a 5-second stride, including an end-aligned window when needed. Recordings shorter than ten seconds contribute their full duration. The same window extraction is applied to generated streams and continuous reference recordings, with each reference recording included once. Retrieval is evaluated on the labeled action intervals.

%% file: sec/C_datasets/2_babel.tex
\subsection{BABEL}
\label{app:data-babel}

\paragraph{Source.}
BABEL~\cite{punnakkal2021babel} annotates AMASS~\cite{mahmood2019amass} recordings with action labels and their temporal boundaries.\footnote{\raggedright\url{https://babel.is.tue.mpg.de/}.} Its 13,220 motion sequences span 43.5 hours and contain 28,055 sequence-level labels and 63,353 temporally localized action annotations. These annotations identify when one action gives way to another within continuous motion, allowing us to construct instruction sequences with corresponding action durations and transitions.

\paragraph{Preprocessing.}
HumanML3D and BABEL annotate overlapping AMASS recordings under independently defined splits. Following \citet{bensabath2024crossdataset}, we enforce separation of training and evaluation motion sources to avoid cross-dataset data leakage. For evaluation of the HumanML3D-pretrained motion prior, we include all BABEL test intervals lasting at least two seconds whose source recordings are absent from the HumanML3D training set and the BABEL training and validation splits. This gives 884 intervals from 552 test recordings (Table~\ref{app:tab-babel-preprocessing}). To adapt BABEL to text-driven generation with the HumanML3D prior, we annotate each retained interval with a sentence grounded in its visible motion, preserving the original boundaries while describing the body's action and progression. The resulting 884 descriptions contain 877 distinct sentences over 1.21 hours of action intervals (Table~\ref{app:tab-dataset-overview}). Note that the 20-to-30-fps conversion refers only to mapping annotation boundaries onto the model timeline. Body motion is sampled directly at 30\,fps from high-quality original AMASS recordings (Table~\ref{app:tab-babel-preprocessing}).

GPT-6.1 Sol\footnote{\label{fn:gpt-6-1-sol}\raggedright\url{https://developers.openai.com/api/docs/models/gpt-6.1-sol}.} processes batches of 16--32 intervals using rendered pose sequences and measured motion descriptors (Prompt~\ref{app:prompt-babel}). Each interval receives one English description, supporting pose evidence, and a separate account of uncertain observations. The original held-out action labels and generation scores are excluded from the annotation input. Human reviewers inspect samples of the revised descriptions against the corresponding motions, ensuring the accuracy and temporal alignment of the annotations. The TMR retrieval results in Table~\ref{app:tab-evaluator-retrieval} further validate the quality of the enhanced descriptions.

\datasetpromptbox{app:prompt-babel-preparation}{BABEL preparation summary}{\normalfont Input. Original action intervals, AMASS motions, and source split assignments.
\par\smallskip
Task. Prepare uniform and event-focused body renderings with frame indices. Measure body-relative travel, facing direction, height, and limb movement. Preserve interval timing and withhold the original test labels from visual annotation.
\par\smallskip
Output. An interval-indexed evidence package containing ordered renderings and measured motion descriptors.
}

\datasetpromptbox{app:prompt-babel}{BABEL annotation summary}{\normalfont Input. An action interval, ordered body renderings, and motion descriptors.
\par\smallskip
Task. Describe the principal visible action in natural third-person English. Capture posture, body-relative movement direction, and action progression. Distinguish entering, holding, and leaving a pose. Ground the caption in the complete interval and preserve its timing.
\par\smallskip
Output. One caption per interval, supporting pose evidence, and a separate record of uncertain observations.
}

\datasetpromptbox{app:prompt-babel-review}{BABEL visual review summary}{\normalfont Input. A draft description and its original temporal motion evidence.
\par\smallskip
Task. Check action identity, order, posture, and movement direction against the full interval. Revisit ambiguous transitions with denser renderings. Correct omitted movements and unsupported details, incorporating human feedback while preserving case identities and timing.
\par\smallskip
Output. The reviewed caption, supporting evidence, and any observations requiring further inspection.
}

\begin{table*}[!t]
\begin{minipage}[t]{0.315\textwidth}
\centering
\caption{\textbf{BABEL test-set preparation.} Source-disjoint selection follows \citet{bensabath2024crossdataset}. Groups follow the 32-instruction construction of \citet{barquero2024flowmdm}, with 20 instructions in the final group.}
\label{app:tab-babel-preprocessing}
\scriptsize
\renewcommand{\arraystretch}{1.12}
\setlength{\tabcolsep}{2pt}
\begin{tabular}{lcc}
\toprule
\textbf{Stage} & \textbf{Count} & \textbf{Unit} \\
\rowcolor{black!8}
\multicolumn{3}{l}{\textbf{Source}} \\
Full dataset~\cite{punnakkal2021babel} & 13,220 & Recording \\
Test~\cite{bensabath2024crossdataset} & 552 & Recording \\
\midrule
\rowcolor{black!8}
\multicolumn{3}{l}{\textbf{Processed test subset}} \\
Sequence~\cite{bensabath2024crossdataset} & 552 & Recording \\
Interval~\cite{punnakkal2021babel} & 884 & Interval \\
Group~\cite{barquero2024flowmdm} & 28 & Stream \\
\bottomrule
\end{tabular}
\end{minipage}
\hfill
\begin{minipage}[t]{0.315\textwidth}
\centering
\caption{\textbf{InterHuman preparation.} Source statistics and split assignments follow \citet{liang2024intergen}. Processed counts include nonempty recordings. Each eligible test pair yields two reaction queries following \citet{ye2026remogen}.}
\label{app:tab-interhuman-preprocessing}
\scriptsize
\renewcommand{\arraystretch}{1.12}
\setlength{\tabcolsep}{2pt}
\begin{tabular}{lcc}
\toprule
\textbf{Stage} & \textbf{Count} & \textbf{Unit} \\
\rowcolor{black!8}
\multicolumn{3}{l}{\textbf{Source}} \\
All~\cite{liang2024intergen} & 7,779 & Pair \\
\midrule
\rowcolor{black!8}
\multicolumn{3}{l}{\textbf{Processed}} \\
Nonempty & 7,777 & Pair \\
Training & 6,021 & Pair \\
Validation & 580 & Pair \\
Test & 1,176 & Pair \\
Eligible test & 612 & Pair \\
\bottomrule
\end{tabular}
\end{minipage}
\hfill
\begin{minipage}[t]{0.315\textwidth}
\centering
\caption{\textbf{Inter-X preparation.} Source statistics and split assignments follow \citet{xu2024interx}. Each eligible test pair yields two reaction queries following \citet{ye2026remogen}.}
\label{app:tab-interx-preprocessing}
\scriptsize
\renewcommand{\arraystretch}{1.12}
\setlength{\tabcolsep}{2pt}
\begin{tabular}{lcc}
\toprule
\textbf{Stage} & \textbf{Count} & \textbf{Unit} \\
\rowcolor{black!8}
\multicolumn{3}{l}{\textbf{Source}} \\
All~\cite{xu2024interx} & 11,388 & Pair \\
\midrule
\rowcolor{black!8}
\multicolumn{3}{l}{\textbf{Processed}} \\
Training~\cite{xu2024interx} & 9,110 & Pair \\
Validation~\cite{xu2024interx} & 570 & Pair \\
Test~\cite{xu2024interx} & 1,708 & Pair \\
Eligible test & 1,695 & Pair \\
\bottomrule
\end{tabular}
\end{minipage}
\end{table*}

\paragraph{Statistics and task construction.}
Following \citet{barquero2024flowmdm}, we construct multi-instruction streams from held-out action intervals. This selection yields 884 intervals from 552 test recordings, with durations of two to ten seconds. A fixed random permutation groups them into 27 compositions of 32 actions and one of 20, giving 28 streams with 130,237 frames and 856 instruction switches. Every interval remains linked to its source recording, description, and original timing.

\paragraph{Evaluation.}
Following \citet{barquero2024flowmdm}, we evaluate motion quality and instruction alignment in continuous streams using FID and text--motion retrieval. For fair comparison, all methods use a Pos10TMR~\cite{petrovich2023tmr} adapted with 23,204 HumanML3D training intervals and 1,305 BABEL training recordings. To preserve a common semantic space across motion representations, the motion encoder learns to match frozen reference embeddings of the same training motion in two body representations, and is trained for 1500 epoches. The text encoder and normalization remain frozen. The motion encoder is fixed for all methods.  Table~\ref{app:tab-evaluator-retrieval} reports its ground-truth retrieval on the 884 reannotated test intervals. These descriptions provide the instructions and retrieval queries for the test streams.

As in the 1-hour long streaming evaluation in Table~\ref{tab:history_future_carry}, for BABEL, Motion FID measures overall quality across the generated streams. Streams shorter than 10 seconds contribute their complete duration. Transition FID uses 3-second windows centered on instruction changes, covering 1.5 seconds before and after each boundary. Reference transition embeddings come from 3-second windows sampled from held-out continuous recordings. All windows are encoded at 10\,fps, and all methods share the same reference pool. Retrieval scores each labeled action interval against its corresponding instruction. We score FMS on the trajectories scheduled for 30-Hz presentation. We also provide results on only the action intervals in Appendix~\ref{app:exp-babel-action} for reference, following \citet{barquero2024flowmdm}.

Spatial targets specify the world-space XYZ positions of the pelvis, both feet, the head, and both wrists at 10\,Hz. We report the mean Euclidean error in centimeters over all 260,496 valid joint--time targets. Following \citet{aksan2019structured}, we also evaluate PCK20, which is the percentage of these targets whose error is at most 20\,cm, measured at the specified time without temporal tolerance. All methods follow the same instruction schedule and evaluation windows. Methods with spatial control receive targets at the specified joints and times.

%% file: sec/C_datasets/3_interhuman.tex
\subsection{InterHuman}
\label{app:data-interhuman}

\paragraph{Source.}
InterHuman~\cite{liang2024intergen} pairs full-body motions of two interacting people with descriptions of their joint interaction.\footnote{\raggedright\url{https://github.com/tr3e/InterGen}.} Both participants are recorded in one coordinate system, preserving the relative positions and facing directions that define their interaction.

\paragraph{Preprocessing.}
To preserve the interaction geometry needed for text-driven reaction generation, we transform both bodies into the same window coordinate system. Applying the same transform to both preserves the relative distance and facing relationships that define the interaction. Reaction exchanges the observed and generated roles while retaining the same paired reference (Table~\ref{app:tab-interhuman-preprocessing}).

To provide precise action supervision for each generated participant, we verify and refine the single-person descriptions provided by \citet{ruizponce2024in2in} against that participant's visible movements. These revised descriptions specify individual action progress within the interaction. Human reviewers also inspect samples of the revised descriptions against both participants' motions, ensuring accurate action descriptions and correct participant assignments. The improved TMR retrieval scores in Table~\ref{app:tab-text-refinement} further validate the quality of the person-specific annotations.

Six GPT-6.1 Sol\textsuperscript{\ref{fn:gpt-6-1-sol}} workers verify the person-specific text against rendered timelines, with the two participants consistently shown as blue A and orange B (Prompt~\ref{app:prompt-interhuman}). Each request contains the paired captions, candidate person-specific text, and images for ten pairs. Cases requiring closer inspection are revisited in batches of four with denser temporal evidence. The batch workers use medium reasoning. Task coordination and the final case resolutions use max reasoning.

\datasetpromptbox{app:prompt-ih-preparation}{InterHuman preparation summary}{\normalfont Input. Paired motions, interaction captions, and candidate person-specific descriptions.
\par\smallskip
Task. Render both participants with fixed identities, blue A for person 0 and orange B for person 1. Prepare chronological views of the complete interaction. Preserve motion IDs and source splits, and collect denser evidence for ambiguous actions or role assignments.
\par\smallskip
Output. Motion timelines and candidate descriptions grouped for visual role verification.
}

\datasetpromptbox{app:prompt-ih-pilot}{InterHuman pilot task summary}{\normalfont Input. A pilot of 100 paired cases,\allowbreak{} including known role-control examples,\allowbreak{} with the same evidence and candidate descriptions used for full review.
\par\smallskip
Task. Apply the role-verification instructions to every pilot case. Check that the reviewer preserves person identities and distinguishes direct assignments,\allowbreak{} exchanged roles,\allowbreak{} equivalent descriptions,\allowbreak{} and unsupported action details. Revisit ambiguous pilot cases using denser frames. Inspect the known role controls before scaling the procedure to the full dataset.
\par\smallskip
Output. Per-case role assignments and corrected descriptions,\allowbreak{} explicit cases requiring further inspection,\allowbreak{} and pilot coverage and timing statistics for configuring the six-worker run.
}

\datasetpromptbox{app:prompt-interhuman}{InterHuman role verification summary}{\normalfont Input. Chronological motion views with fixed blue A and orange B identities, two candidate descriptions, and an interaction caption.
\par\smallskip
Task. Verify each description against its participant. Identify direct, exchanged, or equivalent roles. Preserve supported actions and their order, and correct role assignments or unsupported details. For ambiguous cases, request specific time intervals for denser inspection.
\par\smallskip
Output. A decision for every case, the A/B assignment, two concise person-specific descriptions, temporal visual evidence, and intervals requiring further review.
}

\datasetpromptbox{app:prompt-ih-dense}{InterHuman dense review instructions}{\normalfont Use the role-verification instructions with the denser temporal evidence supplied for this round. Re-examine the complete new image set. Use the previous decision only to locate the ambiguity rather than as an accepted answer.
\par\smallskip
Verify the action and the A/B assignment again. Return corrected or verified text when the denser motion establishes the interpretation. When it remains unresolved,\allowbreak{} preserve that status and leave the two text fields empty. Return the same case identifiers and output fields as in the initial verification.
}

\datasetpromptbox{app:prompt-ih-final}{InterHuman final revision summary}{\normalfont Input. Remaining ambiguous cases, prior descriptions and reviews, rendered motion, and human feedback.
\par\smallskip
Task. Resolve participant assignments and action content using the visual evidence and corresponding human answers. Retain correct descriptions or rewrite supported actions. Preserve unresolved cases explicitly when further inspection is needed, keeping annotation decisions attached to their original motions.
\par\smallskip
Output. Per-case descriptions, person assignments, usability decisions, visual evidence, and the applied human corrections.
}

\paragraph{Statistics and task construction.}
Removing two empty source recordings gives 7,777 nonempty InterHuman pairs, with 6,021 training, 580 validation, and 1,176 test pairs. Of the test pairs, 612 last at least two seconds and provide 1,224 reaction queries. Following \citet{ye2026remogen}, we evaluate each pair twice, with each participant taking a turn as the ground-truth partner while the model generates the other's reaction.

\paragraph{Evaluation.}
Following \citet{ye2026remogen}, we evaluate reaction generation with a ground-truth actor and a generated reactor. The reference uses both participants' ground-truth motions. We compute retrieval separately for the two actor--reactor assignments, using the first source interaction caption and the same 32-candidate permutation, and give the two recalls equal weight. FID pools the motion embeddings from all 1,224 evaluated sequences. The partner follows the ground-truth motion throughout inference and scoring, and both assignments use the original participant order for joint embedding.

Following \citet{subramanian2025posepriors,ye2026remogen}, Contact F1 compares generated and reference actor--reactor contact states at 10\,fps. A frame is in contact if either hand of either person lies within 15\,cm of any of the other person's 22 joints. We apply the same rule to the generated reactor paired with the ground-truth actor and to the ground-truth pair. True-positive (TP), false-positive (FP), and false-negative (FN) frame counts are pooled over all evaluated sequences and both reaction directions. The contact score is
\begin{equation}
 \operatorname{Contact\ F1}=100\,\frac{2\mathrm{TP}}
 {2\mathrm{TP}+\mathrm{FP}+\mathrm{FN}}\,\%.
 \label{app:eq-eval-contact}
\end{equation}

Following \citet{liang2024intergen}, we train the evaluator on paired InterHuman training motions. For fair comparison, we use a Pos10TMR~\cite{petrovich2023tmr}. Excluding two training pairs without descriptions gives 6,019 text--motion training pairs. Its features contain joint positions and forward displacements computed from those positions for both participants, totaling 264 dimensions. R@1 on the 281 eligible validation pairs selects epoch 125. Table~\ref{app:tab-evaluator-retrieval} reports its ground-truth retrieval alongside the published InterGen results.

Both participants use the same coordinate system, defined by the first participant's pelvis position and facing direction in the initial ground-truth frame. The horizontal pelvis position sets the origin, and the cross product of world up with the horizontal left-to-right hip vector defines forward. We resample all outputs to 10\,fps and then compute forward displacements. In every case, the evaluated reactor follows its executed trajectory.

For fair comparison, all methods are evaluated in the same Y-up coordinate system. ReMoGen~\cite{ye2026remogen} supplies Z-up positions, so we convert its evaluator input with a fixed orthonormal rotation before alignment,
\begin{equation}
\begin{aligned}
 S_{Z\to Y}&=\begin{bmatrix}1&0&0\\0&0&1\\0&-1&0\end{bmatrix},\\
 p^Y&=S_{Z\to Y}p^Z .
\end{aligned}
\label{app:eq-evaluator-basis}
\end{equation}
This change of coordinates preserves the generated motion geometry and all Euclidean joint distances, expressing the same trajectory in the same coordinate system for alignment and scoring.

%% file: sec/C_datasets/4_inter_x.tex
\subsection{Inter-X}
\label{app:data-interx}

\paragraph{Source.}
Inter-X~\cite{xu2024interx} records two-person interactions at 120\,fps and provides SMPL-X~\cite{pavlakos2019smplx} parameters with interaction-level sentence descriptions.\footnote{\raggedright\url{https://github.com/liangxuy/Inter-X}.} The body rotations and global translations describe each participant's articulation and placement in the shared interaction space.

\paragraph{Preprocessing.}
To adapt Inter-X to text-driven reaction generation, we use the 30-fps body states and retain the shared placement of both participants. The motion is converted to the 22-joint Global-268 representation while preserving the source descriptions and split assignments. Exchanging the observed actor and generated reactor gives two reaction tasks per pair (Table~\ref{app:tab-interx-preprocessing}).

We use the individual actor and reactor descriptions provided by \citet{ye2026remogen}.\footnote{\raggedright\url{https://github.com/4DVLab/ReMoGen}.} The official interaction-order annotation assigns each description to its corresponding participant, so the text specifies the action of the person being generated.

\paragraph{Statistics and task construction.}
Inter-X covers 40 interaction categories in 11,388 paired sequences.  11,386 sequences have three descriptions each, totaling 34,158 captions. The official split assigns 9,110 pairs to training, 570 to validation, and 1,708 to testing. Excluding 13 test pairs shorter than two seconds leaves 1,695 pairs and 3,390 reaction tasks. Following \citet{ye2026remogen}, each reaction task uses the description corresponding to the generated participant, preserves the shared coordinates and observed initial motion, and takes the partner's ground-truth motion as input.

\paragraph{Evaluation.}
Following \citet{ye2026remogen}, we evaluate actor--reactor generation with a partner that follows the ground-truth motion throughout inference and scoring. For joint embedding, we retain the original participant order and apply the same coordinate transform to both trajectories, using the horizontal pelvis position and facing direction of the first participant in the initial ground-truth frame. Retrieval uses the source interaction description and averages recall over the two role assignments. FID pools all 3,390 paired motion embeddings. Contact F1 applies the 15-cm framewise contact rule and pools TP, FP, and FN over the same sequences in Eq.~\eqref{app:eq-eval-contact}.

Following \citet{xu2024interx}, we train the evaluator on the 9,110 training pairs. For fair comparison, we use our Pos10TMR~\cite{petrovich2023tmr}. Its features contain positions and forward displacements computed from those positions for both participants, totaling 264 dimensions. Training runs for 500 epochs.  R@1 on the 563 eligible validation pairs selects the model at epoch 370. Its ground-truth retrieval and the published official Inter-X results appear in Table~\ref{app:tab-evaluator-retrieval}.

%% file: sec/C_datasets/5_trumans.tex
\subsection{TRUMANS}
\label{app:data-trumans}

\paragraph{Source.}
TRUMANS~\cite{jiang2024trumans} records long sequences of human activity together with scene geometry, moving objects, and temporally localized action labels.\footnote{\raggedright\url{https://jnnan.github.io/trumans/}.  \url{https://github.com/jnnan/trumans_utils}.} Body and object poses are registered to the scene in a metric Y-up world coordinate system at 30\,fps, so action annotations and spatial targets refer to the same physical scene.

\paragraph{Statistics.}
TRUMANS contains 688 original recordings totaling 1,335,540 frames, or 12.366 hours, with a median duration of 65.867\,s. Together with 1,136 augmented recordings, the collection contains 1,824 recordings and 3,792,068 frames. It also provides 192 scene variants and 9,488 annotated action intervals. Preprocessing preserves the original training, validation, and test assignments.

\begin{figure}[!t]
\centering
\includegraphics[width=\linewidth]{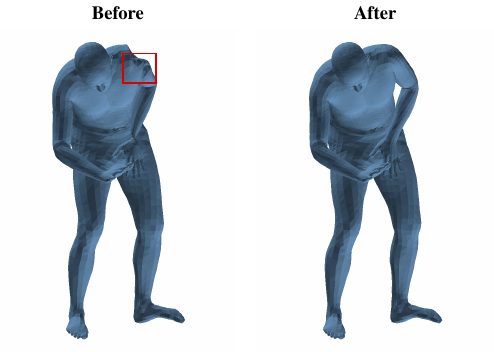}
\caption{\textbf{TRUMANS body meshes before and after repair.} The person leans forward with both hands near the waist.}
\label{app:fig-repair}
\end{figure}

\begin{figure}[!t]
\centering
\includegraphics[width=\linewidth]{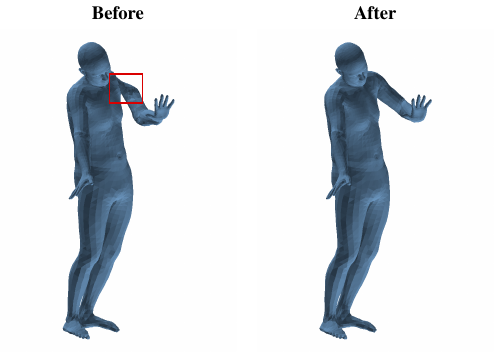}
\caption{\textbf{TRUMANS body meshes before and after repair.} The person stands with one hand raised in front of the body.}
\label{app:fig-repair-wrist}
\end{figure}

\begin{figure}[!t]
\centering
\includegraphics[width=\linewidth]{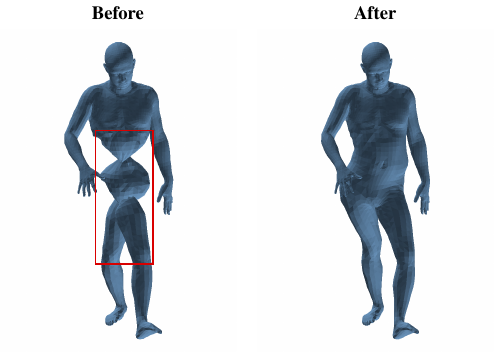}
\caption{\textbf{TRUMANS body meshes before and after repair.} The person stands with one hand resting near the waist.}
\label{app:fig-repair-pelvis}
\end{figure}

\begin{figure*}[tp]
\centering
\includegraphics[width=.88\textwidth]{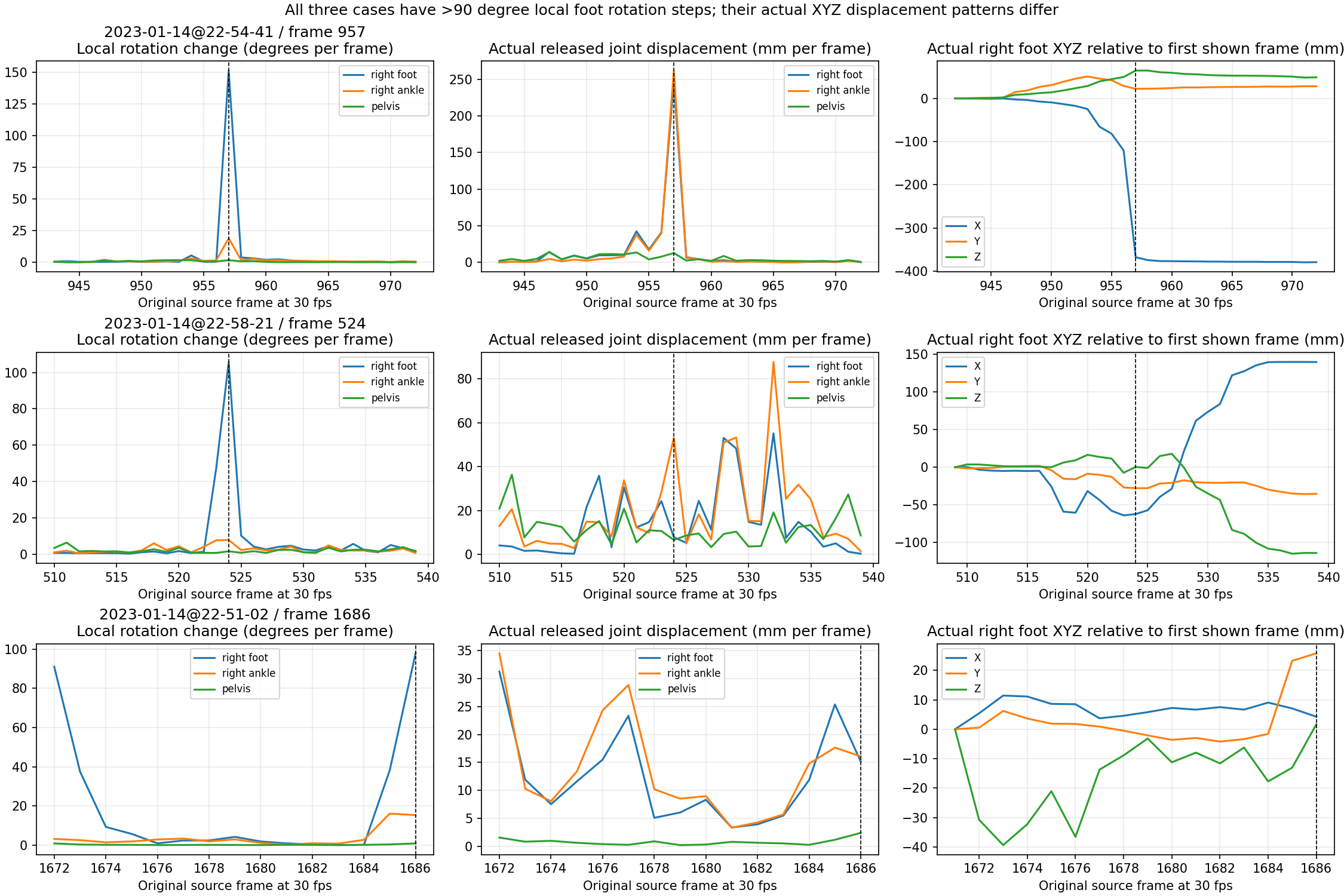}
\caption{\textbf{Complementary rotation and position diagnostics for three TRUMANS motions at 30\,fps.} Columns show the rotation step from Eq.~\eqref{app:eq-rotation-diagnostic}, joint displacement, and foot trajectory. Dashed lines mark the inspected frames. The examples range from a rotation jump with a large positional excursion to sharp foot rotation with little XYZ change, showing how rotation inspection reveals articulation errors that are less apparent in joint trajectories.}
\label{app:fig-rotation}
\end{figure*}

\paragraph{Action-preserving repair.}
The source motion-capture recordings contain local tracking artifacts and erroneous joint rotations, including torso distortion, limb twists, and abrupt articulation changes. To improve the quality of the source motion, we use our pretrained $A^3$VAE as a learned prior for reconstruction and pose refinement. The multimodal vision--language model GPT-6.1 Sol\textsuperscript{\ref{fn:gpt-6-1-sol}} assists inspection, repair decisions, and annotation of rendered source motion. Joint trajectories, rotation-derived forward-kinematic (FK) joints, and body surfaces jointly guide inspection. Figures~\ref{app:fig-repair}--\ref{app:fig-repair-pelvis} show shoulder and pelvis corrections. Surface inspection exposes axial-rotation errors alongside the joint-trajectory checks (Figure~\ref{app:fig-rotation}).

Corrections preserve the observed action and its scene placement. Same-acquisition pose references anchor repairs to the recorded configuration. For the surface-twist repairs, redistributing axial rotations along an articulated chain preserves its joint trajectory. Inspection of consecutive frames verifies the repaired surface and its temporal transition together. Human collaborators participate throughout repair, adding overlooked error types to the inspection criteria and correcting inappropriate repair procedures. They also review samples of the repaired motions, ensuring repair quality and preservation of the recorded actions. Table~\ref{app:tab-repair-types} summarizes the corrected error types within retained recording spans.

Repairs follow Prompt~\ref{app:prompt-repair}. GPT-6.1 Sol inspects the rendered body together with the original and VAE-reconstructed trajectories. The VAE supplies the numerical motion prior, while the language-model calls support visual inspection and repair decisions. The expenditure in Table~\ref{app:tab-enhancement-cost} includes developing and debugging the repair code, preparing visualizations, and reviewing successive repair candidates.

\datasetpromptbox{app:prompt-repair}{TRUMANS motion repair summary}{\normalfont Input. Original and candidate motion, joint trajectories, articulated body meshes, VAE reconstructions, and human feedback.
\par\smallskip
Task. Inspect torso distortion, limb twists, abnormal bending, and foot articulation. Use same-acquisition pose references and the learned motion prior to repair supported errors while preserving the action and scene placement. Check temporal continuity and consistency between positions, rotations, and surfaces.
\par\smallskip
Output. Repaired motion, affected frames and joints, retained spans, and reconstruction and visual inspection findings.
}

\datasetpromptbox{app:prompt-visual-review-tr}{TRUMANS repair review summary}{\normalfont Input. Retained recording parts, source and repaired body renderings, and reconstruction outliers.
\par\smallskip
Task. Independently inspect suspicious poses and their temporal neighborhoods. Compare body surfaces and joint trajectories across source, repaired, and reconstructed motion. Verify that corrections preserve the recorded action, support relationships, and temporal continuity. Apply the error types identified through human feedback.
\par\smallskip
Output. Per-case retain, revise, or exclude decisions with affected body parts, source frames, and concrete visual evidence.
}

After repair and quality filtering, we retain 3,497,071 frames from 1,816 recordings, preserving 92.22\% of the source frames. Of these recordings, 408 remain complete and 1,408 are divided into contiguous valid segments, yielding 4,644 motion segments in total. We align each caption with its retained motion span and adjust its timestamps to the segment start. Every segment keeps its source recording and split assignment (Table~\ref{app:tab-clean-splits}).

\begin{table}[!t]
\centering
\caption{\textbf{TRUMANS preprocessing at 30\,fps.} Source includes original and augmented recordings from \citet{jiang2024trumans}. Retained recordings are divided into contiguous valid parts, preserving the source IDs and split assignments.}
\label{app:tab-clean-splits}
\scriptsize
\renewcommand{\arraystretch}{1.12}
\setlength{\tabcolsep}{3pt}
\begin{tabular}{lcccc}
\toprule
\textbf{Stage} & \textbf{Runs} & \textbf{Parts} & \textbf{Frames} & \textbf{Hours} \\
\midrule
\rowcolor{black!8}
\multicolumn{5}{l}{\textbf{Source}} \\
All~\cite{jiang2024trumans} & 1,824 & 1,824 & 3,792,068 & 35.112 \\
\midrule
\rowcolor{black!8}
\multicolumn{5}{l}{\textbf{Processed}} \\
Retained & 1,816 & 4,644 & 3,497,071 & 32.380 \\
\midrule
Training & 1,363 & 3,595 & 2,692,435 & 24.930 \\
Validation & 177 & 482 & 400,829 & 3.711 \\
Test & 138 & 349 & 270,866 & 2.508 \\
Unassigned & 138 & 218 & 132,941 & 1.231 \\
\bottomrule
\end{tabular}
\end{table}

Runs without a source-split assignment remain in the dataset inventory and are excluded from training and evaluation. Unlabeled valid motion supplies VAE training or historical context, while language-conditioned targets use annotated intervals.

The dataset-adapted $A^3$VAEs reconstruct every retained test action or recording part. Across all 270,866 TRUMANS frames, mean XYZ and FK joint errors are 9.82 and 10.33\,mm. Across all 459,580 LINGO frames, they are 7.00 and 7.07\,mm. Table~\ref{app:tab-repair-numbers} shows that further dataset adaptation reduces both mean and tail errors over these complete test sets, complementing the surface corrections shown in Figures~\ref{app:fig-repair}--\ref{app:fig-repair-pelvis}.

\begin{table}[!t]
\centering
\caption{\textbf{$A^3$VAE reconstruction before and after further dataset adaptation on the same retained test motions.} TRUMANS sequences are recording parts. LINGO sequences are complete actions. XYZ and FK MPJPE average the 22 joint errors at each frame. Mean, P95, and P100 summarize all native frames in millimeters, counted once. Each complete motion uses a fixed native or root-aligned input configuration.}
\label{app:tab-repair-numbers}
\scriptsize
\renewcommand{\arraystretch}{1.12}
\setlength{\tabcolsep}{1.5pt}
\begin{tabular}{llcccccccc}
\toprule
\textbf{Dataset} & \textbf{Stage} & \textbf{Seqs.} & \textbf{Frames} & \multicolumn{3}{c}{\textbf{XYZ MPJPE (mm) $\downarrow$}} & \multicolumn{3}{c}{\textbf{FK MPJPE (mm) $\downarrow$}} \\
\cmidrule(lr){5-7}\cmidrule(lr){8-10}
 & & & & \textbf{Mean} & \textbf{P95} & \textbf{P100} & \textbf{Mean} & \textbf{P95} & \textbf{P100} \\
\midrule
\multirow{2}{*}{TRUMANS} & Before & \multirow{2}{*}{349} & \multirow{2}{*}{270,866} & \underline{10.53} & \underline{18.81} & \underline{64.05} & \underline{11.37} & \underline{20.89} & \underline{62.38} \\
 & After & &  & \textbf{9.82} & \textbf{18.15} & \textbf{50.98} & \textbf{10.33} & \textbf{19.17} & \textbf{57.52} \\
\midrule
\multirow{2}{*}{LINGO} & Before & \multirow{2}{*}{3,622} & \multirow{2}{*}{459,580} & \underline{8.10} & \underline{16.53} & \underline{49.22} & \underline{7.92} & \underline{17.06} & \underline{65.69} \\
 & After & &  & \textbf{7.00} & \textbf{14.77} & \textbf{46.02} & \textbf{7.07} & \textbf{15.28} & \textbf{54.17} \\
\bottomrule
\end{tabular}
\end{table}

\begin{table}[!t]
\centering
\caption{\textbf{Statistics of articulation-error corrections on the TRUMANS and LINGO datasets.} Sample counts use source recordings for TRUMANS and complete actions for LINGO. Frame counts cover corrected source frames retained after processing. A motion with multiple error types appears in each corresponding row.}
\label{app:tab-repair-types}
\scriptsize
\renewcommand{\arraystretch}{1.12}
\setlength{\tabcolsep}{2pt}
\begin{tabular}{lcccc}
\toprule
\multirow{2}{*}{\textbf{Error type}} & \multicolumn{2}{c}{\textbf{TRUMANS}} & \multicolumn{2}{c}{\textbf{LINGO}} \\
\cmidrule(lr){2-3}\cmidrule(lr){4-5}
 & \textbf{Runs} & \textbf{Frames} & \textbf{Actions} & \textbf{Frames} \\
\midrule
Torso articulation & 212 & 4,504 & 205 & 4,269 \\
Shoulder articulation & 3 & 219 & 40 & 1,516 \\
Elbow/forearm rotation & 135 & 3,858 & 279 & 10,120 \\
Wrist rotation & 156 & 10,743 & 138 & 4,426 \\
Hip/knee articulation & 128 & 2,406 & 847 & 17,325 \\
Foot/ankle rotation & 346 & 45,804 & 218 & 5,125 \\
\bottomrule
\end{tabular}
\end{table}

For rotation diagnostics, $R_{t,j}\in SO(3)$ is the rotation of joint $j$ relative to its parent. The root uses world orientation. Orthonormalization converts the 6-dimensional features to these matrices. Figure~\ref{app:fig-rotation} plots the geodesic step in degrees per native frame,
\begin{equation}
 \delta^R_{t,j}=\frac{180}{\pi}\arccos\!\left(
 \left[
 \frac{\operatorname{tr}(R_{t-1,j}^{\top}R_{t,j})-1}{2}
 \right]_{-1}^{1}\right).
 \label{app:eq-rotation-diagnostic}
\end{equation}
Here $[u]_{-1}^{1}=\min(1,\max(-1,u))$. Joint displacement is $1000\|p_{t,j}-p_{t-1,j}\|_2$ in millimeters per frame. The foot trajectory subtracts its position at the first shown frame. Rotation and position traces expose complementary articulation and trajectory errors.

\begin{samepage}
\paragraph{Annotations of complete events.}
Short source labels may identify an action without describing its preparation, progression, or completion. We annotate 6,183 complete events across 560 original recordings. The events comprise 4,973 training, 741 validation, and 469 test intervals. To provide complete event descriptions for text-driven generation, we use GPT-6.1 Sol to inspect ordered rendered motion and revise the text and temporal boundaries where the visible event requires it. For a recline event, the revised annotation connects the original action phases and adds the visible change in body posture (Figure~\ref{app:fig-caption-example}).
\end{samepage}

The annotation records retain source-frame evidence and observed action facts. Correct source descriptions are reused where their content and temporal scope still apply. Genuine simultaneous actions can overlap, and a short complete event is retained at its true duration. We check each revised description against the same rendered scene and motion. This procedure improves the correspondence between an instruction and the complete movement it is meant to supervise. Human reviewers additionally inspect samples of the revised annotations against the rendered motion, ensuring accurate event descriptions and temporal boundaries. The VAE reconstruction results in Table~\ref{app:tab-repair-numbers} further validate the quality of the refined motions. The improved TMR recall in Table~\ref{app:tab-text-refinement} further validates the quality of the enhanced descriptions.

Six GPT-6.1 Sol annotators follow Prompt~\ref{app:prompt-events-tr} to process complete recordings, supported by two independent visual reviewers. The three annotation subagents use low reasoning. Independently launched CLI workers retain the runner's default reasoning setting. A subsequent review revisits short events and their neighboring intervals with eight parallel workers.

\datasetpromptbox{app:prompt-coordination-tr}{TRUMANS coordination summary}{\normalfont Input. Complete source recordings, existing action intervals and captions, rendered evidence, and fixed split assignments.
\par\smallskip
Task. Distribute complete recordings among the visual annotators and independent reviewers. Track missing events, fragmented intervals, and completed reviews. Preserve source identities and scene bindings. After visual verification, retain the complete-event caption and request additional descriptions at different levels of detail.
\par\smallskip
Output. Reviewed event intervals, source-bound captions, and caption-expansion requests.
}

\datasetpromptbox{app:prompt-events-tr}{TRUMANS visual annotation summary}{\normalfont Input. A complete rendered recording with its original captions and action intervals.
\par\smallskip
Task. Identify each visible event from preparation through completion. Refine fragmented boundaries, add missing events, and preserve simultaneous actions and genuine short events. Reuse correct source wording within its supported temporal scope. Describe visible posture, movement, and interaction facts in chronological order.
\par\smallskip
Output. Complete-event intervals with source-frame evidence, verified captions, observed facts, and uncertain details for independent review.
}

\datasetpromptbox{app:prompt-annotation-review-tr}{TRUMANS annotation review summary}{\normalfont Input. The complete recording, proposed event boundaries, verified-caption drafts, and source annotations.
\par\smallskip
Task. Independently compare every proposed event with its temporal motion evidence. Inspect missing actions, fragmented boundaries, short events, and transitions between neighboring intervals. Verify action order and source-caption reuse. Correct the boundaries and text together when the visible event requires revision.
\par\smallskip
Output. Reviewed event intervals and descriptions, documented corrections, and cases needing additional visual inspection.
}

Qwen3.8-27B~\cite{qwen2026qwen38} expands each verified complete-event caption into five additional descriptions (Prompt~\ref{app:prompt-trumans-expansion}), using 32 concurrent requests, temperature 0.3, disabled thinking, and a maximum of 2,400 output tokens per request. The five generated descriptions comprise two coarse, two medium, and one fine caption. The verified original supplies the second fine caption. The six captions per event give 37,098 complete-event descriptions. An additional 28,240 descriptions cover action subintervals, giving the 65,338 texts reported in Table~\ref{app:tab-dataset-overview}. Each description fits within 256 SentenceT5~\cite{ni2022sentencet5} tokens. The Qwen expenditure in Table~\ref{app:tab-enhancement-cost} covers saved draft-generation calls. Cached-input usage was not recorded.

\datasetpromptbox{app:prompt-trumans-expansion}{TRUMANS caption expansion summary}{\normalfont Input. A visually verified complete-event caption, observed facts, and uncertain details.
\par\smallskip
Task. Write five additional HumanML3D-style descriptions of the same interval, comprising two coarse, two medium, and one fine caption. Preserve the major event stages and their order. Vary detail while keeping actions, spatial subjects, and supported interaction facts consistent. Keep each caption within 256 SentenceT5 tokens.
\par\smallskip
Output. Five new descriptions alongside the unchanged verified caption, forming two captions at each detail level.
}

Three GPT-6.1 Sol reviewers then process 16 segments per batch at low reasoning effort (Prompt~\ref{app:prompt-trumans-review}). Review preserves the verified caption verbatim, checks the complete event order, and maintains two descriptions at each detail level.

\datasetpromptbox{app:prompt-trumans-review}{TRUMANS caption review summary}{\normalfont Input. Six candidate descriptions of one motion interval, the visually verified caption, observed action facts, and uncertain details.
\par\smallskip
Task. Review every candidate against the verified evidence. Preserve the major action stages, their order, and the correct subjects of spatial descriptions. Correct unsupported details and omitted event stages. Maintain two coarse, two medium, and two fine descriptions with meaningful differences in detail. Each description covers the complete principal event. Keep the verified caption unchanged as the final fine description and preserve the motion boundaries.
\par\smallskip
Output. Six reviewed captions, an approval or revision decision, and the specific issue and correction for each edited caption.
}

Two complementary annotation sets serve different tasks. The study of caption specificity keeps 464 complete held-out motion intervals fixed and assigns two coarse, two medium, and two fine descriptions to each interval. Coarse text identifies the principal action. Medium and fine text add supported posture and timing details. The generation set uses event-level annotations that recover complete actions, add missing events, and join fragmented boundaries. It contains 461 held-out scene segments. The study of caption specificity compares levels of description on fixed motion intervals, while scene generation uses the revised event boundaries.

\begin{figure*}[tp]
\centering
\setlength{\fboxsep}{8pt}
\fcolorbox{black!30}{black!3}{\begin{minipage}{0.94\textwidth}
\small
\textbf{Original}\quad $[1758,1797)$\quad Sit down.\quad $[1797,1920)$\quad Lie down.
\par\medskip
\textbf{Revised}\quad $[1758,1920)$\quad The person bends forward and lowers onto the sofa, briefly brings the torso upright with both forearms forward, then leans back until the shoulders and torso lie nearly horizontal, settling into a reclined position with the knees bent and feet extending off the seat.
\end{minipage}}
\caption{\textbf{Original and revised TRUMANS annotations for a reclining action.} Intervals are given in frames at 30\,fps.}
\label{app:fig-caption-example}
\end{figure*}

\paragraph{Retrieval before and after reannotation.}
We compare original and revised annotations across every split where both are available, using the same frozen HumanML3D-trained Pos10TMR~\cite{petrovich2023tmr}. The motion intervals and candidate pools remain identical for both sets of annotations. InterHuman evaluates the reannotated training motions separately for each participant. TRUMANS covers training, validation, and test intervals, with overlapping original labels concatenated in temporal order over each revised interval. SAMP compares its source action categories with the new interval descriptions across all available annotated portions. Recall is averaged over the descriptions of each motion. The paired comparison includes 5,179 TRUMANS intervals with overlapping original labels. SAMP contributes 651 training intervals, 27 test intervals, and two intervals outside the scene-interaction split, totaling 680 matched intervals. Table~\ref{app:tab-text-refinement} reports per-split retrieval and retrieval recomputed on the pooled motions. The revised descriptions improve R@1, R@2, and R@3 across all three datasets.

\begin{table}[tp]
\centering
\caption{\textbf{Retrieval of original and revised annotations across all matched motion intervals using a frozen HumanML3D-trained Pos10TMR~\cite{petrovich2023tmr}.} Each score lists R@1 / 2 / 3 in percent. Each row uses identical ground-truth motions and candidate pools for both sets of annotations. InterHuman counts participants separately and averages recall over the two participant directions. All recomputes retrieval on the pooled motions with newly formed candidate groups, including two SAMP intervals outside the HSI split. $^{*}$SAMP's original annotations are categorical action labels.}
\label{app:tab-text-refinement}
\scriptsize
\renewcommand{\arraystretch}{1.12}
\setlength{\tabcolsep}{2.2pt}
\begin{tabular}{llcccc}
\toprule
\multirow{2}{*}{\textbf{Dataset}} & \multirow{2}{*}{\textbf{Split}} & \multirow{2}{*}{\textbf{Matched}} & \multirow{2}{*}{\textbf{Pool}} & \multicolumn{2}{c}{\textbf{R@1 / 2 / 3 $\uparrow$}} \\
\cmidrule(lr){5-6}
 & & & & \textbf{Original} & \textbf{Revised} \\
\midrule
InterHuman & Train & 12,038 & 32 & \underline{15.03 / 24.67 / 31.75} & \textbf{27.63 / 40.96 / 49.67} \\
\midrule
\multirow{4}{*}{TRUMANS} & Train & 4,159 & 32 & \underline{13.44 / 22.36 / 30.25} & \textbf{21.32 / 34.73 / 44.97} \\
 & Val & 620 & 32 & \underline{12.90 / 21.45 / 26.77} & \textbf{20.27 / 34.09 / 43.47} \\
 & Test & 400 & 32 & \underline{15.25 / 22.75 / 31.00} & \textbf{20.04 / 32.58 / 41.67} \\
 & \textbf{All} & 5,179 & 32 & \underline{13.90 / 22.24 / 29.25} & \textbf{20.84 / 34.30 / 43.97} \\
\midrule
\multirow{3}{*}{SAMP$^{*}$} & Train & 651 & 32 & \underline{5.84 / 10.60 / 15.51} & \textbf{11.34 / 19.61 / 26.65} \\
 & Test & 27 & 27 & \underline{3.70 / 7.41 / 11.11} & \textbf{10.49 / 20.99 / 28.40} \\
 & \textbf{All} & 680 & 32 & \underline{5.74 / 11.03 / 15.59} & \textbf{10.27 / 19.44 / 26.59} \\
\bottomrule
\end{tabular}
\end{table}

\begin{samepage}
\paragraph{Caption specificity and held-out retrieval.}
We use a Pos10TMR trained on the revised TRUMANS annotations to compare coarse, medium, and fine descriptions of the same 464 held-out motion intervals. Applying the 2-second evaluation threshold to the 4,973 training, 741 validation, and 469 test events gives 4,949, 738, and 464 evaluated intervals, respectively. Each interval has two descriptions at each level. The motion candidates remain fixed across levels, so the comparison isolates how well the descriptions distinguish the underlying actions. The Pos10TMR is trained for 15,600 updates with batch size 32 and AdamW~\cite{loshchilov2019adamw} at a learning rate of $10^{-4}$, using 455 training, 59 validation, and 46 test recordings. Motion normalization is fitted on the training split, and validation performance selects the model used for evaluation.

R@1 increases from 66.59\% for coarse descriptions to 72.52\% for medium descriptions and 73.81\% for fine descriptions (Table~\ref{app:tab-label-granularity}). R@2 and R@3 improve at each level as well. The finer descriptions distinguish action posture and progression within the same motion intervals. Validation and test R@1 are 71.16\% and 70.98\%, respectively (Table~\ref{app:tab-label-generalization}). Visual review checks action facts, object identity, and temporal boundaries against the rendered motion.

\end{samepage}

\begin{table}[t]
\centering
\caption{\textbf{TRUMANS ground-truth retrieval with coarse, medium, and fine revised descriptions.} The same frozen Pos10TMR~\cite{petrovich2023tmr}, trained on the revised annotations, scores all 464 held-out intervals. Each level contributes 928 caption-to-motion queries, with two descriptions per interval. R-precision is in percent under the same 32-candidate protocol.}
\label{app:tab-label-granularity}
\scriptsize
\setlength{\tabcolsep}{7pt}
\begin{tabular}{lccc}
\toprule
\textbf{Caption level} & \textbf{R@1 $\uparrow$} & \textbf{R@2 $\uparrow$} & \textbf{R@3 $\uparrow$} \\
\midrule
Coarse & 66.59 & 85.34 & 90.63 \\
Medium & \underline{72.52} & \underline{89.22} & \underline{94.07} \\
Fine & \textbf{73.81} & \textbf{89.44} & \textbf{94.83} \\
\bottomrule
\end{tabular}
\end{table}

\begin{table}[t]
\centering
\caption{\textbf{Retrieval on training and held-out TRUMANS intervals lasting at least two seconds, using the frozen model trained on revised annotations.} R-precision is in percent. The six descriptions of each interval receive equal query weight, giving 29,694 training, 4,428 validation, and 2,784 test caption queries. The training row contains 4,949 complete intervals of at least two seconds.}
\label{app:tab-label-generalization}
\scriptsize
\setlength{\tabcolsep}{5pt}
\begin{tabular}{lcccc}
\toprule
\textbf{Split} & \textbf{Intervals} & \textbf{R@1 $\uparrow$} & \textbf{R@2 $\uparrow$} & \textbf{R@3 $\uparrow$} \\
\midrule
Training & 4,949 & 95.04 & 99.49 & 99.92 \\
Validation & 738 & 71.16 & 87.38 & 93.22 \\
Test & 464 & 70.98 & 88.00 & 93.18 \\
\bottomrule
\end{tabular}
\end{table}

\paragraph{Scene-generation segments.}
Following \citet{ye2026remogen}, we construct HSI continuations conditioned on observed motion, scene geometry, and spatial interaction targets. Of the 349 retained test recording parts, 94 contain labeled events lasting at least two seconds. These provide 433 complete events and 28 events clipped to retained valid spans, yielding 461 generation intervals. The study of caption specificity uses 464 complete reference intervals to compare descriptions at different detail levels. 

\paragraph{Evaluation.}
Following \citet{collorone2025monster}, we assess motion quality and language alignment with a frozen text--motion evaluator. For fair comparison across generators, we use a Pos10TMR trained on the revised TRUMANS training annotations. Table~\ref{app:tab-evaluator-retrieval} reports its ground-truth retrieval alongside the published text-only TMR results on TRUMANS+. 

Scene generation produces one motion per event. Text-conditioned generators use the first enhanced description of each event. For other methods, we follow the original input specifications, which ensures faithful reproduction. All six associated descriptions then provide equal-weight retrieval references. TRUMANS FID uses 461 generated motions and 461 references, while retrieval uses 2,766 caption queries. 

Outputs are compared in the same 22-joint world coordinate system, with articulated joint positions recovered through FK. At each specified joint--time target in the generated continuation, we compute the Euclidean error restricted to the constrained coordinate axes. Specifically, we compute the arithmetic mean and 95th percentile of these errors pooled over all evaluated motions, reported in millimeters.

%% file: sec/C_datasets/6_lingo.tex
\subsection{LINGO}
\label{app:data-lingo}
\label{app:data-cleaning}

\paragraph{Source.}
LINGO~\cite{jiang2024lingo} pairs human--scene motion with short instructions, annotated interaction frames, and scene occupancy.\footnote{\raggedright\href{https://github.com/mileret/lingo-release}{LINGO code}.} Its 30-fps body positions, root orientation, parent-relative rotations, and translation place the moving person in the same metric frame as the scene geometry.

\paragraph{Preprocessing.}
The original motion-capture data contain distorted waist poses and abnormal limb, wrist, and ankle rotations. These errors affect joint trajectories and the reconstructed body surface. To improve motion quality, we inspect and repair the motion through the same joint-position, rotation, and surface views used for TRUMANS. Filtering operates on complete annotated actions. Every retained action keeps its original identifier, start and end frames, text binding, and split. An action with unresolved invalid frames is excluded in full. Historical context comes from contiguous valid source motion ending at a screened boundary. Frames on opposite sides of a removed interval remain separate.

GPT-6.1 Sol\textsuperscript{\ref{fn:gpt-6-1-sol}} follows Prompt~\ref{app:prompt-lingo-repair} with max reasoning effort. The original language annotations are retained. The LINGO expenditure in Table~\ref{app:tab-enhancement-cost} includes code development, debugging, visualization, and review throughout the repair process. Human collaborators guide the entire repair process, contribute overlooked error types, and correct inappropriate repair procedures. They inspect samples of the repaired motions, ensuring repair quality while preserving the recorded actions. Table~\ref{app:tab-repair-types} summarizes corrected error types across the retained complete actions. The improved VAE reconstruction results in Table~\ref{app:tab-repair-numbers} further validate the quality of the retained motion data.

\datasetpromptbox{app:prompt-lingo-repair}{LINGO motion repair summary}{\normalfont Input. Complete annotated actions, original frame bounds and splits, source and candidate motion, body renderings, and VAE reconstructions.
\par\smallskip
Task. Inspect waist distortion, crossed legs, limb twists, and wrist or ankle articulation. Repair supported errors using the motion prior and human feedback. Preserve each complete action, scene placement, original identifier, language binding, and temporal bounds.
\par\smallskip
Output. Repaired whole actions with affected frames and joints, inspection findings, and retained or excluded action decisions.
}

\datasetpromptbox{app:prompt-lingo-review}{LINGO visual review summary}{\normalfont Input. Complete actions, original and repaired body renderings, VAE reconstructions, and cases flagged for inspection.
\par\smallskip
Task. Compare the source and repaired motion throughout each action. Inspect articulation and reconstructed surfaces around suspicious poses. Verify that local corrections preserve the remaining movement and original action bounds. Incorporate the error types and corrective guidance supplied by human review.
\par\smallskip
Output. Retain, revise, or exclude decisions with source-frame evidence and specific requested corrections.
}

\paragraph{Statistics.}
LINGO contains 19,450 annotated actions across 40 motion types, with 29,632 text annotations and a median action duration of 3.60\,s. Cleaning retains 18,105 complete actions and 2,279,964 annotated frames, preserving 93.08\% of the actions and 91.04\% of the frames. Of the 3,622 retained test actions, 3,198 last at least two seconds and are used for generation. The scene data include 127 meshes and 254 occupancy grids. Frame totals sum annotated intervals, including overlapping and augmented examples. Table~\ref{app:tab-clean} summarizes the retained splits.

\begin{table}[!t]
\centering
\caption{\textbf{LINGO preprocessing at 30\,fps.} Source action intervals and split assignments follow \citet{ye2026remogen} on the dataset of \citet{jiang2024lingo}. Every retained action preserves its original ID, temporal bounds, text binding, and split. Text counts include all available source descriptions.}
\label{app:tab-clean}
\scriptsize
\renewcommand{\arraystretch}{1.12}
\setlength{\tabcolsep}{3pt}
\begin{tabular}{lcccc}
\toprule
\textbf{Stage} & \textbf{Actions} & \textbf{Frames} & \textbf{Hours} & \textbf{Texts} \\
\midrule
\rowcolor{black!8}
\multicolumn{5}{l}{\textbf{Source}} \\
All~\cite{ye2026remogen} & 19,450 & 2,504,384 & 23.189 & 29,632 \\
\midrule
\rowcolor{black!8}
\multicolumn{5}{l}{\textbf{Processed}} \\
Retained & 18,105 & 2,279,964 & 21.111 & 27,716 \\
\midrule
Training & 12,673 & 1,595,777 & 14.776 & 19,435 \\
Validation & 1,810 & 224,607 & 2.080 & 2,742 \\
Test & 3,622 & 459,580 & 4.255 & 5,539 \\
\bottomrule
\end{tabular}
\end{table}

\paragraph{Task construction.}
Following \citet{ye2026remogen}, each HSI task generates a continuation from the observed initial motion, language instruction, scene geometry, and interaction target.

\paragraph{Evaluation.}
Following \citet{jiang2024lingo,ye2026remogen}, we evaluate language-guided scene interaction through motion quality, text alignment, and spatial accuracy. We evaluate the 3,198 complete test actions lasting at least two seconds, using one source description per action. For fair comparison, all methods use a frozen Pos10TMR~\cite{petrovich2023tmr} with positions from 22 joints. In Table~\ref{tab:hsi_full_control}, we directly use the evaluator trained on HumanML3D to better assess cross-dataset transferability. We also fine-tune the evaluator on LINGO training motions to align with the evaluation settings of other experiments. We initialize from the HumanML3D-trained Pos10TMR and fine-tune on 12,673 training actions for 100 epochs with batch size 256 and AdamW at a learning rate of $10^{-5}$, retaining the pretrained normalization. R@3 on the 1,810 validation actions selects epoch 95. Table~\ref{app:tab-evaluator-retrieval} reports its ground-truth retrieval alongside the reference results of \citet{ye2026remogen}. We additionally report 64-candidate ground-truth retrieval to match the reference pool size.

Every method uses the same reference intervals and designated joint targets. Outputs are compared with the same 22-joint world-coordinate reference. We use the same coordinates and target masks for all methods. Each error is the Euclidean distance restricted to the constrained coordinate axes. Specifically, we calculate the arithmetic mean and 95th percentile of these errors pooled over all 3,198 continuations, reported in millimeters.

%% file: sec/C_datasets/7_samp.tex
\subsection{SAMP}
\label{app:data-samp}

\paragraph{Source.}
SAMP~\cite{hassan2021samp} records people approaching furniture, sitting down, and lying down in 3D scenes.\footnote{\raggedright\url{https://samp.is.tue.mpg.de/}.} The registered body and furniture geometry describe both the approach to an interaction location and the posture used to complete the action.

\paragraph{Preprocessing.}
The source action labels identify interaction categories. To adapt SAMP to text-driven generation, we annotate action intervals with six descriptions, two each at coarse, medium, and fine detail. As with TRUMANS, the descriptions are grounded in rendered motion and capture the principal action, body posture, and temporal progression. Motion and furniture remain in one world coordinate system, and every description is paired with its motion interval, scene, and interaction target (Table~\ref{app:tab-samp-preprocessing}). Table~\ref{app:tab-text-refinement} compares the original action labels with these revised descriptions on all annotated intervals with corresponding source labels.

\begin{figure*}[!t]
\centering
\includegraphics[width=\textwidth]{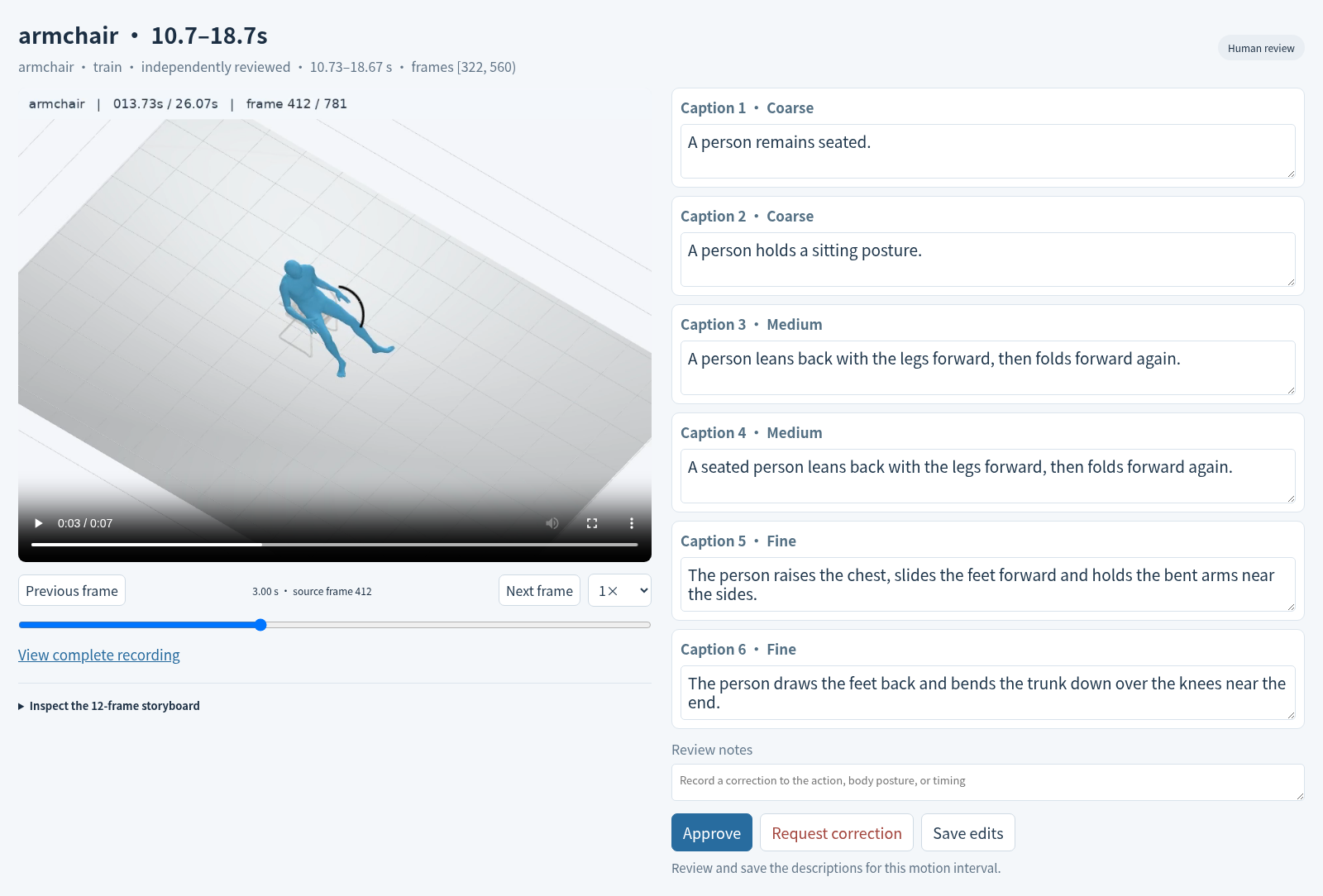}
\caption{\textbf{Annotation user interface for human inspection, using SAMP as an example.} A frame-by-frame motion viewer and timeline accompany the six editable descriptions, with two captions at each detail level. Reviewers can inspect the complete recording, revise the text, and record approval or a requested correction. Interface labels are translated into English for display.}
\label{app:fig-samp-review}
\end{figure*}

Three GPT-6.1 Sol\textsuperscript{\ref{fn:gpt-6-1-sol}} workers use medium reasoning and follow Prompt~\ref{app:prompt-samp}, each inspecting complete recordings and the storyboards for their action intervals before reviewing a peer's annotations. Each completed recording is saved before the worker proceeds to the next. Human reviewers examine every resulting SAMP caption against its motion using the synchronized motion viewer and editable descriptions shown in Figure~\ref{app:fig-samp-review}, ensuring annotation quality. The improved TMR recall in Table~\ref{app:tab-text-refinement} further validates the quality of the annotations.

\datasetpromptbox{app:prompt-samp-preparation}{SAMP preparation summary}{\normalfont Input. Complete motion recordings, scene renderings, and source split assignments.
\par\smallskip
Task. Prepare an overview of every recording and ordered storyboards for proposed action intervals. Use automatic boundaries as proposals to be checked against the motion. Update media when boundaries change and preserve complete source-frame coverage, original identities, and split assignments.
\par\smallskip
Output. Recording overviews and interval-indexed videos and storyboards for annotation and review.
}

\datasetpromptbox{app:prompt-samp-pilot}{SAMP pilot task summary}{\normalfont Input. The pilot motion intervals,\allowbreak{} their ordered body renderings,\allowbreak{} source context,\allowbreak{} and the proposed coarse,\allowbreak{} medium,\allowbreak{} and fine caption policy.
\par\smallskip
Task. Apply the annotation instructions to produce six English captions for each exact interval with Chinese translations for review. Inspect the visible motion and check that the levels differ in abstraction while describing the same action. Check temporal scope,\allowbreak{} action phase,\allowbreak{} supported body details,\allowbreak{} and the distinction between sitting down,\allowbreak{} remaining seated,\allowbreak{} and standing up. Independently review the proposed descriptions before applying the policy to the full dataset.
\par\smallskip
Output. Reviewed pilot annotations,\allowbreak{} specific factual or abstraction corrections,\allowbreak{} and the accepted caption policy used by the three full-run workers.
}

\datasetpromptbox{app:prompt-samp}{SAMP caption annotation summary}{\normalfont Input. A complete recording overview and the motion and scene evidence for one action interval.
\par\smallskip
Task. Write six HumanML3D-style English captions, two each at coarse, medium, and fine detail. Describe the same interval at each level, preserving the visible action, posture, and progression. Ground interaction details in the scene evidence. Preserve source identities, split assignments, and interval boundaries.
\par\smallskip
Output. Six captions with Chinese translations for human inspection, observed action facts, and uncertain details.
}

\datasetpromptbox{app:prompt-samp-review}{SAMP caption review summary}{\normalfont Input. A peer annotator's six captions, the recording overview, and interval storyboards.
\par\smallskip
Task. Review the complete motion interval before revising its descriptions. Check action identity, posture, chronology, and visible interaction details. Preserve two captions at each detail level and correct unsupported or omitted facts. Incorporate human corrections while keeping source identities and full temporal coverage.
\par\smallskip
Output. A review decision, concrete notes, and approved caption revisions attached to their original intervals.
}

\begin{table}[!t]
\centering
\caption{\textbf{SAMP preparation.} Frames and hours are measured at 30\,fps. Source statistics use the recordings of \citet{hassan2021samp}, and the scene-interaction split follows \citet{yi2024tesmo}. Source segments are complete recordings. Processed segments are annotated action intervals with six descriptions produced in this work. Evaluation uses held-out segments lasting at least two seconds.}
\label{app:tab-samp-preprocessing}
\scriptsize
\renewcommand{\arraystretch}{1.12}
\setlength{\tabcolsep}{2.5pt}
\begin{tabular}{lccccc}
\toprule
\textbf{Stage} & \textbf{Runs} & \textbf{Segments} & \textbf{Frames} & \textbf{Hours} & \textbf{Texts} \\
\midrule
\rowcolor{black!8}
\multicolumn{6}{l}{\textbf{Source}} \\
All~\cite{hassan2021samp} & 166 & 166 & 155,236 & 1.437 & 0 \\
\midrule
\rowcolor{black!8}
\multicolumn{6}{l}{\textbf{Processed}} \\
Annotated & 166 & 770 & 155,236 & 1.437 & 4,620 \\
Scene-aligned~\cite{yi2024tesmo} & 154 & 694 & 134,147 & 1.242 & 4,164 \\
\midrule
Training~\cite{yi2024tesmo} & 148 & 667 & 128,671 & 1.191 & 4,002 \\
Held-out~\cite{yi2024tesmo} & 6 & 27 & 5,476 & 0.051 & 162 \\
Evaluated & 6 & 25 & 5,393 & 0.050 & 150 \\
\bottomrule
\end{tabular}
\end{table}

\paragraph{Statistics and task construction.}
SAMP contains 166 recordings. The scene-interaction split uses 154 recordings in 17 scenes, with 148 training motions and six held-out motions. Following \citet{yi2024tesmo}, we construct language-guided scene-interaction tasks conditioned on observed motion, scene geometry, and a spatial goal. The held-out motions contain 27 annotated segments. Of these, 25 last at least two seconds and provide six descriptions each, giving 150 evaluation queries. Every description is paired with its complete motion interval, observed initial motion, scene geometry, and spatial goal.

\paragraph{Evaluation.}
Following \citet{yi2024tesmo}, we evaluate language-guided scene interaction through motion quality, text alignment, and goal accuracy. For fair comparison, all methods use a Pos10TMR~\cite{petrovich2023tmr} trained on the newly annotated SAMP training segments, with ground-truth retrieval reported in Table~\ref{app:tab-evaluator-retrieval}. 

Evaluation has 150 caption-query entries from 25 segments. Each entry carries its caption, reference motion, and generated motion. Geometry-driven methods reuse their segment prediction across its six entries. FID and retrieval retain all 150 entries with the same per-query weighting. For spatial control, we measure the Euclidean distance between the generated and reference pelvis positions at each valid 30\,Hz frame of the continuation. We pool these frame errors across the 150 entries and report their arithmetic mean and 95th percentile in millimeters.

%% file: sec/D_implementation.tex
\section{Implementation}
\label{app:implementation}

FMS is a latent diffusion model (LDM) that generates motion by denoising sequences of motion latents. Its Alignment-Augmented Absolute-Coordinate VAE ($A^3$VAE) encodes joint trajectories and articulated body poses into the latent space in which the controllable Diffusion Forcing Transformer (DFoT) operates. Conditioned on text, spatial targets, and available motion observations, the DFoT denoises future tokens into a motion prediction that the VAE decodes for execution. Streaming configurations can refine an unexecuted prediction or sample a new continuation from the executed history. Configurations that reuse future motion retain it in world coordinates and re-encode it at the next update. Future-driven control TTO adjusts the denoised future to the supplied spatial targets before execution.

\input{sec/D_implementation/1_absolute_coordinate_representation}\input{sec/D_implementation/2_a3vae}\input{sec/D_implementation/3_controllable_dfot}\input{sec/D_implementation/4_task_adaptation}\input{sec/D_implementation/5_model_training}\input{sec/D_implementation/6_streaming_inference}\input{sec/D_implementation/7_future_driven_control_tto}

%% file: sec/D_implementation/1_absolute_coordinate_representation.tex
\subsection{Absolute-Coordinate Representation}
\label{app:impl-representation}

\paragraph{Motion features.}
At 30\,fps, each frame represents a 22-joint body as
\begin{equation}
 m_t=[p_t,v_t,r_t,\theta_t,f_t]\in\mathbb{R}^{268}.
 \label{app:eq-motion}
\end{equation}
$p_t,v_t\in\mathbb R^{66}$ store the positions and incoming displacements of the 22 joints, with $v_{t,j}=p_{t,j}-p_{t-1,j}$. Positions are measured in meters and displacements in meters per frame. Together, they describe where the body is and how it moves between consecutive frames. The root rotation $r_t$ expresses the pelvis orientation in the window coordinate system, while $\theta_t$ contains the 21 parent-relative body rotations. All rotations use the continuous 6-dimensional representation of \citet{zhou2019continuity}. The remaining four channels, $f_t$, indicate foot contact (Table~\ref{app:tab-features}).

We derive the foot-contact flags from joint motion and height above the support plane. A joint is marked as in contact when its squared displacement between adjacent frames is below $0.001$\,m$^2$ and its height is below the corresponding threshold. In left-ankle, left-foot, right-ankle, and right-foot order, these height thresholds are $(0.12,0.05,0.12,0.05)$\,m. For $t>0$, the flag at frame $t$ describes the incoming interval $(t-1,t)$ and uses the height at $t-1$. The first frame of a newly initialized motion has zero contact flags and zero incoming displacement. Cropped and carried windows preserve the displacement from their preceding physical frame.

\begin{table}[!t]
\centering
\caption{\textbf{Global-268 motion features.} Channel intervals exclude their upper endpoint. Root orientation and all positions and displacements use the window coordinate system. Contacts are binary supervision flags in left-ankle, left-foot, right-ankle, right-foot order.}
\label{app:tab-features}
\scriptsize
\renewcommand{\arraystretch}{1.15}
\setlength{\tabcolsep}{1.5pt}
\begin{tabular}{llcccc}
\toprule
\textbf{Symbol} & \textbf{Encoded quantity} & \textbf{Reference} & \textbf{Units} & \textbf{Channels} & \textbf{Width} \\
\midrule
$p_t$ & \tablelines[l]{Absolute positions\\of 22 joints} & Shared window & Meters & $[0,66)$ & 66 \\
\midrule
$v_t$ & \tablelines[l]{Incoming joint\\displacements} & Shared window & Meters/frame & $[66,132)$ & 66 \\
\midrule
$r_t$ & \tablelines[l]{6-dimensional\\root rotation} & Shared window & Dimensionless & $[132,138)$ & 6 \\
\midrule
$\theta_t$ & \tablelines[l]{21 parent-relative\\rotations} & Parent joint & Dimensionless & $[138,264)$ & 126 \\
\midrule
$f_t$ & \tablelines[l]{Four foot-contact\\channels} & Support plane & Binary targets & $[264,268)$ & 4 \\
\bottomrule
\end{tabular}
\end{table}

Expressing joint positions in one coordinate system makes geometric control direct. A hand target and the generated hand trajectory use the same coordinates, so their separation can be evaluated without first integrating root velocities. The displacement channels complement this positional information by describing movement across each frame boundary. The rotation channels additionally recover the articulated body through forward kinematics (FK), giving the decoder both a direct estimate of joint trajectories and a kinematically structured body reconstruction.

To recover a rotation matrix from its 6-dimensional features, we orthogonalize the two stored three-vectors $u^{(1)},u^{(2)}$ using Gram--Schmidt,
\begin{equation}
\begin{aligned}
 e_1&=\frac{u^{(1)}}{\|u^{(1)}\|_2},&
 v_2&=u^{(2)}-(e_1^\top u^{(2)})e_1,\\
 e_2&=\frac{v_2}{\|v_2\|_2},&
 R&=[e_1,\ e_2,\ e_1\times e_2]^\top.
\end{aligned}
 \label{app:eq-rotation-decode}
\end{equation}
The first two rows of $R$ are the stored features. Applying this conversion to $r_t$ recovers the root orientation in the window coordinate system. Applying it to each rotation in $\theta_t$ recovers that joint's orientation relative to its parent.

\paragraph{Relative feature configuration.}
We construct Relative-271 as a reconstruction baseline to test whether a singularity-free root-relative representation can match Global-268. The key difference from MoStreamer~\cite{xiao2025motionstreamer}'s Relative-272 is the complete root coordinate system. Its three orientation channels are the lengths of the root forward vector's projections onto the XZ, XY, and YZ planes. Let $u_t=R^w_{t,0}e_Z$ be the unit root forward vector, where $R^w_{t,0}$ is the world-space pelvis rotation and $e_Z=(0,0,1)^\top$. The projection lengths are
\begin{equation}
\begin{aligned}
 \ell_t^{XZ}&=\sqrt{u_{t,X}^2+u_{t,Z}^2},\\
 \ell_t^{XY}&=\sqrt{u_{t,X}^2+u_{t,Y}^2},\\
 \ell_t^{YZ}&=\sqrt{u_{t,Y}^2+u_{t,Z}^2}.
\end{aligned}
\label{app:eq-relative-projections}
\end{equation}
We store these three scalars in XZ, XY, YZ order. Since $\|u_t\|_2=1$, their squared lengths sum to two and cannot all vanish. Using all three planes therefore avoids relying on a horizontal projection that vanishes when the forward vector is vertical.

Alongside these three channels, the representation stores three root-ground displacements in meters per frame, one heading increment in radians, 66 local joint positions, 66 local joint velocities, and 132 local rotation channels, giving $3+1+3+66+66+132=271$ channels. Root-ground displacements use the preceding root coordinate system, with zero initial displacement. Both Relative-271 and MoStreamer's 272-channel representation express motion relative to a frame that changes with the body (Table~\ref{app:tab-representation}), while Global-268 uses one coordinate system for the complete window.

\paragraph{Position-only global representation.}
The Global-66~\cite{meng2025absolute} representation in the main paper represents each frame as $m_t=p_t\in\mathbb R^{66}$, containing the XYZ coordinates of all 22 joints in a single window coordinate system. Comparing it with Global-268 evaluates the contribution of the additional displacement, rotation, and contact features while retaining the absolute-coordinate representation.

\paragraph{Window coordinate system.}
To define this coordinate system, we choose one horizontal origin $b_a$ and one yaw rotation $Q_a$ for the entire window. The anchor token $a$ begins at frame $3a$, since each latent token represents three motion frames. Frame indices here are local to the window. The global streaming timeline advances by the number of frames executed at each update. We transform every joint position and displacement using
\begin{equation}
 \begin{aligned}
 p'_{t,j}&=Q_a(p_{t,j}-b_a),\\
 v'_{t,j}&=Q_a v_{t,j}.
 \end{aligned}
 \label{app:eq-transform}
\end{equation}
Setting the vertical component of $b_a$ to zero preserves world-space height. The root rotation undergoes the same coordinate transform, $R'_t=Q_aR_t$, before being converted back to 6-dimensional features. We apply this transform to the supplied goals, scene geometry, and partner motion as well, keeping all spatial conditions aligned with the generated body and preserving body--scene and inter-person distances throughout the window.

We obtain the anchor heading from its root rotation $R$ by using a body axis with a nonzero horizontal projection. Let $e_Y,e_Z$ be the world vertical and forward unit vectors, so that $f=Re_Z$ and $u=Re_Y$ are the corresponding root axes in world coordinates. With $c=e_Y^\top f$ and $\Pi_{XZ}$ denoting projection onto the horizontal plane, the axis used and its normalized direction are
\begin{equation}
 u_{\mathrm{sel}}(R)=\begin{cases}
 f,&|c|\leq\tfrac12,\\
 -u,&c>\tfrac12,\\
 u,&c<-\tfrac12,
 \end{cases}
 \qquad
 d(R)=\frac{\Pi_{XZ}u_{\mathrm{sel}}(R)}{\|\Pi_{XZ}u_{\mathrm{sel}}(R)\|_2}.
 \label{app:eq-anchor-direction}
\end{equation}
The Y-axis rotation $\operatorname{Yaw}(R)$ is defined to have forward direction $d(R)$. When the root forward axis is sufficiently horizontal, its projected norm is at least $\sqrt{3}/2$. Otherwise, orthogonality of the root axes guarantees that the corresponding up axis has horizontal norm at least $1/2$. The heading is therefore defined for every valid root orientation, allowing the same alignment rule to handle upright, prone, and inverted poses.

During VAE training, the horizontal pelvis position and root heading of a valid anchor define the transform in Eq.~\eqref{app:eq-transform}. During streaming, the anchor follows the executed motion. We use the latest executed root orientation and extrapolate the horizontal pelvis position by one frame,
\begin{equation}
 b_a=\Pi_{XZ}(p_{3a-1,0}+v_{3a-1,0}),\qquad
 Q_a=\operatorname{Yaw}(R^w_{3a-1,0})^{\top}.
 \label{app:eq-streaming-anchor}
\end{equation}
Here joint 0 is the pelvis, and $R^w_{t,0}$ is its world-space rotation matrix recovered by Eq.~\eqref{app:eq-rotation-decode}. The transpose of $\operatorname{Yaw}(R^w_{3a-1,0})$ aligns its heading with the window's forward axis. Empty-history generation begins with identity placement. When a configuration retains an unexecuted future, the new transform expresses that same world-space trajectory together with the current history in one coordinate system for VAE encoding.

%% file: sec/D_implementation/2_a3vae.tex
\subsection{\texorpdfstring{$A^3$VAE}{A3VAE}}
\label{app:impl-vae}

\paragraph{Architecture.}
The VAE in Table~\ref{app:tab-architecture} maps motion at 30\,fps to a 10\,Hz latent sequence by grouping three frames per token. Before encoding, motion features are normalized using statistics fitted on training motion. The decoder reconstructs these normalized channels, which are then converted back to physical units and placed in world coordinates.

The encoder and decoder use the Transformer~\cite{vaswani2017attention} dimensions in Table~\ref{app:tab-architecture}, with skip connections and dropout 0.1. Each network has four input blocks, one middle block, and four output blocks. An output block concatenates its current activation with the activation of the matching input block and projects the result back to the hidden width. In the encoder, a linear projection maps normalized frame features to this hidden width, and learned posterior queries produce a mean and log-variance for each latent token.

For token $i$, the posterior is
\begin{equation}
 q_\psi(z_i\mid m)=\mathcal{N}\!\left(\mu_i,
             \operatorname{diag}(\exp\gamma_i)\right).
 \label{app:eq-posterior}
\end{equation}
Here $\gamma_i\in\mathbb R^{64}$ contains the posterior log-variances. During training, we sample $z_i=\mu_i+\exp(\gamma_i/2)\odot\xi_i$, with $\xi_i\sim\mathcal{N}(0,I)$. Reconstruction comparisons and retained-future re-encoding instead use $\mu_i$, making repeated encoding of the same retained motion deterministic.

Attention masks preserve temporal order at the level of 3-frame groups. Posterior queries for group $i$ can read motion frames $s<3(i+1)$ and posterior queries in groups $j\leq i$. An encoder motion frame $s$ can read motion frames through $s$ and posterior groups through $\lfloor s/3\rfloor$. The decoder uses the corresponding rule, allowing its frame query $s$ to read motion queries through $s$ and latent groups through $\lfloor s/3\rfloor$. Validity masks exclude padded frames and groups from these attention operations.

\paragraph{Random anchor alignment.}
During VAE training, we uniformly sample one anchor from the valid frames of each cropped window. Its horizontal pelvis position and root heading define the single transform in Eq.~\eqref{app:eq-transform}, applied to every frame before feature normalization. Resampling the anchor across epochs lets $A^3$VAE align the same motion window to any valid frame at the native frame rate while preserving temporal order and world-space height.

For clarity, Section~\ref{sec:a3vae} uses the same index $a$ to locate the alignment frame $3a$ and the prediction boundary. In our implementation, $A^3$VAE uses the frame-level anchors described above, and the DFoT uses $a$ as its latent-token boundary.

\paragraph{Feature configurations and parameter counts.}
The four variants in our reconstruction comparison share the Transformer backbone and latent layout in Table~\ref{app:tab-architecture}. Each uses input and output projections for its feature width. Global-66~\cite{meng2025absolute} contains joint XYZ coordinates, and Global-268 contains the complete vector in Table~\ref{app:tab-features}. Relative-272 uses the MoStreamer~\cite{xiao2025motionstreamer} feature layout, while Relative-271 uses the three projection lengths described above. Changing the feature width $D$ affects only the input and output projections, which contribute $256D$ and $256D+D$ parameters, respectively. A width change of $\Delta D$ therefore changes the total by $513\Delta D$. Alignment augmentation and position--velocity interpolation modify the window transform and trajectory recovery, respectively, without adding VAE parameters.

\paragraph{Learning objective.}
For Global-268, the VAE combines feature reconstruction, absolute and pelvis-relative joint reconstruction, and KL regularization,
\begin{equation}
 \mathcal{L}_{\mathrm{VAE}}=
 \mathcal{L}_{\mathrm{feat}}+\mathcal{L}_{\mathrm{pos}}
 +2.5\mathcal{L}_{\mathrm{rel}}+10^{-4}\mathcal{L}_{\mathrm{KL}}.
 \label{app:eq-vae-loss}
\end{equation}
Let $V_{bs}$ mark valid frames in sample $b$, let $N_b=\sum_sV_{bs}$, and let $B$ be the batch size. For a $d$-channel error tensor $e$, define
\begin{equation}
 \mathcal A_d(e)=\frac1B\sum_b\frac1{dN_b}
 \sum_sV_{bs}\sum_{c=1}^d\operatorname{SL1}(e_{bsc}),
 \label{app:eq-vae-reduction}
\end{equation}
where $\operatorname{SL1}(x)=x^2/2$ for $|x|<1$ and $|x|-1/2$ otherwise. We normalize motion features using fixed training means and scales,
\begin{equation}
 \mathcal N(m)_c=\frac{m_c-\mu_c^{\mathrm{feat}}}{\sigma_c^{\mathrm{feat}}},
 \qquad c=0,\ldots,267.
 \label{app:eq-normalization}
\end{equation}
To compute these statistics, we give equal weight to each training source motion and sample uniformly over its legal crop starts, valid alignment anchors, and valid frames within each crop. Windows contain up to 90 frames. Shorter motions contribute their full valid span, excluding padding. We compute the moments by exactly averaging over all crop and anchor choices. For the resulting distribution $\mathcal P$ of aligned frames, the per-channel mean and initial standard deviation are
\begin{equation}
\begin{aligned}
 \mu_c^{\mathrm{feat}}&=\mathbb E_{\mathcal P}[m_c],\\
 s_c&=\max\!\left\{10^{-8},
 \sqrt{\mathbb E_{\mathcal P}[(m_c-\mu_c^{\mathrm{feat}})^2]}\right\}.
\end{aligned}
\label{app:eq-normalization-moments}
\end{equation}
Positions, displacements, root rotations, and contact flags use their individual $s_c$. The 126 parent-relative body-rotation channels share a scale equal to the root mean square of their individual standard deviations,
\begin{equation}
 \sigma_c^{\mathrm{feat}}=
 \begin{cases}
 \displaystyle\sqrt{\frac1{126}\sum_{d=138}^{263}s_d^2},
       &138\leq c<264,\\
 s_c,&\text{otherwise}.
 \end{cases}
\label{app:eq-normalization-scales}
\end{equation}
Every channel retains its own mean, including the body rotations. These statistics remain fixed during VAE and generator training. The position slice $\sigma^p$ comprises the first 66 entries of $\sigma^{\mathrm{feat}}$. With decoded physical features $\hat m$, the reconstruction terms are
\begin{equation}
\begin{aligned}
 \mathcal L_{\mathrm{feat}}&=\mathcal A_{268}(\mathcal N(\hat m)-\mathcal N(m)),\\
 \mathcal L_{\mathrm{pos}}&=\mathcal A_{66}(\hat p-p),\\
 \mathcal L_{\mathrm{rel}}&=\mathcal A_{63}
 \operatorname{concat}_{j=1}^{21}\big[(\hat p_j-\hat p_0)-(p_j-p_0)\big].
\end{aligned}
\label{app:eq-vae-reconstruction}
\end{equation}
The position terms use meters in the common coordinate system, while feature reconstruction uses normalized channels. Let $w_{bi}=1$ when token $i$ contains at least one valid frame of sample $b$, and zero otherwise. KL regularization is
\begin{equation}
 \mathcal L_{\mathrm{KL}}=
 \frac{\sum_{b,i}w_{bi}\sum_{c=1}^{64}
 (\mu_{bic}^2+e^{\gamma_{bic}}-1-\gamma_{bic})}
 {128\sum_{b,i}w_{bi}}.
 \label{app:eq-vae-kl}
\end{equation}
Together, the absolute and pelvis-relative position losses supervise the body's placement and its articulation around the pelvis, while KL regularization shapes the continuous latent space used by the diffusion model.

\paragraph{Position--velocity interpolation.}
Position--velocity interpolation combines decoded positions $\hat p_t$ and per-frame displacements $\hat v_t$ using equal weights. After inverse placement, the world-space recursion is
\begin{equation}
 \begin{aligned}
 \tilde p_{t,j}&=\tfrac12\hat p_{t,j}
 +\tfrac12\big(\tilde p_{t-1,j}+\hat v_{t,j}\big),\\
 \tilde v_{t,j}&=\tilde p_{t,j}-\tilde p_{t-1,j}.
 \end{aligned}
 \label{app:eq-fusion}
\end{equation}
The resulting $\tilde p_{t,j}$ and $\tilde v_{t,j}$ are the positions and displacements returned for execution. With an observed prefix, the recursion begins at the last executed position, joining the prediction to the realized motion. Without a prefix, it begins at the decoded first position, whose incoming displacement is set to zero, and interpolation starts at the second generated frame. Recomputing displacements from the executed positions keeps the next update's motion features consistent with its actual boundary.

Decoded rotations and contacts accompany the trajectory, and FK recovers articulated joint geometry from the rotations for spatial and scene control.

\paragraph{Computational cost and stability analysis.}
Without the auxiliary reconstruction losses and position--velocity interpolation, the base VAE already reconstructs motion accurately enough for stable streaming. Adding them further improves reconstruction fidelity and continuity at the executed boundary at low computational cost.

The extra losses reuse the decoded features, and interpolation uses coordinate-wise arithmetic. Both add only $O(FJ)$ work per $F$-frame window with $J=22$ joints, without extra network passes or learned parameters. For reconstruction error $e_t$ and decoded position and displacement errors $\delta_t^p,\delta_t^v$, Eq.~\eqref{app:eq-fusion} gives
\begin{equation}
 e_t=\tfrac12e_{t-1}+\tfrac12\delta_t^p+\tfrac12\delta_t^v.
 \label{app:eq-fusion-error}
\end{equation}
Thus boundary errors contract by $1/2$ per frame, and bounded prediction errors yield bounded trajectory errors. This is a mathematical stability benefit over displacement integration, which can accumulate bias over time.

\begin{table*}[t]
\centering
\caption{\textbf{Architecture of the shared VAE and DFoT with task-specific modules.} FF denotes feed-forward. Layers count Transformer~\cite{vaswani2017attention} blocks or linear layers, with embeddings treated as linear projections. LoRA~\cite{hu2022lora} rows report the dimensions of the adapted blocks. A latent token represents three frames. Allocated VAE layouts use 90 frames and 30 tokens. Masks identify valid frames and groups. Interaction modules add conditions within the 2-second prediction horizon.}
\label{app:tab-architecture}
\scriptsize
\setlength{\tabcolsep}{5pt}
\begin{tabular}{llcccc}
\toprule
\textbf{Component} & \textbf{Input and output} & \textbf{Layers} & \textbf{Width} & \textbf{FF width} & \textbf{Heads} \\
\midrule
\rowcolor{gray!15}
\multicolumn{6}{l}{\textbf{\boldmath$A^3$VAE}} \\
VAE encoder & \mbox{$90\times268\to(\mu,\gamma)$, each $30\times64$} & 9 & 256 & 1024 & 4 \\
VAE decoder & $30\times64$ latents to $90\times268$ features & 9 & 256 & 1024 & 4 \\
\midrule
\rowcolor{gray!15}
\multicolumn{6}{l}{\textbf{Controllable DFoT}~\cite{song2025history}} \\
DFoT denoiser & $20\times64$ future tensor, noise prediction & 13 & 512 & 2048 & 8 \\
Spatial-condition projection & $600\to512$ value/mask/time projection & 1 & 512 & -- & -- \\
Text encoder & Frozen Sentence-T5-large~\cite{ni2022sentencet5}, 768-D output & 24 & 1024 & 4096 & 16 \\
Prompt timing MLP (BABEL) & $12\to512\to512$, SiLU~\cite{elfwing2018silu} & 2 & 512 & -- & -- \\
\midrule
\rowcolor{gray!15}
\multicolumn{6}{l}{\textbf{TVT adaptation}~\cite{yi2025tvt}} \\
Scene ViT~\cite{dosovitskiy2021vit} & Two occupancy crops, patch size 8 & 6 & 512 & 1024 & 16 \\
Partner encoder & 90 frames $\times$ 268 features, plus a null token & 2 & 512 & 2048 & 8 \\
Partner cross-attention & One residual branch after each motion block & 13 & 512 & -- & 8 \\
Scene attention (SAMP) & \mbox{16 patches + shared center embedding} & 13 & 512 & -- & 8 \\
Interaction adapters (HSI) & Inherited residual adapters at blocks 1,3,5,7,9,11 & 6 & 512 & 2048 & 8 \\
Scene attention (HSI) & Inherited branches at blocks 0,2,4,6,8,10,12 & 7 & 512 & -- & 8 \\
Full-condition attention (HSI) & Scene/goal/clock, patches, text, and spatial targets & 13 & 512 & -- & 8 \\
Goal MLP (LINGO/TRUMANS) & $3\to512\to512$, SiLU~\cite{elfwing2018silu} & 2 & 512 & -- & -- \\
Crop-center MLP (SAMP) & $4\to512\to512$, SiLU~\cite{elfwing2018silu} & 2 & 512 & -- & -- \\
Pose predictor (SAMP) & $132/81/768/3\to21\times68$ & 8 & 512 & -- & -- \\
Clock MLP (LINGO/TRUMANS) & $2\to512\to512$, SiLU~\cite{elfwing2018silu} & 2 & 512 & -- & -- \\
VAE LoRA~\cite{hu2022lora} & Rank 16, encoder/decoder weights & 9 & 256 & 1024 & 4 \\
DFoT LoRA~\cite{hu2022lora} & Ranks 16/64/256, denoiser weights & 13 & 512 & 2048 & 8 \\
\bottomrule
\end{tabular}
\end{table*}

%% file: sec/D_implementation/3_controllable_dfot.tex
\subsection{Controllable DFoT}
\label{app:impl-denoiser}
\label{app:impl-diffusion}

\paragraph{Causal future queries.}
The DFoT predicts noise for up to 20 future tokens, covering 60 frames or two seconds. Its Transformer~\cite{vaswani2017attention}, with dimensions given in Table~\ref{app:tab-architecture}, uses six input blocks, one middle block, and six output blocks. The skip connections follow the same symmetric structure as the VAE.

\begin{figure*}[t]
\centering
\includegraphics[width=\linewidth]{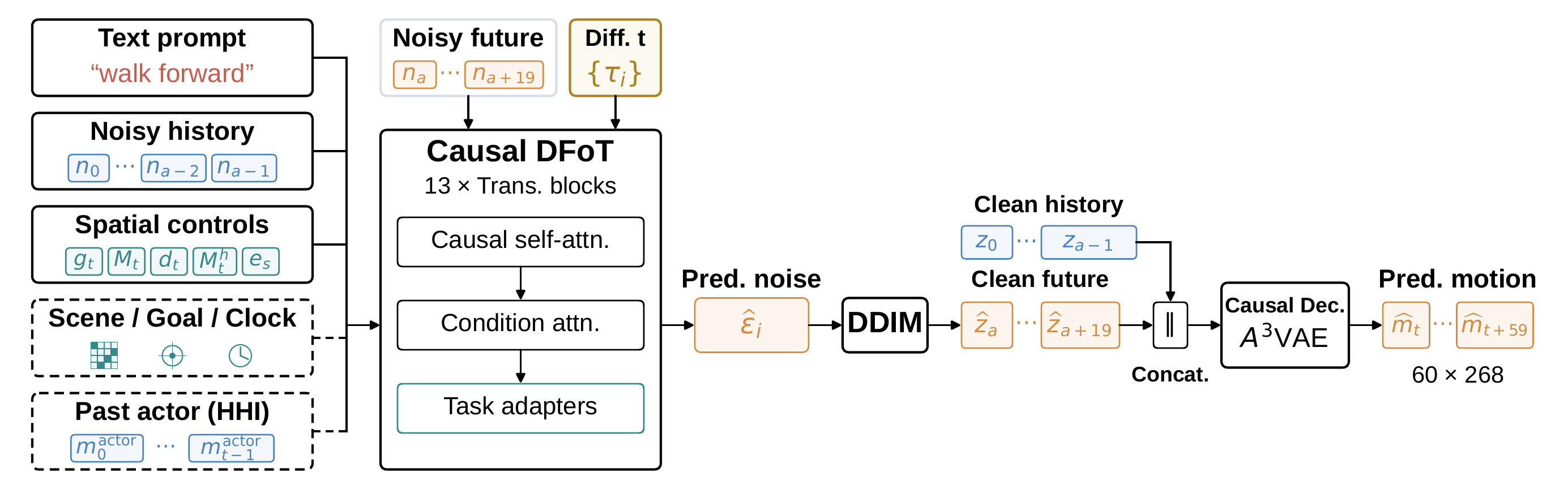}
\caption{\textbf{Controllable DFoT inputs and motion output.} Text, historical latents, spatial controls, and token-wise diffusion levels condition future denoising. Dashed cards show task-specific inputs, comprising scene geometry, goals, and clock signals for HSI, or strictly past actor motion for HHI. Predicted noise drives iterative DDIM~\cite{song2021denoising} sampling. The resulting clean future latents and clean historical latents enter the causal A3VAE decoder to produce 60 future motion frames. Blue denotes history, orange future motion, and teal spatial controls.}
\label{app:fig-denoiser}
\end{figure*}

Within the VAE window, the boundary index $0\leq a\leq10$ separates up to 30 historical frames from the predicted future. Tokens $i<a$ represent the $3a$ historical frames, and local future query $q\in\{0,\ldots,19\}$ corresponds to window token $a+q$. Each window token $i$ represents frames $3i,3i+1,3i+2$. Causal self-attention allows a future query to read its own and earlier future motion tokens. Historical latents and spatial targets enter through separate conditioning branches, giving every future query access to all valid history and supplied targets within the prediction window. Figure~\ref{app:fig-denoiser} summarizes the input conditions and the path to motion output.

The conditioning memory combines the text embedding from a frozen Sentence-T5-large encoder~\cite{ni2022sentencet5}, diffusion-time embeddings, historical latents with their noise embeddings, and active spatial controls. Text embeddings are cached for reuse while an instruction remains active. Inactive spatial slots are masked, while text and diffusion-time conditioning remain available. The motion-attention mask permits a future query $q$ to attend to motion keys $r\leq q$, whereas the control-attention mask permits access to any active target frame $s\in\{0,\ldots,59\}$. Future positional indices follow the valid historical tokens in the VAE sequence, and a boundary-count embedding marks their split. These indices keep the denoiser's timeline consistent with the VAE as the available history grows from initialization to a full window.

\paragraph{Token-wise noise prediction.}
Training uses 1,000 diffusion timesteps with fixed noise-variance endpoints $\beta_{\min}=0.00085$ and $\beta_{\max}=0.012$. With diffusion index $u=0,\ldots,999$, the scaled-linear schedule is
\begin{equation}
\begin{aligned}
 \beta_u^{\mathrm{diff}}&=
 \left(\sqrt{\beta_{\min}}+\frac{u}{999}
 [\sqrt{\beta_{\max}}-\sqrt{\beta_{\min}}]\right)^2,\\
 \bar\alpha_u&=\prod_{v=0}^{u}(1-\beta_v^{\mathrm{diff}}).
\end{aligned}
 \label{app:eq-beta-schedule}
\end{equation}
At diffusion timestep $\tau_i$, this schedule corrupts latent token $z_i$ as
\begin{equation}
 n_i=\sqrt{\bar\alpha_{\tau_i}}z_i
       +\sqrt{1-\bar\alpha_{\tau_i}}\epsilon_i,
 \label{app:eq-forward}
\end{equation}
where $\epsilon_i\sim\mathcal N(0,I)$ and $\bar\alpha_{\tau_i}$ is the cumulative signal coefficient. We sample a timestep independently and uniformly from $\{0,\ldots,999\}$ for each future token $i\geq a$. To train the denoiser with different strengths of historical guidance, a random half of each batch receives clean historical tokens $z_i$, $i<a$, while the remaining examples receive history corrupted by independently sampled timesteps from the same distribution.

The boundary $a=0$ or a pure noise history represents generation without history. Once a stream has executed motion, its last frame anchors spatial placement and interpolation.

The DFoT denoiser $\mathcal D_\phi$ predicts future-token noise as
\begin{equation}
 \{\widehat\epsilon_i\}_{i\geq a}
 =\mathcal D_\phi\!\left(
 \{n_i,\tau_i\}_{i\geq a}
 \mid c,\mathcal C,\{h_i,\nu_i^h\}_{i<a}\right),
 \label{app:eq-denoiser}
\end{equation}
with text $c$ and spatial conditions $\mathcal C$, whose encoding is defined next. For each history token, $h_i$ is the input latent and $\nu_i^h$ is its noise-level embedding (Appendix~\ref{app:impl-profiles}). Task-adapted models additionally pass scene/goal memory or observed partner motion through the residual attention branches defined below. For batch element $b$, let $\chi_{b,i}\in[0,1]$ be the fraction of valid frames in future token $i$. Fully valid tokens have weight one and padding has weight zero. The noise-prediction objective is
\begin{equation}
 \mathcal L_{\mathrm{diff}}=
 \frac{\sum_{b,i}\chi_{b,i}
       \|\epsilon_{b,i}-\widehat\epsilon_{b,i}\|_2^2}
      {64\sum_{b,i}\chi_{b,i}}.
 \label{app:eq-epsilon-loss}
\end{equation}
Dividing by 64 averages the error across latent coordinates. Weighting each token by its valid-frame fraction gives partially valid groups weight $1/3$ or $2/3$ and excludes padding, so the objective reflects the amount of valid motion represented by each prediction.

\paragraph{Unified spatial conditions.}
Spatial conditions $\mathcal C$ use the motion feature layout to specify both a target value and which channels it constrains. At absolute frame index $t$, the vector $g_t\in\mathbb R^{268}$ stores target features in physical units, and the binary mask $M_t\in\{0,1\}^{268}$ marks their active channels. Position requests specify either complete XYZ groups or horizontal XZ pairs, both of which preserve their coordinate subspaces under yaw alignment.

Before embedding a target, we express it in the window coordinate system and apply the training feature statistics to obtain $\bar g_t$. Positions transform as $Q_a(g^p_{t,j}-b_a)$ and displacements as $Q_a g^v_{t,j}$. Root orientation is converted to a matrix, left-multiplied by $Q_a$, and stored as its first two rows. Parent-relative body rotations and contact flags already have the required frame and retain their values. All these channels then undergo feature normalization. Heading is represented separately by a unit horizontal direction $d_t\in\mathbb R^2$, rotated into the same window coordinate system, with mask $M_t^h\in\{0,1\}^2$.

To preserve the target's timing, let $t_0$ be the current future boundary and use the one-hot code $e_s^{\mathrm{time}}$ for its relative frame $s=t-t_0\in\{0,\ldots,59\}$. We project the target, masks, heading, and time code into one condition token,
\begin{equation}
 C_s=W_C[M_t\odot\bar g_t,M_t,M_t^h\odot d_t,M_t^h,e_s^{\mathrm{time}}]+b_C.
 \label{app:eq-control}
\end{equation}
This projection maps $268+268+2+2+60=600$ inputs to $C_s\in\mathbb R^{512}$. A token enters spatial cross-attention when at least one target channel is active. Inactive values are zeroed after normalization, and the explicit mask distinguishes an unconstrained channel from a requested value of zero. Heading directions retain unit length without feature standardization, with both mask components activated together. Rotation requests similarly activate their complete 6-dimensional group.

The evaluated commands assign one value to each active frame--channel pair. Requests at the same frame either constrain disjoint channels or agree on their shared values, allowing their masks to be merged by union. For example, an XZ waypoint activates the horizontal pelvis coordinates, while a full-body keyframe activates the specified joint channels at its frame.

This interface preserves the frame timing of spatial commands even though motion queries operate on 3-frame latent groups. For example, a hand target 54 frames after the future boundary lies 1.8 seconds ahead at 30\,fps. An early future query can read this target through control cross-attention while reading only its own and earlier motion tokens through self-attention. The model can therefore prepare the approach before the hand target is due. Root waypoints, sparse joint constraints, full-body keyframes, and continuous trajectories all use this same value/mask interface.

\paragraph{Control sampling.}
We train the DFoT in two stages. Stage 1 learns the motion prior with sparse spatial requests whose target times start at least 15 frames into the future. Stage 2 fine-tunes the same model with targets at every valid future frame and adds dense trajectories. Both stages update the denoiser and spatial-condition projection with the VAE fixed. Their optimization schedules are given in Appendix~\ref{app:impl-training}.

Using fixed sampling hyperparameters, both stages draw root, selected-joint, full-body, and combined root/joint requests with probabilities 0.25, 0.35, 0.20, and 0.20, conditional on an example receiving controls (Table~\ref{app:tab-control-mixture}). Selected-joint requests draw one to four distinct joints from all 22, with the set size sampled uniformly. Root requests independently activate position, displacement, and heading with probability 0.65 each, activating position if the draw is empty. Full-body requests use either all joint positions or all root/body rotations with equal probability. Combined requests activate root position, displacement, and heading together with the sampled joint positions.

In Stage 1, an example with $U$ valid future frames receives controls with probability $0.8\min(n/5000,1)\mathbf1[U>15]$ at optimizer step $n$. Root, selected-joint, and full-body requests draw one target time. Combined requests draw one to four. Each time is sampled as $s=\operatorname{round}(15+(U-16)\sqrt{\xi})$, with independent $\xi\sim\mathcal U[0,1)$, and duplicate times are removed. Thus this stage already includes all four spatial-control families, but its targets begin 15 frames, or 0.5 seconds, into the future and favor later frames. Under the training-window sampler, about 91.4\% of windows satisfy $U>15$. The steady-state overall control probability is therefore $0.8\times0.914\approx0.731$, combining the conditional control rate with the fraction of eligible windows.

Stage 2 matches this steady-state overall rate with a fixed control probability of approximately 0.731 from its first step, while admitting every positive future length and every valid target frame. Sparse times are drawn without replacement with weights $0.75/U+0.25\mathbf1[s=U-1]$. This mixture distributes 75\% of the sampling mass uniformly across valid frames and assigns 25\% to the final frame. Root, selected-joint, and full-body requests normally use one time. Combined requests draw $K$ uniformly from $\{1,2,3,4\}$ and use $\min(K,U)$ times. Within each non-full-body family, 10\% of controlled examples instead specify a complete trajectory over all valid frames. Dense requests keep their active feature channels and joint set fixed across time, while sparse combined requests draw a joint set at each target time. Both training stages use text dropout 0.1.

\begin{table}[t]
\centering
\caption{\textbf{Control-sampling proportions (\%).} Overall includes all training examples. No control denotes examples without spatial control. Control, Sparse control, and Dense control report proportions within spatially controlled examples. The two Stage 2 control rows together sum to 100\%. Stage 1 overall proportions are steady-state estimates after the 5,000-step ramp. Stage 2 uses approximately 0.731 from its first step, matching the Stage 1 steady-state rate. Percentages are rounded to one decimal place.}
\label{app:tab-control-mixture}
\scriptsize
\setlength{\tabcolsep}{2pt}
\begin{tabular}{lccccc}
\toprule
\textbf{Sampling pool} & \textbf{No control} & \textbf{Root} & \textbf{Selected joints} & \textbf{Full body} & \textbf{Root + joints} \\
\midrule
\rowcolor{gray!15}
\multicolumn{6}{l}{\textbf{Stage 1}} \\
Overall & $\approx26.9$ & $\approx18.3$ & $\approx25.6$ & $\approx14.6$ & $\approx14.6$ \\
Control & -- & 25.0 & 35.0 & 20.0 & 20.0 \\
\midrule
\rowcolor{gray!15}
\multicolumn{6}{l}{\textbf{Stage 2}} \\
Overall & 26.9 & 18.3 & 25.6 & 14.6 & 14.6 \\
Sparse control & -- & 22.5 & 31.5 & 20.0 & 18.0 \\
Dense control & -- & 2.5 & 3.5 & 0.0 & 2.0 \\
\bottomrule
\end{tabular}
\end{table}

%% file: sec/D_implementation/4_task_adaptation.tex
\subsection{Task Adaptation}
\label{app:impl-interaction}

\subsubsection{Adapting the pretrained motion prior}
\label{app:adapt-prior}
We adapt the pretrained motion prior to human--scene and human--human interaction. Each adaptation uses the corresponding dataset's training partition. Appendices~\ref{app:datasets} and~\ref{app:comparisons} give the task inputs and comparison protocols.

\paragraph{Transfer VAE training.}
For scene and actor--reactor generation, TVT transfers the shared motion representation before we train the conditional generator. Following the Transfer VAE Training (TVT) procedure of \citet{yi2025tvt}, originally developed for image super-resolution, we first adapt the decoder to task-specific contact poses and articulation with the encoder fixed. We then fix the updated decoder and adapt the encoder to it. This staged transfer gives each VAE component a fixed counterpart and establishes the latent space that remains fixed during generator adaptation.

Decoder training minimizes the reconstruction loss $\mathcal L_R$. Encoder adaptation uses the same reconstruction terms and KL regularization of the encoder posterior. The loss terms follow Appendix~\ref{app:impl-vae},
\begin{equation}
\begin{aligned}
 \mathcal L_R &= \mathcal L_{\mathrm{feat}}+\mathcal L_{\mathrm{pos}}+2.5\mathcal L_{\mathrm{rel}},\\
 \mathcal L_{\mathrm{VAE}} &= \mathcal L_R+10^{-4}\mathcal L_{\mathrm{KL}}.
\end{aligned}
 \label{app:eq-tvt-objective}
\end{equation}
All five datasets retain the feature normalizer and the common objective weights during transfer.

\paragraph{Low-rank adaptation and task inputs.}
For scene and actor--reactor transfer, both TVT stages and subsequent generator adaptation use the LoRA~\cite{hu2022lora} parameterization $W+BA$. We initialize $A$ with Kaiming initialization~\cite{he2015rectifiers} and $B$ to zero, using unit update scaling. The adapters modify 2-dimensional linear weights and attention input projections. During TVT, the active encoder or decoder also adapts its input/output projections. We use generator adapter ranks that reflect the scale and complexity of each dataset. Table~\ref{app:tab-training} gives the adapter rank for each task.

Residual attention branches incorporate scene and goal observations for HSI or actor observations for HHI into the pretrained motion model. Their output projections or gates are initialized to zero, so adaptation begins from the pretrained single-person mapping. The adapters and conditioning modules then learn task-specific responses while the fixed backbone retains the shared motion prior.

\paragraph{Generator objective.}
In scene and actor--reactor transfer, $\mathcal L_G=\mathcal L_{\mathrm{diff}}$ is the noise-prediction loss in Eq.~\eqref{app:eq-epsilon-loss}, as in Figure~\ref{fig:single-column}. The trainable adapters and conditioning modules predict the noise added to future motion latents, with padding excluded and partially valid groups weighted by their valid-frame fraction. The control objective $\mathcal L_C$ denotes the contribution to this loss from windows with spatial commands. Scene and goal observations condition the SAMP, LINGO, and TRUMANS predictions, and actor observations condition the InterHuman and Inter-X predictions under Eq.~\eqref{app:eq-partner-masks}. The interaction objective $\mathcal L_I$ groups the additional supervision in reactor transfer, including decoded motion geometry and reference matching. The pretrained motion backbone and transferred VAE remain fixed.

\subsubsection{Human--scene interaction}
\label{app:adapt-scene}
We follow the scene-and-goal-conditioned interaction settings of \citet{hassan2021samp,jiang2024lingo,jiang2024trumans}, generating a continuation from observed initial motion, scene geometry, and a supplied interaction goal. We first encode local geometry around the body and goal. We then combine the scene representation with the trajectory conditions used by SAMP or the goal-and-clock context used by LINGO and TRUMANS before injecting these conditions into the causal DFoT.

\paragraph{Scene observations and encoding.}
Following the paired local occupancy inputs of \citet{jiang2024lingo}, we query geometry near the current pelvis and the supplied goal. Voxel lookup floors each point's grid coordinates within half-open scene bounds and treats points outside those bounds as occupied.

At each query location, we sample a $32\times32\times32$ crop using its XZ coordinates as the horizontal center and the motion window's yaw for orientation. Each grid spans $[-0.6,0.6]$\,m along X and Z and $[0.1,1.2]$\,m above the common ground plane along Y. The sampling spacings are $1.2/31$, $1.1/31$, and $1.2/31$ meters along X, Y, and Z. Reordering each XYZ grid as YXZ and concatenating the crops along the Y/channel axis gives a $64\times32\times32$ input. The scene ViT in Table~\ref{app:tab-architecture} encodes this input as a $4\times4$ grid of patch tokens.

\paragraph{Goal and clock conditioning.}
For LINGO and TRUMANS, the task inputs include the supplied interaction goal and elapsed instruction time, as in \citet{ye2026remogen}. Before encoding, we transform the world-space goal $g$ to $Q_a(g-b_a)$. An XZ-only request sets Y to zero in the goal-MLP input and activates only XZ in the separate spatial-control token. Goal validity follows the supplied task, keeping the goal context and spatial commands tied to the same interaction request.

The goal and clock MLPs in Table~\ref{app:tab-architecture} encode these inputs. At source-frame boundary $u$, the clock/validity pair is $((u-s_0)/30,1)$, where $s_0$ is the instruction start. Each new instruction supplies its own goal and clock origin. If a retained part is rebased, subtracting the same source offset from $u$ and $s_0$ preserves elapsed time.

The pooled ViT descriptor, goal embedding, and clock embedding form a 3-token task memory. Interaction adapters and scene-attention branches read these three tokens at the motion blocks listed in Table~\ref{app:tab-architecture}. After each task-specific branch, a full-condition attention branch adds a second residual update. Its memory combines the three task tokens with 16 ViT patch tokens, one text token, and 60 frame command tokens. Validity masks exclude absent scene, goal, clock, and command entries. Each motion block can use scene geometry and upcoming spatial requests across the full prediction window while preserving causal motion self-attention.

\paragraph{LINGO.}
LINGO uses its supplied pelvis goal and measures elapsed instruction time from the original action start.

\paragraph{TRUMANS.}
TRUMANS uses the annotated event target and measures elapsed instruction time from the revised event start. Scene geometry comes from the object snapshot at the last observed initialization frame. The snapshot remains fixed throughout the generated segment, while the query locations follow the current pelvis and goal. The annotated future goal enters separately through the spatial-command interface.

\textbf{\emph{(1) VAE transfer.}}
To account for motion-data quality in TRUMANS, decoder adaptation additionally supervises rotation-derived FK joints, extending the joint-position supervision used in general-motion pretraining. This term aligns reconstructed trajectories with the articulated geometry used by spatial control. Its normalized frame error is
\begin{equation}
 \ell_s^{\mathrm{FK}}=\frac1{66}\sum_{j=0}^{21}\sum_{c\in\{X,Y,Z\}}
 \operatorname{SL1}\!\left(
 \frac{p^{\mathrm{FK}}_{s,j,c}-p^{\mathrm{GT}}_{s,j,c}}{\sigma^p_{j,c}}
 \right),
 \label{app:eq-vae-fk-frame}
\end{equation}
where $\sigma^p$ is the fixed training position scale and both joint trajectories are expressed in the same coordinate system. Let $w_s$ be zero for history and padding, one for valid predicted frames, and three for identified training peak-error frames and their immediate neighbors. With $\mathcal S=\{s:w_s>0\}$, let $\mathcal T$ contain the $\max(1,\lfloor|\mathcal S|/4\rfloor)$ largest unweighted frame errors. We combine the weighted frame mean and the high-error subset and include the resulting FK term in the decoder reconstruction loss,
\begin{equation}
\begin{aligned}
 \mathcal L_{\mathrm{FK}}&=\frac12
 \frac{\sum_s w_s\ell_s^{\mathrm{FK}}}{\sum_s w_s}
 +\frac1{2|\mathcal T|}\sum_{s\in\mathcal T}\ell_s^{\mathrm{FK}},\\
 \mathcal L_R&=\mathcal L_{\mathrm{feat}}+\mathcal L_{\mathrm{pos}}
 +2.5\mathcal L_{\mathrm{rel}}+0.25\mathcal L_{\mathrm{FK}}.
\end{aligned}
 \label{app:eq-vae-fk-adapt}
\end{equation}
This reconstruction loss enters $\mathcal L_{\mathrm{VAE}}$ in Eq.~\eqref{app:eq-tvt-objective}. The window losses are averaged over the batch.

\paragraph{SAMP.}
SAMP receives text, scene occupancy, observed initial motion, and a supplied 10\,Hz pelvis XYZ trajectory with its terminal point. We interpolate this trajectory to frames for TTO and derive pelvis displacements from the same trajectory.

\textbf{\emph{(1) Pose predictor.}}
Following~\citet{hassan2021samp}, a frozen pose predictor augments the denoiser's conditions with pelvis-relative joint positions and heading, using the actual past pose and displacement, the supplied pelvis trajectory, text, and three scene dimensions as inputs. The predicted head, wrist, and alternating ankle targets let the denoiser coordinate the upper body and foot placement with the supplied pelvis trajectory.

Table~\ref{app:tab-architecture} gives the pose predictor's dimensions. Separate branches encode the four inputs using linear layers, LayerNorm~\cite{ba2016layernorm}, and SiLU~\cite{elfwing2018silu}. The history branch receives the latest pelvis-relative pose and displacement. The trajectory branch takes XYZ samples, validity indicators, and the valid-duration fraction. After concatenation, a residual block combines the branch outputs. A linear output predicts the joint positions and heading components at each three-frame sample and at the valid endpoint.

The auxiliary predictor is supervised on official training motion with equally weighted non-root joint positions. Its objective is $\mathcal L_{\mathrm{pred}}=\mathcal L_{\mathrm{position}}+0.1\mathcal L_{\mathrm{displacement}}+0.1\mathcal L_{\mathrm{heading}}$. Position and displacement errors use normalized pelvis-relative coordinates, and heading uses its two-component direction. Validity masks exclude padded times. This predictor is trained separately from the generator and remains fixed during inference.

\textbf{\emph{(2) Generator conditioning.}}
We place the supplied pelvis targets and predicted body conditions into the unified spatial-command interface. The denoiser reads at most four target times in the 2-second future, at offsets 15, 30, 45, and 59 after truncation to the valid duration. Targets before offset 15 remain available to TTO. The crop-center MLP in Table~\ref{app:tab-architecture} embeds the aligned XZ centers of the two crops. We add this embedding to every patch token so that scene attention can use the crop locations along with their geometry.

\subsubsection{Human--human interaction}
\label{app:adapt-reactor}
\paragraph{Actor and reactor observations.}
Following the action--reaction settings of \citet{xu2024regennet,cen2025ready,tan2025think}, FMS generates a reactor in response to an observed ground-truth actor on InterHuman~\cite{liang2024intergen} and Inter-X~\cite{xu2024interx}. Swapping the observed and generated roles gives two reaction queries per pair.

At each inference update, every future query reads only the actor poses and displacements observed before the execution boundary, preventing access to unobserved future states. During Inter-X training, we also use a full-causal observation setting. In that setting, each future query can read recorded actor frames preceding its own start. We express both participants in the reactor's coordinate system, preserving their paired placement, relative distance, and facing. As new actor frames arrive, the model updates its observations and revises the unexecuted reaction.

\paragraph{Partner encoding and attention.}
The partner encoder projects normalized actor frames and processes them with the Transformer layers in Table~\ref{app:tab-architecture}, using GELU activations and dropout 0.1. Sinusoidal positions encode frame timestamps relative to the execution boundary. Each motion block reads the encoded observations through its residual cross-attention branch with a zero-initialized output projection. We add a learnable default token as a valid key for cross-attention when streaming starts before any actor frames have been observed.

The two contexts use the same encoder and attention operations, with the available actor frames set by $V_v^{\mathrm{actor}}$. Let $u,v$ index actor frames in the 90-frame window, let $a$ be the number of historical latent tokens, and let future query $q\in\{0,\ldots,19\}$ start at frame $3(a+q)$. Let $V_v$ mark valid recorded actor frames. We define the input mask as
\[
 V_v^{\mathrm{actor}}=V_v
 \begin{cases}
  1, & \text{Inter-X training (full-causal)},\\
  \mathbf 1\{v<3a\}, & \text{otherwise}.
 \end{cases}
\]
Partner self-attention and reactor cross-attention use
\begin{equation}
\begin{aligned}
 A^{\mathrm{partner}}_{uv}
 &=V_u^{\mathrm{actor}}V_v^{\mathrm{actor}}\mathbf 1\{v\leq u\ \text{or}\ (u<3a\ \text{and}\ v<3a)\},\\
 A^{\mathrm{cross}}_{qv}
 &=V_v^{\mathrm{actor}}\,\mathbf 1\{v<3(a+q)\}.
\end{aligned}
\label{app:eq-partner-masks}
\end{equation}
The encoder combines information across the observed prefix and follows temporal order for later actor frames. Each reactor query reads the available actor frames preceding its own start. At inference, all 20 queries read the same observed actor prefix. Invalid keys are masked, and invalid frame outputs are zeroed. The default token attends only to itself and remains visible to every valid reactor query.

\paragraph{Reaction retention.}
To preserve the learned reaction prior during adaptation to spatial constraints, the actor-reactor task additionally uses reference matching on examples without spatial commands. This adds the retention term $\mathcal L_{\mathrm{retain}}$ to the generator objective. Let $r_b$ mark those examples and $\widehat\epsilon^{\mathrm{ref}}_{bi}$ denote the prediction of a fixed reference denoiser under the same noisy latents and conditions. We use
\begin{equation}
 \mathcal L_{\mathrm{retain}}=
 10\frac{\sum_{b,i}r_b\chi_{bi}(1-\bar\alpha_{\tau_{bi}})
 \|\widehat\epsilon_{bi}-\widehat\epsilon^{\mathrm{ref}}_{bi}\|_2^2}
 {64\sum_{b,i}\chi_{bi}}.
 \label{app:eq-reactor-retention}
\end{equation}
The reference uses the same actor-visibility regime as each training example. The normalization includes all valid batch tokens, so the contribution of $r_b=1$ examples follows their frequency in the batch.

\paragraph{Inter-X.}
We train the Inter-X reactor on its individual descriptions and use the past-only and full-causal observation settings in equal proportions. For evaluation, we use past-only actor observations and the reactor's individual description from \citet{ye2026remogen} (Table~\ref{tab:interx_reactor}).

\paragraph{InterHuman.}
We initialize InterHuman from the prior learned on the Inter-X training split and adapt it with past-only actor observations. For an InterHuman training example with both annotation types, we sample either the original interaction description or the reactor's individual description with equal probability. The main comparison uses the original interaction descriptions (Table~\ref{tab:interx_reactor}). Table~\ref{app:tab-interhuman-individual} gives the separate comparison with individual descriptions.

%% file: sec/D_implementation/5_model_training.tex
\subsection{Model Training}
\label{app:impl-training}

For each task, we select the checkpoint and inference configuration by grid search on a fixed validation subset. The task-specific grids cover DDIM and TTO step counts, text and control guidance scales, history and retained-future noise levels, and commitment length (Tables~\ref{app:tab-scene-operating} and~\ref{app:tab-inference-noise}).

\subsubsection{General-motion pretraining}
General-motion pretraining first learns the VAE from cropped motion, then trains the DFoT on variable history/future splits in its fixed latent space. The VAE samples an alignment frame for reconstruction, and the DFoT samples a temporal boundary for prediction. Both use batch size 256, warm-up followed by cosine decay, gradient clipping at 1.0, zero weight decay, and 32-bit floating-point (FP32) computation. Table~\ref{app:tab-training} gives the training budgets and learning rates.

\textbf{\emph{(1) $A^3$VAE.}}
For a source motion of $L$ frames, we use a crop of $n=\min(L,90)$ frames and sample its start uniformly over the $L-n+1$ legal positions. Short motions retain all their frames and are padded to 90, with padding excluded from attention and reconstruction losses. We draw the spatial anchor uniformly from the $n$ valid crop frames, as described in Appendix~\ref{app:impl-vae}. This anchor sets the coordinate system for reconstruction of the entire window.

We train the base VAE for 6,000 epochs with peak learning rate $5\times10^{-4}$ and 1,000 warm-up steps. Its 504,000 updates include the auxiliary losses. Table~\ref{app:tab-training-time} gives the corresponding training compute estimate.

\textbf{\emph{(2) 2-stage DFoT training.}}
With the VAE fixed, both DFoT stages draw a temporal boundary and a compatible history/future pair. Let $[t_s,t_e)$ be a captioned interval in the source motion, with source-frame indices starting at zero. Training includes captioned intervals of at least 31 frames. We sample the future boundary $t_0$ uniformly from all positions that leave at least one complete 3-frame group. The historical token count $a$ is then sampled uniformly from its available range, and the future token count $n_f$ is the longest available continuation capped at 20,
\begin{equation}
\begin{aligned}
 t_0&\sim\operatorname{Unif}\{t_s,\ldots,t_e-3\},\\
 a&\sim\operatorname{Unif}\{0,\ldots,\min(10,\lfloor t_0/3\rfloor)\},\\
 n_f&=\min(20,\lfloor(t_e-t_0)/3\rfloor).
\end{aligned}
 \label{app:eq-training-window}
\end{equation}
The resulting window spans $[t_0-3a,t_0+3n_f)$, with up to 30 history frames and 60 future frames. History may precede the current caption, while the future remains inside its interval. The suffix length therefore follows the sampled boundary and available motion. For example, a 90-frame action with $t_0=30$ permits up to 30 history frames and 60 future frames. A 45-frame action at the same boundary permits the same history range but only 15 future frames. Shorter windows are padded to the allocated 90-frame layout and masked. This sampler exposes all legal history lengths from the first epoch and is unchanged between the two training stages.

Stage 1 trains the denoiser and spatial-condition projection for 3,000 epochs at peak learning rate $2\times10^{-4}$ with 2,000 warm-up steps. It learns the motion prior together with the sparse control families described in the Control sampling paragraph. Stage 2 fine-tunes the same parameters for another 3,000 epochs at peak learning rate $5\times10^{-5}$ with 2,000 warm-up steps. This stage includes targets near the execution boundary and dense trajectories over the predicted future, while retaining all 22 joint-control slots. Both stages optimize the same noise-prediction objective, and short-motion HumanML3D generation uses the Stage 2 weights.

Each DFoT stage contains 276,000 updates. Table~\ref{app:tab-training-time} estimates training compute from the measured optimizer-update latency for this denoiser.

\textbf{\emph{(3) Long-stream tuning.}}
Following the instruction-duration schedules in \citet{barquero2024flowmdm}, BABEL uses the annotated instruction sequence and its timing. The timing MLP in Table~\ref{app:tab-architecture} encodes phase and remaining phase, log duration and inverse duration, elapsed and remaining time, and sinusoidal phase features at frequencies 1, 2, and 4. The resulting timing embedding conditions the future queries while preserving causal motion attention.

Long-stream denoiser adaptation uses the valid-token noise-prediction objective, with Min-SNR weighting~\cite{hang2023minsnr} $\min(\mathrm{SNR},5)/\mathrm{SNR}$ and $\mathrm{SNR}=\bar\alpha_\tau/(1-\bar\alpha_\tau)$.

The long-stream prior first learns instruction timing on HumanML3D training captions through three 500-epoch adaptation phases, using batch size 256 and peak learning rates $2\times10^{-5}$ for the denoiser and $10^{-4}$ for the timing MLP. The two BABEL phases train on an equal mix of HumanML3D replay and BABEL training actions and transitions. They retain the shared VAE. Tables~\ref{app:tab-training} and~\ref{app:tab-training-numerics} give the training schedule and numerical settings. The BABEL inference backbone averages the weights before and after the second BABEL phase with coefficient 0.5.

\subsubsection{Downstream task transfer}
Scene interaction and actor--reactor first transfer the VAE and then train the conditional generator in its fixed latent space. Long-stream adaptation keeps the shared VAE fixed. Appendix~\ref{app:impl-interaction} describes the model changes and learning objectives. Tables~\ref{app:tab-training} and~\ref{app:tab-training-numerics} give the training schedules and optimization settings.

\paragraph{VAE transfer.}
Feature normalizers remain fixed throughout transfer. TRUMANS decoder training also uses the articulated-joint objective in Eq.~\eqref{app:eq-vae-fk-adapt}. The resulting task-specific VAEs are fixed during generator training and shared by FMS and ReMoGen~\cite{ye2026remogen} on LINGO and TRUMANS.

\paragraph{Scene-generator training.}\mbox{}\par
\textbf{\emph{(1) SAMP.}}
SAMP transfers the Global30 pretraining checkpoint associated with its VAE. Each batch mixes equal numbers of SAMP and HumanML3D windows. Training uses dropout 0.1 for both text and scene conditions.

The SAMP auxiliary pose predictor is trained separately on official SAMP training motion, with a motion-disjoint internal validation split and training-only normalization. An epoch contains 35 updates. The learning rate follows the warm-up in Table~\ref{app:tab-training} and decays to 5\% of its peak. Inference uses the epoch-500 predictor with the generator and VAE fixed.

\textbf{\emph{(2) LINGO and TRUMANS.}}
After learning the task-conditioning modules on LINGO and TRUMANS, spatial-control fine-tuning freezes the scene, goal, and clock encoders and their task-specific attention branches, and trains full-condition attention at $10^{-4}$. LINGO also updates its pretrained-path adapters and low-rank spatial projection, while TRUMANS holds them fixed.

For LINGO and TRUMANS, each batch assigns spatial controls to its first example. Each remaining example receives controls with probability 0.8. Scene observations are independently dropped with probability 0.1, and goal context with probability 0.15. During generator training, computation in the frozen VAE uses FP32.

\paragraph{Reactor training.}
Appendix~\ref{app:adapt-reactor} gives the actor observation and text conditions for the two reactors. Both mix recorded and detached model-generated reactor histories.

\begin{table*}[t]
\centering
\caption{\textbf{Training schedules.} Durations are in epochs, with each TVT~\cite{yi2025tvt} row applying separately to decoder and encoder transfer. In DFoT training at batch size 256, Inter-X uses 72 optimizer updates per epoch and InterHuman uses 48. Learning rates are initial peak values, with paired values for pretrained-path adapters and task-conditioning modules. Warm-up is measured in optimizer updates.}
\label{app:tab-training}
\scriptsize
\renewcommand{\arraystretch}{1.12}
\setlength{\tabcolsep}{3pt}
\begin{tabular}{llcccc}
\toprule
\textbf{Training} & \textbf{Trainable components} & \textbf{Duration (epoch)} & \textbf{Batch} & \textbf{Learning rate} & \textbf{Warm-up (steps)} \\
\midrule
\rowcolor{gray!15}\multicolumn{6}{l}{\textbf{Base}} \\
Base $A^3$VAE & Encoder and decoder & 6,000 & 256 & $5\times10^{-4}$ & 1,000 \\
DFoT~\cite{song2025history} Stage 1 & Denoiser and control interface & 3,000 & 256 & $2\times10^{-4}$ & 2,000 \\
DFoT~\cite{song2025history} Stage 2 & Denoiser and control interface & 3,000 & 256 & $5\times10^{-5}$ & 2,000 \\
\midrule
\rowcolor{gray!15}\multicolumn{6}{l}{\textbf{Adaptation}} \\
BABEL & Denoiser and timing MLP & 1,000 & 256 & $2\times10^{-6}$ & 2,000 \\
SAMP VAE, per stage & Rank-16 VAE LoRA~\cite{hu2022lora} adapters & 3,000 & 64 & $10^{-5}$ & 1,000 \\
LINGO VAE, per stage & Rank-16 VAE LoRA~\cite{hu2022lora} adapters & 1,000 & 256 & $2\times10^{-5}$ & 1,000 \\
TRUMANS VAE, per stage & Rank-16 VAE LoRA~\cite{hu2022lora} adapters & 3,000 & 64 & $10^{-5}$ & 1,000 \\
InterHuman VAE, per stage & Rank-16 VAE LoRA~\cite{hu2022lora} adapters & 1,000 & 256 & $2\times10^{-5}$ & 250 \\
Inter-X VAE, per stage & Rank-16 VAE LoRA~\cite{hu2022lora} adapters & 1,000 & 256 & $2\times10^{-5}$ & 250 \\
SAMP DFoT~\cite{song2025history} & Rank-16 and scene/goal modules & 3,000 & 64 & $10^{-5}/10^{-4}$ & 2,000 \\
SAMP pose predictor & Auxiliary predictor & 3,000 & 1,024 & $3\times10^{-4}$ & 1,750 \\
LINGO DFoT~\cite{song2025history} & Rank-64 and task-conditioning modules & 500 & 256 & $2\times10^{-5}/2\times10^{-4}$ & 500 \\
TRUMANS DFoT~\cite{song2025history} & Rank-64 and task-conditioning modules & 1,500 & 256 & $2\times10^{-5}/2\times10^{-4}$ & 500 \\
Inter-X DFoT~\cite{song2025history} & Rank-256 and partner parameters & 1,000 & 256 & $10^{-4}/2\times10^{-4}$ & 500 \\
InterHuman DFoT~\cite{song2025history} & Rank-256 and partner parameters & 150 & 256 & $3\times10^{-5}$ & 100 \\
\bottomrule
\end{tabular}
\end{table*}

\begin{table}[t]
\centering
\caption{\textbf{Numerical and optimization settings for the schedules in Table~\ref{app:tab-training}.} These runs use AdamW~\cite{loshchilov2019adamw} with $(\beta_1,\beta_2)=(0.9,0.999)$, $\epsilon=10^{-8}$, and gradient clipping at 1. Weight decay is zero except for the SAMP pose predictor, which uses 0.01. Learning-rate schedules use warm-up followed by cosine decay.}
\label{app:tab-training-numerics}
\scriptsize
\renewcommand{\arraystretch}{1.15}
\setlength{\tabcolsep}{4pt}
\begin{tabular}{lcc}
\toprule
\textbf{Training family} & \textbf{Network} & \textbf{Objective} \\
\midrule
General-motion pretraining & FP32 & FP32 \\
TVT~\cite{yi2025tvt} encoder/decoder stages & FP32 & FP32 \\
SAMP scene generator & FP32 & FP32 \\
SAMP pose predictor & FP32 & FP32 \\
LINGO/TRUMANS scene generators & BF16 & FP32 \\
Ground-truth-conditioned reactors & FP32 & FP32 \\
Long-stream prior adaptation & BF16 & FP32 \\
Long-stream final-step residual & FP32 & FP32 \\
\bottomrule
\end{tabular}
\end{table}

%% file: sec/D_implementation/6_streaming_inference.tex
\subsection{Streaming Inference}
\label{app:impl-profiles}

\subsubsection{Streaming configurations}
\begin{figure*}[t]
\centering
\includegraphics[width=\linewidth,pagebox=cropbox]{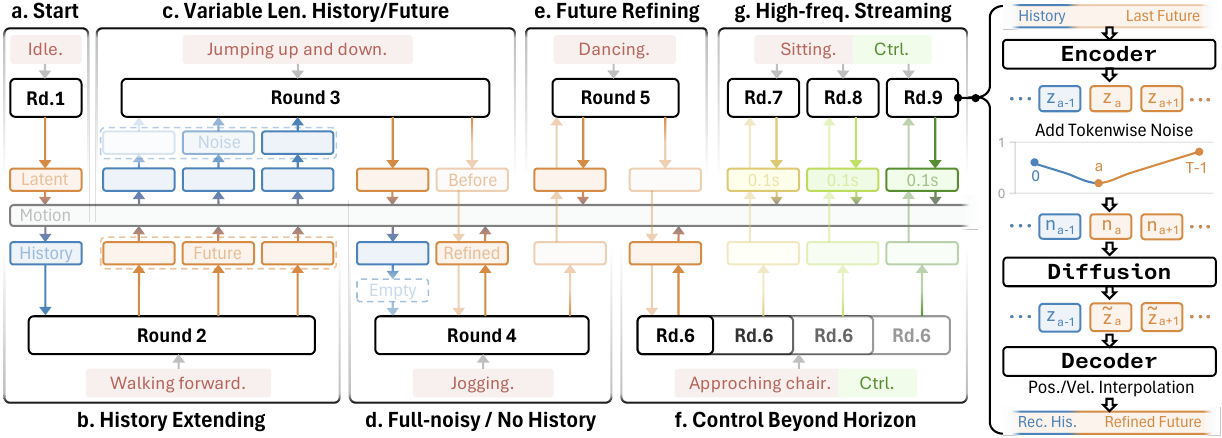}
\caption{\textbf{Streaming configurations supported by FMS.} The left panels illustrate initialization, history extension, variable-length history and future windows, generation without historical conditioning, refinement of retained futures, control beyond the immediate execution interval, and frequent updates under changing conditions. The right panel details one streaming update with re-encoding, token-wise noise assignment, denoising, and decoding with position--velocity interpolation.}
\label{app:fig-streaming}
\end{figure*}

Figure~\ref{app:fig-streaming} illustrates the streaming configurations supported by FMS. Generation can start without history, extend accumulated history, or use variable-length history and future windows. Future motion can be initialized from full noise or refined from a retained prediction, and historical guidance can be used or omitted. Supplied controls may target times beyond the current execution interval, while repeated updates allow the unexecuted motion to respond to changing conditions. The right panel details one update with retained-future refinement.

We combine these options using the settings in Table~\ref{app:tab-scene-operating} and the noise schedules in Table~\ref{app:tab-inference-noise}. All listed settings allocate a 2-second future of $N=20$ latent tokens at 30\,fps, with validity masks for shorter segments. Commit lengths are measured in frames.

For clarity, Algorithm~\ref{alg:df-tto} uses $\operatorname{InitMotion}$ to denote the abstract choice of initial history $H$ and future state $U$. For example, a stream could start with an empty history and identity placement and generate its initial future from Gaussian noise. For motion continuation, observed frames could initialize the history. Subsequent updates fill the history and future windows to their configured lengths.

\paragraph{General-motion generation.}
We use the Stage 2 motion model for HumanML3D and generate 10-second motion sequences. At each update, we execute one token and retain the remaining prediction, continuing until the 10-second sequence is complete.

\paragraph{Long-sequence streaming.}
BABEL streams and the supplementary composed HumanML3D streams in Appendix~\ref{app:exp-long} start from empty history and follow the annotated instruction schedule. Following~\citet{barquero2024flowmdm}, at each update, the model receives the active instruction, its timing, the motion already executed, and the available targets within the next two seconds. 

For BABEL, we initialize the future from Gaussian noise at the start of each stream. At each later update, including when the instruction or spatial targets change, we fix the motion before the execution boundary and align and re-encode it together with the retained future. The current text and spatial targets guide each denoising round. Reusing the future gives the denoiser an existing prediction to refine as the conditions change. Tables~\ref{app:tab-scene-operating} and~\ref{app:tab-inference-noise} specify the update and noise settings.

Following \citet{jian2026bibo}, before executing the leading token, we fit its poses to the supplied targets with a damped least-squares solve. The fit preserves bone lengths while bringing the joints closer to their targets. The next update starts from the motion actually executed.

\paragraph{Scene interaction.}
For scene interaction, FMS uses the same motion-continuation setting as comparison methods in Table~\ref{tab:hsi_full_control}. It receives the matched scene observations and supplied goals defined in Appendix~\ref{app:impl-interaction} and uses the same evaluation cohorts. FMS uses the adapted model and applies future-driven control TTO before each commitment. SAMP executes three frames after eight TTO steps and conditions on the supplied pelvis trajectory together with the frozen pose predictor's outputs. LINGO and TRUMANS execute six frames after 16 TTO steps. Their objectives and solvers are specified separately in Appendix~\ref{app:impl-fd-tto}.

\paragraph{Online actor--reactor.}
FMS uses the same motion-continuation setting as the comparison methods in Table~\ref{tab:interx_reactor}. On InterHuman, the model uses the source interaction text for both reaction directions. On Inter-X, it uses the individual description for the generated participant. Each update conditions only on this text, the executed reactor history, and actor frames observed before the execution boundary. As new observations arrive, FMS revises the unexecuted reaction and commits the decoded motion directly. We generate the two role assignments independently under the visibility rules in Appendix~\ref{app:impl-interaction}.

\begin{table*}[!t]
\centering
\caption{\textbf{FMS inference profiles.} All predict up to two seconds. CFG~\cite{ho2021classifierfree} columns give the base text and control gains, with a dash for absent spatial targets. Commit counts 30-Hz frames and is shortened at instruction endpoints where required. Full denotes full-weight prior adaptation, and Full+16 includes the trained final-step rank-16 residual. For HumanML3D and BABEL, the two TTO counts apply to the first update and later updates with active spatial targets.}
\label{app:tab-scene-operating}
\scriptsize
\renewcommand{\arraystretch}{1.15}
\setlength{\tabcolsep}{3pt}
\begin{tabular}{llcccccc}
\toprule
\textbf{Task profile} & \textbf{Conditions} & \textbf{DDIM~\cite{song2021denoising}} & \textbf{Text CFG~\cite{ho2021classifierfree}} & \textbf{Control CFG} & \textbf{Rank} & \textbf{Commit (frames)} & \textbf{TTO steps} \\
\midrule
HumanML3D & Text, prefix, spatial targets & 5 & 7.5 & 7.5 & Full & 3 & 4 / 12 \\
BABEL & Text schedule, spatial targets & 5 & 7.5 & 7.5 & Full & 3 & 4 / 6 \\
TRUMANS & Text, scene, spatial targets & 5 & 2.5 & 2.5 & 64 & 6 & 16 \\
LINGO & Text, scene, spatial targets & 5 & 5 & 5 & 64 & 6 & 16 \\
SAMP & Text, scene, spatial targets & 5 & 12.5 & 10 & 16 & 3 & 8 \\
InterHuman & Text, past ground-truth actor & 10 & 7.5 & -- & 256 & 9 & 0 \\
Inter-X & Text, past ground-truth actor & 10 & 7.5 & -- & 256 & 9 & 0 \\
\bottomrule
\end{tabular}
\end{table*}

\subsubsection{One streaming update}
We use the same update procedure for the configurations above. Their differences enter through the available conditions, future initialization, noise schedule, optional future-driven control TTO, and commitment length.

\textbf{\emph{(1) Window alignment and conditions.}}
At the execution boundary, we gather the available motion history, current text, timed spatial commands, and task observations. The shared placement of Eq.~\eqref{app:eq-streaming-anchor} expresses them in one window coordinate system. Actor observations contain only frames preceding the boundary. When retained motion is available, we transform that world-space trajectory with the current history and jointly re-encode them using posterior means. The boundary $a$ separates historical tokens from the future queries.

For historical token $i<a$ in round $k$, noisy history uses $\tau_i^{h,(k)}\in\{0,\ldots,999\}$. The denoiser receives
\begin{equation}
 h_i^{(k)}=\begin{cases}
 z_i,&\text{clean history},\\
 \sqrt{\bar\alpha_{\tau_i^{h,(k)}}}z_i+
 \sqrt{1-\bar\alpha_{\tau_i^{h,(k)}}}\epsilon_i,&\text{noisy history},\\
 \epsilon_i,&\text{pure-noise history},
 \end{cases}
 \label{app:eq-history-guidance}
\end{equation}
where $\epsilon_i\sim\mathcal N(0,I)$ is drawn independently of the history and the draws for other tokens. One draw per token and update is reused throughout sampling. Table~\ref{app:tab-inference-noise} gives the historical noise levels. Constant-level configurations keep $\tau_i^{h,(k)}$ fixed, while matched-history long-stream updates vary it with the future noise level. The main-text denoiser equation in Section~\ref{sec:controllable_ldm} uses $n_i$ as shorthand for these inputs. The implementation also accepts the clean latent $z_i$ and pure Gaussian noise directly.

{\widowpenalty=10000
For clean history, we pass $z_i$ to the denoiser and a zero noise-level embedding to the history-time projection. For noisy history, we pass the noised latent to the denoiser and the corresponding timestep embedding to the same projection. This choice affects denoiser guidance. The VAE decoder always receives clean historical latents. In the \textit{Future only} ablation (Table~\ref{tab:history_future_carry}), we feed the denoiser pure noise in all history slots.\par}

\textbf{\emph{(2) Future initialization and noise schedule.}}
Let $N$ be the number of allocated future-token slots, with validity masks identifying their valid frames. Full-noise initialization draws Gaussian latents directly for these slots and assigns their initial timestep for denoising. Retained-future configurations instead re-encode the unexecuted span and append Gaussian tokens for newly exposed time.

For each retained token $i$, the schedule specifies its initial diffusion level $\tau_i^{(0)}$. We initialize its noisy state from the re-encoded latent,
\begin{equation}
 n_i^{(0)}=\sqrt{\bar\alpha_{\tau_i^{(0)}}}z_i^{\mathrm{carry}}
 +\sqrt{1-\bar\alpha_{\tau_i^{(0)}}}\kappa\epsilon_i,
 \qquad \epsilon_i\sim\mathcal N(0,I).
 \label{app:eq-carried-noising}
\end{equation}
Here $\kappa=0.8$ for SAMP and $\kappa=1$ otherwise. We sample the perturbations $\epsilon_i$ independently at each update and reuse them across its denoising rounds. Historical Gaussian draws are also reused, including when their noise levels vary between rounds. New tail tokens start from Gaussian noise at the schedule's highest level.

We use two parameterizations of the token-wise schedule. Both supply levels $\tau_i^{(k)}$ to the same denoising procedure in step (3).

\emph{Stage-based levels.}
Let $S$ be the number of nonclean noise stages, with ascending levels $\tau(1)<\cdots<\tau(S)$ and $K=S$ denoising rounds. A re-noising floor $\tau_{\min}$ determines
\begin{equation}
 \rho_{\min}=\min\{r\in\{1,\ldots,S\}:\tau(r)\geq\tau_{\min}\}.
\end{equation}
The retained tokens occupy $\mathcal I_{\mathrm{carry}}=\{a,\ldots,a+N_{\mathrm{carry}}-1\}$. Their initial stages increase with distance from the boundary,
\begin{equation}
\begin{aligned}
 \rho_i^{(0)}
 &=\max\!\left\{\rho_{\min},
 \left\lceil\frac{i-a+1}{N/S}\right\rceil\right\},\\
 \tau_i^{(0)}&=\tau(\rho_i^{(0)}),
 \qquad i\in\mathcal I_{\mathrm{carry}}.
\end{aligned}
 \label{app:eq-future-floor}
\end{equation}
The token-bin width is $N/S$. It equals four only for the $N=20$, $S=5$ configuration. Padding does not change the allocated $N$. New tail tokens use stage $S$, and full-noise initialization starts every slot at stage $S$. After round $k$, stages advance as
\begin{equation}
 \rho_i^{(k+1)}=
 \begin{cases}
 \max\{\rho_i^{(k)}-1,1\},&0\leq k<K-1,\\
 0,&k=K-1.
 \end{cases}
 \label{app:eq-token-stages}
\end{equation}
For $k<K$, the denoiser uses $\tau_i^{(k)}=\tau(\rho_i^{(k)})$. A token at stage one keeps that noisy state while participating in subsequent denoiser evaluations. Stage zero denotes the clean output returned after the last round, distinct from training timestep zero. The 5-stage ladders and floors are given in Table~\ref{app:tab-inference-noise}.

\emph{Interpolated levels.}
Alternatively, divide the $N$ future slots into $B$ distance bins and use $K$ denoising rounds. With local index $q=i-a$, define $b_q=\lceil(q+1)/(N/B)\rceil-1$. The schedule interpolates each retained token's starting level between a floor $F$ and $\tau_{\max}$, then decreases it over the rounds,
\begin{equation}
\begin{aligned}
 s_q&=F+(\tau_{\max}-F)\frac{b_q}{B-1},\\
 \tau_{a+q}^{(k)}
 &=\operatorname{round}\!\left[
 1+(s_q-1)\frac{K-1-k}{K-1}\right].
\end{aligned}
 \label{app:eq-reactor-schedule}
\end{equation}
Here $0\leq q<N$, $0\leq k<K$, and $B,K\geq2$. Full-noise initialization and new tail tokens use $s_q=\tau_{\max}$. The final round returns a clean prediction. Table~\ref{app:tab-inference-noise} gives the noise settings.

\begin{table}[!t]
\centering
\caption{\textbf{Diffusion noise schedules for Table~\ref{app:tab-scene-operating}.} Cold-start levels are listed in increasing order and traversed in reverse. Older and Latest give the noise levels for older history tokens and the most recent history token. Clean denotes direct latent conditioning. Stage floor is the minimum starting timestep for retained future tokens. Interp. denotes interpolated future initialization.}
\label{app:tab-inference-noise}
\scriptsize
\renewcommand{\arraystretch}{1.15}
\setlength{\tabcolsep}{1.4pt}
\begin{tabular}{llccc}
\toprule
\textbf{Profile} & \textbf{Future init.} & \textbf{Cold-start levels} & \textbf{Older} & \textbf{Latest} \\
\midrule
HumanML3D & Stage floor 1 & $[1,201,401,601,801]$ & 201 & Clean \\
BABEL & Stage floor 401 & $[1,201,401,601,801]$ & 201 & Clean \\
SAMP & Stage floor 201 & $[1,201,401,601,801]$ & 201 & 201 \\
LINGO & Stage floor 201 & $[1,201,401,601,801]$ & 401 & 401 \\
TRUMANS & Stage floor 201 & $[1,201,401,601,801]$ & 201 & 201 \\
InterHuman & Interp. ($F{=}401$) & $[1,101,\ldots,901]$ & 201 & 201 \\
Inter-X & Interp. ($F{=}201$) & $[1,101,\ldots,901]$ & 201 & 201 \\
\bottomrule
\end{tabular}
\end{table}

\textbf{\emph{(3) Denoising and guidance.}}
Text and spatial control have independently configurable guidance gains $w_{\mathrm{text}}$ and $w_{\mathrm{ctrl}}$. Let $\widehat\epsilon_u$ receive empty text and zero spatial values and masks, $\widehat\epsilon_t$ receive text without spatial commands, and $\widehat\epsilon_{tc}$ receive both. All branches share the noisy motion, history, temporal masks, scene or partner observations, and interaction-goal context. A text-first decomposition combines their predictions as
\begin{equation}
\begin{aligned}
 \widehat\epsilon={}&\widehat\epsilon_u+
 w_{\mathrm{text}}(\widehat\epsilon_t-\widehat\epsilon_u)\\
 &+w_{\mathrm{ctrl}}(\widehat\epsilon_{tc}-\widehat\epsilon_t).
\end{aligned}
 \label{app:eq-cfg}
\end{equation}
HumanML3D, BABEL, LINGO, and TRUMANS use equal base gains for text and spatial control. For $w_{\mathrm{text}}=w_{\mathrm{ctrl}}=w$, the expression reduces to $\widehat\epsilon_u+w(\widehat\epsilon_{tc}-\widehat\epsilon_u)$, requiring only the unconditional and joint predictions. SAMP instead uses $w_{\mathrm{text}}=12.5$ and $w_{\mathrm{ctrl}}=10$, with all three condition branches. Without spatial commands, guidance acts only on text.

At round $k$, the DFoT predicts guided noise $\widehat\epsilon_i^{(k)}$ for each future token. Its clean estimate is
\begin{equation}
 \widehat z_i^{(k)}=
 \frac{n_i^{(k)}-\sqrt{1-\bar\alpha_{\tau_i^{(k)}}}
       \widehat\epsilon_i^{(k)}}
      {\sqrt{\bar\alpha_{\tau_i^{(k)}}}}.
 \label{app:eq-clean}
\end{equation}
For $k<K-1$, deterministic DDIM constructs the next noisy state using the next level of the same schedule,
\begin{equation}
 n_i^{(k+1)}=
 \sqrt{\bar\alpha_{\tau_i^{(k+1)}}}\widehat z_i^{(k)}
 +\sqrt{1-\bar\alpha_{\tau_i^{(k+1)}}}
       \widehat\epsilon_i^{(k)}.
 \label{app:eq-token-ddim}
\end{equation}
The last round returns $n_i^{(K)}=\widehat z_i^{(K-1)}$ for every valid future token. Both schedule parameterizations use these same noise-prediction and DDIM equations.

\textbf{\emph{(4) Optional future-driven control TTO.}}
When enabled, future-driven control TTO updates the predicted future latents before execution. The objective and solver settings are defined in Appendix~\ref{app:impl-fd-tto}. Untargeted generation uses the denoised continuation directly.

\textbf{\emph{(5) Decoding and feedback.}}
The causal VAE decodes the future latents together with clean historical latents. Inverse alignment places the reconstructed positions and displacements in world coordinates,
\begin{equation}
 \begin{aligned}
 \hat p_{t,j}&=Q_a^\top\hat p'_{t,j}+b_a,\\
 \hat v_{t,j}&=Q_a^\top\hat v'_{t,j}.
 \end{aligned}
 \label{app:eq-inverse-placement}
\end{equation}
We apply the same inverse yaw to the decoded root rotation. Position--velocity interpolation joins generated positions to the last executed position.

We execute the leading valid interval of up to $\beta$ frames, as specified by Commit in Table~\ref{app:tab-scene-operating}, and append it to the history. Configurations with future reuse retain the remaining motion in world coordinates for the next update. Fresh-proposal configurations discard it and sample anew from the updated history. Cached text embeddings remain available until the instruction changes.

%% file: sec/D_implementation/7_future_driven_control_tto.tex
\subsection{Future-driven control TTO}
\label{app:impl-fd-tto}

In the main text, we primarily discuss TTO for precise control. In practice, TTO can also improve geometric consistency.
We apply future-driven control TTO to the denoised future before executing its leading frames. Gradients pass through the fixed VAE decoder to update only the future latents. Targets throughout the 2-second prediction window guide the upcoming motion toward later constraints. Configurations with future reuse retain the remaining optimized motion for the next update.

The objective follows the available control information and execution geometry. Geometric and temporal terms preserve motion properties during optimization. We define these objectives first, then give their numerical solvers and runtime implementations.

\paragraph{Spatial target error.}
Let $P_{s,j,c}$ and $G_{s,j,c}$ denote the predicted and target values at frame $s$, joint $j$, and coordinate $c$. With nonnegative weights $W$ that are zero for unavailable target coordinates, the weighted error is
\begin{equation}
 \mathcal L_{\mathrm{target}}(P,G,W)=
 \frac{\sum_{s,j,c} W_{s,j,c}(P_{s,j,c}-G_{s,j,c})^2}
 {\max\{1,\sum_{s,j,c}W_{s,j,c}\}}.
 \label{app:eq-fd-tto-point}
\end{equation}
The term is zero when no target coordinates are available.

\subsubsection{General motion and spatial control}
\paragraph{HumanML3D.}
The HumanML3D objective guides the articulated body toward supplied spatial targets while preserving a coherent continuation of the executed motion. We measure target errors on joint positions and parent--child offsets obtained by forward kinematics. To preserve body geometry during optimization, we penalize ground penetration and disagreement between the articulated joints and decoded position channels. Temporal regularization connects the optimized future to the executed history and preserves the progression of the sampled motion. Rotation regularization complements these constraints by maintaining valid rotation features and limiting abrupt changes in joint rotation. Together, these terms balance the next execution interval against the later future and form the complete objective in Eq.~\eqref{app:eq-fd-tto-objective}.

Let $g^p_{s,j,c}$ denote the target for coordinate $c$ of joint $j$ at frame $s$, with a binary mask $M^p_{s,j,c}$ indicating constrained coordinates. For a future starting at frame $t$, let $\mathcal A=[t,t+60)$ be the 2-second prediction window and $\mathcal V\subseteq\mathcal A$ its valid frames. We distinguish the next three executed frames $\mathcal N=[t,t+3)$ from the later future $\mathcal F=\mathcal A\setminus\mathcal N$. The target mask is zero outside $\mathcal V$.

\paragraph{Control losses.}
We measure control errors on world-space joints reconstructed from the decoded rotations and fused pelvis position. Let $\pi(j)$ be joint $j$'s parent and $d_j$ its fixed rest offset in the parent joint coordinate system. For HumanML3D, we estimate $d_j$ from the observed motion prefix by transforming each observed bone into its parent joint coordinate system and taking the componentwise median. The decoded root rotation $R'_{s,0}$ is expressed in the window coordinate system, and body rotations $R_{s,j}$ are parent-relative. Forward kinematics (FK) combines these rotations with the fused pelvis position,
\begin{equation}
\begin{aligned}
 x_{s,0}&=\tilde p_{s,0},\qquad R^w_{s,0}=Q_a^\top R'_{s,0},\\
 x_{s,j}&=x_{s,\pi(j)}+R^w_{s,\pi(j)}d_j,\\
 R^w_{s,j}&=R^w_{s,\pi(j)}R_{s,j},\qquad j>0.
\end{aligned}
 \label{app:eq-fd-tto-fk}
\end{equation}
The resulting $x_{s,j}$ are the positions used by the target losses.

To give near-term execution and later targets comparable influence, we balance their total coordinate weights. Let $n_{\mathcal N}$ and $n_{\mathcal F}$ count constrained coordinates in the two intervals. We use
\begin{equation}
 \omega_{s,j,c}=M^p_{s,j,c}
 \begin{cases}
 n_{\mathcal F}/n_{\mathcal N},&
 s\in\mathcal N,\ n_{\mathcal N}n_{\mathcal F}>0,\\
 1,&\text{otherwise}.
 \end{cases}
 \label{app:eq-fd-tto-weights}
\end{equation}
When both intervals contain targets, each receives the same total weight. The positional loss is $\mathcal L_{\mathrm{point}}=\mathcal L_{\mathrm{target}}(x,g^p,\omega)$.
We also constrain the articulation between a controlled joint and its controlled parent. Let $u_{s,j,c}=\min(\omega_{s,j,c},\omega_{s,\pi(j),c})$ and define the edge residual as $e^{\mathrm{edge}}_{s,j}=(x_{s,j}-x_{s,\pi(j)})-(g^p_{s,j}-g^p_{s,\pi(j)})$. Coordinates contribute only when both endpoints are constrained,
\begin{equation}
 \mathcal L_{\mathrm{edge}}=
 \frac{\sum_{s,j>0,c}u_{s,j,c}
 (e^{\mathrm{edge}}_{s,j,c})^2}
 {\max\{1,\sum_{s,j>0,c}u_{s,j,c}\}}.
 \label{app:eq-fd-tto-edge}
\end{equation}

\paragraph{Geometric regularization.}
The geometric and temporal terms use the same balance between the next commitment and the later future. For a contributing frame set $\mathcal S$, define
\begin{equation}
 \mathcal B_{\mathcal S}(e)=
 \frac{\sum_{s\in\mathcal S\cap\mathcal N}e_s}
 {2\max\{1,|\mathcal S\cap\mathcal N|\}}
 +\frac{\sum_{s\in\mathcal S\cap\mathcal F}e_s}
 {2\max\{1,|\mathcal S\cap\mathcal F|\}}.
 \label{app:eq-fd-tto-balance}
\end{equation}
Each interval contributes half of its mean penalty, and an empty interval contributes zero.

FK preserves the rest lengths estimated from the observed prefix,
\begin{equation}
 \|x_{s,j}-x_{s,\pi(j)}\|_2=\|d_j\|_2,\quad s\in\mathcal V,\ j>0.
 \label{app:eq-fd-tto-bones}
\end{equation}
We additionally penalize below-ground joints and disagreement between the articulated body and the interpolated XYZ channels,
\begin{equation}
\begin{aligned}
 \mathcal L_{\mathrm{ground}}&=
 \mathcal B_{\mathcal V}\!\left(
 \frac1{22}\sum_j[-x_{s,j,Y}]_+^2\right),\\
 \mathcal L_{\mathrm{head}}&=
 \mathcal B_{\mathcal V}\!\left(
 \frac1{63}\sum_{j>0}\|x_{s,j}-\tilde p_{s,j}\|_2^2\right).
\end{aligned}
 \label{app:eq-fd-tto-geometry}
\end{equation}
Here $\tilde p$ is the trajectory from Eq.~\eqref{app:eq-fusion}. Its pelvis position is also the FK root, so that joint has zero consistency error. The denominator $63$ averages the remaining $21\times3$ coordinates.

\paragraph{Temporal continuity.}
Temporal regularization connects the optimized future to the two latest executed poses. For $s\in\{t-2,t-1\}$, we set $x_{s,j}=p^{\mathrm{exec}}_{s,j}$ and $R^w_{s,j}=R^{\mathrm{exec},w}_{s,j}$. These boundary values provide the position and orientation increments needed by the losses below.

We preserve the progression of the retained prediction by matching its frame-to-frame displacements. Let $\bar p$ contain its world-space position channels, or those of the newly sampled future at initialization. The reference covers $\mathcal V_v=\mathcal V\cap[t,t+r)$, with $r=57$ for a retained prediction and $r=60$ at initialization,
\begin{equation}
 v^{\mathrm{plan}}_{s,j}=
 \begin{cases}
 p^{\mathrm{exec}}_{t-1,j}-p^{\mathrm{exec}}_{t-2,j},&s=t,\\
 \bar p_{s,j}-\bar p_{s-1,j},&s>t.
 \end{cases}
 \label{app:eq-fd-tto-plan-reference}
\end{equation}
The first reference displacement repeats the last executed displacement. Later values follow successive positions in the retained prediction. We combine this displacement loss with a limit on root acceleration,
\begin{equation}
\begin{aligned}
 \mathcal L_{\mathrm{plan}}&=
 \mathcal B_{\mathcal V_v}\!\left(
 \frac1{66}\sum_j
 \|x_{s,j}-x_{s-1,j}-v^{\mathrm{plan}}_{s,j}\|_2^2\right),\\
 \mathcal L_{\mathrm{root\text{-}acc}}&=
 \mathcal B_{\mathcal V}\!\left(
 [\|x_{s,0}-2x_{s-1,0}+x_{s-2,0}\|_2^2
       -a_{\max}^2]_+\right).
\end{aligned}
 \label{app:eq-fd-tto-translation}
\end{equation}
The displacement loss averages all $22\times3=66$ coordinates. The acceleration limit $a_{\max}=0.0262$\,m per frame squared is the empirical 99.9th-percentile upper bound of root second-difference magnitudes in ground-truth training motion at 30\,fps. The penalty compares the squared second-difference norm with $a_{\max}^2$.

\paragraph{Rotation regularization.}
We regularize the decoded 6-dimensional rotation features before their conversion to matrices. Let $\sigma_b^2=\frac1{21}\sum_{j>0}\|d_j\|_2^2$ be the squared bone-length scale. For the two raw rotation vectors $u^{(1)}_{s,j}$ and $u^{(2)}_{s,j}$, the basis penalty encourages unit lengths and orthogonality,
\begin{equation}
\begin{aligned}
 q_{s,j}={}&(\|u^{(1)}_{s,j}\|_2^2-1)^2
          +(\|u^{(2)}_{s,j}\|_2^2-1)^2\\
          &+2\big((u^{(1)}_{s,j})^\top u^{(2)}_{s,j}\big)^2,\\
 \mathcal L_{\mathrm{basis}}={}&
 \sigma_b^2\mathcal B_{\mathcal V}
 \left(\frac1{22}\sum_j q_{s,j}\right).
\end{aligned}
 \label{app:eq-fd-tto-basis}
\end{equation}
After matrix conversion, we regularize changes in rotational increments. With $A_{s,j}=(R^w_{s-1,j})^\top R^w_{s,j}$, the penalty is
\begin{equation}
 \mathcal L_{\mathrm{rot\text{-}acc}}=
 \sigma_b^2\mathcal B_{\mathcal V}\!\left(
 \frac1{22}\sum_j
 \left[\frac{\|A_{s,j}-A_{s-1,j}\|_F^2}{9}
       -h_j^2\right]_+\right).
 \label{app:eq-fd-tto-rotation}
\end{equation}
Division by nine averages the squared differences over the matrix entries. The two executed poses supply the initial increments, so this term also connects to realized motion.

For each joint, $h_j$ is the empirical 99.9th-percentile upper bound of $\|A_{s,j}-A_{s-1,j}\|_F/3$ in ground-truth training motion at 30\,fps. We use histogram bins of width $10^{-4}$ and take the upper edge of the percentile bin. Table~\ref{app:tab-fd-tto-joints} reports the thresholds at this resolution.
\begin{table}[t]
\centering
\caption{\textbf{Body-joint order, kinematic parents, and training-derived 99.9th-percentile rotation thresholds $h_j$ in Eq.~\eqref{app:eq-fd-tto-rotation}.} The pelvis uses world orientation.}
\label{app:tab-fd-tto-joints}
\scriptsize
\setlength{\tabcolsep}{5pt}
\begin{tabular}{lccc}
\toprule
\textbf{Joint} & \textbf{ID} & \textbf{Parent} & \textbf{$h_j$} \\
\midrule
Pelvis & 0 & -- & 0.0439 \\
Left hip & 1 & 0 & 0.0665 \\
Right hip & 2 & 0 & 0.0665 \\
Spine 1 & 3 & 0 & 0.0508 \\
Left knee & 4 & 1 & 0.1020 \\
Right knee & 5 & 2 & 0.1020 \\
Spine 2 & 6 & 3 & 0.0488 \\
Left ankle & 7 & 4 & 0.1560 \\
Right ankle & 8 & 5 & 0.1560 \\
Spine 3 & 9 & 6 & 0.0414 \\
Left foot & 10 & 7 & 0.1537 \\
Right foot & 11 & 8 & 0.1537 \\
Neck & 12 & 9 & 0.0644 \\
Left collar & 13 & 9 & 0.0718 \\
Right collar & 14 & 9 & 0.0718 \\
Head & 15 & 12 & 0.0521 \\
Left shoulder & 16 & 13 & 0.0900 \\
Right shoulder & 17 & 14 & 0.0900 \\
Left elbow & 18 & 16 & 0.1539 \\
Right elbow & 19 & 17 & 0.1539 \\
Left wrist & 20 & 18 & 0.2666 \\
Right wrist & 21 & 19 & 0.2666 \\
\bottomrule
\end{tabular}
\end{table}

\paragraph{Complete objective.}
The target and regularization terms form the HumanML3D objective,
\begin{equation}
\begin{aligned}
 \mathcal L_{\mathrm{FD\text{-}TTO}}={}&
 \mathcal L_{\mathrm{point}}+\mathcal L_{\mathrm{edge}}
 +\mathcal L_{\mathrm{basis}}\\
 &+\mathcal L_{\mathrm{ground}}+0.1\mathcal L_{\mathrm{head}}
 +\mathcal L_{\mathrm{plan}}\\
 &+9\mathcal L_{\mathrm{root\text{-}acc}}
 +81\mathcal L_{\mathrm{rot\text{-}acc}}.
\end{aligned}
 \label{app:eq-fd-tto-objective}
\end{equation}
All validity sets follow the actual predicted duration, excluding padding. Updates without targets use the sampled continuation directly.

\subsubsection{Long-sequence generation on BABEL}
We measure position errors on the unexecuted motion in world coordinates. We decode the future latents $u$ together with the clean history and apply position--velocity interpolation. We then enforce the fixed bone lengths and the ground constraint to obtain joint positions $p(u)$. Let $M^p$ mark the supplied target coordinates $g^p$ for the six joints specified in Appendix~\ref{app:data-babel}. We use $\mathcal L_{\mathrm{BABEL}}=\mathcal L_{\mathrm{target}}(p(u),g^p,M^p)$, with unit weight on each supplied coordinate. Equal weighting lets every supplied coordinate guide refinement across the future window. Gradients pass through the decoder and the geometric operations to update the future latents. Keeping the history fixed preserves the committed motion.

\subsubsection{Human--scene interaction}
\label{app:impl-tto}
\paragraph{SAMP.}
SAMP optimizes the supplied pelvis trajectory while preserving the body geometry and contacts of the sampled continuation. Its losses act on the interpolated XYZ positions $\tilde p$. The control term is $\mathcal L_{\mathrm{target}}(\tilde p,g^p,\omega)$, with the mask in Eq.~\eqref{app:eq-fd-tto-weights} restricted to the supplied pelvis coordinates. We denote this term by $\mathcal L_{\mathrm{ctrl}}^{\mathrm{SAMP}}$. The predictor's auxiliary body targets condition the denoiser, while TTO uses the external pelvis trajectory and references derived from its own proposal.

\emph{Body geometry.}
Let $\ell_j$ be the bone length measured from the initial observed motion and let $\tilde p^{\mathrm{init}}$ be the sampled proposal before optimization. Define $\delta p_{s,j}=\tilde p_{s,j}-\tilde p_{s,0}$ and $\delta p^{\mathrm{init}}_{s,j}=\tilde p^{\mathrm{init}}_{s,j}-\tilde p^{\mathrm{init}}_{s,0}$. Using the near/future averaging operator in Eq.~\eqref{app:eq-fd-tto-balance}, we penalize bone-length changes, ground penetration, and pose changes,
\begin{equation}
\begin{aligned}
 \mathcal L_{\mathrm{bone}}&=\mathcal B_{\mathcal A}\!\left(
 \frac1{21}\sum_{j>0}
 [\|\tilde p_{s,j}-\tilde p_{s,\pi(j)}\|_2-\ell_j]^2\right),\\
 \mathcal L_{\mathrm{floor}}&=\mathcal B_{\mathcal A}\!\left(
 \frac1{22}\sum_j[-0.005-\tilde p_{s,j,Y}]_+^2\right),\\
 \mathcal L_{\mathrm{pose}}&=\mathcal B_{\mathcal A}\!\left(
 \frac1{66}\sum_j\|\delta p_{s,j}-\delta p^{\mathrm{init}}_{s,j}\|_2^2\right).
\end{aligned}
 \label{app:eq-samp-tto-geometry}
\end{equation}
The floor tolerance is 5\,mm. SAMP evaluates these regularizers over the allocated 60-frame proposal $\mathcal A$, with half their weight on the next three executed frames and half on the later future. Target masks restrict the control terms to the supplied trajectory.

\emph{Trajectory and contact continuity.}
For $s>t$, the reference displacement is $v_s^g=g^p_{s,0}-g^p_{s-1,0}$. At the first future frame $t$, we use $v_t^g=g^p_{t+1,0}-g^p_{t,0}$. Let $\nu_s$ mark the pairs with valid pelvis targets, with $\nu_t=\nu_{t+1}$. The last executed pose supplies $\tilde p_{t-1,j}$ for differences across the boundary. For the two foot joints $\mathcal J_f=\{10,11\}$, a fixed mask $\zeta_{s,j}$ identifies planted intervals in the initial proposal. Both endpoint heights must be below 0.05\,m and the horizontal displacement below 0.025\,m per frame. We use
\begin{equation}
\begin{aligned}
 \mathcal L_{\mathrm{root\text{-}vel}}&=\mathcal B_{\mathcal A}\!\left(
 \frac{\nu_s}{3}
 \|\tilde p_{s,0}-\tilde p_{s-1,0}-v_s^g\|_2^2\right),\\
 \mathcal L_{\mathrm{slide}}&=\mathcal B_{\mathcal A}\!\left(
 \frac12\sum_{j\in\mathcal J_f}\zeta_{s,j}
 \|\Pi_{XZ}(\tilde p_{s,j}-\tilde p_{s-1,j})\|_2^2\right).
\end{aligned}
 \label{app:eq-samp-tto-continuity}
\end{equation}
The contact masks and pose references stay fixed to the sampled proposal throughout the solve.

\emph{Complete objective.}
The SAMP objective combines pelvis matching with these body and contact terms,
\begin{equation}
\begin{aligned}
 \mathcal L_{\mathrm{SAMP}}={}&\mathcal L_{\mathrm{ctrl}}^{\mathrm{SAMP}}
 +10\mathcal L_{\mathrm{bone}}+50\mathcal L_{\mathrm{floor}}\\
 &+40\mathcal L_{\mathrm{slide}}
 +30\mathcal L_{\mathrm{root\text{-}vel}}
 +\mathcal L_{\mathrm{pose}}.
\end{aligned}
 \label{app:eq-samp-tto-objective}
\end{equation}

\paragraph{LINGO and TRUMANS.}
For LINGO and TRUMANS, we combine target matching on articulated joints with a penalty on changes to the sampled latents. LINGO additionally preserves the sampled pelvis trajectory, while TRUMANS penalizes scene penetration during the next execution interval. These terms let spatial optimization adjust the interaction while remaining close to the generated motion prior.

We evaluate controls on the FK joints in Eq.~\eqref{app:eq-fd-tto-fk}. LINGO uses neutral SMPL-X~\cite{pavlakos2019smplx} rest offsets, and TRUMANS uses male SMPL-X offsets. Both use zero shape parameters and the body configuration used for rendering. The decoded rotations determine articulation, while the interpolated pelvis position supplies the root trajectory.

\emph{Control losses.}
For valid future frames, let $\hat p^{\mathrm{ctrl}}$ be the world-space FK joint positions and $\hat v^{\mathrm{ctrl}}_{t,j}=\hat p^{\mathrm{ctrl}}_{t,j}-\hat p^{\mathrm{ctrl}}_{t-1,j}$ the corresponding displacements. At the future boundary, the previous position comes from the last executed pose. With position and displacement targets $g^p$ and $g^v$ and their binary masks $M^p$ and $M^v$, the losses are
\begin{equation}
\begin{aligned}
 \mathcal L_p &= \mathcal L_{\mathrm{target}}(\hat p^{\mathrm{ctrl}},g^p,M^p),\\
 \mathcal L_v &= \mathcal L_{\mathrm{target}}(\hat v^{\mathrm{ctrl}},g^v,M^v).
\end{aligned}
 \label{app:eq-target-loss}
\end{equation}
We restrict both masks to the valid future frames $\mathcal V$ in this reduction.
For rotation and heading controls, let $\mathcal R$ and $\mathcal H$ contain the specified joint rotations and heading times. Rotation targets $R^\star_{t,j}$ and predictions $\hat R_{t,j}$ are $3\times3$ matrices. Heading targets $h_t^\star$ and predictions $\hat h_t$ are unit horizontal directions. Their losses are
\begin{equation}
\begin{aligned}
 \mathcal L_R&=\frac{\sum_{(t,j)\in\mathcal R}
 \|\hat R_{t,j}-R^\star_{t,j}\|_F^2}
 {9\max\{1,|\mathcal R|\}},\\
 \mathcal L_{\mathrm{heading}}&=
 \frac{\sum_{t\in\mathcal H}\|\hat h_t-h_t^\star\|_2^2}
 {\max\{1,|\mathcal H|\}}.
\end{aligned}
\label{app:eq-rotation-heading-loss}
\end{equation}
Each term contributes zero when its target set is empty. Displacement and heading residuals use world coordinates. Root rotations also use world coordinates, while body rotations use their parent-joint frames.

\emph{Motion proximity.}
We limit changes from the sampled motion through latent proximity. Let $z_i^{\mathrm{init}}$ be the newly denoised future before optimization. The proximity loss is
\begin{equation}
 \mathcal L_{\mathrm{prox}}=
 \frac{1}{64(T-a)}\sum_{i=a}^{T-1}
 \|z_i-z_i^{\mathrm{init}}\|_2^2.
 \label{app:eq-latent-proximity}
\end{equation}
For the 2-second future, $T=a+20$, so the normalization covers all 20 allocated future tokens. frame validity masks restrict decoded losses to valid motion.

LINGO additionally limits changes to the pelvis trajectory. Let $\tilde p^{\mathrm{init}}_{t,0}$ and $\tilde p_{t,0}$ be the sampled and optimized pelvis positions after position--velocity interpolation. Both start from the same executed boundary under the same spatial transform. The root-proximity loss averages their 3-axis squared distance,
\begin{equation}
 \mathcal L_{\mathrm{root}}=
 \frac{1}{3|\mathcal V|}\sum_{t\in\mathcal V}
 \|\tilde p_{t,0}-\tilde p^{\mathrm{init}}_{t,0}\|_2^2.
 \label{app:eq-root-proximity}
\end{equation}

\emph{Scene clearance.}
TRUMANS uses a signed-distance field to penalize body penetration into the supplied scene. We construct the field from its occupancy grid and query it in world coordinates using trilinear interpolation with border padding. Positive values indicate free space. The scene registry also supplies floor and boundary geometry. An occupied box contributes the minimum signed distance to its axis-aligned faces in grid coordinates, and a floor at height $h$ contributes clearance $p_Y-h$. The minimum of these distances and the grid field defines $d_{\mathrm{scene}}$.

We evaluate clearance along the body and between consecutive poses. The body samples cover the pelvis, hips, knees, ankles, three spine joints, neck, and head. We place eight equispaced samples on each of their 12 parent--child segments. Four temporal samples at fractions $1/4$, $1/2$, $3/4$, and $1$ sweep each point from its preceding position to its current position, giving 384 samples per frame. The first sweep begins at the last executed body position. The pelvis is its own parent, and its coincident samples retain their multiplicity.

The clearance radii are 0.12\,m at the pelvis, 0.08\,m at the hips and neck, 0.10\,m at the spine joints and head, and 0.065\,m at the knees. Radii are interpolated along each segment except for the knee--ankle segments, which use zero-radius centerline samples. For sample $s_{t,q}$ with radius $r_q$, the squared violation is
\begin{equation}
 a_{t,q}=\big[r_q-d_{\mathrm{scene}}(s_{t,q})
                 -\varepsilon_{\mathrm{vox}}\big]_+^2,
 \label{app:eq-scene-clearance}
\end{equation}
Here $[x]_+=\max(x,0)$, and $\varepsilon_{\mathrm{vox}}$ is the largest voxel side length. We average the eight largest violations at each frame to obtain $\ell_t$. Coincident samples keep their original multiplicity in this reduction.

The scene loss concentrates on the valid frames of the next commitment,
\begin{equation}
 \mathcal L_{\mathrm{scene}}=
 \max_{t\in\mathcal V_{\mathrm{exec}}}\ell_t,
 \label{app:eq-scene-reduction}
\end{equation}
where $\mathcal V_{\mathrm{exec}}$ is the execution interval. Successive updates revisit the retained future as this interval advances, allowing later parts of the approach to be adjusted before execution.

\emph{Complete objective.}
The scene-interaction objective combines the feature controls with proximity and clearance terms,
\begin{equation}
\begin{aligned}
 \mathcal L_{\mathrm{FD\text{-}TTO}}^{\mathrm{scene}}={}&10\mathcal L_p
 +600\mathcal L_v+20\mathcal L_R\\
 &+0.1\mathcal L_{\mathrm{heading}}
 +0.01\mathcal L_{\mathrm{prox}}
 +\lambda_s\mathcal L_{\mathrm{scene}}\\
 &+\lambda_p\mathcal L_{\mathrm{root}}.
\end{aligned}
\label{app:eq-refinement-objective}
\end{equation}
LINGO uses $(\lambda_s,\lambda_p)=(0,100)$, and TRUMANS uses $(500,0)$. The control terms act at their supplied times throughout the future. The clearance term focuses on the motion about to be executed.

\subsubsection{Optimization}
Algorithm~\ref{alg:df-tto} refines the denoised future latents before motion is committed. For clarity, the pseudocode abstracts the solver-specific optimization details into a gradient update. In practice, we minimize each objective over the denoised future latents. HumanML3D uses projected AdamW, while BABEL and SAMP use unconstrained AdamW. These solvers return the lowest-objective iterate, including initialization. LINGO and TRUMANS instead use Adam~\cite{kingma2015adam} and return the final iterate. Table~\ref{app:tab-solvers} distinguishes their step counts, learning rates, and control geometry. Table~\ref{app:tab-refinement-configs} gives the LINGO/TRUMANS proximity and clearance settings.
\begin{table}[t]
\centering
\caption{\textbf{Future-driven control TTO solvers.} FK denotes articulated joints reconstructed from rotations. XYZ denotes positions after enforcing fixed bone lengths and the ground constraint. Fused XYZ denotes the decoded position channels after position--velocity interpolation. Best includes initialization. Paired step counts give the initial and later solves. Only the HumanML3D solver projects latents. LR gives the learning rate and its schedule.}
\label{app:tab-solvers}
\scriptsize
\renewcommand{\arraystretch}{1.15}
\setlength{\tabcolsep}{1.5pt}
\begin{tabular}{llccccc}
\toprule
\textbf{Profile} & \textbf{Optimizer} & \textbf{Latent bound} & \textbf{Return} & \textbf{Geometry} & \textbf{Steps} & \textbf{LR} \\
\midrule
HumanML3D & \tablelines{Projected\\AdamW~\cite{loshchilov2019adamw}} & \tablelines{$0.5\|z_i^{\mathrm{init}}\|_2$\\ball} & Best & FK & 4 / 12 & \tablelines{0.12\\cosine} \\
\midrule
BABEL & AdamW~\cite{loshchilov2019adamw} & None & Best & XYZ & 4 / 6 & \tablelines{0.06\\constant} \\
\midrule
SAMP & AdamW~\cite{loshchilov2019adamw} & None & Best & Fused XYZ & 8 & \tablelines{0.08\\cosine} \\
\midrule
LINGO & Adam~\cite{kingma2015adam} & None & Final & FK & 16 & \tablelines{0.025\\constant} \\
\midrule
TRUMANS & Adam~\cite{kingma2015adam} & None & Final & FK & 16 & \tablelines{0.025\\constant} \\
\bottomrule
\end{tabular}
\end{table}

\begin{table}[!t]
\centering
\caption{\textbf{LINGO and TRUMANS TTO proximity and clearance settings for Eq.~\eqref{app:eq-refinement-objective}.} Sweeps counts spatial and temporal clearance samples per frame. A dash denotes an inactive clearance term. Sampling gains and execution intervals are given in Table~\ref{app:tab-scene-operating}.}
\label{app:tab-refinement-configs}
\scriptsize
\renewcommand{\arraystretch}{1.15}
\setlength{\tabcolsep}{3pt}
\begin{tabular}{llccc}
\toprule
\textbf{Dataset} & \textbf{Scene reduction} & \textbf{$\lambda_s$} & \textbf{$\lambda_p$} & \textbf{Sweeps} \\
\midrule
LINGO & -- & 0 & 100 & -- \\
TRUMANS & Max, next 6 frames & 500 & 0 & 384 \\
\bottomrule
\end{tabular}
\end{table}

\paragraph{HumanML3D initialization.}
We first take the newly denoised future as an initialization candidate. When a retained prediction is available, we construct a second candidate by jointly re-encoding its unexecuted motion with the current history under placement $Q_a,b_a$. For the commitment of $\beta=3$ frames, the retained span contains $60-\beta$ frames. Its posterior means fill the first $N_{\mathrm{carry}}=20-\beta/3$ future tokens, and the newly denoised future supplies the remaining $\beta/3$ tokens.

We decode both candidates in the same coordinate system and evaluate the HumanML3D objective on valid future geometry. The lower-objective candidate becomes $z^{\mathrm{init}}$.

\paragraph{HumanML3D optimization.}
We optimize with projected AdamW. The optimizer uses $(0.5,0.9)$ moments together with numerical offset $10^{-8}$ and weight decay $10^{-6}$. Initialization uses $K=4$ gradient steps. Later updates with pending targets use $K=12$. The learning rate follows
\begin{equation}
 \eta_k=\frac{0.12}{2}\bigl(1+\cos(\pi k/K)\bigr),
 \qquad k=0,\ldots,K-1.
 \label{app:eq-fd-tto-lr}
\end{equation}
After each step, we project token $i$ onto $\|z_i-z_i^{\mathrm{init}}\|_2\leq0.5\|z_i^{\mathrm{init}}\|_2$. The solver returns the lowest-objective iterate, including the initialization.

\paragraph{BABEL optimization.}
We initialize AdamW from the denoised future and optimize its valid latents. We keep the candidate with the lowest control loss among the initialization and the subsequent iterates. This preserves the most accurate target fit found during the update. Table~\ref{app:tab-solvers} gives the step counts and learning rate.

\paragraph{SAMP optimization.}
SAMP initializes from the denoised future produced by its retained-future sampler. AdamW takes eight steps with peak learning rate 0.08 and cosine decay, using $(0.5,0.9)$ moments, weight decay $10^{-6}$, and numerical offset $10^{-8}$. The learning rate at step $k$ is $(0.08/2)[1+\cos(\pi k/8)]$, for $k=0,\ldots,7$. We return the lowest-objective iterate, including initialization, without latent projection. The fixed pose references and contact masks come from this initialization. The next three frames are executed after optimization.

\paragraph{LINGO and TRUMANS optimization.}
We initialize LINGO and TRUMANS optimization directly from the denoised future. Adam takes 16 steps at learning rate 0.025 and returns the final iterate. Its moment coefficients are $(0.9,0.999)$, and its numerical offset is $10^{-8}$. The latent-proximity term limits deviation from the initialization with weight 0.01. These scene solves use no latent projection.

\subsubsection{Runtime implementation}
The context caches and compiled kernels below accelerate the HumanML3D solver's 4-step initial solve and 12-step solves at later updates with pending targets. SAMP separately captures its 8-step solver. These accelerations preserve each task's objective, optimization settings, and execution interval.

\paragraph{Denoiser context caching.}
We prepare the historical and spatial-control embeddings once per update and cache their cross-attention keys and values across the five denoising rounds. The sampled historical noise is reused during these rounds. Diffusion-time embeddings are prepared separately for the required noise levels. The conditioning caches are rebuilt after each execution update, while text embeddings remain cached until the instruction changes. DDIM coefficients stay on the GPU, and the pointwise DDIM update is compiled.

\paragraph{VAE context caching.}
The causal decoder's historical queries cannot read future latents, so their activations are independent of the optimization variables. We process the 30 historical frame queries once per solve and cache their self-attention keys and values at every decoder layer together with the projected historical latents. Each gradient step then evaluates only the 60 future frame queries using the original masks and positional indices. The cache is refreshed from the actual history and its new spatial placement at the next update.

\paragraph{Compiled optimization.}
We compile the future decoder together with world placement and the geometric objective. The compiled computation includes FK and position--velocity interpolation. Interpolation uses a precomputed lower-triangular matrix multiplication over the 60 future frames to implement Eq.~\eqref{app:eq-fusion}. During optimization, the output projection computes only the position, displacement, and rotation channels required by the losses. Gradients propagate through this computation to the future latents. The native full-feature decoder is used for the final execution output.

\paragraph{CUDA graph execution.}
Separate CUDA graphs capture the complete 4-step and 12-step solves. Each graph includes initialization comparison and projected AdamW updates, retaining the lowest-objective iterate. We allocate static GPU buffers for the candidate initializations and control inputs before capture. Geometric references and optimizer states also use fixed GPU storage. Each invocation copies the current inputs into these buffers and resets the optimizer moments before replaying the graph. This avoids per-step Python dispatch and host transfers. The denoiser and the native execution decoder also use captured forward graphs.

\paragraph{SAMP optimization graph.}
SAMP captures its complete 8-step AdamW solve in a separate CUDA graph. Each invocation loads the denoised future and current pelvis targets, resets the optimizer moments, and retains the best iterate. The graph includes VAE decoding, world placement, position--velocity interpolation, and all terms in Eq.~\eqref{app:eq-samp-tto-objective}. Its scalar learning-rate schedule is fixed during capture, while the motion and control inputs are refreshed at every update.

\paragraph{Numerical precision.}
During HumanML3D TTO, neural-network tensors and optimizer states use FP32 while geometric reductions use FP64. TensorFloat32 matrix multiplication is enabled for this solve. Its diffusion sampling and final execution decode use full FP32 matrix multiplication. BABEL and SAMP keep network and optimizer computation in FP32 with TensorFloat32 disabled. SAMP retains FP64 world-space geometry calculations.

%% file: sec/E_comparison.tex
\section{Comparison Methods}
\label{app:comparisons}

We compare FMS with methods for motion reconstruction, text-driven generation, spatial control, and human interaction. For generation, we use the authors' official releases to reproduce the models and their native inference procedures. Training on the task data uses each method's released training components and objective.

For fair comparison, the comparison methods we train also use held-out validation data for hyperparameter search and checkpoint selection. For methods with officially released checkpoints, we use the authors' selected settings. Each task uses a shared test protocol.

\input{sec/E_comparison/1_motion_reconstruction}\input{sec/E_comparison/2_text_and_spatial_control}\input{sec/E_comparison/3_human_scene_interaction}\input{sec/E_comparison/4_human_human_interaction}

%% file: sec/E_comparison/1_motion_reconstruction.tex
\subsection{Motion Reconstruction}
\label{app:comparison-codecs}

We compare our VAE with three representative state-of-the-art methods to evaluate how different latent representations preserve motion detail. SALAD~\cite{hong2025salad} uses skeleton-aware continuous latents, MoStreamer~\cite{xiao2025motionstreamer} uses causal temporal compression for streaming generation, and MoMask~\cite{guo2024momask} uses residual vector quantization to obtain discrete motion tokens.

\paragraph{SALAD.}
SALAD~\cite{hong2025salad}\footnote{\raggedright\url{https://github.com/seokhyeonhong/salad}.} is evaluated with a noncausal Global-268 VAE variant using its skeleton-aware latent factorization. We train this Global-268 variant with a dataset-specific implementation on 90-frame windows at 30\,fps, with batch size 256 and AdamW~\cite{loshchilov2019adamw} at a peak learning rate of $2\times10^{-4}$. The 6,000-epoch schedule uses 2,000 warm-up updates and multiplies the learning rate by 0.05 at epochs 3,000 and 5,000. Validation MPJPE selects the checkpoint. Each latent token represents three motion frames through seven 32-dimensional skeleton units. Reconstruction decodes the posterior mean.

\paragraph{MoStreamer temporal autoencoder.}
We use MoStreamer's causal temporal autoencoder~\cite{xiao2025motionstreamer}\footnote{\raggedright\url{https://github.com/zju3dv/MotionStreamer}.} and its official reconstruction procedure, using posterior-mean encoding. The HumanML3D checkpoint encodes native 272-dimensional features at 30\,fps, producing one 16-dimensional latent token per four motion frames.

\paragraph{MoMask.}
We use the HumanML3D residual vector-quantized VAE of MoMask~\cite{guo2024momask}\footnote{\raggedright\url{https://github.com/EricGuo5513/momask-codes}.} with its official encoder and decoder. Its native input comprises 263-dimensional features at 20\,fps. Every four motion frames produce six deterministically assigned residual code indices. Their embeddings are summed into the 512-dimensional latent expected by the decoder.

\begin{samepage}

%% file: sec/E_comparison/2_text_and_spatial_control.tex
\subsection{Text and Spatial Control}
\label{app:comparison-text}
\label{app:comparison-control}

\paragraph{MoStreamer.}
We use the HumanML3D text-to-motion checkpoint of MoStreamer~\cite{xiao2025motionstreamer}\footnote{\raggedright\url{https://github.com/zju3dv/MotionStreamer}.} together with its causal temporal autoencoder. Following the official input preparation, we convert the observed prefix to native 272-dimensional features and encode it with the temporal autoencoder. Text conditions use the Sentence-T5-XXL~\cite{ni2022sentencet5} encoder. The official sampler uses 50 diffusion steps, classifier-free guidance~\cite{ho2021classifierfree} 4.0, and temperature 1.0. Each latent token decodes to four frames at 30\,fps.

\end{samepage}

\paragraph{ACMDM~\cite{meng2025absolute}.}
We use ACMDM's absolute-coordinate motion generator, causal temporal autoencoder, and official flow-matching implementation\footnote{\raggedright\url{https://github.com/neu-3dvi/ACMDM}.}. Following the official input representation, motion and spatial targets use absolute 22-joint XYZ coordinates at 20\,fps with the normalization statistics. The observed prefix is encoded by the paired autoencoder, while supplied controls retain their corresponding native joint and frame indices. Text conditions use CLIP~\cite{radford2021clip} ViT-B/32. Spatially controlled streaming uses the prefix-conditioned autoregressive implementation and the Euler ODE solver. In Table~\ref{app:tab-babel-text-only}, we use ACMDM's released text-to-motion checkpoint and official sampler.

\paragraph{CMDM~\cite{yu2026causal}.}
We use CMDM's HumanML3D causal VAE and EMA generator checkpoint\footnote{\raggedright\url{https://github.com/lycorp-jp/CMDM}.}. Following the official conditioning procedure, the observed prefix is converted to normalized 263-dimensional features at 20\,fps and encoded by the causal VAE. Its latent tokens enter the sampler as fixed prefix conditions, together with the text embedding from the encoder. Inference follows the progressive sampling procedure and token-wise noise schedule.

In Table~\ref{app:tab-babel-text-only}, we report results for CMDM trained on the revised BABEL descriptions using its official training method. We initialize from the HumanML3D checkpoint, as in FMS. We train for 10,000 updates and use the 3,000-update EMA weights with the lowest validation loss.

\paragraph{ActionPlan~\cite{nazarenus2026actionplan}.}
We follow the official inference procedure using the released checkpoint and code\footnote{\raggedright\url{https://github.com/Coral79/ActionPlan-Code}.}.

\paragraph{FloodDiffusion 2~\cite{cai2026flooddiffusion2}.}
We use the official FloodDiffusion 2 implementation\footnote{\raggedright\url{https://github.com/AlayaLab/FloodDiffusion2}.}. Text-driven generation uses the HumanML3D checkpoint trained for 60,000 updates, with EMA weights and native 263-dimensional features at 20\,fps. Following its official streaming interface, normalized observed frames initialize the history buffer, and each update receives the active instruction. For XZ navigation, we use a separate path-conditioned checkpoint trained on HumanML3D for 55,000 updates. Following the root-motion conversion, the supplied route and heading are expressed as local horizontal displacements and heading increments at native frame times. Both settings use the same Diffusion Forcing sampler.

\paragraph{BiBo~\cite{jian2026bibo}.}
We use the released CACLDM checkpoint and follow the official inference procedure and parameter settings.

\paragraph{DartControl~\cite{zhao2025dartcontrol}.}
We use DartControl's HumanML3D generator and paired SMPL-H~\cite{romero2017embodied} motion VAE at 20\,fps\footnote{\raggedright\url{https://github.com/zkf1997/DART}.}. Following the official input preparation, the observed prefix initializes the motion primitive, and text is encoded with the CLIP encoder~\cite{radford2021clip}. Supplied root and joint positions enter the native masked goal objective at their corresponding frame indices. XZ navigation uses the planar pelvis objective. Following the optimizer, control runs use 300 Adam~\cite{kingma2015adam} updates, an initial learning rate of 0.01, linear annealing, unit-normalized gradients, and the masked Huber loss. Each primitive conditions on two history frames and predicts eight new frames.

\paragraph{ARDY~\cite{zhao2026ardy}.}
We use ARDY's Core-RP-20FPS-Horizon40 checkpoint\footnote{\raggedright\url{https://github.com/nv-tlabs/ardy}.}. Following the official skeleton definition, we directly map Core27 positions to the 22-joint SMPL position representation~\cite{loper2015smpl} by selecting and reordering the corresponding body joints. Discarding the five additional joints leaves the 22 evaluated joint positions unchanged. These positions provide compatible inputs to the Pos10TMR~\cite{petrovich2023tmr} without requiring SMPL rotation parameters. For conditioning, the condition builder maps observed positions and timed targets to the corresponding Core27 feature channels and joint/frame masks. XZ goals populate the root's horizontal position channels, while full-body keyframes provide joint XYZ positions. Inference uses ten diffusion levels, guidance weights $(2,2)$, and a history crop of 160 native frames.

In Table~\ref{app:tab-extra-baselines}, we report results for the released ARDY denoiser fine-tuned on HumanML3D in its native motion representation with a fixed autoencoder. We evaluate checkpoints every 2,000 updates on 512 held-out HumanML3D motions. We train for 6,000 updates and use the final checkpoint with the lowest validation FID.

\paragraph{ACanvas~\cite{ling2026animatecanvas}.}
We use the ACanvas checkpoint and motion-canvas inference implementation for HumanML3D and BABEL. Following the official canvas construction, observed motion occupies position and rotation channels, while supplied spatial targets populate the requested joint-position entries. Condition masks specify their joints and native frame times. The active instruction supplies the text condition. Following the sampling configuration, the flow-matching model uses 50 Euler steps and text guidance 5.0.

We use the released ACanvas trainer with its motion canvas and the revised BABEL descriptions. We train for 6,000 updates and use the 5,000-update weights with the lowest validation loss. Table~\ref{app:tab-babel-additional} reports the results.

\paragraph{MDM~\cite{tevet2023human}.}
We use MDM's 512-dimensional transformer-encoder checkpoint trained for 50-step sampling\footnote{\raggedright\url{https://github.com/GuyTevet/motion-diffusion-model}.}. Following the official motion-inpainting format, observed prefix features are normalized with the HumanML3D statistics and marked in the frame mask. These frames remain fixed during denoising. The official text-conditioned sampler uses classifier-free guidance 2.5 and produces native 263-dimensional motion at 20\,fps.

\paragraph{GMD~\cite{karunratanakul2023guided}.}
We use the GMD checkpoint and official guided-diffusion sampler\footnote{\raggedright\url{https://github.com/korrawe/guided-motion-diffusion}.}. Following the official key-location conditioning format, supplied pelvis XZ targets are transformed into the generation frame and inserted at their native frame indices with spatial and temporal masks. Dense controls fill the root trajectory, while sparse controls activate the requested waypoint times. The control configuration uses MSE guidance with classifier scale 100, text guidance 2.5, conditioning until step 20, and imputation until step 1.

\paragraph{OmniControl~\cite{xie2024omnicontrol}.}
We use OmniControl's HumanML3D checkpoint and official spatial-guidance sampler\footnote{\raggedright\url{https://github.com/neu-3dvi/OmniControl}.}. Following the official hint construction, supplied joint XYZ coordinates are transformed into the generation frame, normalized with the spatial statistics, and packed into 66-dimensional position hints. Joint and frame masks identify root, trajectory, sparse-joint, or full-pose requests. The observed prefix enters the motion-inpainting interface.

\paragraph{MaskControl~\cite{pinyoanuntapong2025maskcontrol}.}
We use MaskControl's HumanML3D control transformer, residual transformer, and RVQ-VAE\footnote{\raggedright\url{https://openaccess.thecvf.com/content/ICCV2025/html/Pinyoanuntapong_MaskControl_Spatio-Temporal_Control_for_Masked_Motion_Synthesis_ICCV_2025_paper.html}.}. Text-conditioned continuation follows the official token-editing interface, fixing encoded prefix tokens and using residual guidance 2. Spatial control follows the control-network interface. Observed prefix positions and supplied targets fill a joint-position tensor, with a binary joint/frame mask identifying known entries. Sampling uses ten masked rounds, text guidance 4, residual guidance 5, temperature 1, and top-$k$ ratio 0.9. The optimizer performs 100 logit/embedding updates at each guided round and 600 final updates, all at learning rate 0.06.

\paragraph{Kimodo~\cite{rempe2026kimodo}.}
We use Kimodo's SMPL-X checkpoint trained on Rigplay and its official inference interface\footnote{\raggedright\url{https://github.com/nv-tlabs/kimodo}.}. Following its official constraint builders, observed poses supply joint positions and rotations, future joint requests supply position constraints, and XZ navigation uses root-plane constraints. Target times are expressed as native 30-fps frame indices, and the motion representation constructs normalized conditions and masks. Sampling uses guidance weights $(2,2)$, and native postprocessing. Root-XZ control applies the trajectory correction after sampling.

In Table~\ref{app:tab-extra-baselines}, we report results for the released Kimodo denoiser fine-tuned on HumanML3D in its native SMPL-X representation. We train for 6,000 updates and use the 2,000-update checkpoint with the lowest FID on the same validation split as for ARDY.

%% file: sec/E_comparison/3_human_scene_interaction.tex
\subsection{Human--Scene Interaction}
\label{app:comparison-hsi}

\paragraph{SAMP~\cite{hassan2021samp}.}
We use SAMP's scene-aware model and official inference implementation\footnote{\raggedright\url{https://samp.is.tue.mpg.de}.}. Following the official input preparation, we supply the observed body state, scene geometry, and interaction goal through the conditioning interfaces.

\paragraph{HGHOI~\cite{pi2023hierarchical}.}
We use HGHOI's hierarchical generator and all six associated checkpoints\footnote{\raggedright\url{https://openaccess.thecvf.com/content/ICCV2023/html/Pi_Hierarchical_Generation_of_Human-Object_Interactions_with_Diffusion_Probabilistic_Models_ICCV_2023_paper.html}.}. The five inference stages generate goals, milestones, trajectories, key poses, and motion, with an additional VQ-VAE supplying the goal representation. Following the official observation processing, we supply the observed human state, target geometry and placement, and categorical interaction goal. Each stage retains its sampler and normalization statistics.

\paragraph{DIMOS~\cite{zhao2023synthesizing}.}
We use DIMOS's locomotion and interaction motion-primitive models\footnote{\raggedright\url{https://github.com/zkf1997/DIMOS}.}. Following its official observation and goal preparation, we supply scene geometry, the observed initial body state, and the interaction goal to the primitive generator.

\paragraph{TeSMo~\cite{yi2024tesmo}.}
We use TeSMo's full scene-interaction checkpoint and official inference implementation\footnote{\raggedright\url{https://github.com/nv-tlabs/tesmo}.}. Following the official observation processing, scene geometry is encoded through the basis-point-set interface~\cite{prokudin2019bps} and supplied with text, the observed body state, and the interaction goal. Sampling retains the pretrained geometry branch and uses text guidance 2.5 at the native 20\,fps.

In Table~\ref{app:tab-samp-annotations}, we report TeSMo trained on the enhanced SAMP descriptions and their paired motions with its official training method. We train for 6,000 updates and use the 5,000-update weights with the lowest validation loss.

\paragraph{DIP~\cite{gong2026diffusion}.}
We use DIP's motion prior and ControlNet~\cite{zhang2023controlnet} checkpoint with its official inference implementation\footnote{\raggedright\url{https://doi.org/10.1609/aaai.v40i6.42422}.}. Following the official observation and goal preparation, we supply the categorical action, scene geometry, interaction goal, and observed body state. Sampling and motion blending follow the 1,000-step DDPM and spatial-guidance implementation.

\paragraph{LINGO~\cite{jiang2024lingo}.}
We use LINGO's 16-frame, two-occupancy checkpoint and official sampler\footnote{\raggedright\href{https://github.com/mileret/lingo-release}{LINGO code}.}. The model has eight layers, width 512, 16 attention heads, and an 84-dimensional joint-position input and output. Text uses normalized CLIP ViT-L/14 features~\cite{radford2021clip}. Following the official observation processing, we supply the observed joint positions and two scene-occupancy regions. The original annotation supplies the pelvis endpoint and hand-interaction target through the goal interface. Following the inference configuration, each 16-frame window at 10\,fps conditions on two frames and predicts 14 new frames using 100-step DDPM.

\paragraph{TRUMANS~\cite{jiang2024trumans}.}
We use TRUMANS's interaction checkpoint and official sampler\footnote{\raggedright\url{https://jnnan.github.io/trumans}.}. We retain the original ten-class action schedule and follow the official condition processing, which ensures faithful reproduction. The sampler receives scene occupancy and observed motion. At each prediction-window endpoint, it receives the pelvis XZ goal sampled from the supplied route. Sampling uses 100 DDPM steps and generates 14 frames at 10\,fps from two observed frames.

In Table~\ref{app:tab-trumans-retrained}, we report two TRUMANS variants trained from scratch on the repaired motions. Both variants follow the official training method and use the original ten-class action labels. The text-conditioned variant appends the Sentence-T5 caption embedding used by FMS as a single Transformer input token. We train both variants for 600 epochs and use the checkpoints with the lowest validation loss (epoch 330 for the action-label variant and epoch 350 for the text-conditioned variant).

\paragraph{ReMoGen~\cite{ye2026remogen}.}
We use ReMoGen's official HSI implementation\footnote{\raggedright\url{https://github.com/4DVLab/ReMoGen}.} with dataset-specific models.

\textbf{\emph{(1) SAMP.}} We use the official HSI training script with the enhanced SAMP descriptions and paired motions (Table~\ref{app:tab-samp-annotations}). Training uses 65,000 updates, batch size 1,024, peak learning rate $10^{-4}$, exponential moving-average coefficient 0.999, and FP32 computation. Following the official observation and goal preparation, we supply text, observed body motion, two scene-occupancy regions, and pelvis XYZ goals sampled from the supplied trajectory at each primitive's endpoint. Inference follows the sampler with 10-step DDPM, guidance 5.0, two history frames at 10\,fps, and 8-frame future primitives. Native initialization uses states at 0.7 and 0.8 seconds with forward displacements ending at 0.9 seconds. The overlapping 0.9-second prediction is replaced by the observed prefix before the continuation is appended. Subsequent history updates use the last two generated states of each primitive.

\textbf{\emph{(2) LINGO.}} We train on LINGO using ReMoGen's official HSI model implementation. Training uses batch size 256, learning rate $2\times10^{-4}$, and a 1,000-epoch schedule with 50 updates per epoch. Following the official scene-observation interface, we supply the observed motion prefix and two occupancy grids, together with text and the supplied sparse spatial targets. Spatial conditions retain their joint/time masks in the prediction window. Validation selects the epoch-500 checkpoint, trained for 25,000 updates, along with 10-step DDIM and guidance 7.5. Spatial refinement takes 16 future-latent updates through the frozen VAE and forward-kinematic joints, with step size 0.025 and latent proximity weight 0.01. The refinement objective adds the root-rotation penalty in Eq.~\eqref{app:eq-root-rotation-smoothness} with weight 2.

Let $R_{t,n}$ be the decoded root rotation matrix at future frame $t$ in sequence $n$, and let $R_{0,n}$ be the last observed or executed root rotation in the same window coordinate system. For each sequence, we take the maximum squared rotation change over its valid future frames $\mathcal V_n$ and average over the $B$ sequences with active targets.
\begin{equation}
 \mathcal L_{\mathrm{rot\text{-}smooth}}
 =\frac{1}{B}\sum_{n=1}^{B}\max_{t\in\mathcal V_n}
 \frac{\|R_{t,n}-R_{t-1,n}\|_F^2}{9}.
 \label{app:eq-root-rotation-smoothness}
\end{equation}

\textbf{\emph{(3) TRUMANS.}} We train on TRUMANS using ReMoGen's official HSI model implementation. Training uses batch size 256, learning rate $2\times10^{-4}$, and a 1,000-epoch schedule with 20 updates per epoch. Following the official scene-observation interface, we supply the observed motion prefix, two occupancy grids, text, and the sparse spatial targets with their joint/time masks. Validation selects the epoch-500 checkpoint, trained for 10,000 updates, along with 10-step DDIM and guidance 2.5. Future-latent refinement uses 16 iterations with step size 0.025 and latent proximity weight 0.01. TRUMANS additionally uses body--scene weight 1,000 for clearance from occupied geometry. The objective evaluates body joints and parent-bone midpoints with four temporal substeps, giving 64 swept samples per frame. It averages the eight largest squared clearance violations within each frame, then averages over valid future frames, as defined in Eq.~\eqref{app:eq-scene-clearance}.

\paragraph{HOSIG~\cite{yao2026hosig}.}
We use HOSIG's TRUMANS checkpoint and official guided sampler\footnote{\raggedright\url{https://github.com/yw0208/HOSIG}.}. Following its inference configuration, sampling uses 1,000 diffusion steps and ten guidance iterations per step, increasing to 500 iterations at each of the final ten steps. Following the official observation and hint construction, we supply scene occupancy, text, the observed boundary pose, a pelvis route at native frames 0, 38, 76, 114, and 152, and the supplied joint targets. Each target activates the native XYZ hint channels for its joint at the requested time. Horizontal targets use the supplied XZ coordinates and the reference height required by the native 3-dimensional interface. Scene and kinematic guidance retain the objectives.

%% file: sec/E_comparison/4_human_human_interaction.tex
\subsection{Human--Human Interaction}
\label{app:comparison-hhi}

We reproduce interaction generation using the authors' released implementations. InterHuman uses the released two-person models and the InterHuman-trained ReMoGen reactor described below. Each text-conditioned model receives the original interaction description. Inter-X uses the official split and the individual descriptions released by \citet{ye2026remogen}. The shared test pairs, observed reactor prefix, and frozen evaluator ensure a fair comparison within each dataset in Table~\ref{tab:interx_reactor}.

\paragraph{ReGenNet~\cite{xu2024regennet}.}
We train ReGenNet on the official Inter-X training split using its released online reactor and diffusion-loss implementation\footnote{\raggedright\url{https://github.com/liangxuy/ReGenNet}.}. Following the official observation interface, actor motion is expressed in the native 55-joint rotation representation and passed through the causal conditioning mask. We use the 65,000-update checkpoint with the lowest validation loss. Reaction sampling uses 50 DDIM steps at 10\,fps, with the observed reactor prefix fixed through inversion. ReGenNet conditions on actor motion without a text input.

\paragraph{FreeMotion~\cite{fan2024freemotion}.}
We train FreeMotion on the official Inter-X training split using its released two-stage training code\footnote{\raggedright\url{https://github.com/VankouF/FreeMotion-Codes}.}. Training first learns the single-person generation module and then initializes the interaction module from it. Validation selects the single-person checkpoint at 65,000 updates and the interaction checkpoint at 10,000 updates. The model retains its 262-dimensional motion representation at 10\,fps. Following the official interaction-conditioning interface, we supply the complete ground-truth actor trajectory in the native motion representation, person-specific text, and the interaction description. Sampling uses 50 DDIM steps with guidance 3.5 and preserves the observed reactor prefix through forward noising.

\paragraph{InterGen~\cite{liang2024intergen}.}
We use InterGen's InterHuman checkpoint and official interaction-diffusion implementation\footnote{\raggedright\url{https://github.com/tr3e/InterGen}.}. Following the official motion preprocessing, the complete ground-truth actor sequence and observed reactor prefix use the normalization statistics. The reaction adaptation fixes these observations through 50-step DDIM inversion and sampling, with text guidance 3.5.

\paragraph{TIMotion~\cite{wang2025timotion}.}
We use TIMotion's InterHuman LPA checkpoint and official sampler\footnote{\raggedright\url{https://openaccess.thecvf.com/content/CVPR2025/html/Wang_TIMotion_Temporal_and_Interactive_Framework_for_Efficient_Human-Human_Motion_Generation_CVPR_2025_paper.html}.}. Following the official motion preprocessing, we normalize the complete ground-truth actor trajectory and observed reactor prefix with the statistics. The offline reaction adaptation fixes these observations through 50-step DDIM inversion and sampling, with text guidance 3.5. The pretrained temporal and interaction modules are retained.

\paragraph{InterMoE~\cite{wang2026intermoe}.}
We use InterMoE's InterHuman VAE and diffusion-transformer checkpoints\footnote{\raggedright\url{https://github.com/Lighten001/InterMoE}.}. Following the official motion preprocessing, the ground-truth actor and observed reactor prefix are normalized with the statistics and encoded by the pretrained VAE. Reaction generation fixes the corresponding latent tokens during 50-step DDIM inversion and sampling, retaining the mixture-of-experts denoiser and text guidance 3.5.

\paragraph{PINO~\cite{ota2025pino}.}
We use PINO's official inference implementation with the InterGen motion prior~\cite{liang2024intergen}\footnote{\raggedright\url{https://github.com/sinc865/PINO}.}. Following the official input representation, we prepare the complete ground-truth actor sequence and observed reactor prefix in InterGen motion features. The reaction adaptation fixes these observations through 50-step DDIM inversion and sampling, with text guidance 3.5. The observed prefix supplies the reactor's initial root placement used by the spatial objective.

\paragraph{Text2Interact~\cite{wu2026text2interact}.}
We use Text2Interact's InterActor \texttt{finetune-0.35} checkpoint and official motion-diffusion implementation\footnote{\raggedright\url{https://github.com/Qingxuan-Wu/Text2Interact}.}. Following the official text and motion preprocessing, we supply the interaction description, complete ground-truth actor trajectory, and observed reactor prefix in the input representation. Reaction generation applies 50-step DDIM inversion and sampling with guidance 3.5, retaining the pretrained word-level text conditioning and interaction modules.

\paragraph{ReMoGen~\cite{ye2026remogen}.}
We use ReMoGen's official Frame-Wise Streaming Reactor implementation\footnote{\raggedright\url{https://github.com/4DVLab/ReMoGen}.}. Following the official observation processing, ground-truth actor observations and executed reactor history are converted to native motion features at 10\,fps. Actor self-attention and reactor cross-attention retain the masks, restricting conditioning to actor observations preceding each update.

\textbf{\emph{(1) Inter-X.}} We use the released Inter-X Frame-Wise Streaming Reactor checkpoint, which uses the same Inter-X training split as FMS. Following the official inference settings, sampling uses ten DDPM steps, guidance 5.0, a 2-frame history, and an 8-frame plan, committing one native frame per update. A 10-frame (1\,s) observed prefix initializes the reactor at its native frame rate (10\,fps). The last observed actor displacement repeats the preceding observed interval, so forward-displacement features are constructed entirely from observed motion.

\textbf{\emph{(2) InterHuman.}} We initialize the interaction modules from the Inter-X checkpoint. We use the released training code to fine-tune them on the original InterHuman interaction descriptions, as in FMS. The two stages run for 4,000 updates each, first for the interaction modules and then for frame-wise refinement. Both stages use batch size 256, initial learning rate $10^{-4}$ with linear decay, and FP32 computation. The first stage updates interaction parameters, and the second updates the frame-wise refinement module. We use the 1,000-update refinement checkpoint selected by validation FID. Observation processing, initialization, and sampling follow the same official reactor settings as Inter-X.

For the individual-description comparison in Table~\ref{app:tab-interhuman-individual}, we continue training the InterHuman reactor with the same individual descriptions as FMS. Both InterHuman variants use the released interaction and frame-wise refinement training code.

%% file: sec/F_experiments.tex
\section{Supplementary Experiments}
\label{app:experiments}

We complement the main results with measurements of generation speed, TTO cost, and training time, together with analyses of training losses and motion representations. Additional comparisons cover motion generation, interaction settings, and text--motion evaluators, followed by visualization examples.

\input{sec/F_experiments/1_generation_and_training_efficiency}\input{sec/F_experiments/2_training_losses}\input{sec/F_experiments/3_motion_representations}\input{sec/F_experiments/4_additional_motion_generation_comparisons}\input{sec/F_experiments/5_additional_interaction_experiments}\input{sec/F_experiments/6_text_motion_evaluators}\input{sec/F_experiments/8_history_guidance}\input{sec/F_experiments/7_case_studies}

%% file: sec/F_experiments/1_generation_and_training_efficiency.tex
\subsection{Compute Configuration}
\label{app:exp-efficiency}

The test machine has two Intel Xeon Gold 6326 processors, 512\,GB of system memory, and eight NVIDIA GeForce RTX~4090 GPUs. All training and experiments can run on a single GPU. The software environment uses Ubuntu 22.04.5 LTS, NVIDIA driver 570.172.08, Python 3.12.13, PyTorch 2.11.0 with CUDA 12.8, Transformers 4.46.3, and Diffusers 0.31.0.

\paragraph{Streaming inference.}
As described in Appendix~\ref{app:implementation}, we measure streaming inference for an online responsive human actor across different task settings. Each run executes 2,700 frames of motion over 90 seconds at 30\,fps. We measure end-to-end wall-clock response from raw command arrival to delivery of the first motion frame generated under that command.

\begin{figure*}[p]
\vbox to .995\textheight{\centering
\includegraphics[width=0.81\textwidth]{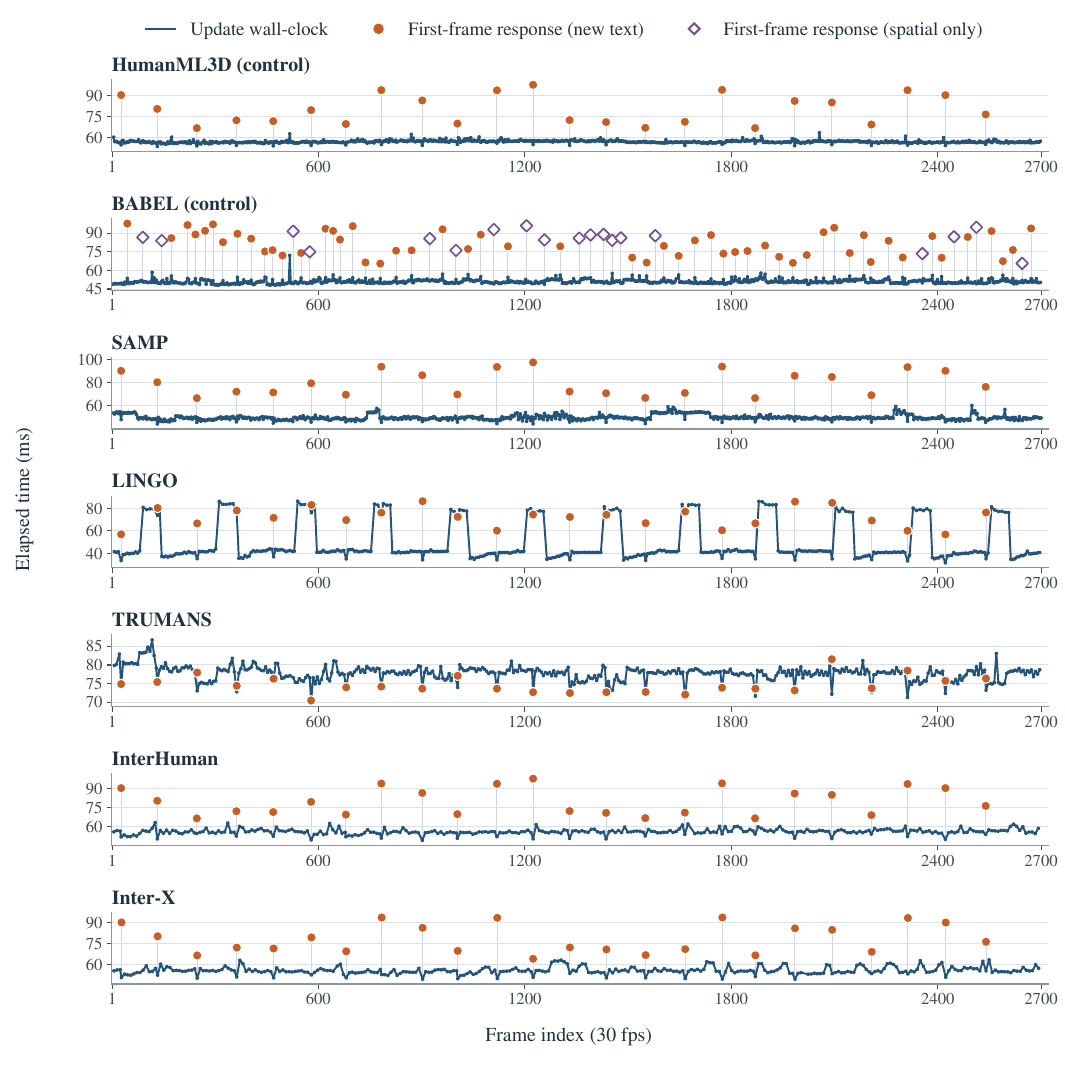}
\caption{\textbf{Wall-clock update time and first-frame response during streaming.} Blue curves show the complete wall-clock time of each update. Orange circles show the first-frame response to commands with new text, and purple diamonds show the response to spatial-only commands in BABEL. Each vertical line pairs the response with its corresponding update.}
\label{app:fig-runtime-wallclock}

\par\medskip
\begin{minipage}[t]{\columnwidth}
\captionof{table}{\textbf{Per-update inference time (ms).} The component columns give mean times over published updates. Text gives the overall mean with the mean for newly encoded instructions in parentheses. Task denotes task-specific input preparation. Component timings can overlap in implementation.}
\label{app:tab-runtime-update}
\input{fig/runtime/streaming_runtime_tabular}
\end{minipage}\hfill
\begin{minipage}[t]{\columnwidth}
\captionof{table}{\textbf{End-to-end first-frame latency (ms).} We time each raw command from receipt to delivery of its first generated frame. P100 is the maximum observed latency. In the runtime test, the BABEL stream includes 31 text-only commands, 19 spatial-only commands, and 22 that update both.}
\label{app:tab-runtime-response}
\input{fig/runtime/streaming_response_tabular}
\end{minipage}
\par\vfil
}
\end{figure*}

Specifically, general motion generation and HSI use spatial control, while HHI uses no spatial control. Therefore, the remaining compute budget supports more denoising steps, as described in Appendix~\ref{app:impl-profiles}. For every task, we encode new text on arrival and can overlap this work with motion alignment and task input preparation. Table~\ref{app:tab-runtime-update} reports the timing breakdown, and Figure~\ref{app:fig-runtime-wallclock} shows the wall-clock times for updates and command responses throughout each run.

As shown in Table~\ref{app:tab-runtime-response} and Figure~\ref{app:fig-runtime-wallclock}, FMS responds to every incoming command in less than 0.1 seconds across seven streaming tasks. All motion frames are delivered on time.

In LINGO, the periodic rises in update time occur as recurring spatial targets enter the two-second future window. FMS runs TTO while a target is inside the window. Updates average 80.04~ms during these intervals and 40.16~ms between them.

In TRUMANS, every future window contains a spatial target, so TTO runs on every update. During regular updates, FMS waits for each denoising step to finish before checking for new text. When new text arrives, FMS encodes it while preparing the spatial targets, then runs all denoising steps together without pausing between them. Therefore, the mean update time drops from 78.00~ms for regular updates to 72.97~ms for updates with new text.

\paragraph{Comparison with other generators.}
Table~\ref{app:tab-hml-streaming-comparison} compares model size and streaming latency on HumanML3D. We use the same GPU, timing endpoints, and CUDA and PyTorch inference optimizations wherever supported. Each method encodes new text on arrival and follows its own sampling and control settings. FMS commits 0.1\,s of motion per update, and the comparison methods generate 2\,s per update. With TTO active, FMS achieves the lowest P95 and maximum first-frame latency.

\paragraph{Training time.}
We train the general motion prior once and reuse it across downstream tasks. Table~\ref{app:tab-training} specifies the training schedules. Table~\ref{app:tab-training-time} estimates training compute by multiplying the mean time of a CUDA-synchronized optimizer update by the scheduled update count. For example, LINGO runs 50 updates per epoch for 500 epochs. We use the rank-64 update measured on LINGO to estimate compute for both rank-64 scene generators. Reactor timings include the sampled histories used during training.

\par\medskip\noindent
\begin{minipage}{\columnwidth}
\centering
\captionof{table}{\textbf{Estimated GPU time for the training schedules.} We multiply the mean update time by the scheduled update count. We time TVT~\cite{yi2025tvt} decoder and encoder transfer separately at the corresponding batch sizes. Both rank-64 scene generators use the LINGO update profile.}
\label{app:tab-training-time}
\scriptsize
\setlength{\tabcolsep}{2pt}
\renewcommand{\arraystretch}{1.08}
\begin{tabular}{lccccc}
\toprule
\textbf{Stage} & \textbf{Epochs} & \textbf{Batch} & \textbf{Updates} & \textbf{ms/update} & \textbf{GPU (h)} \\
\midrule
Base $A^3$VAE & 6,000 & 256 & 504,000 & 268.29 & 37.56 \\
DFoT~\cite{song2025history} Stage 1 & 3,000 & 256 & 276,000 & 192.05 & 14.72 \\
DFoT~\cite{song2025history} Stage 2 & 3,000 & 256 & 276,000 & 192.05 & 14.72 \\
\midrule
BABEL & 1,000 & 256 & 184,000 & 365.03 & 18.66 \\
SAMP TVT~\cite{yi2025tvt} dec. & 3,000 & 64 & 111,000 & 60.23 & 1.86 \\
SAMP TVT~\cite{yi2025tvt} enc. & 3,000 & 64 & 111,000 & 67.66 & 2.09 \\
LINGO TVT~\cite{yi2025tvt} dec. & 1,000 & 256 & 107,000 & 149.76 & 4.45 \\
LINGO TVT~\cite{yi2025tvt} enc. & 1,000 & 256 & 107,000 & 223.40 & 6.64 \\
TRUMANS TVT~\cite{yi2025tvt} dec. & 3,000 & 64 & 129,000 & 60.23 & 2.16 \\
TRUMANS TVT~\cite{yi2025tvt} enc. & 3,000 & 64 & 129,000 & 67.66 & 2.42 \\
InterHuman TVT~\cite{yi2025tvt} dec. & 1,000 & 256 & 95,000 & 149.76 & 3.95 \\
InterHuman TVT~\cite{yi2025tvt} enc. & 1,000 & 256 & 95,000 & 223.40 & 5.90 \\
Inter-X TVT~\cite{yi2025tvt} dec. & 1,000 & 256 & 143,000 & 149.76 & 5.95 \\
Inter-X TVT~\cite{yi2025tvt} enc. & 1,000 & 256 & 143,000 & 223.40 & 8.87 \\
\midrule
SAMP DFoT~\cite{song2025history} & 3,000 & 64 & 63,000 & 157.26 & 2.75 \\
SAMP pose predictor & 3,000 & 1,024 & 105,000 & 10.88 & 0.32 \\
LINGO DFoT~\cite{song2025history} & 500 & 256 & 25,000 & 226.64 & 1.57 \\
TRUMANS DFoT~\cite{song2025history} & 1,500 & 256 & 30,000 & 226.64 & 1.89 \\
Inter-X DFoT~\cite{song2025history} & 1,000 & 256 & 72,000 & 1460.59 & 29.21 \\
InterHuman DFoT~\cite{song2025history} & 150 & 256 & 7,200 & 3457.22 & 6.91 \\
\bottomrule
\end{tabular}
\end{minipage}\par\medskip

We time each update with input tensors already on the GPU. The timing covers the forward pass, objective, backward pass, and optimizer step. Input preparation and checkpoint I/O are outside the timed interval.

\par\medskip\noindent
\begin{minipage}{\columnwidth}
\centering
\captionof{table}{\textbf{Model size and streaming latency on HumanML3D.} Params counts the loaded motion generator weights in millions, including the VAE and control modules. Regular-update columns give complete wall-clock update times. Response columns time each raw command from arrival to first-frame delivery over 24 commands per method. Times are in milliseconds.}
\label{app:tab-hml-streaming-comparison}
\scriptsize
\setlength{\tabcolsep}{3pt}
\renewcommand{\arraystretch}{1.1}
\begin{tabular}{lccccc}
\toprule
\multirow{2}{*}{\textbf{Method}} & \multirow{2}{*}{\textbf{Params}} & \multicolumn{2}{c}{\textbf{Regular update}} & \multicolumn{2}{c}{\textbf{First-frame response}} \\
\cmidrule(lr){3-4}\cmidrule(lr){5-6}
 & & Mean & P95 & P100 & P95 \\
\midrule
CMDM~\cite{yu2026causal} & 115.01 & 517.86 & 633.47 & 990.12 & 934.94 \\
ACMDM~\cite{meng2025absolute} & 97.19 & 1224.63 & 1566.56 & 2823.44 & 2476.52 \\
Kimodo~\cite{rempe2026kimodo} & 282.79 & 725.59 & 731.53 & 2666.62 & 2623.11 \\
MaskControl~\cite{pinyoanuntapong2025maskcontrol} & 67.84 & 22744.55 & 23007.46 & 45924.89 & 45744.28 \\
OmniControl~\cite{xie2024omnicontrol} & 38.55 & 12664.83 & 12982.83 & 25347.40 & 25195.34 \\
\midrule
\textbf{FMS (ours)} & 77.94 & \textbf{57.02} & \textbf{58.38} & \textbf{97.55} & \textbf{93.93} \\
\bottomrule
\end{tabular}
\end{minipage}\par\medskip

%% file: fig/runtime/streaming_runtime_tabular.tex
{\scriptsize
\setlength{\tabcolsep}{1.55pt}
\renewcommand{\arraystretch}{1.10}
\begin{tabular*}{\linewidth}{@{}l@{\extracolsep{\fill}}rrrrrrr@{}}
\toprule
 & \multicolumn{5}{c}{\textbf{Component means}} & \multicolumn{2}{c}{\textbf{Wall clock}} \\
\cmidrule(lr){2-6}\cmidrule(l){7-8}
\textbf{Dataset} & \textbf{Text} & \textbf{Task} & \textbf{VAE} & \textbf{DFoT} & \textbf{TTO} & Mean & P95 \\
\midrule
HumanML3D & 0.25 (3.67) & 0.56 & 3.27 & 14.55 & 35.52 & 56.95 & 58.37 \\
BABEL & 0.33 (4.04) & 3.36 & 3.73 & 13.41 & 24.98 & 51.01 & 53.93 \\
SAMP & 0.27 (3.86) & 6.60 & 3.27 & 18.73 & 18.74 & 49.90 & 54.37 \\
LINGO & 0.40 (3.45) & 5.05 & 3.61 & 27.79 & 7.78 & 47.32 & 83.06 \\
TRUMANS & 0.47 (5.21) & 4.48 & 3.45 & 27.26 & 39.82 & 77.73 & 80.40 \\
InterHuman & 0.56 (4.37) & 3.32 & 3.84 & 45.46 & -- & 56.30 & 60.38 \\
Inter-X & 0.53 (4.44) & 3.17 & 3.81 & 45.22 & -- & 55.83 & 60.88 \\
\bottomrule
\end{tabular*}
}

%% file: fig/runtime/streaming_response_tabular.tex
{\scriptsize
\setlength{\tabcolsep}{2pt}
\renewcommand{\arraystretch}{1.10}
\begin{tabular*}{\linewidth}{@{}l@{\extracolsep{\fill}}rrr@{}}
\toprule
\textbf{Dataset} & \textbf{Commands} & \textbf{Mean} & \textbf{P100} \\
\midrule
HumanML3D & 24 & 79.75 & 97.55 \\
BABEL & 72 & 82.19 & 97.79 \\
SAMP & 24 & 79.71 & 97.53 \\
LINGO & 24 & 71.98 & 86.40 \\
TRUMANS & 24 & 74.65 & 81.53 \\
InterHuman & 24 & 79.73 & 97.57 \\
Inter-X & 24 & 78.34 & 93.83 \\
\bottomrule
\end{tabular*}
}

%% file: sec/F_experiments/2_training_losses.tex
\subsection{Training Losses}
\label{app:exp-training-cost}

\begin{figure*}[!t]
\centering
\includegraphics[width=.85\textwidth]{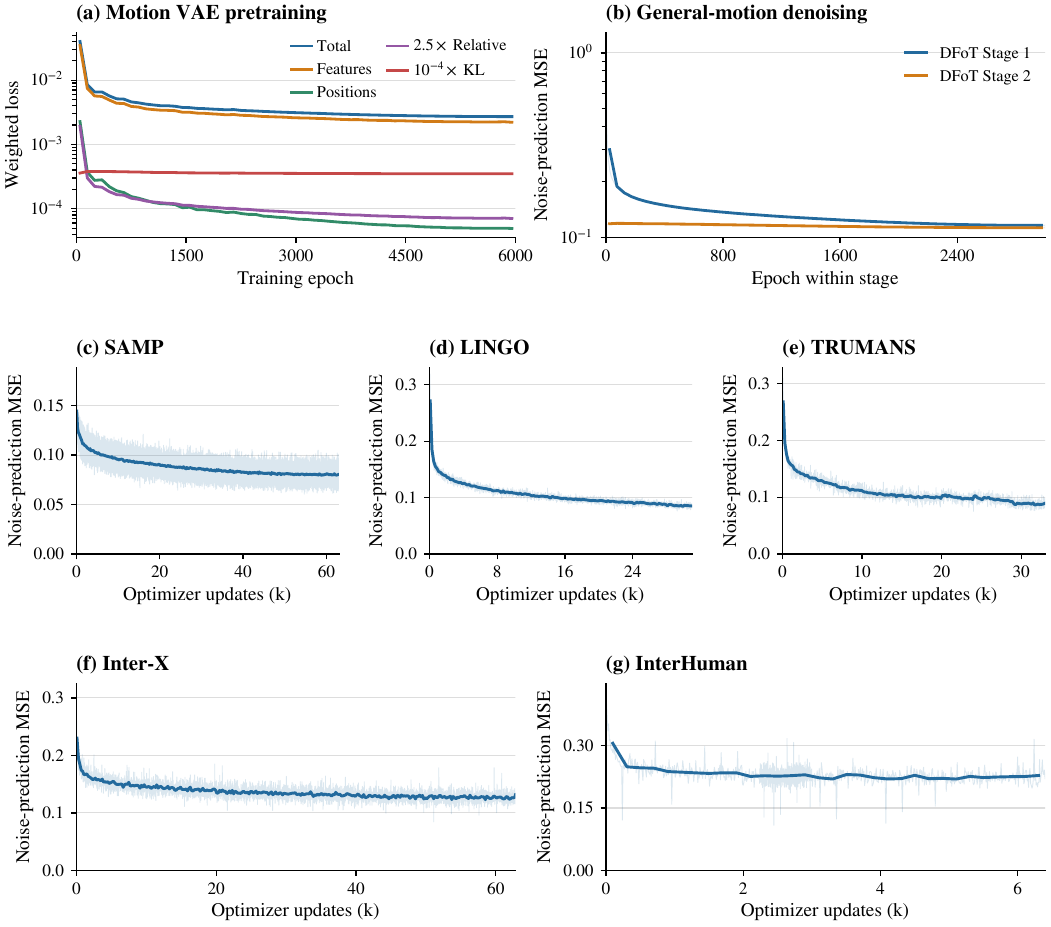}
\caption{\textbf{Loss curves for VAE pretraining, general-motion training, and downstream generator transfer.} (a) Motion VAE pretraining, with total, feature, absolute-position, pelvis-relative, and KL losses. The pelvis-relative and KL terms use their training weights of 2.5 and $10^{-4}$. (b) Noise-prediction MSE for the two DFoT stages. (c--e) Scene-conditioned generator training on SAMP, LINGO, and TRUMANS. (f,g) Reactor transfer on Inter-X and InterHuman. Solid curves show means over 100 epochs in (a), 50 epochs in (b), and 200 optimizer updates in (c--g). Light traces in (b--g) show individual recorded losses. Panels (a,b) use logarithmic loss axes.}
\label{app:fig-loss}
\end{figure*}

Figure~\ref{app:fig-loss} shows the training trajectories of the motion VAE, the general-motion denoiser, and the five downstream generators. The VAE's feature, absolute-position, and pelvis-relative reconstruction losses decrease together. Comparing the first and last 100 epochs, feature loss falls from 0.03449 to 0.002214, position loss from 0.002266 to $4.953\times10^{-5}$, and pelvis-relative loss from $7.664\times10^{-4}$ to $2.827\times10^{-5}$. These changes correspond to reductions of 93.6\%, 97.8\%, and 96.3\%.

The mean noise-prediction loss decreases from 0.244 to 0.116 between the first and last 100 epochs of denoiser pretraining. Control fine-tuning reaches 0.113 over its final 100 epochs.

Panels (c--g) show generator training on SAMP, LINGO, TRUMANS, Inter-X, and InterHuman. The horizontal axis gives the optimizer update count for each dataset.

\begin{figure*}[!t]
\centering
\includegraphics[width=.96\textwidth]{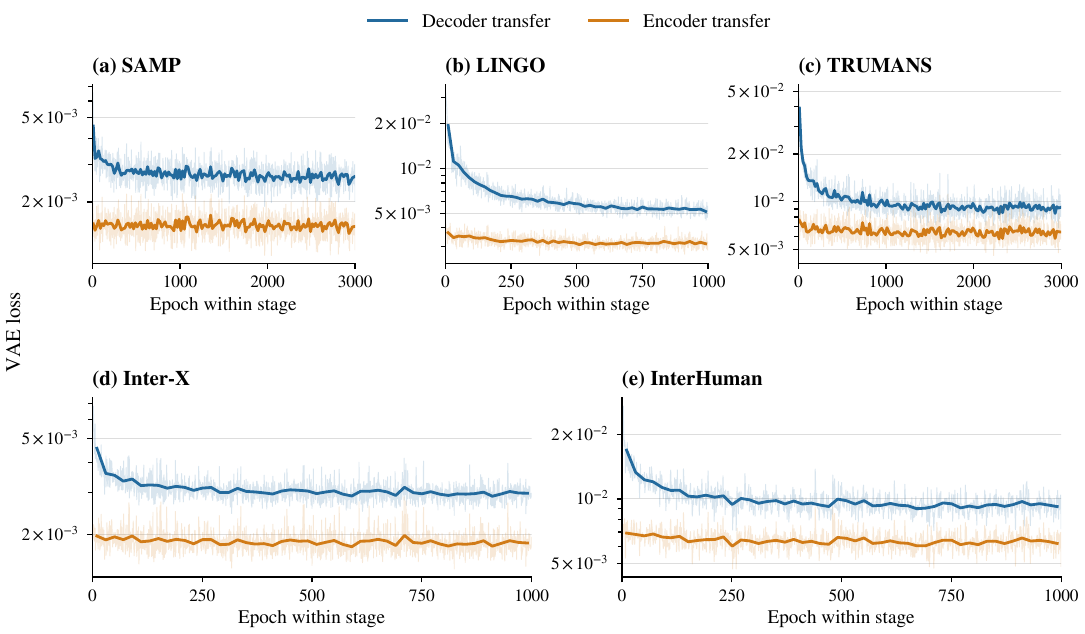}
\caption{\textbf{VAE transfer on (a) SAMP, (b) LINGO, (c) TRUMANS, (d) Inter-X, and (e) InterHuman.} Blue and orange curves show the training objectives for decoder and encoder transfer. Light traces show losses sampled every 100 optimizer updates, and solid curves show means over 20-epoch bins. Loss axes are logarithmic.}
\label{app:fig-tvt-loss}
\end{figure*}

Figure~\ref{app:fig-tvt-loss} shows decoder and encoder transfer on all five downstream datasets over their training budgets.

The curves show consistent convergence across both representation learning and conditional generation. VAE pretraining reduces feature and joint reconstruction errors together, and downstream VAE and generator transfer reach stable loss levels across all five datasets. FMS therefore adapts the shared motion prior to scene and partner conditions through effective optimization of both its motion representation and its conditional generator.

%% file: sec/F_experiments/3_motion_representations.tex
\subsection{Motion Representations}
\label{app:exp-representation}

\paragraph{Reconstruction with a shared VAE backbone.}
For reconstruction, we compare Relative-271, Relative-272~\cite{xiao2025motionstreamer}, Global-66~\cite{meng2025absolute}, and Global-268 with the same Transformer backbone and temporal compression. Each representation uses input and output projections for its feature width. A full comparison window contains 84 valid frames and 28 latent tokens. We reconstruct up to ten seconds of every test motion using nonoverlapping windows, retaining the valid final window. Encoding uses the posterior mean. Table~\ref{app:tab-vae-reconstruction} reports model size and geometric reconstruction error. Global-268 with random alignment obtains 8.258\,mm global MPJPE, compared with 17.384\,mm for position-only Global-66.

\begin{table}[t]
\centering
\caption{\textbf{Reconstruction on the same 3,972 HumanML3D test motions.} Global and root-relative (RR) mean per-joint position error are frame-weighted at 30\,fps and reported in millimeters. All rows allocate a $28\times64$ latent for a 2.8-second valid window. Global-268 uses random alignment.}
\label{app:tab-vae-reconstruction}
\scriptsize
\setlength{\tabcolsep}{3pt}
\renewcommand{\arraystretch}{1.08}
\begin{tabular}{lccc}
\toprule
\textbf{Representation} & \textbf{Params (M)} & \textbf{Global MPJPE $\downarrow$} & \textbf{RR MPJPE $\downarrow$} \\
\midrule
Relative-271 & 17.890 & \underline{11.548} & 8.017 \\
Relative-272~\cite{xiao2025motionstreamer} & 17.890 & 11.749 & \textbf{6.106} \\
Global-66~\cite{meng2025absolute} & 17.784 & 17.384 & 11.529 \\
Global-268 & 17.888 & \textbf{8.258} & \underline{6.414} \\
\bottomrule
\end{tabular}
\end{table}

\paragraph{Generation with a shared evaluator.}
We compare generation and spatial control for Relative-271, Relative-272~\cite{xiao2025motionstreamer}, Global-66~\cite{meng2025absolute}, and Global-268, using the Pos10TMR~\cite{petrovich2023tmr} for the motion quality metrics.

As shown in Table~\ref{app:tab-representation-generation}, Global-268 achieves the highest success rates on all five control tasks, the lowest FID, and the highest R-precision at all three ranks among the four representations. For Root XYZ control, MPJPE is 4.14\,cm with Global-268 and 13.27\,cm with Relative-272. These results indicate that an absolute-coordinate representation facilitates control modeling by expressing motion and spatial targets in one coordinate system.

\begin{table*}[t]
\centering
\caption{\textbf{Comparison of motion representations for generation and spatial control.} Evaluation uses the same 3,972 HumanML3D test motions as the main comparison. All generators run without TTO. Motion quality uses the Pos10TMR~\cite{petrovich2023tmr}. The control metrics use the units and thresholds in Table~\ref{tab:motion_generation_protocol_c}. \textbf{Bold} and \underline{underlining} mark the best and second-best generated results. Diversity is ranked by distance from ground truth.}
\label{app:tab-representation-generation}
\scriptsize
\setlength{\tabcolsep}{2.5pt}
\renewcommand{\arraystretch}{1.12}
\begin{tabular}{lccccccccccccc}
\toprule
\textbf{Representation} & \multicolumn{4}{c}{\textbf{Motion quality}} & \multicolumn{2}{c}{\textbf{Root XYZ}} & \multicolumn{2}{c}{\textbf{Dense trajectories}} & \multicolumn{2}{c}{\textbf{Sparse keyframes}} & \multicolumn{2}{c}{\textbf{Full-body pose}} & \textbf{Root XZ} \\
\cmidrule(lr){2-5}\cmidrule(lr){6-7}\cmidrule(lr){8-9}\cmidrule(lr){10-11}\cmidrule(lr){12-13}\cmidrule(lr){14-14}
 & \textbf{FID $\downarrow$} & \textbf{R@1 / 2 / 3 $\uparrow$} & \textbf{MM $\downarrow$} & \textbf{Div. $\rightarrow$} & \textbf{MPJPE $\downarrow$} & \textbf{SR5 $\uparrow$} & \textbf{MPJPE $\downarrow$} & \textbf{SR5 $\uparrow$} & \textbf{MPJPE $\downarrow$} & \textbf{SR5 $\uparrow$} & \textbf{MPJPE $\downarrow$} & \textbf{SR5 $\uparrow$} & \textbf{SR10 $\uparrow$} \\
\midrule
\textit{Ground truth} & \textit{0.000} & \textit{68.88 / 84.14 / 90.33} & \textit{14.574} & \textit{24.930} & \textit{0.00} & \textit{100.00} & \textit{0.00} & \textit{100.00} & \textit{0.00} & \textit{100.00} & \textit{0.00} & \textit{100.00} & \textit{100.00} \\
\midrule
Global-66~\cite{meng2025absolute} & 42.244 & 59.89 / 75.55 / 84.14 & \textbf{16.106} & \underline{24.865} & \underline{8.62} & \underline{21.7} & \textbf{7.95} & \underline{2.3} & 24.64 & 6.1 & \underline{11.92} & \underline{6.2} & \underline{33.5} \\
Global-268 & \textbf{31.412} & \textbf{60.90} / \textbf{77.37} / \textbf{85.78} & \underline{16.144} & 24.997 & \textbf{4.14} & \textbf{27.2} & \underline{8.34} & \textbf{4.6} & \textbf{9.58} & \textbf{13.4} & \textbf{6.54} & \textbf{10.9} & \textbf{45.1} \\
Relative-271 & 38.269 & 59.34 / 75.40 / 83.74 & 16.360 & 25.014 & 15.48 & 7.5 & 20.03 & 1.4 & 30.88 & 2.2 & 27.81 & 2.5 & 20.8 \\
Relative-272~\cite{xiao2025motionstreamer} & \underline{36.583} & \underline{60.12} / \underline{75.86} / \underline{84.64} & 16.715 & \textbf{24.891} & 13.27 & 13.9 & 27.37 & 0.1 & \underline{22.36} & \underline{6.8} & 15.37 & 1.7 & 27.4 \\
\bottomrule
\end{tabular}
\end{table*}

%% file: sec/F_experiments/4_additional_motion_generation_comparisons.tex
\subsection{Additional Motion Generation Comparisons}
\label{app:exp-generation}

\subsubsection{Evaluation with MoStreamer's TMR}
\label{app:exp-native-tmr}

We evaluate the token-streaming settings from the main paper using MoStreamer's 30-fps Relative-272 TMR~\cite{xiao2025motionstreamer}. The test set contains the same 3,972 HumanML3D motions. Each method generates ten new seconds from the observed motion prefix. We score the generated continuation. The generator checkpoints, conditioning inputs, execution intervals, and sampling settings match the main comparison. FMS uses future-driven control TTO.

As shown in Table~\ref{app:tab-native-tmr}, FMS achieves a lower FID than MoStreamer~\cite{xiao2025motionstreamer} (16.241 vs.\ 41.215) and higher R-precision at all three ranks. The same ranking in the main comparison supports the use of the Pos10TMR~\cite{petrovich2023tmr} to assess relative generation quality. The shared 22-joint position input also lets it evaluate generators across motion representations and native frame rates.

\begin{table}[t]
\centering
\caption{\textbf{Token streaming with MoStreamer's 30-fps Relative-272 TMR.} FMS uses future-driven control TTO. Both methods generate 10-second continuations from observed motion on the 3,972 HumanML3D test motions. R-precision is in percent.}
\label{app:tab-native-tmr}
\scriptsize
\setlength{\tabcolsep}{3pt}
\renewcommand{\arraystretch}{1.08}
\begin{tabular}{lcccccc}
\toprule
\textbf{Method} & \textbf{FID $\downarrow$} & \textbf{R@1 $\uparrow$} & \textbf{R@2 $\uparrow$} & \textbf{R@3 $\uparrow$} & \textbf{MM $\downarrow$} & \textbf{Div. $\rightarrow$} \\
\midrule
\textit{Ground truth} & \textit{0.000} & \textit{72.68} & \textit{86.76} & \textit{91.92} & \textit{15.520} & \textit{27.420} \\
\midrule
MoStreamer~\cite{xiao2025motionstreamer} & \underline{41.215} & \underline{61.68} & \underline{77.29} & \underline{83.79} & \underline{17.475} & \underline{26.864} \\
\textbf{FMS (ours)} & \textbf{16.241} & \textbf{71.37} & \textbf{86.71} & \textbf{91.69} & \textbf{16.105} & \textbf{27.583} \\
\bottomrule
\end{tabular}
\end{table}

\subsubsection{Additional Generators}
\label{app:exp-extra-baselines}

We extend the text-to-motion comparison with SALAD~\cite{hong2025salad}, MotionLCM~\cite{dai2024motionlcm}, MotionHiFlow~\cite{li2026motionhiflow}, HY-Motion~\cite{wen2025hymotion}, TEACH~\cite{athanasiou2022teach}, and ViMoGen~\cite{lin2026vimogen}. All methods use the same 3,972 HumanML3D test motions and frozen Pos10TMR. Each generator follows its conditioning interface. Following \citet{tevet2025closd} and \citet{jian2026bibo}, we provide an observed motion prefix to methods that accept motion history.

ARDY~\cite{zhao2026ardy} and Kimodo~\cite{rempe2026kimodo} have different pretraining data distributions. In the main text, we use the official release checkpoints for faithful reproduction. We also fine-tune both models on HumanML3D for reference. We evaluate their released and adapted checkpoints under the same settings (Appendix~\ref{app:comparison-text}). Fine-tuning lowers ARDY's FID from 122.736 to 95.896. Kimodo achieves its best FID of 68.952 with the released checkpoint (Table~\ref{app:tab-extra-baselines}).

We assess text alignment over both the complete rollout and the reference motion's valid duration. Full sequence scores ten newly generated seconds. Streaming generators operate over short prediction horizons of up to three seconds. Extending a rollout to ten seconds can repeat an action beyond its captioned duration and reduce retrieval recall. Ground-truth length scores the one-second ground-truth prefix and the generated continuation through the reference's valid duration, up to ten seconds in total. FID and Diversity use Full sequence throughout.

For ablation, we compare block execution and token streaming with and without TTO. We also evaluate token streaming before Stage~2 to measure the contribution of the two-stage training. Table~\ref{app:tab-hml-control-ablation} reports control accuracy for the Root XYZ targets.

As shown in Table~\ref{app:tab-extra-baselines}, token-streaming FMS achieves the lowest FID of 29.925. Stage~2 reduces token-streaming FID from 39.863 to 31.412. TTO reduces Root XYZ MPJPE from 14.75 to 2.70\,cm in block execution and from 4.14 to 0.91\,cm in token streaming (Table~\ref{app:tab-hml-control-ablation}).

\begin{table*}[t]
\centering
\caption{\textbf{Additional motion-generation comparisons and FMS ablations on 3,972 HumanML3D test motions using the Pos10TMR~\cite{petrovich2023tmr}.} Full sequence scores ten new seconds. Ground-truth length scores the one-second ground-truth prefix and continuation through the reference duration, up to ten seconds total. FID and Diversity use the full sequence. R-precision is in percent.}
\label{app:tab-extra-baselines}
\scriptsize
\setlength{\tabcolsep}{2pt}
\renewcommand{\arraystretch}{1.12}
\begin{tabular}{llcccccccccc}
\toprule
\multirow{2}{*}{\textbf{Method}} & \multirow{2}{*}{\textbf{Mode}} & \multirow{2}{*}{\textbf{FID $\downarrow$}} & \multicolumn{4}{c}{\textbf{Full sequence}} & \multicolumn{4}{c}{\textbf{Ground-truth length}} & \multirow{2}{*}{\textbf{Div. $\rightarrow$} } \\
\cmidrule(lr){4-7}\cmidrule(lr){8-11}
 & & & \textbf{R@1 $\uparrow$} & \textbf{R@2 $\uparrow$} & \textbf{R@3 $\uparrow$} & \textbf{MM $\downarrow$} & \textbf{R@1 $\uparrow$} & \textbf{R@2 $\uparrow$} & \textbf{R@3 $\uparrow$} & \textbf{MM $\downarrow$} & \\
\midrule
\textit{Ground truth} & & \textit{0.000} & \textit{68.88} & \textit{84.14} & \textit{90.33} & \textit{14.574} & \textit{68.88} & \textit{84.14} & \textit{90.33} & \textit{14.574} & \textit{24.930} \\
\midrule
HY-Motion~\cite{wen2025hymotion} & fixed & 49.637 & \textbf{67.07} & \textbf{82.70} & \textbf{89.22} & \underline{15.784} & 61.66 & 79.20 & 85.85 & 16.206 & 24.333 \\
MotionLCM~\cite{dai2024motionlcm} & fixed & 47.100 & 64.07 & 80.72 & 87.99 & 15.927 & 66.49 & 82.35 & 88.82 & 15.388 & 24.662 \\
MotionHiFlow~\cite{li2026motionhiflow} & fixed & 40.909 & \underline{66.34} & 81.45 & \underline{88.72} & \textbf{15.691} & 61.61 & 76.46 & 83.81 & 16.214 & 24.662 \\
TEACH~\cite{athanasiou2022teach} & block & 145.172 & 14.55 & 23.06 & 29.68 & 22.575 & 23.51 & 34.92 & 42.62 & 21.304 & 22.048 \\
ActionPlan~\cite{nazarenus2026actionplan} & block & 63.944 & 48.04 & 64.70 & 73.21 & 17.672 & 57.30 & 73.46 & 80.64 & 16.254 & \underline{24.889} \\
ViMoGen~\cite{lin2026vimogen} & fixed & 186.794 & 23.16 & 36.20 & 45.22 & 21.524 & 18.81 & 30.46 & 37.59 & 22.743 & 20.067 \\
SALAD~\cite{hong2025salad} & fixed & 42.605 & 65.68 & \underline{82.02} & 88.49 & 15.877 & \textbf{70.07} & \textbf{85.85} & \textbf{91.47} & 14.835 & 24.843 \\
\midrule
ARDY~\cite{zhao2026ardy} (released) & block & 122.736 & 35.50 & 51.46 & 60.27 & 19.977 & 43.66 & 59.84 & 68.20 & 18.771 & 22.741 \\
ARDY~\cite{zhao2026ardy} (adapted) & block & 95.896 & 36.51 & 52.22 & 61.66 & 19.678 & 43.96 & 60.67 & 69.13 & 18.618 & 23.208 \\
Kimodo~\cite{rempe2026kimodo} (released) & fixed & 68.952 & 41.99 & 57.91 & 66.39 & 19.053 & 47.41 & 63.49 & 71.10 & 17.977 & 24.623 \\
Kimodo~\cite{rempe2026kimodo} (adapted) & fixed & 97.485 & 32.38 & 46.53 & 54.03 & 20.275 & 40.18 & 54.31 & 62.13 & 19.121 & 23.707 \\
\midrule
\textbf{FMS (ours)} & block & 34.696 & 61.83 & 78.40 & 85.15 & 16.120 & 67.98 & 83.89 & 89.83 & 14.774 & 25.030 \\
FMS (ours, w/o TTO) & block & 32.712 & 63.09 & 78.80 & 86.15 & 16.064 & \underline{69.69} & \underline{85.37} & 90.38 & 14.661 & 25.110 \\
\textbf{FMS (ours)} & token & \textbf{29.925} & 60.55 & 77.42 & 85.73 & 16.131 & 68.18 & 84.37 & \underline{90.41} & \textbf{14.572} & 25.072 \\
FMS (ours, w/o TTO) & token & \underline{31.412} & 60.90 & 77.37 & 85.78 & 16.144 & 68.78 & 84.47 & 90.33 & \underline{14.578} & 24.997 \\
FMS (ours, w/o Stage 2 and TTO) & token & 39.863 & 55.66 & 72.13 & 80.77 & 16.966 & 61.98 & 79.25 & 85.80 & 15.686 & \textbf{24.941} \\
\bottomrule
\end{tabular}
\end{table*}

\begin{table}[t]
\centering
\caption{\textbf{Root XYZ control ablation on HumanML3D.} All configurations use the Root XYZ targets and scoring in Table~\ref{tab:control-main}. MPJPE is in centimeters and SR5 is in percent.}
\label{app:tab-hml-control-ablation}
\scriptsize
\setlength{\tabcolsep}{4pt}
\begin{tabular}{lllrr}
\toprule
\textbf{Mode} & \textbf{Training} & \textbf{TTO} & \textbf{MPJPE $\downarrow$} & \textbf{SR5 $\uparrow$} \\
\midrule
block & Stage 2 & Yes & 2.70 & 49.9 \\
block & Stage 2 & No & 14.75 & 12.2 \\
\midrule
token & Stage 2 & Yes & 0.91 & 77.2 \\
token & Stage 2 & No & 4.14 & 27.2 \\
token & Stage 1 & No & 12.09 & 2.5 \\
\bottomrule
\end{tabular}
\end{table}

\subsubsection{HumanML3D Text and Spatial Control}
\label{app:exp-hml-spatial-targets}

In Table~\ref{tab:motion_generation_protocol_c}, we report FMS motion quality with Root XYZ, a widely supported spatial control input. We also report text-only generation and other spatial controls for reference (Table~\ref{app:tab-hml-spatial-targets}).

We additionally compare (1) the text-only mode of FD2~\cite{cai2026flooddiffusion2} and (2) CMDM~\cite{yu2026causal} with one-token streaming. For FMS, we report motion quality across spatial control tasks and compare generation with and without TTO under the same Root XYZ targets.

\begin{table*}[t]
\centering
\caption{\textbf{Motion quality for text-only and spatially controlled generation on HumanML3D.} We score ten newly generated seconds on the same 3,972 test motions with the frozen Pos10TMR. R-precision is in percent.}
\label{app:tab-hml-spatial-targets}
\scriptsize
\setlength{\tabcolsep}{5pt}
\renewcommand{\arraystretch}{1.1}
\begin{tabular}{lllcrrrrrr}
\toprule
\textbf{Method} & \textbf{Mode} & \textbf{Spatial targets} & \textbf{TTO} & \textbf{FID $\downarrow$} & \textbf{R@1 $\uparrow$} & \textbf{R@2 $\uparrow$} & \textbf{R@3 $\uparrow$} & \textbf{MM $\downarrow$} & \textbf{Div. $\rightarrow$} \\
\midrule
\textit{Ground truth} & & & & \textit{0.000} & \textit{68.88} & \textit{84.14} & \textit{90.33} & \textit{14.574} & \textit{24.930} \\
\midrule
BiBo~\cite{jian2026bibo} & block & Root XYZ & -- & 46.773 & 61.25 & 78.78 & 86.63 & 16.175 & 24.716 \\
CMDM~\cite{yu2026causal} & block & None & -- & 68.691 & 60.65 & 76.38 & 83.89 & 16.675 & 24.120 \\
CMDM~\cite{yu2026causal} & token & None & -- & 106.775 & 42.35 & 57.48 & 64.90 & 19.059 & 22.647 \\
FD2~\cite{cai2026flooddiffusion2} & token & None & -- & 51.382 & 53.47 & 68.93 & 77.22 & 17.304 & 24.632 \\
\midrule
\rowcolor{black!8}
\multicolumn{10}{l}{\textbf{FMS (ours), token streaming}} \\
 & & None & No & 34.425 & 61.12 & 78.63 & 85.67 & 16.123 & 24.838 \\
\midrule
 & & Root XYZ & Yes & 29.925 & 60.55 & 77.42 & 85.73 & 16.131 & 25.072 \\
 & & Root XYZ & No & 31.412 & 60.90 & 77.37 & 85.78 & 16.144 & 24.997 \\
 & & Dense trajectories & No & 32.311 & 60.15 & 77.11 & 84.52 & 16.271 & 25.113 \\
 & & Sparse keyframes & No & 34.268 & 59.77 & 77.06 & 84.67 & 16.317 & 25.091 \\
 & & Full-body pose & No & 33.560 & 61.25 & 78.95 & 85.73 & 16.193 & 24.989 \\
\bottomrule
\end{tabular}
\end{table*}

\subsubsection{Long HumanML3D Streams}
\label{app:exp-long}

We follow the action composition procedure of \citet{barquero2024flowmdm} to construct 146 HumanML3D instruction streams containing 4,658 labeled actions. FID uses 10-second sliding windows, while retrieval scores each labeled action. The comparison methods use their native update schedules. We report FMS with five DDIM denoising steps and with one additional DDIM denoising step.

As shown in Table~\ref{app:tab-long}, 5-step FMS achieves the lowest FID (46.26). The additional DDIM denoising step raises R@1, R@2, and R@3 to 62.92\%, 78.81\%, and 85.70\%, respectively, with FID increasing to 47.02. FMS leads at R@1 and R@3 and comes within 0.09 percentage points of CMDM~\cite{yu2026causal} at R@2. These results demonstrate that FMS maintains motion naturalness and text alignment across long streams of changing instructions.

\begin{table}[t]
\centering
\caption{\textbf{Comparison of long-stream generation on 146 HumanML3D streams with 4,658 labeled actions.} Each comparison method uses its native update schedule. FMS uses five or six DDIM denoising steps. R-precision is reported in percent. FID and R-precision in each row use the same complete set of generated streams.}
\label{app:tab-long}
\scriptsize
\setlength{\tabcolsep}{3pt}
\renewcommand{\arraystretch}{1.08}
\begin{tabular}{lcccc}
\toprule
\textbf{Method} & \textbf{FID $\downarrow$} & \textbf{R@1 $\uparrow$} & \textbf{R@2 $\uparrow$} & \textbf{R@3 $\uparrow$} \\
\midrule
CMDM~\cite{yu2026causal} & 47.25 & \underline{62.71} & \textbf{78.90} & \underline{85.59} \\
FD2~\cite{cai2026flooddiffusion2} & 61.86 & 35.14 & 48.37 & 56.25 \\
ARDY~\cite{zhao2026ardy} & 60.583 & 24.47 & 36.15 & 43.58 \\
ACMDM~\cite{meng2025absolute} & 69.073 & 33.30 & 46.59 & 55.84 \\
ACanvas~\cite{ling2026animatecanvas} & 124.880 & 38.26 & 52.04 & 60.13 \\
FMS (ours, 5 steps) & \textbf{46.26} & 62.47 & 78.12 & 85.14 \\
FMS (ours, 6 steps) & \underline{47.02} & \textbf{62.92} & \underline{78.81} & \textbf{85.70} \\
\bottomrule
\end{tabular}
\end{table}

\subsubsection{Additional BABEL Comparisons and TTO Ablation}
\label{app:exp-babel-additional}

For a fair comparison, we train CMDM~\cite{yu2026causal} and ACanvas~\cite{ling2026animatecanvas} on the same BABEL action and transition descriptions as FMS (Appendix~\ref{app:data-babel}). Both start from their released checkpoints and use the paired training motions in their native representations. The training procedures are given in Appendix~\ref{app:comparison-text}.

\paragraph{Text-only generation.}
The FMS control checkpoint shows a dependence on spatial targets in long-sequence generation, with performance dropping when used directly for text-only generation, a pattern also seen in the R-precision of ACanvas and ACMDM (Tables~\ref{app:tab-babel-text-only} and~\ref{app:tab-babel-additional}). With attention reweighting, FMS surpasses one-token CMDM at all three retrieval ranks and narrows the gap to the released checkpoint. A separately trained text-only FMS further improves R@1 by 4.63 percentage points and reduces M.FID by 1.381 relative to the reweighted control checkpoint.

\begin{table}[t]
\centering
\caption{\textbf{Comparison between methods on BABEL with text-only input.} We use the same 28 test streams and scoring protocol as Table~\ref{tab:babel_long_sequence}. R-precision is in percent. \textbf{Bold} and \underline{underlining} mark the best and second-best results.}
\label{app:tab-babel-text-only}
\scriptsize
\setlength{\tabcolsep}{2.4pt}
\renewcommand{\arraystretch}{1.1}
\begin{tabular}{lrrrrr}
\toprule
\textbf{Method} & \textbf{M.FID $\downarrow$} & \textbf{T.FID $\downarrow$} & \textbf{R@1 $\uparrow$} & \textbf{R@2 $\uparrow$} & \textbf{R@3 $\uparrow$} \\
\midrule
\rowcolor{black!8}
\multicolumn{6}{l}{\textbf{Text-only methods}} \\
CMDM~\cite{yu2026causal} (released) & 113.163 & 69.685 & \underline{36.20} & \underline{53.05} & \underline{62.44} \\
CMDM~\cite{yu2026causal} (one token) & 118.176 & 62.694 & 21.15 & 34.39 & 41.74 \\
CMDM~\cite{yu2026causal} (adapted) & 158.396 & 94.626 & 33.26 & 48.87 & 60.29 \\
ActionPlan~\cite{nazarenus2026actionplan} & 113.142 & 65.441 & 27.38 & 41.97 & 53.73 \\
\midrule
\rowcolor{black!8}
\multicolumn{6}{l}{\textbf{Spatially controllable methods, text input only}} \\
ACanvas~\cite{ling2026animatecanvas} & 132.900 & 91.974 & 31.79 & 45.81 & 56.00 \\
ACMDM~\cite{meng2025absolute} & 142.732 & 78.996 & 15.72 & 27.60 & 35.52 \\
\midrule
\rowcolor{black!8}
\multicolumn{6}{l}{\textbf{FMS (ours)}} \\
Control checkpoint & 117.576 & 61.260 & 22.74 & 36.09 & 46.15 \\
\hspace{0.35em}\(\llcorner\) + Attention Reweighting & \underline{109.074} & \underline{56.114} & 32.13 & 47.51 & 58.03 \\
Text-only checkpoint & \textbf{107.693} & \textbf{55.735} & \textbf{36.76} & \textbf{54.41} & \textbf{64.25} \\
\bottomrule
\end{tabular}
\end{table}

\paragraph{Spatial control.}
Fine-tuning improves ACanvas's M.FID from 98.695 to 87.309 and its T.FID from 73.780 to 61.036. FMS retains the lead in motion quality and control precision (Table~\ref{app:tab-babel-additional}).

\begin{table*}[t]
\centering
\caption{\textbf{Comparison between methods for spatially controlled streaming on BABEL.} We use the same 28 test streams and scoring protocol as Table~\ref{tab:babel_long_sequence}. R-precision and PCK20 are in percent. Control errors are in centimeters.}
\label{app:tab-babel-additional}
\scriptsize
\setlength{\tabcolsep}{4pt}
\begin{tabular}{lrrrrrrr}
\toprule
 & \multicolumn{5}{c}{\textbf{Motion generation}} & \multicolumn{2}{c}{\textbf{Spatial control}} \\
\cmidrule(lr){2-6}\cmidrule(lr){7-8}
\textbf{Method} & \textbf{M.FID $\downarrow$} & \textbf{T.FID $\downarrow$} & \textbf{R@1 $\uparrow$} & \textbf{R@2 $\uparrow$} & \textbf{R@3 $\uparrow$} & \textbf{C. mean $\downarrow$} & \textbf{PCK20 $\uparrow$} \\
\midrule
ACMDM~\cite{meng2025absolute} & 126.463 & 88.669 & 35.86 & 51.92 & 61.99 & 2.366 & 99.731 \\
ACanvas~\cite{ling2026animatecanvas} (released) & 98.695 & 73.780 & 40.05 & 57.01 & 66.74 & 6.121 & 96.409 \\
ACanvas~\cite{ling2026animatecanvas} (adapted) & 87.309 & 61.036 & 40.50 & 59.50 & 70.59 & 6.012 & 96.77 \\
\midrule
FMS (ours, w/o TTO) & 82.235 & 54.008 & 41.18 & 60.86 & 70.81 & \textbf{0.074} & \textbf{100.00} \\
\textbf{FMS (ours)} & \textbf{80.646} & \textbf{52.687} & \textbf{42.42} & \textbf{61.09} & \textbf{71.61} & 0.139 & \textbf{100.000} \\
\bottomrule
\end{tabular}
\end{table*}

\subsubsection{BABEL Action-Interval Evaluation}
\label{app:exp-babel-action}

We also compute FID on only the annotated BABEL action intervals for reference, following \citet{barquero2024flowmdm}. The evaluator favors timely responses to instruction changes. FMS benefits from this criterion and achieves the lowest action-interval FID (2.95) in Table~\ref{app:tab-babel-action-fid}. Some comparison methods are still transitioning during the scored intervals and perform the requested actions later in the stream. Therefore, we report complete-stream Motion FID in Table~\ref{tab:babel_long_sequence} to assess overall sequence quality, including the switches and the motion that follows them.

\begin{table}[t]
\centering
\caption{\textbf{BABEL FID across evaluation intervals.} Action-interval FID follows \citet{barquero2024flowmdm}. M.FID and T.FID are taken from Table~\ref{tab:babel_long_sequence}.}
\label{app:tab-babel-action-fid}
\scriptsize
\begin{tabular}{lccc}
\toprule
\textbf{Method} & \textbf{Action-interval FID $\downarrow$} & \textbf{M.FID $\downarrow$} & \textbf{T.FID $\downarrow$} \\
\midrule
CMDM~\cite{yu2026causal} & 45.83 & 113.163 & \underline{69.685} \\
ACanvas~\cite{ling2026animatecanvas} & \underline{34.94} & \underline{98.695} & 73.780 \\
FD2~\cite{cai2026flooddiffusion2} & 105.66 & 159.345 & 134.866 \\
ARDY~\cite{zhao2026ardy} & 84.96 & 154.348 & 131.616 \\
ACMDM~\cite{meng2025absolute} & 48.17 & 126.463 & 88.669 \\
FMS (ours) & \textbf{2.95} & \textbf{80.646} & \textbf{52.687} \\
\bottomrule
\end{tabular}
\end{table}

\subsubsection{Execution and Conditioning Settings}
\label{app:exp-block}

\paragraph{Independent history and future strengths.}
The strength experiment fixes history at ten latent tokens, corresponding to one second, and independently varies historical noise and the minimum re-noising of the retained future. All nine configurations use the same pretrained generator and VAE, 5-step DDIM, guidance 7.5, a 2-second future window, and 3-frame commitment. Each sample generates ten new seconds. The two guidance controls remain independently adjustable throughout streaming.

As shown in Table~\ref{app:tab-strength-matrix}, combining a history noise level of 201 with a future floor of 801 yields the lowest FID (31.998) and highest R@1 (62.21\%). With the same history noise level, a floor of 401 yields the highest R@2 and R@3 (79.13\% and 86.46\%). At history noise 999, increasing the future floor from 1 to 401 raises FID from 36.035 to 49.614. These results indicate that balancing historical conditioning and retained-future guidance improves generation.

\begin{table}[t]
\centering
\caption{\textbf{Crossed history noise and future re-noising floor on 3,972 HumanML3D motions.} History length is fixed at one second. The retained future is used in every row. R-precision is in percent.}
\label{app:tab-strength-matrix}
\scriptsize
\setlength{\tabcolsep}{3pt}
\renewcommand{\arraystretch}{1.08}
\begin{tabular}{llccccc}
\toprule
\textbf{History noise} & \textbf{Future floor} & \textbf{FID $\downarrow$} & \textbf{R@1 $\uparrow$} & \textbf{R@2 $\uparrow$} & \textbf{R@3 $\uparrow$} & \textbf{MM $\downarrow$} \\
\midrule
Clean & 1 & 35.738 & 60.67 & 77.52 & 84.84 & 16.323 \\
Clean & 401 & 34.135 & 61.96 & 78.10 & 85.50 & 16.196 \\
Clean & 801 & 33.891 & 60.90 & 76.76 & 84.34 & 16.323 \\
\midrule
201 & 1 & 34.396 & 61.08 & 77.57 & 84.87 & 16.261 \\
201 & 401 & \underline{32.529} & \underline{62.16} & \textbf{79.13} & \textbf{86.46} & \textbf{16.065} \\
201 & 801 & \textbf{31.998} & \textbf{62.21} & \underline{78.88} & \underline{85.60} & \underline{16.115} \\
\midrule
999 & 1 & 36.035 & 61.13 & 77.27 & 85.30 & 16.312 \\
999 & 401 & 49.614 & 58.74 & 76.33 & 84.26 & 16.696 \\
999 & 801 & 46.508 & 60.67 & 77.87 & 85.30 & 16.480 \\
\bottomrule
\end{tabular}
\end{table}

\paragraph{TTO step count.}
We vary the TTO step count after initialization on HumanML3D. For each control type, the 4-, 8-, and 12-step settings share the same initialization and objective. Increasing the step count improves spatial accuracy (Table~\ref{app:tab-tto-step-control}) and reduces FID from 29.952 to 29.813. At 12 steps, the 95th percentile of the complete update time is 95.30\,ms (Table~\ref{app:tab-tto-step-count}).

\begin{table*}[!t]
\centering
\caption{\textbf{Effect of the TTO step count on HumanML3D motion quality and update time.} The 0-step row uses the reference without TTO in Table~\ref{tab:motion_generation_protocol_c}. We time complete steady updates with cached text and report milliseconds. R-precision is in percent.}
\label{app:tab-tto-step-count}
\scriptsize
\setlength{\tabcolsep}{5pt}
\renewcommand{\arraystretch}{1.08}
\begin{tabular}{lcccccccc}
\toprule
 & \multicolumn{6}{c}{\textbf{Motion quality}} & \multicolumn{2}{c}{\textbf{Update Time}} \\
\cmidrule(lr){2-7}\cmidrule(lr){8-9}
\textbf{TTO steps} & \textbf{FID $\downarrow$} & \textbf{R@1 $\uparrow$} & \textbf{R@2 $\uparrow$} & \textbf{R@3 $\uparrow$} & \textbf{MM $\downarrow$} & \textbf{Div. $\rightarrow$} & \textbf{Mean} & \textbf{P95} \\
\midrule
0 & 31.412 & 60.90 & 77.37 & 85.78 & 16.144 & 24.997 & 31.94 & 32.31 \\
4 & 29.952 & 60.73 & 77.24 & 85.57 & 16.127 & 25.087 & 71.75 & 75.07 \\
8 & 29.890 & 60.60 & 77.72 & 85.65 & 16.139 & 25.043 & 82.53 & 85.10 \\
12 & 29.813 & 60.47 & 77.59 & 85.37 & 16.141 & 25.076 & 93.69 & 95.30 \\
\bottomrule
\end{tabular}
\end{table*}

\begin{table*}[!t]
\centering
\caption{\textbf{Effect of the TTO step count on HumanML3D spatial control.} The 0-step row uses the reference without TTO in Table~\ref{tab:motion_generation_protocol_c}. MPJPE is in centimeters. SR5 and SR10 are in percent.}
\label{app:tab-tto-step-control}
\scriptsize
\setlength{\tabcolsep}{5pt}
\renewcommand{\arraystretch}{1.08}
\begin{tabular}{lccccccccc}
\toprule
 & \multicolumn{2}{c}{\textbf{Root XYZ}} & \multicolumn{2}{c}{\textbf{Dense}} & \multicolumn{2}{c}{\textbf{Sparse}} & \multicolumn{2}{c}{\textbf{Full body}} & \textbf{Root XZ} \\
\cmidrule(lr){2-3}\cmidrule(lr){4-5}\cmidrule(lr){6-7}\cmidrule(lr){8-9}\cmidrule(lr){10-10}
\textbf{TTO steps} & \textbf{MPJPE $\downarrow$} & \textbf{SR5 $\uparrow$} & \textbf{MPJPE $\downarrow$} & \textbf{SR5 $\uparrow$} & \textbf{MPJPE $\downarrow$} & \textbf{SR5 $\uparrow$} & \textbf{MPJPE $\downarrow$} & \textbf{SR5 $\uparrow$} & \textbf{SR10 $\uparrow$} \\
\midrule
0 & 4.144 & 27.22 & 8.338 & 4.58 & 9.580 & 13.44 & 6.542 & 10.93 & 45.14 \\
4 & 0.916 & 77.09 & 1.907 & 46.70 & 1.853 & 73.64 & 1.409 & 88.02 & 98.11 \\
8 & 0.708 & 82.30 & 1.125 & 64.70 & 1.025 & 89.17 & 1.084 & 94.52 & 99.75 \\
12 & 0.607 & 84.79 & 0.756 & 76.13 & 0.672 & 95.14 & 0.941 & 95.82 & 99.95 \\
\bottomrule
\end{tabular}
\end{table*}

%% file: sec/F_experiments/5_additional_interaction_experiments.tex
\subsection{Additional Interaction Experiments}
\label{app:exp-interaction}

We evaluate the impact of TVT~\cite{yi2025tvt} adaptation on reconstruction performance. Then, we evaluate interaction generation with 1-latent commitments and examine how the HumanML3D-trained motion prior transfers through geometric control. We also assess LINGO generation with a dedicated text--motion evaluator.

\paragraph{Reconstruction before and after TVT.}
We compare the pretrained HumanML3D VAE with its TVT-adapted counterpart on fixed held-out motions from SAMP, LINGO, TRUMANS, InterHuman, and Inter-X. The HSI evaluation uses 49 SAMP, 3,457 LINGO, and 138 TRUMANS sequences from their respective test splits. Each window uses one second of context to reconstruct the next two seconds at 30\,fps, retaining valid tail frames and excluding context from the error. The HHI evaluation uses 281 InterHuman validation pairs and 563 Inter-X validation pairs in windows of at most 90 frames, excluding padding. Each before/after comparison uses identical motions and the encoder's posterior mean. Table~\ref{app:tab-tvt-reconstruction} shows reduced mean and P95 reconstruction error in HSI and HHI, alongside improved relative body placement in HHI.

\begin{table}[t]
\centering
\caption{\textbf{HSI and HHI reconstruction before and after TVT~\cite{yi2025tvt}.} Entries report mean / frame-level P95 in millimeters. MPJPE averages the 22 joints within each valid frame. Relative root error measures the error in the displacement between the two participants.}
\label{app:tab-tvt-reconstruction}
\scriptsize
\setlength{\tabcolsep}{3pt}
\renewcommand{\arraystretch}{1.08}
\begin{tabular}{llcc}
\toprule
\textbf{Dataset} & \textbf{Quantity} & \textbf{Before TVT $\downarrow$} & \textbf{After TVT~\cite{yi2025tvt} $\downarrow$} \\
\midrule
SAMP & MPJPE & \underline{15.28 / 47.62} & \textbf{7.21 / 17.65} \\
LINGO & MPJPE & \underline{24.05 / 52.22} & \textbf{9.40 / 19.91} \\
TRUMANS & MPJPE & \underline{29.21 / 54.33} & \textbf{12.01 / 21.41} \\
\midrule
InterHuman & Person 1 MPJPE & \underline{41.65 / 85.03} & \textbf{17.19 / 32.52} \\
 & Person 2 MPJPE & \underline{56.81 / 105.63} & \textbf{24.09 / 40.86} \\
 & Relative root & \underline{40.84 / 98.77} & \textbf{15.21 / 35.54} \\
\midrule
Inter-X & Person 1 MPJPE & \underline{14.58 / 32.32} & \textbf{6.27 / 13.32} \\
 & Person 2 MPJPE & \underline{26.90 / 62.55} & \textbf{11.04 / 22.09} \\
 & Relative root & \underline{21.39 / 54.71} & \textbf{7.58 / 18.06} \\
\bottomrule
\end{tabular}
\end{table}

\paragraph{One-latent interaction generation.}
We evaluate Inter-X, InterHuman, TRUMANS, and LINGO by executing one latent token at each update. A token spans three motion frames, giving an execution interval of 0.1 seconds at 30\,fps. The prediction window remains two seconds, and its unexecuted motion is retained across updates. The remaining evaluation settings follow Tables~\ref{tab:hsi_full_control} and~\ref{tab:interx_reactor}.

For adapted HHI, we generate each participant in turn while the other follows the ground-truth motion. The reactor receives only partner observations preceding the current execution boundary. HSI uses the supplied scene observations and interaction goals. Quality and text alignment are measured with the frozen Pos10TMR~\cite{petrovich2023tmr} evaluators used in the main comparison.

Geometric control provides another route from the general motion prior to interaction. We therefore also run the HumanML3D-trained generator and VAE at their original, frozen weights. The controlled base model receives the reference root and both wrist trajectories as explicit spatial commands. HSI additionally retains the annotated joint targets and uses the known scene geometry during TTO. Future-driven control TTO enforces these commands before each 3-frame commitment. The adapted and controlled-base configurations use the same test cohorts described in Appendix~\ref{app:datasets}.

As shown in Table~\ref{app:tab-interaction-token}, shorter commitments give the adapted model lower FID on Inter-X and InterHuman, and longer commitments give lower FID on TRUMANS and LINGO. At either tested interval, the adapted model retains lower FID than the comparison methods for those tasks in Tables~\ref{tab:hsi_full_control} and~\ref{tab:interx_reactor}. With the supplied root and both wrist trajectories, the unadapted HumanML3D base achieves FIDs of 4.210 and 4.382 on Inter-X and InterHuman, respectively, and the highest R-precision at all three ranks on TRUMANS within this comparison. This demonstrates that the shared FMS motion prior can support different interaction tasks given suitable spatial conditions.

\begin{table*}[t]
\centering
\caption{\textbf{Interaction generation with FMS at different commitment lengths.} Latents denotes the number of tokens committed per update, with three motion frames per token at 30\,fps. The controlled base model retains the original HumanML3D generator and VAE and receives reference root/wrist trajectories. HHI control errors apply to these supplied trajectories. HSI control errors use the original annotated joint--time targets. C. mean and C. P95 report the mean and 95th-percentile control errors in millimeters. R-precision is in percent. Adapted HHI conditions on observed partner motion. LINGO uses the HumanML3D-trained Pos10TMR~\cite{petrovich2023tmr}, matching the main comparison. The 2-latent LINGO row uses the result in Table~\ref{tab:hsi_full_control}. Dashes denote unreported values.}
\label{app:tab-interaction-token}
\scriptsize
\setlength{\tabcolsep}{3pt}
\renewcommand{\arraystretch}{1.1}
\begin{tabular}{llcccccccc}
\toprule
\textbf{Dataset} & \textbf{Method} & \textbf{Latents} &
\textbf{FID $\downarrow$} &
\textbf{R@1 $\uparrow$} & \textbf{R@2 $\uparrow$} & \textbf{R@3 $\uparrow$} & \textbf{MM $\downarrow$} &
\textbf{C. mean $\downarrow$} & \textbf{C. P95 $\downarrow$} \\
\midrule
\multirow{4}{*}{Inter-X}
 & \textit{Ground truth} & \textit{\textemdash}
 & \textit{0.000} & \textit{56.17} & \textit{71.50} & \textit{76.93} & \textit{1.845} & \textit{0} & \textit{0} \\
 & \multirow{2}{*}{FMS (ours, adapted)} & 1
 & \underline{10.871} & \underline{51.86} & 66.28 & 72.21 & 1.987 & \textemdash & \textemdash \\
 & & 3
 & 12.400 & 51.68 & \underline{66.31} & \underline{72.39} & \underline{1.985} & \textemdash & \textemdash \\
 & FMS (ours, base + control) & 1
 & \textbf{4.210} & \textbf{55.40} & \textbf{71.00} & \textbf{75.81} & \textbf{1.882} & 43.89 & 105.61 \\
\midrule
\multirow{4}{*}{InterHuman}
 & \textit{Ground truth} & \textit{\textemdash}
 & \textit{0.000} & \textit{46.57} & \textit{62.91} & \textit{73.20} & \textit{26.613} & \textit{0} & \textit{0} \\
 & \multirow{2}{*}{FMS (ours, adapted)} & 1
 & \underline{11.391} & \underline{46.73} & \underline{64.05} & \underline{73.77} & \underline{26.658} & \textemdash & \textemdash \\
 & & 3
 & 12.344 & \textbf{47.79} & \textbf{65.11} & \textbf{75.49} & \textbf{26.534} & \textemdash & \textemdash \\
 & FMS (ours, base + control) & 1
 & \textbf{4.382} & 44.69 & 61.85 & 71.32 & 27.133 & 69.28 & 173.22 \\
\midrule
\multirow{4}{*}{TRUMANS}
 & \textit{Ground truth} & \textit{\textemdash}
 & \textit{0.000} & \textit{66.20} & \textit{83.12} & \textit{89.52} & \textit{14.974} & \textit{0} & \textit{0} \\
 & \multirow{2}{*}{FMS (ours, adapted)} & 1
 & \underline{10.798} & 50.33 & 66.31 & 75.34 & 16.707 & \textbf{11.13} & \textbf{40.28} \\
 & & 2
 & \textbf{7.734} & \underline{53.94} & \underline{70.54} & \underline{79.83} & \textbf{16.329} & \underline{12.31} & \underline{48.57} \\
 & FMS (ours, base + control) & 1
 & 21.322 & \textbf{57.66} & \textbf{75.96} & \textbf{84.13} & \underline{16.410} & 65.20 & 238.13 \\
\midrule
\multirow{4}{*}{LINGO}
 & \textit{Ground truth} & \textit{\textemdash}
 & \textit{0.000} & \textit{23.98} & \textit{39.40} & \textit{51.16} & \textit{18.702} & \textit{0} & \textit{0} \\
 & \multirow{2}{*}{FMS (ours, adapted)} & 1
 & \underline{1.687} & \underline{23.95} & \underline{40.65} & \underline{52.97} & \textbf{18.590} & \textbf{10.95} & \underline{35.19} \\
 & & 2
 & \textbf{1.540} & \textbf{24.98} & \textbf{41.59} & \textbf{53.44} & \textemdash & \underline{11.281} & \textbf{33.961} \\
 & FMS (ours, base + control) & 1
 & 8.353 & 23.89 & 39.62 & 51.31 & \underline{18.669} & 46.84 & 145.74 \\
\bottomrule
\end{tabular}
\end{table*}

\paragraph{TRUMANS with repaired motion.}
In the main text, we use officially released checkpoints with their native inputs to faithfully reproduce their results. Table~\ref{tab:hsi_full_control} reports the released TRUMANS checkpoint, ReMoGen, and FMS on the shared spatial targets. For reference, we also add a text encoder to TRUMANS and train it on both repaired text and the original action labels. At inference, it receives the original action schedule, the observed scene, and the recorded pelvis XZ waypoint at each prediction-window endpoint. The text-conditioned version also receives the same enhanced description as FMS. Table~\ref{app:tab-trumans-retrained} reports the results on the 461 test events. R-precision uses the six enhanced descriptions for each event.

The enhanced descriptions specify posture and action progression within each class. With these finer instructions, FID drops from 26.787 to 25.223 (Table~\ref{app:tab-trumans-retrained}). Mean control error also falls from 458.245 to 419.819\,mm. R-precision is lower at all three ranks under the same scoring protocol. This is consistent with the greater difficulty of following more detailed instructions.

\begin{table}[t]
\centering
\caption{\textbf{Comparison of methods on TRUMANS, including a variant trained on refined motion captions.} TRUMANS$^{a}$ uses the released checkpoint with action labels. TRUMANS$^{b}$ is adapted with action labels, and TRUMANS$^{c}$ with action labels and refined captions. The released TRUMANS, ReMoGen, and FMS results come from Table~\ref{tab:hsi_full_control}. The adapted variants use native prediction-window waypoints. R-precision is in percent. Control errors are in millimeters. \textbf{Bold} marks the best results within each evaluation protocol.}
\label{app:tab-trumans-retrained}
\scriptsize
\setlength{\tabcolsep}{2pt}
\begin{tabular}{lrrrrrr}
\toprule
\textbf{Method} & \textbf{FID $\downarrow$} & \textbf{R@1 $\uparrow$} & \textbf{R@2 $\uparrow$} & \textbf{R@3 $\uparrow$} & \textbf{C. mean $\downarrow$} & \textbf{C. P95 $\downarrow$} \\
\midrule
TRUMANS$^{a}$~\cite{jiang2024trumans} & 23.273 & 40.74 & 54.92 & 62.51 & 264.145 & 1145.152 \\
TRUMANS$^{b}$ & 26.787 & \textbf{34.67} & \textbf{49.89} & \textbf{59.11} & 458.245 & 1241.311 \\
TRUMANS$^{c}$ & \textbf{25.223} & 34.56 & 48.73 & 57.38 & \textbf{419.819} & \textbf{1189.581} \\
ReMoGen~\cite{ye2026remogen} & 11.491 & 42.99 & 58.53 & 68.26 & 100.814 & 425.478 \\
\textbf{FMS (ours)} & \textbf{7.734} & \textbf{53.94} & \textbf{70.54} & \textbf{79.83} & \textbf{12.314} & \textbf{48.573} \\
\bottomrule
\end{tabular}
\end{table}

\paragraph{SAMP with enhanced annotations.}
In the main text, we evaluate comparison methods with their officially released checkpoints and native inputs to faithfully reproduce their results. For reference, we also evaluate methods trained on our enhanced SAMP annotations (Appendix~\ref{app:data-samp}). Specifically, TeSMo~\cite{yi2024tesmo} and ReMoGen~\cite{ye2026remogen} support text input, so we train both on the enhanced descriptions and their paired motions.

Table~\ref{app:tab-samp-annotations} reports the results. Training on our data lowers TeSMo's FID from 139.057 to 58.269 and improves R-precision at all three ranks under the evaluation in Table~\ref{tab:hsi_full_control}. FMS retains the lead in FID and R-precision. TeSMo's gains show that the enhanced SAMP descriptions provide effective training supervision for other motion generators.

\begin{table}[t]
\centering
\caption{\textbf{SAMP generation with enhanced annotations.} We evaluate the released TeSMo checkpoint and models trained with the enhanced annotations on the same test motions and captions as Table~\ref{tab:hsi_full_control}. All rows use the same frozen evaluator. R-precision is in percent.}
\label{app:tab-samp-annotations}
\scriptsize
\setlength{\tabcolsep}{3pt}
\begin{tabular}{lrrrr}
\toprule
\textbf{Method} & \textbf{FID $\downarrow$} & \textbf{R@1 $\uparrow$} & \textbf{R@2 $\uparrow$} & \textbf{R@3 $\uparrow$} \\
\midrule
TeSMo~\cite{yi2024tesmo} (released) & 139.057 & 16.00 & 32.00 & 42.00 \\
TeSMo~\cite{yi2024tesmo} (trained) & 58.269 & 19.33 & 41.33 & 48.67 \\
ReMoGen~\cite{ye2026remogen} (trained) & 54.561 & 16.00 & 35.33 & 52.67 \\
\textbf{FMS (ours)} & \textbf{49.579} & \textbf{32.67} & \textbf{48.00} & \textbf{58.67} \\
\bottomrule
\end{tabular}
\end{table}

\paragraph{LINGO with original captions.}
For LINGO, we retain the original captions and primarily repair the joint rotations required by FMS's full SMPL representation (Appendix~\ref{app:data-lingo}). The released LINGO model uses its native joint positions, which remain unchanged by the rotation repair. We use its released checkpoint and the shared evaluation protocol to ensure a fair comparison.

\paragraph{Inter-X initialization for InterHuman.}
We compare InterHuman training with and without initialization from the Inter-X reactor. Both runs use the same TVT VAE and a 6,400-update schedule. The interaction prior learned on Inter-X reduces FID from 22.687 to 12.344 and raises Contact F1 from 48.48\% to 54.94\% (Table~\ref{app:tab-interhuman-init}).

\begin{table*}[t]
\centering
\caption{\textbf{Effect of Inter-X initialization on InterHuman reaction generation.} Both variants use the original interaction descriptions. Each participant takes a turn as the reactor and receives only the observed past of the other participant. R-precision and Contact F1 are in percent.}
\label{app:tab-interhuman-init}
\scriptsize
\setlength{\tabcolsep}{4pt}
\begin{tabular}{lrrrrrrrr}
\toprule
\textbf{Training} & \textbf{FID $\downarrow$} & \textbf{R@1 $\uparrow$} & \textbf{R@2 $\uparrow$} & \textbf{R@3 $\uparrow$} & \textbf{MM $\downarrow$} & \textbf{Div.} & \textbf{C.F1 $\uparrow$} & \textbf{Peak jerk $\downarrow$} \\
\midrule
Without Inter-X initialization & 22.687 & 42.89 & 59.89 & 70.83 & 27.724 & 41.377 & 48.48 & 0.8693 \\
\textbf{FMS (ours)} & \textbf{12.344} & \textbf{47.79} & \textbf{65.11} & \textbf{75.49} & \textbf{26.534} & 41.813 & \textbf{54.94} & \textbf{0.8483} \\
\bottomrule
\end{tabular}
\end{table*}

\paragraph{InterHuman with individual descriptions.}
The InterHuman comparison in Table~\ref{tab:interx_reactor} uses the original interaction descriptions for all comparison methods. We additionally evaluate reaction generation from individual descriptions.

We generate each participant in turn on the same 612 InterHuman test pairs as Table~\ref{tab:interx_reactor}. Here, we train ReMoGen~\cite{ye2026remogen} on the same individual descriptions used in FMS training. At inference, both models receive the individual description of the participant they generate. Both observe only ground-truth partner frames before the execution boundary. We use the frozen HumanML3D Pos10TMR to score the generated participant and Contact F1 to score contact in the pair. The shared captions, observations, and scoring ensure a fair comparison. FMS achieves lower FID and higher R-precision at each rank. FMS also achieves higher Contact F1 (Table~\ref{app:tab-interhuman-individual}).

\begin{table}[t]
\centering
\caption{\textbf{InterHuman generation with individual descriptions.} The two role assignments give 1,224 generated responses. Scores cover up to 10 seconds. Pos10TMR uses the generated participant only, and Contact F1 uses the pair. R-precision and Contact F1 are in percent.}
\label{app:tab-interhuman-individual}
\scriptsize
\setlength{\tabcolsep}{2.7pt}
\begin{tabular}{lrrrrrrr}
\toprule
\textbf{Method} & \textbf{FID $\downarrow$} & \textbf{R@1 $\uparrow$} & \textbf{R@2 $\uparrow$} & \textbf{R@3 $\uparrow$} & \textbf{MM $\downarrow$} & \textbf{Div.} & \textbf{C.F1 $\uparrow$} \\
\midrule
\textit{Ground truth} & \textit{0.000} & \textit{32.27} & \textit{47.79} & \textit{57.03} & \textit{18.873} & \textit{23.411} & -- \\
ReMoGen~\cite{ye2026remogen} & 63.246 & 22.71 & 37.66 & 49.51 & 19.616 & 23.524 & 54.55 \\
\textbf{FMS (ours)} & \textbf{12.267} & \textbf{34.07} & \textbf{50.08} & \textbf{60.38} & \textbf{18.632} & 23.526 & \textbf{55.29} \\
\bottomrule
\end{tabular}
\end{table}

\paragraph{A dedicated LINGO evaluator.}
LINGO pairs short instructions with scene-interaction motion. To measure this alignment while comparing motion representations fairly, we use a dedicated Pos10TMR that takes only the XYZ positions of 22 joints. It initializes from the HumanML3D evaluator and is fine-tuned on 12,673 LINGO training actions. Retrieval on 1,810 validation actions selects epoch 95. Its ground-truth test retrieval reaches 57.72\%, 77.27\%, and 86.62\% at R@1, R@2, and R@3, respectively.

Table~\ref{app:tab-lingo-dedicated} compares LINGO~\cite{jiang2024lingo}, ReMoGen~\cite{ye2026remogen}, and a validation-selected FMS configuration under this evaluator. This additional FMS configuration commits 45 frames per update, corresponding to 1.5 seconds, complementing the 1-latent setting above. Every result uses the same 3,198 test actions and one generated continuation per query. FMS outperforms LINGO and ReMoGen in FID, R-precision, and matching distance.

\begin{table}[t]
\centering
\caption{\textbf{LINGO generation evaluated with the dedicated Pos10TMR~\cite{petrovich2023tmr} on 3,198 test actions.} Scores cover each valid sequence for up to ten seconds. FMS uses the validation-selected configuration with 1.5 seconds of motion per commitment. Motion inputs use rendered-body FK joints for FMS and ReMoGen and native joint positions for LINGO. R-precision is in percent. \textbf{Bold} and \underline{underlining} mark the best and second-best generated results. Diversity is ranked by distance from ground truth.}
\label{app:tab-lingo-dedicated}
\scriptsize
\setlength{\tabcolsep}{3pt}
\renewcommand{\arraystretch}{1.1}
\begin{tabular}{lcccccc}
\toprule
\textbf{Method} & \textbf{FID $\downarrow$} & \textbf{R@1 $\uparrow$} & \textbf{R@2 $\uparrow$} & \textbf{R@3 $\uparrow$} & \textbf{MM $\downarrow$} & \textbf{Div. $\rightarrow$} \\
\midrule
\textit{Ground truth} & \textit{0.000} & \textit{57.72} & \textit{77.27} & \textit{86.62} & \textit{12.055} & \textit{25.280} \\
\midrule
LINGO~\cite{jiang2024lingo} & 18.528 & 51.13 & 68.89 & 78.24 & 14.026 & 25.020 \\
ReMoGen~\cite{ye2026remogen} & \underline{2.647} & \underline{57.97} & \underline{77.80} & \underline{87.46} & \underline{11.910} & \underline{25.495} \\
\textbf{FMS (ours)} & \textbf{1.854} & \textbf{58.82} & \textbf{78.77} & \textbf{88.31} & \textbf{11.549} & \textbf{25.373} \\
\bottomrule
\end{tabular}
\end{table}

\paragraph{Extension to two-person generation.}
We extend FMS to generate both participants of an Inter-X interaction from their observed initial motion. Each stream uses the individual description for its assigned role. The two motion streams update synchronously, with each stream observing the other participant's generated past and retaining its own unexecuted prediction. FMS commits nine frames, or 0.3\,s, per update.
Figure~\ref{app:fig-selected-hhi} illustrates this extension for walking together while holding an arm and dancing while holding hands.

Following \citet{ye2026remogen}, we evaluate with the Inter-X text--motion evaluator at 10\,fps using its native 64-candidate retrieval. The same 1,695 test pairs provide 3,390 queries, scoring each participant's generated motion against its role-specific description. ReGenNet~\cite{xu2024regennet} and FreeMotion~\cite{fan2024freemotion} use their Inter-X-trained checkpoints, while ReMoGen uses its Inter-X checkpoint. Table~\ref{app:tab-hhi-extension} shows that FMS achieves the lowest FID and matching distance and the highest R@1, R@2, and R@3 among the compared methods.

\begin{table}[t]
\centering
\caption{\textbf{Two-person generation on Inter-X using the 10-fps text--motion evaluator and native 64-candidate retrieval.} All methods share 1,695 test pairs, 3,390 role-specific queries, and the same observed initialization. Both participants are generated. R-precision is in percent. MM is the mean text--motion embedding distance.}
\label{app:tab-hhi-extension}
\scriptsize
\setlength{\tabcolsep}{2pt}
\renewcommand{\arraystretch}{1.08}
\begin{tabular}{lccccc}
\toprule
\textbf{Method} & \textbf{FID $\downarrow$} & \textbf{R@1 $\uparrow$} & \textbf{R@2 $\uparrow$} & \textbf{R@3 $\uparrow$} & \textbf{MM $\downarrow$} \\
\midrule
ReGenNet~\cite{xu2024regennet} & 2.212 & 8.50 & 15.01 & 19.59 & 6.198 \\
FreeMotion~\cite{fan2024freemotion} & 0.266 & \underline{24.13} & \underline{40.38} & \underline{50.94} & \underline{3.803} \\
ReMoGen~\cite{ye2026remogen} & \underline{0.206} & 21.80 & 37.05 & 46.73 & 4.041 \\
\midrule
\textbf{FMS (ours)} & \textbf{0.187} & \textbf{24.81} & \textbf{41.59} & \textbf{51.95} & \textbf{3.751} \\
\bottomrule
\end{tabular}
\end{table}

%% file: sec/F_experiments/6_text_motion_evaluators.tex
\subsection{Text--Motion Evaluators}
\label{app:exp-evaluator}

\paragraph{Dataset-specific evaluation.}
Table~\ref{app:tab-evaluator-retrieval} compares our dataset-specific Pos10TMR~\cite{petrovich2023tmr} models with published evaluators. Each evaluator uses positions from 22 joints per participant and can score generators operating at 10, 20, or 30\,fps. The InterHuman and Inter-X rows score both participants' motion against the source interaction description.

\paragraph{Transfer of the HumanML3D evaluator.}
We compare the frozen HumanML3D-trained Pos10TMR with evaluators trained on BABEL, TRUMANS, LINGO, and SAMP. Within each dataset, both models score the same ground-truth motion intervals and descriptions using identical 32-candidate groups. Each evaluator retains its own frozen text encoder and normalization.

Table~\ref{app:tab-evaluator-transfer} shows strong transfer from HumanML3D to BABEL and substantial gains from training on scene-interaction data. Dataset-specific training raises R@1 from 15.84\% to 66.20\% on TRUMANS and from 23.98\% to 57.72\% on LINGO. Learning the motion--language associations of these datasets strengthens retrieval while preserving the common position input.

\begin{table}[t]
\centering
\caption{\textbf{Ground-truth retrieval with HumanML3D-trained and dataset-specific Pos10TMR~\cite{petrovich2023tmr} models.} Both models score the same positions, descriptions, and 32-candidate groups within each dataset. The query count is the number of motion--caption pairs. TRUMANS averages retrieval equally over six descriptions per motion. R-precision is in percent. \textbf{Bold} and \underline{underlining} mark the higher and lower results, respectively, for each dataset and metric.}
\label{app:tab-evaluator-transfer}
\scriptsize
\setlength{\tabcolsep}{2pt}
\renewcommand{\arraystretch}{1.08}
\begin{tabular}{lccccccc}
\toprule
 & & \multicolumn{6}{c}{\textbf{Pos10TMR}~\cite{petrovich2023tmr}} \\
\textbf{Dataset} & \textbf{Queries} & \multicolumn{3}{c}{\textbf{HumanML3D-trained}} & \multicolumn{3}{c}{\textbf{Dataset-specific}} \\
\cmidrule(lr){3-5}\cmidrule(lr){6-8}
 & & \textbf{R@1 $\uparrow$} & \textbf{R@2 $\uparrow$} & \textbf{R@3 $\uparrow$} & \textbf{R@1 $\uparrow$} & \textbf{R@2 $\uparrow$} & \textbf{R@3 $\uparrow$} \\
\midrule
BABEL & 884 & \underline{43.67} & \textbf{61.88} & \textbf{74.43} & \textbf{44.00} & \underline{61.54} & \underline{73.30} \\
TRUMANS & 2,766 & \underline{15.84} & \underline{27.87} & \underline{38.11} & \textbf{66.20} & \textbf{83.12} & \textbf{89.52} \\
LINGO & 3,198 & \underline{23.98} & \underline{39.40} & \underline{51.16} & \textbf{57.72} & \textbf{77.27} & \textbf{86.62} \\
SAMP & 150 & \underline{10.00} & \underline{16.00} & \underline{22.00} & \textbf{28.67} & \textbf{45.33} & \textbf{57.33} \\
\bottomrule
\end{tabular}
\end{table}

%% file: sec/F_experiments/8_history_guidance.tex
\subsection{History Guidance and Transition Stability}
\label{app:exp-history-guidance}

We use transitions in BABEL to test how historical guidance affects the executed motion after an instruction change. We form two disjoint sets from the BABEL validation split after excluding source recordings shared with HumanML3D training. The first set randomly selects 144 of 146 eligible annotated transitions to fill batches of 16. The second set randomly selects 64 of 65 eligible transitions from the remaining recordings. It contains 62 switches between adjacent intervals with different action labels and two annotated transitions.

Within each recording, all settings use the same initial motion and paired sampling seeds. We use 6,000 paired bootstrap samples grouped by recording to compute confidence intervals.

Each update predicts two seconds from one second of executed history and commits three frames. Future reuse carries the remaining 57 frames into the next update. Paired runs share the first commitment after the instruction change. We vary history guidance in a single update to measure its immediate effect, then in successive updates to measure its effect on the executed motion.

\paragraph{Transition measures.}
Commitment-boundary jerk measures smoothness where consecutive commitments meet. Following \citet{ye2026remogen}, we use the third finite difference of joint positions. At each boundary, we compute $30^3(p_1-3p_0+3p_{-1}-p_{-2})$ at 30\,fps. We take the root mean square of the vector magnitudes across 22 joints. The reference motion uses the same boundary times.

To measure progress toward the new instruction, we match each generated frame against two sets of templates. One describes the preceding action and the other describes the target action. The frame descriptor uses pelvis-relative pose, pelvis height, and changes in pose and pelvis position over four frames. Let $d_{\mathrm{old}}$ and $d_{\mathrm{target}}$ be the nearest distances to the two sets. The matching score is $(d_{\mathrm{old}}-d_{\mathrm{target}})/\max(d_{\mathrm{old}}+d_{\mathrm{target}},10^{-7})$. We average the score over the frames after the reference enters the target stage.

A rollout reaches the target stage when six consecutive frames score at least 0.20 and meet the recording's target-distance threshold. Arrival time is measured from the instruction change to the last of these six frames. For runs ending before arrival, we use the observation duration. Old-stage duration counts how long the generated motion still matches the preceding action after the reference enters the target stage.

We measure prediction stability over the 57 future frames shared by consecutive predictions. Prediction change is the mean joint displacement between the two predictions. A withdrawal occurs when a frame matches the target stage in the first prediction and its matching score falls to zero or below in the next prediction. We report withdrawals as a percentage of the frames that matched initially.

\paragraph{Varying history guidance at a fixed state.}
We replay updates at 0.4 and 0.9 seconds after the instruction change to isolate the direct effect of historical guidance. Each replay fixes the executed history, retained future, text, diffusion timestep, and sampling noise. We compute predictions with and without historical guidance, denoted by $\widehat\epsilon_H$ and $\widehat\epsilon_{\varnothing}$. The history strength $g$ scales their difference in $\widehat\epsilon_{\varnothing}+g(\widehat\epsilon_H-\widehat\epsilon_{\varnothing})$. We compare $g=1$ and $g=4$ with the same future reuse.

At the same state, $1\times$ guidance gives smoother commitments than $4\times$ guidance in both sets (Table~\ref{app:tab-history-jerk}). In the independent set, $1\times$ reduces the fixed-state P95 jerk by 102.3\,m/s$^3$ and improves the target-stage matching score by 0.0188. The benefit persists across updates. Closed-loop P95 is 381.5\,m/s$^3$ at $1\times$, close to 376.7\,m/s$^3$ in the recorded motions, versus 840.7\,m/s$^3$ at $4\times$.

\begin{table}[!t]
\centering
\caption{\textbf{Comparison of commitment-boundary jerk between different history strengths.} Fixed-state replay measures a single update. Closed-loop runs share the first commitment and then update their own history. Jerk is in m/s$^3$. Differences give $4\times$ minus $1\times$ with 95\% confidence intervals.}
\label{app:tab-history-jerk}
\scriptsize
\setlength{\tabcolsep}{4pt}
\begin{tabular}{lrrr}
\toprule
\textbf{History strength} & \shortstack{\textbf{Closed-loop}\\\textbf{P95}} & \shortstack{\textbf{Fixed-state}\\\textbf{P95}} & \shortstack{\textbf{Fixed-state}\\\textbf{mean}} \\
\midrule
\rowcolor{gray!15}\multicolumn{4}{l}{\textbf{64 recordings, four seeds}} \\
Reference & 426.1 & 358.8 & 137.2 \\
$1\times$ & 383.7 & 384.4 & 195.1 \\
$4\times$ & 548.6 & 471.5 & 227.6 \\
\midrule
Difference & $+164.9$ & $+87.0$ & $+32.6$ \\
 & [65.1, 381.9] & [24.9, 130.0] & [22.7, 43.8] \\
\midrule
\rowcolor{gray!15}\multicolumn{4}{l}{\textbf{144 recordings, two seeds}} \\
Reference & 376.7 & 371.2 & 139.3 \\
$1\times$ & 381.5 & 384.5 & 195.2 \\
$4\times$ & 840.7 & 486.8 & 230.8 \\
\midrule
Difference & $+459.2$ & $+102.3$ & $+35.6$ \\
 & [383.1, 530.1] & [42.7, 137.6] & [27.4, 44.3] \\
\bottomrule
\end{tabular}
\end{table}

\begin{figure*}[!t]
\centering
\includegraphics[width=.72\textwidth]{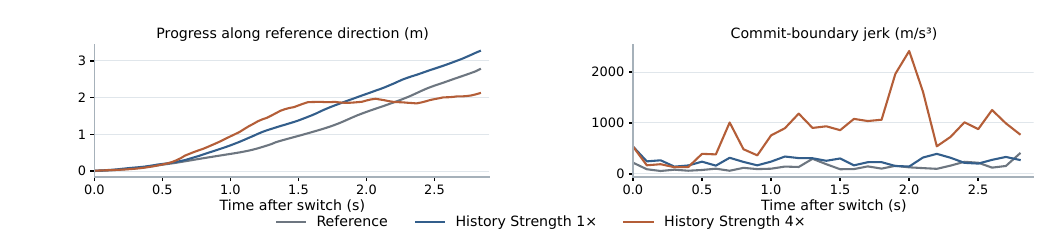}
\caption{\textbf{Progress and jerk in the generated motion transition}, in the sitting-to-walking case. The left plot measures progress along the reference walking direction. The right plot measures jerk at each commitment boundary.}
\label{app:fig-history-curves}
\end{figure*}

\paragraph{History strength during closed-loop execution.}
To measure how the effect accumulates, we retain the future in every run and apply the assigned history strength after the shared first commitment. At $g=0$, the denoiser uses $\widehat\epsilon_{\varnothing}$. At $g=1$, it uses $\widehat\epsilon_H$. Strengths of 2 and 4 amplify the same history contribution. Table~\ref{app:tab-history-gain} follows each run from the instruction change through the subsequent commitments.

\begin{figure*}[t]
\centering
\includegraphics[width=0.75\textwidth]{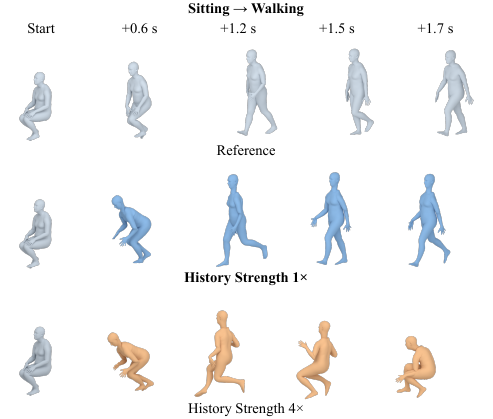}
\caption{\textbf{Visual comparison of generated motion with different history strengths in the sitting-to-walking task.} The two runs share the observed motion, first prediction, text, and seed. With $1\times$ history guidance, the person stands and continues walking.}
\label{app:fig-history-gain}
\end{figure*}

With the same future reuse, $1\times$ guidance brings 122 of 288 independent runs to the target stage, compared with 83 at $4\times$. This is a gain of 13.5 percentage points. At $1\times$, consecutive predictions change by 38.7\,mm, compared with 175.0\,mm at $4\times$. The target-stage matching score also improves from 0.152 to 0.218. The $1\times$ setting keeps predictions stable across updates and lets the requested action progress. Figures~\ref{app:fig-history-curves} and~\ref{app:fig-history-gain} show this effect in a sitting-to-walking transition.

\begin{table}[t]
\centering
\caption{\textbf{Comparison of closed-loop transitions across different history strengths.} Both sets use the HumanML3D motion prior and retain the unexecuted prediction. Arrival counts rollouts that reach the target stage. Time averages arrival times and observation durations. P95 jerk is in m/s$^3$.}
\label{app:tab-history-gain}
\scriptsize
\setlength{\tabcolsep}{1.5pt}
\begin{tabular}{lrrrrrrr}
\toprule
\shortstack[l]{\textbf{History}\\\textbf{strength}} & \textbf{Arrival} & \shortstack{\textbf{Time}\\(s)} & \shortstack{\textbf{Old stage}\\(s)} & \textbf{Match} & \shortstack{\textbf{Change}\\(mm)} & \shortstack{\textbf{Withdrawal}\\(\%)} & \shortstack{\textbf{P95}\\\textbf{jerk}} \\
\midrule
\rowcolor{gray!15}\multicolumn{8}{l}{\textbf{64 recordings, four seeds}} \\
$0\times$ & 169/256 & 1.001 & 0.022 & 0.251 & 51.8 & 0.015 & 404.6 \\
$1\times$ & 173/256 & 0.973 & 0.022 & 0.257 & 42.5 & 0.000 & 383.7 \\
$2\times$ & 174/256 & 0.975 & 0.030 & 0.244 & 54.0 & 0.054 & 392.6 \\
$4\times$ & 161/256 & 1.030 & 0.022 & 0.187 & 135.3 & 0.420 & 548.6 \\
\midrule
\rowcolor{gray!15}\multicolumn{8}{l}{\textbf{144 recordings, two seeds}} \\
$0\times$ & 113/288 & 1.629 & 0.041 & 0.194 & 47.3 & 0.068 & 397.9 \\
$1\times$ & 122/288 & 1.594 & 0.052 & 0.218 & 38.7 & 0.061 & 381.5 \\
$2\times$ & 115/288 & 1.609 & 0.058 & 0.202 & 57.7 & 0.120 & 410.0 \\
$4\times$ & 83/288 & 1.740 & 0.026 & 0.152 & 175.0 & 0.837 & 840.7 \\
\bottomrule
\end{tabular}
\end{table}

\paragraph{Effect of history noising on transitions.}
We evaluate the four history and future settings in Table~\ref{tab:history_future_carry} on the BABEL-adapted FMS. All runs receive text and share the initial commitment within each pair.

With future reuse active in both settings, noising history improves the target-stage matching score by 0.0148 over clean history. It also lowers P95 jerk by 106.7\,m/s$^3$. Relative to \textit{Future only}, the matching score increases by 0.0342. \textit{Noised history + future} gives the highest target-stage match and the smoothest commitments of the four settings in Table~\ref{app:tab-history-babel}.

\begin{table*}[t]
\centering
\caption{\textbf{Effect of history noising on action transitions.} Each setting uses four paired seeds for each of 144 recordings. Future reuse uses $\tau_{\min}=401$. P95 jerk is in m/s$^3$. Paired changes include 95\% confidence intervals.}
\label{app:tab-history-babel}
\scriptsize
\setlength{\tabcolsep}{4pt}
\begin{minipage}{0.94\textwidth}
\begin{tabular*}{\linewidth}{@{\extracolsep{\fill}}lrrrrrrr@{}}
\toprule
\textbf{Condition} & \textbf{Arrival} & \textbf{Time (s)} & \textbf{Old stage (s)} & \textbf{Match} & \textbf{Change (mm)} & \textbf{Withdrawal (\%)} & \textbf{P95 jerk} \\
\midrule
Noised history + future & 180/576 & 1.672 & 0.002 & 0.228 & 62.1 & 0.009 & 1206.7 \\
Future only$^{b}$ & 167/576 & 1.707 & 0.005 & 0.194 & 94.5 & 0.237 & 1307.0 \\
Clean history + future$^{a}$ & 174/576 & 1.706 & 0.004 & 0.213 & 60.7 & 0.016 & 1313.4 \\
History only & 144/576 & 1.772 & 0.005 & 0.191 & 118.1 & 0.515 & 1464.7 \\
\bottomrule
\end{tabular*}
\par\smallskip
{\raggedright\footnotesize
$^{a}$ Noised history + future minus Clean history + future gives Match $+0.0148$ [0.0090, 0.0209] and P95 jerk $-106.7$ [$-190.9$, $-28.9$].\par
$^{b}$ Noised history + future minus Future only gives Match $+0.0342$ [0.0121, 0.0571].\par
}
\end{minipage}
\end{table*}

\paragraph{History noising at increased history strength.}
We return to the HumanML3D motion prior and test whether noising history improves transitions at increased history strength. When history guides the denoiser, we use $g=4$. The two settings with future reuse share the text and initial commitment. Both use $\tau_{\min}=1$. One uses clean history and the other noises all ten history tokens at timestep 601.

At the same history strength, noising raises the number of arrivals from 83 to 109 out of 288 (Table~\ref{app:tab-history-stress}). The arrival rate improves by 9.03 percentage points, and the matching score improves by 0.0488. Noising also reduces prediction change by 72.7\,mm and P95 jerk by 275.4\,m/s$^3$. These paired results show that history noising keeps commitments smoother and helps the motion reach the new action even at increased history strength.

\begin{table*}[t]
\centering
\caption{\textbf{Impact of history noising on transitions at increased history strength.} Each setting uses two paired seeds for each of 144 recordings. History-conditioned settings use $g=4$. Future reuse uses $\tau_{\min}=1$. P95 jerk is in m/s$^3$. Paired changes include 95\% confidence intervals. The change in arrival rate is in percentage points.}
\label{app:tab-history-stress}
\scriptsize
\setlength{\tabcolsep}{4pt}
\begin{minipage}{0.94\textwidth}
\begin{tabular*}{\linewidth}{@{\extracolsep{\fill}}lrrrrrrr@{}}
\toprule
\textbf{Condition} & \textbf{Arrival} & \textbf{Time (s)} & \textbf{Old stage (s)} & \textbf{Match} & \textbf{Change (mm)} & \textbf{Withdrawal (\%)} & \textbf{P95 jerk} \\
\midrule
Noised history + future & 109/288 & 1.651 & 0.025 & 0.201 & 102.3 & 0.146 & 565.3 \\
Future only & 113/288 & 1.629 & 0.041 & 0.194 & 47.3 & 0.068 & 397.9 \\
Clean history + future$^{a}$ & 83/288 & 1.740 & 0.026 & 0.152 & 175.0 & 0.837 & 840.7 \\
History only & 0/288 & 2.100 & 0.000 & $-0.007$ & 1128.9 & 23.488 & 34211.1 \\
\bottomrule
\end{tabular*}
\par\smallskip
{\raggedright\footnotesize
$^{a}$ Noised history + future minus Clean history + future gives arrival rate $+9.03$ percentage points [4.51, 13.89], Match $+0.0488$ [0.0315, 0.0659], prediction change $-72.7$ mm [$-83.8$, $-62.0$], and P95 jerk $-275.4$ m/s$^3$ [$-335.1$, $-206.4$].\par
}
\end{minipage}
\end{table*}

\begin{figure*}[t]
\centering
\includegraphics[page=1,width=\textwidth]{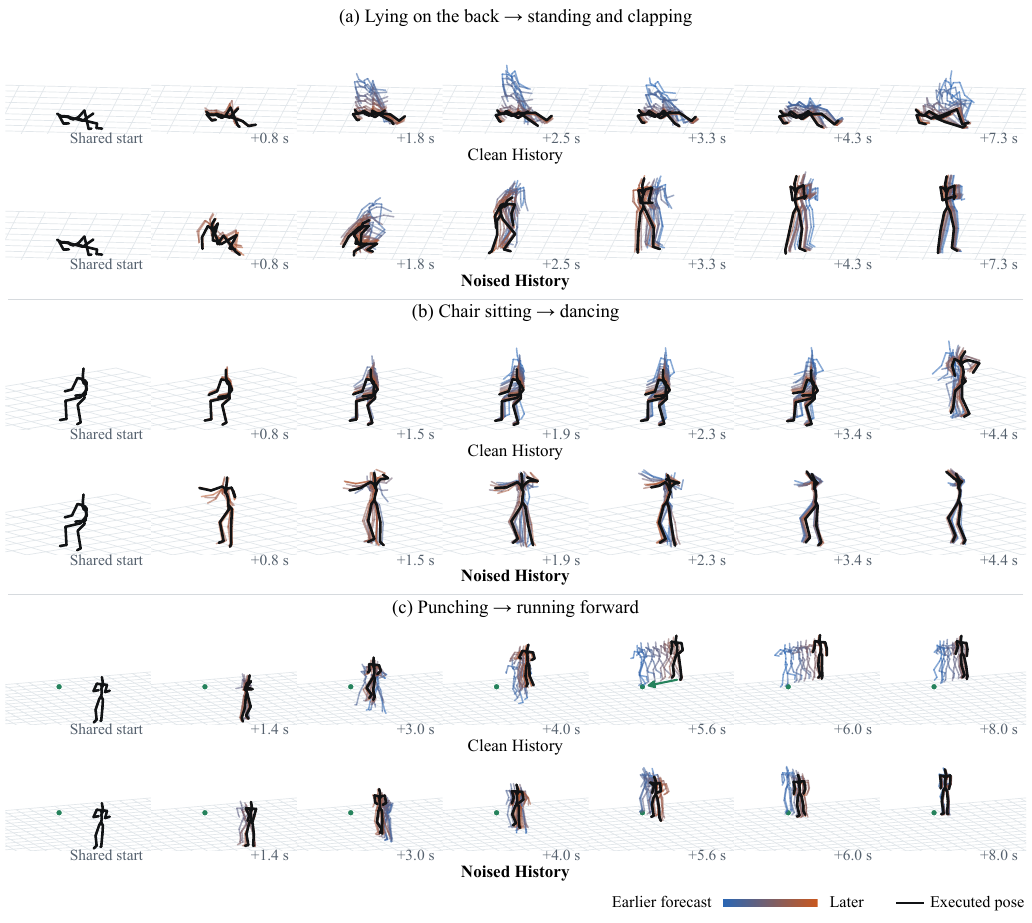}
\caption{\textbf{Predicted and executed poses at shared future times.} Each column aligns successive forecasts to the same motion time. Earlier forecasts are blue and later forecasts are orange. Black shows the executed pose. Each row uses the weights trained for its history setting.}
\label{app:fig-history-overlay}
\end{figure*}

\begin{figure*}[t]
\centering
\includegraphics[width=\linewidth]{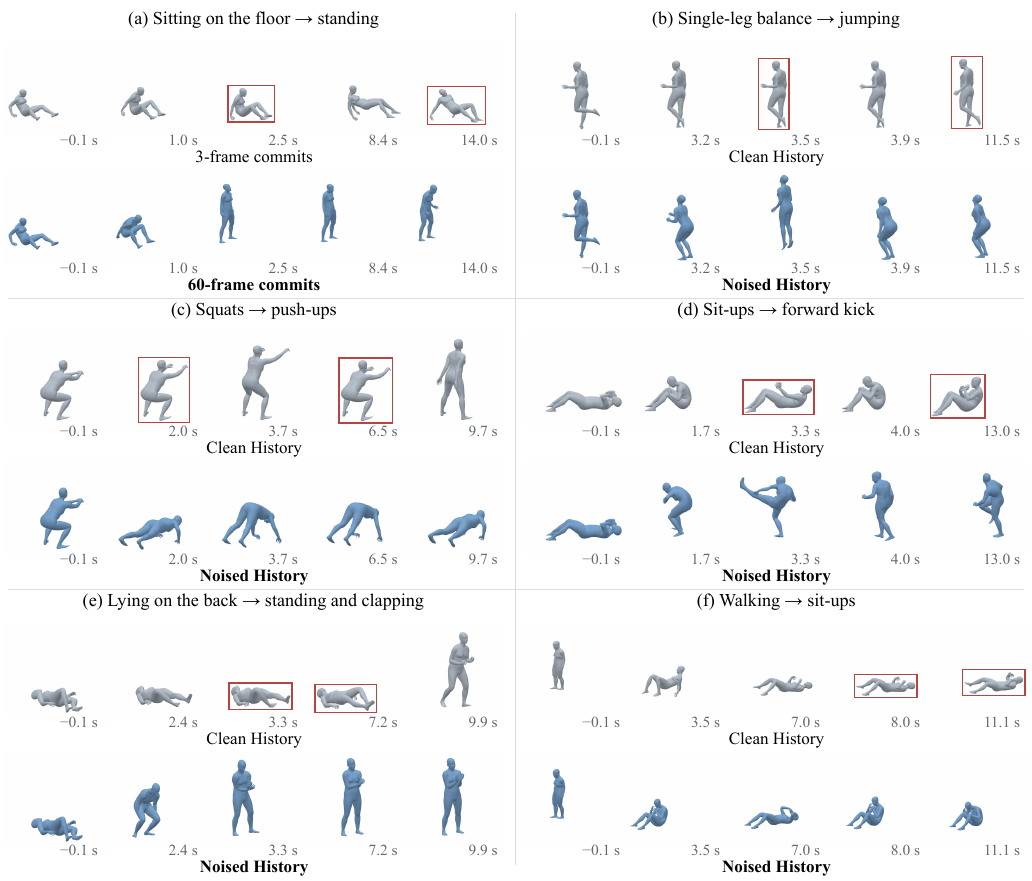}
\caption{\textbf{Executed motion after an instruction change.} The sitting-to-standing example compares two commitment lengths. The remaining examples compare the clean-history and noised-history models. The model with less history strength carries the new action through the executed motion.}
\label{app:fig-history-sequence}
\end{figure*}

\paragraph{Predictions and executed motion.}
Figure~\ref{app:fig-history-overlay} compares forecasts at the same future time with the poses eventually executed by the clean-history and noised-history models. In the standing-and-clapping example, the noised-history model follows through on the rise shown in its predictions. Figure~\ref{app:fig-history-sequence} shows how the requested motion develops over the executed trajectory across different transitions.

%% file: sec/F_experiments/7_case_studies.tex
\subsection{Case Studies}
\label{app:exp-qualitative}

The visualizations examine action details, target adherence, and coordinated interaction. We also present additional FMS generations and instruction transitions from an hour-long stream.

\begin{figure*}[t]
\centering
\includegraphics[width=\textwidth,height=.87\textheight,keepaspectratio]{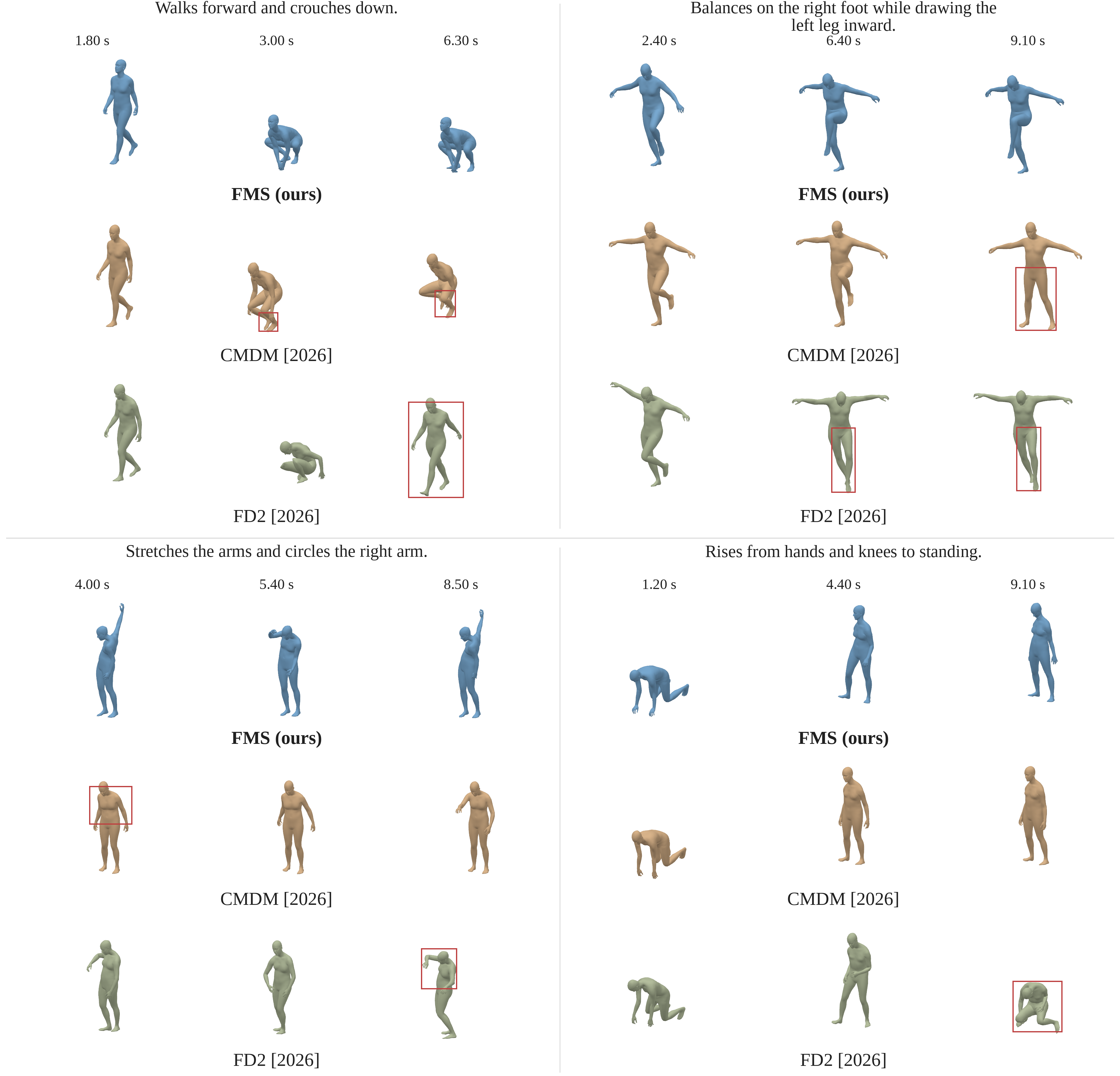}
\caption{\textbf{Visualization comparison of motion generation results between FMS, CMDM~\cite{yu2026causal}, and FD2~\cite{cai2026flooddiffusion2} on HumanML3D.} CMDM suspends the feet above the floor while crouching, lowers the raised foot in balancing, and omits the large arm circles, while FMS maintains single-leg support and completes the arm circles. FD2 stands after crouching, lowers the raised leg, reduces arm circles to small gestures, and kneels again after rising, while FMS maintains the crouch and balance and remains standing after rising. Red boxes highlight motion errors in CMDM and FD2. Snapshots use the same timestamps within each example.}
\label{app:fig-selected-generation}
\end{figure*}

\begin{figure*}[p]
\centering
\includegraphics[width=\textwidth,height=.84\textheight,keepaspectratio]{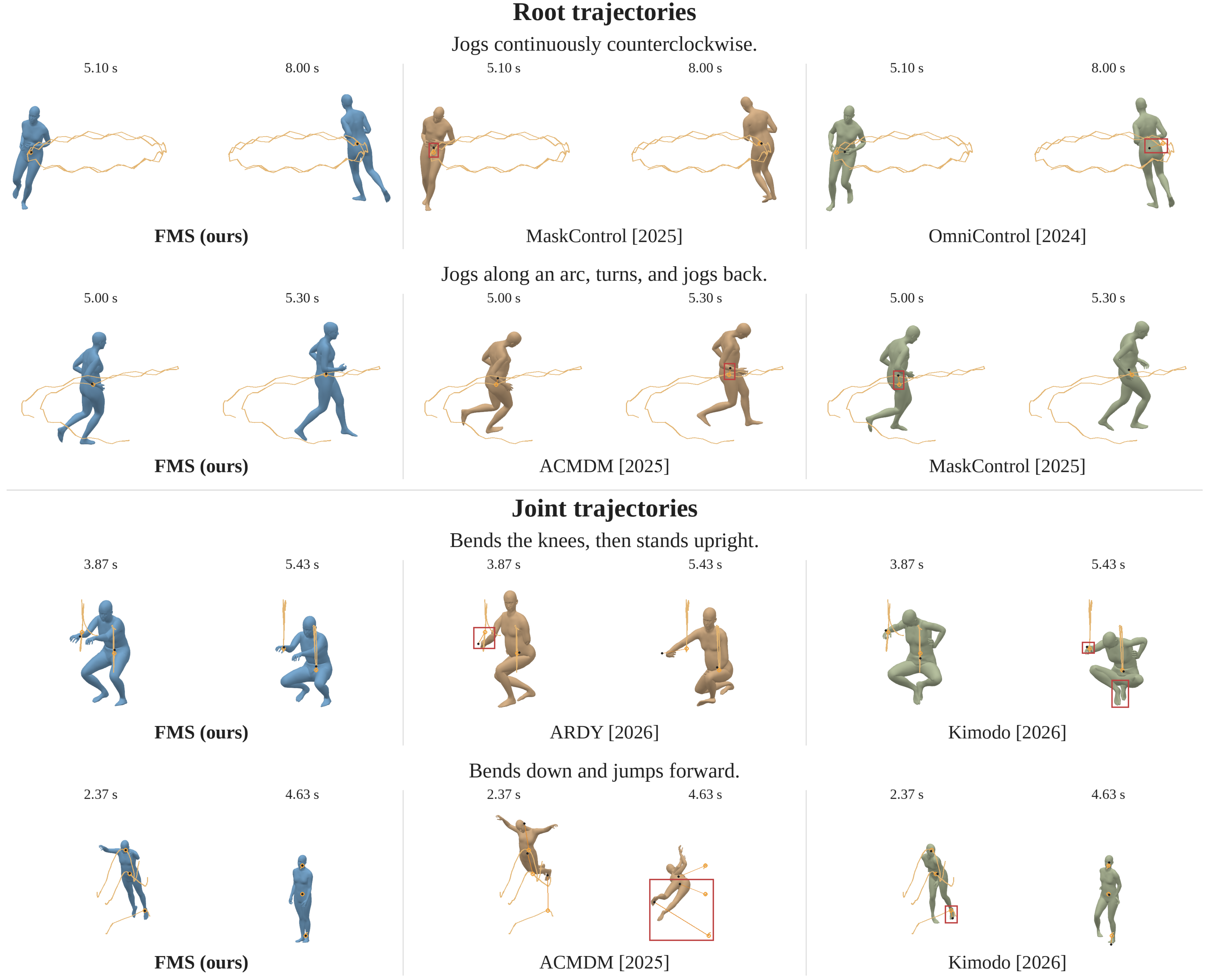}
\caption{\textbf{Visualization comparison of motion control results for root and joint trajectories between FMS and other methods on HumanML3D.} Each mode includes two examples. MaskControl~\cite{pinyoanuntapong2025maskcontrol}, OmniControl~\cite{xie2024omnicontrol}, and ACMDM~\cite{meng2025absolute} deviate from the requested root paths. ARDY~\cite{zhao2026ardy} misses the wrist trajectory, and ACMDM drifts away from the joint targets during the forward jump. Kimodo~\cite{rempe2026kimodo} exhibits wrist and foot deviations, including a toe-down crouching pose, while FMS follows the supplied trajectories through jogging, knee bends, and jumping. Orange curves show the requested trajectories. Rings and black dots indicate target and generated joint positions. Red boxes mark target deviations and unnatural articulation. Kimodo snapshots include the frames with the largest joint-trajectory error. It uses the official constraint builders, 100 denoising steps, guidance weights $(2,2)$, and native postprocessing, including the orientation inputs required by its native constraints.}
\label{app:fig-selected-control}
\end{figure*}

\begin{figure*}[p]
\centering
\includegraphics[width=\textwidth,height=.84\textheight,keepaspectratio]{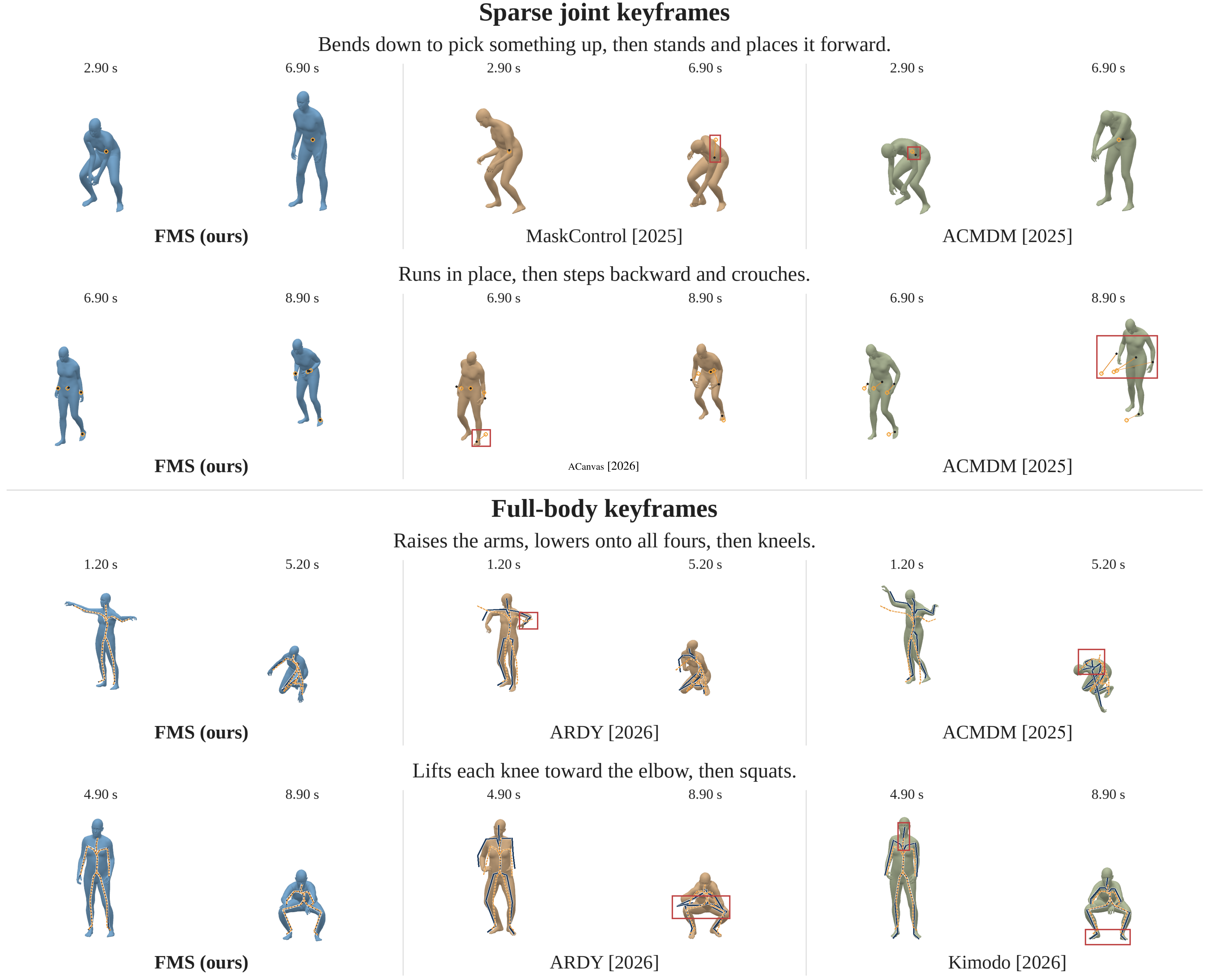}
\caption{\textbf{Visualization comparison of motion control results for sparse joint keyframes and full-body keyframes between FMS and other methods on HumanML3D.} Each mode includes two examples. MaskControl~\cite{pinyoanuntapong2025maskcontrol} misses the requested pelvis height, ACanvas~\cite{ling2026animatecanvas} misses a foot target, and ACMDM~\cite{meng2025absolute} misses wrist and full-body targets. ARDY~\cite{zhao2026ardy} misplaces the arms, and Kimodo~\cite{rempe2026kimodo} exhibits head-position deviations and unnatural foot articulation in the squat, while FMS follows the sparse targets and reproduces the requested full-body poses. Sparse targets use orange rings with black dots for generated joints. Full-body targets use the same pose overlay as the main paper, with dashed orange reference skeletons and solid navy generated skeletons. Red boxes mark control and articulation errors. Kimodo receives the native pose constraints and their associated orientations at the supplied target times.}
\label{app:fig-control-keyframes}
\end{figure*}

\paragraph{Action details and spatial control.}
Figure~\ref{app:fig-selected-generation} compares four actions involving crouching, single-leg balance, arm circles, and rising from the floor. The snapshots capture both intermediate movement and later posture, showing how FMS preserves action details as generation continues. Figures~\ref{app:fig-selected-control} and~\ref{app:fig-control-keyframes} present two examples for each of four control modes, covering root trajectories, joint trajectories, sparse joint keyframes, and full-body keyframes. FMS follows the supplied paths and poses while coordinating the surrounding body movement.

\begin{figure*}[t]
\centering
\includegraphics[width=\textwidth,height=.40\textheight,keepaspectratio]{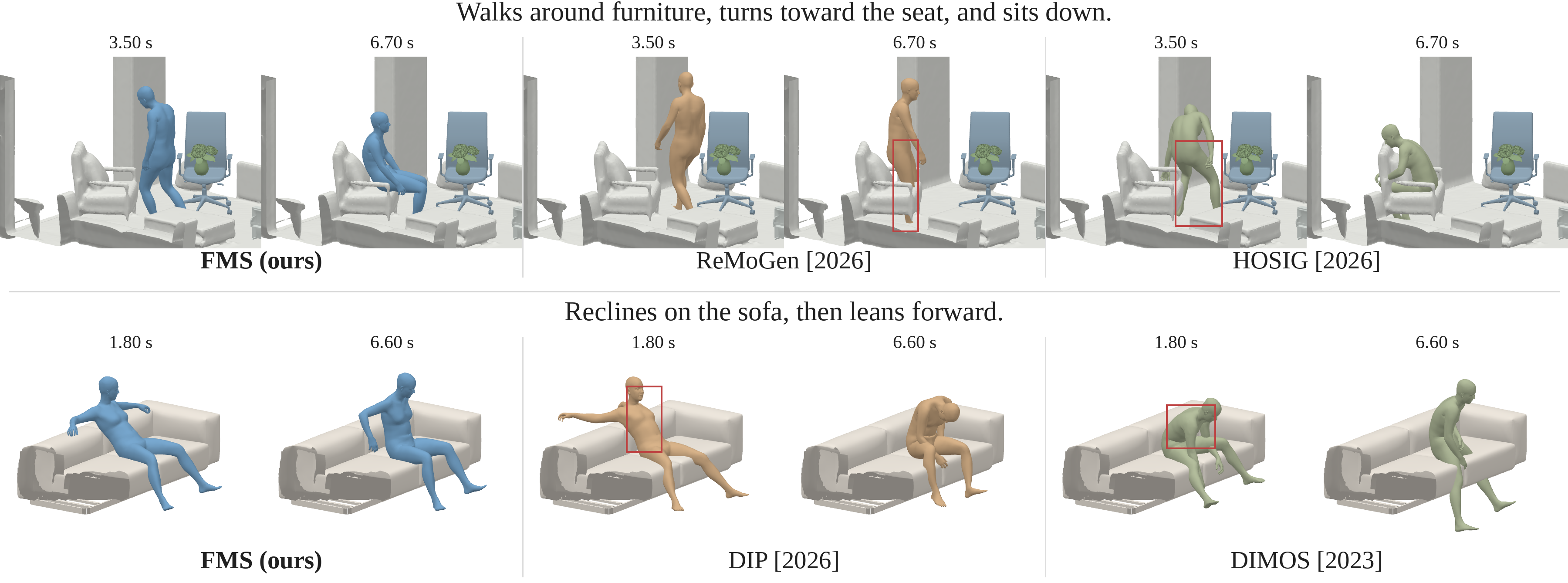}
\caption{\textbf{Visualization comparison of human--scene interaction motion generation results between FMS and other methods on TRUMANS (top) and SAMP (bottom).} ReMoGen~\cite{ye2026remogen} remains standing in front of the seat, and HOSIG~\cite{yao2026hosig} folds forward over widely separated legs, while FMS walks around the furniture and sits down in the intended seat. During the reclining phase, DIP~\cite{gong2026diffusion} sits upright and DIMOS~\cite{zhao2023synthesizing} bends forward, while FMS reclines against the sofa and then leans forward. Red boxes highlight motion errors in the other methods. Scenes, cameras, and timestamps are shared within each example.}
\label{app:fig-selected-hsi}
\end{figure*}

\paragraph{Scene interaction.}
Figure~\ref{app:fig-selected-hsi} compares approaching a seat on TRUMANS and reclining followed by leaning forward on SAMP. These examples involve navigating around furniture and coordinating the torso and legs with a supporting surface. The marked regions show differences in body placement and articulation across methods.

\begin{figure*}[p]
\centering
\includegraphics[width=\textwidth,height=.87\textheight,keepaspectratio]{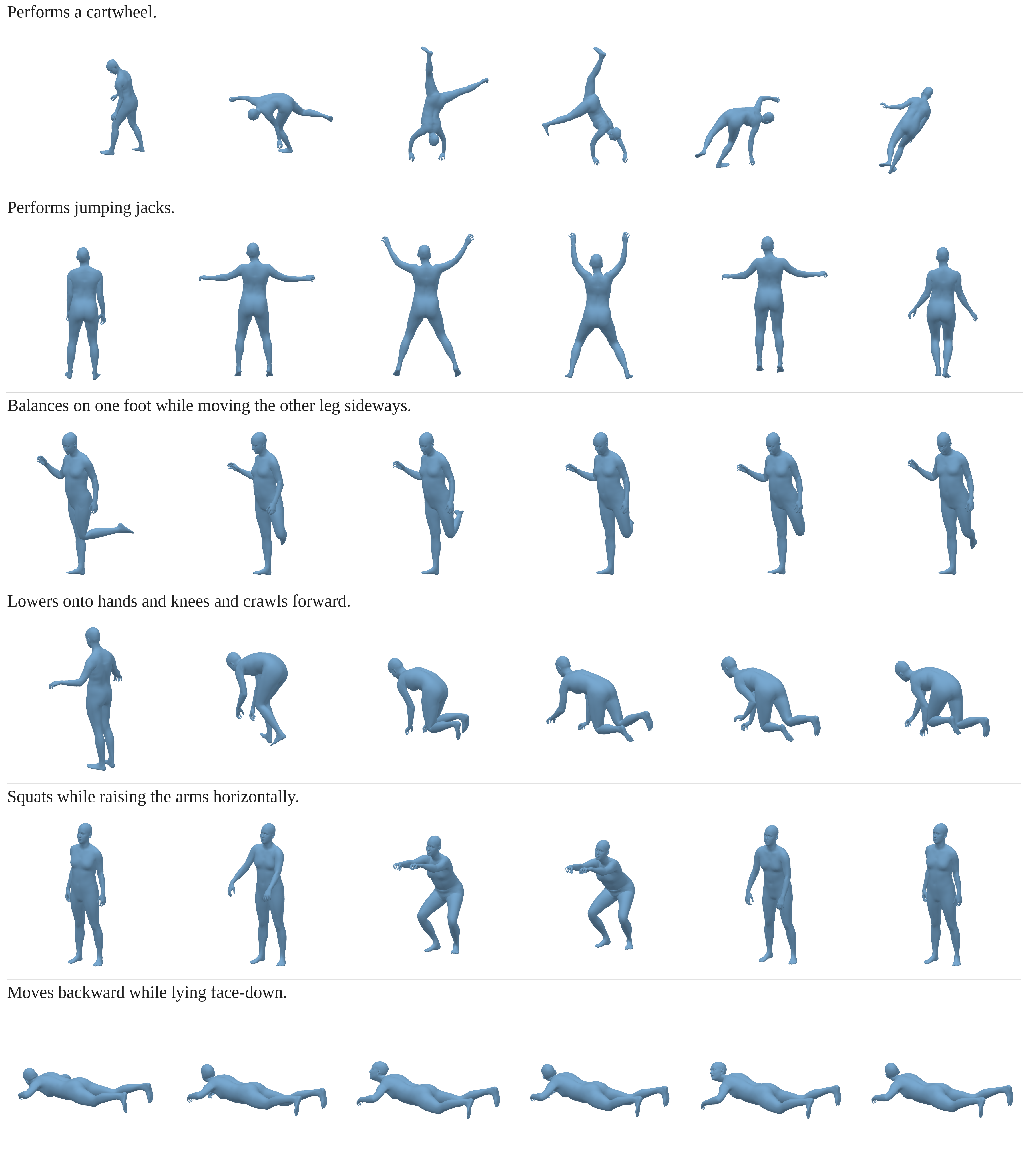}
\caption{\textbf{Visualization of additional motion generation results from FMS.} Rows show cartwheels, jumping jacks, lateral leg motion, crawling, squatting, and prone locomotion. The first two rows are excerpts from the hour-long stream at different times from Figure~\ref{app:fig-long-transitions}. Time progresses from left to right. All displayed frames belong to the generated motion.}
\label{app:fig-fms-generation-gallery}
\end{figure*}

\begin{figure*}[p]
\centering
\includegraphics[width=\textwidth,height=.40\textheight,keepaspectratio]{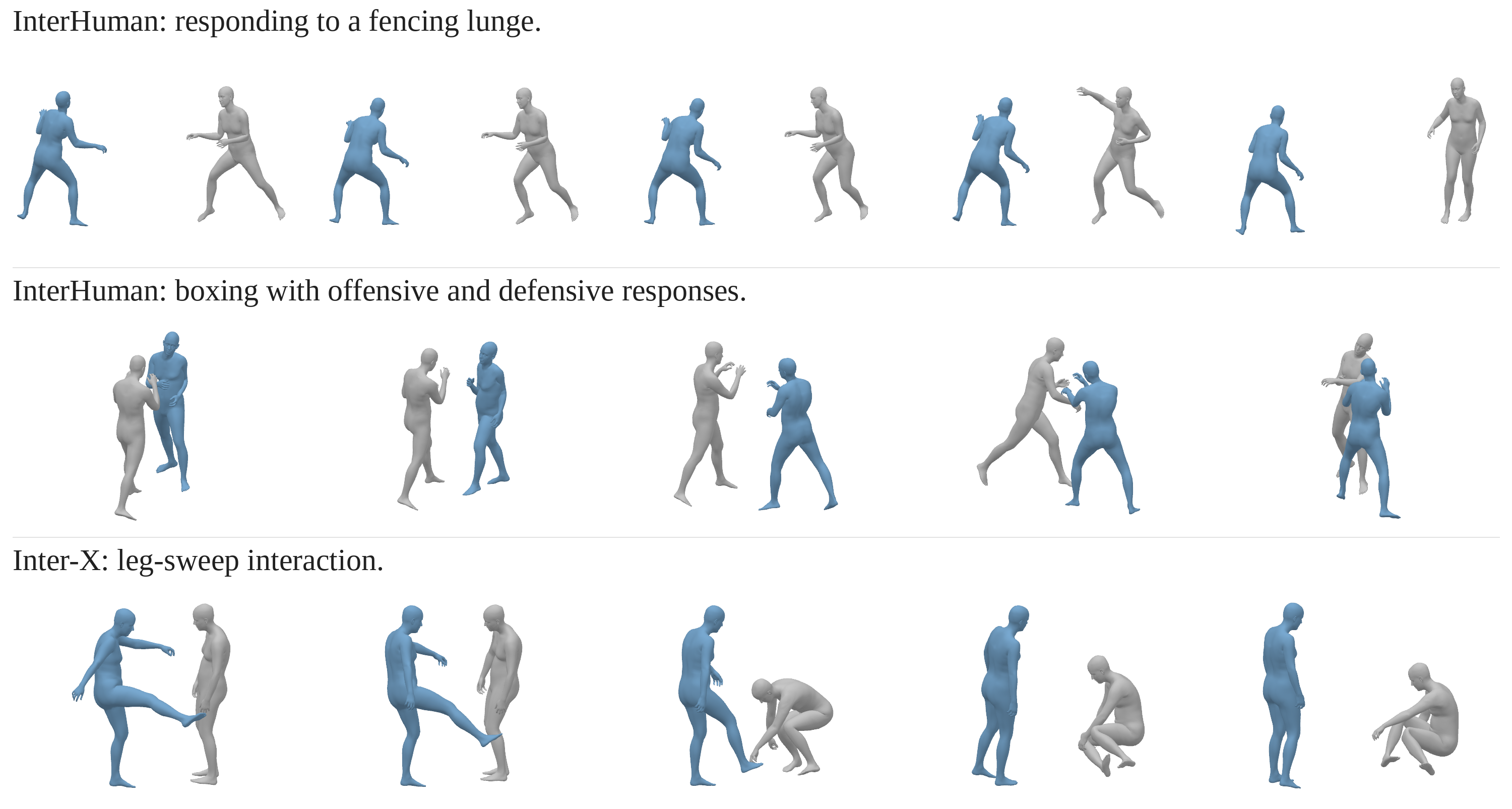}
\caption{\textbf{Visualization of human--human interaction motion generation results from FMS on InterHuman and Inter-X.} Rows show fencing, boxing, and leg-sweep interaction. The generated participant is blue, and its observed ground-truth partner is gray. Time progresses from left to right.}
\label{app:fig-fms-hhi-gallery}
\end{figure*}

\begin{figure*}[p]
\centering
\includegraphics[width=\textwidth,height=.49\textheight,keepaspectratio]{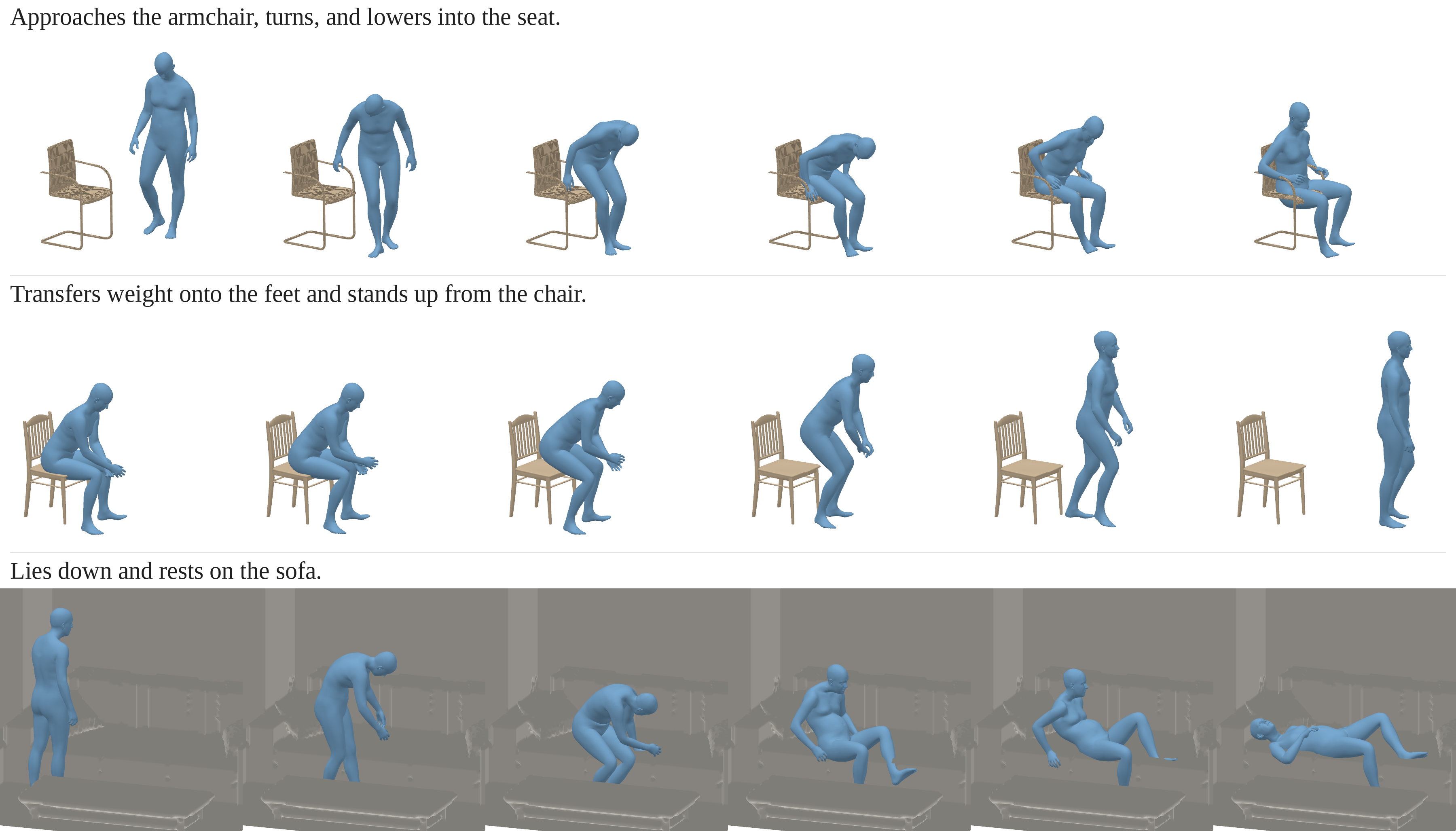}
\caption{\textbf{Visualization of human--scene interaction motion generation results from FMS on SAMP (first two rows) and LINGO (last row).} FMS approaches an armchair and sits down, rises from a chair, and lies down to rest on a sofa. Ground-truth heading targets accompany the spatial controls. The LINGO example uses a pelvis trajectory and timed head, wrist, and ankle targets. Snapshots show lowering into a seat, transferring support onto the feet, and reclining onto the sofa. Time progresses from left to right.}
\label{app:fig-fms-hsi-gallery}
\end{figure*}

\paragraph{Additional FMS generations.}
Figure~\ref{app:fig-fms-generation-gallery} presents a full page of further generations spanning cartwheels, jumping jacks, lateral leg motion, crawling, squatting, and prone locomotion. The cartwheel snapshots capture entry, inversion, and landing. Together, these examples cover different support patterns, body heights, limb coordination, and orientations. Figure~\ref{app:fig-fms-hhi-gallery} shows reactive fencing, boxing, and leg-sweep interactions. Figure~\ref{app:fig-fms-hsi-gallery} follows approaching and sitting down on an armchair, rising from a chair, and lying down to rest on a sofa. Ground-truth heading targets specify body orientation during these interactions. The LINGO example additionally uses a pelvis trajectory and timed head, wrist, and ankle positions to place the body on the sofa. Closely spaced snapshots emphasize the changes in body support.

\begin{figure*}[p]
\centering
\includegraphics[width=\textwidth,height=.87\textheight,keepaspectratio]{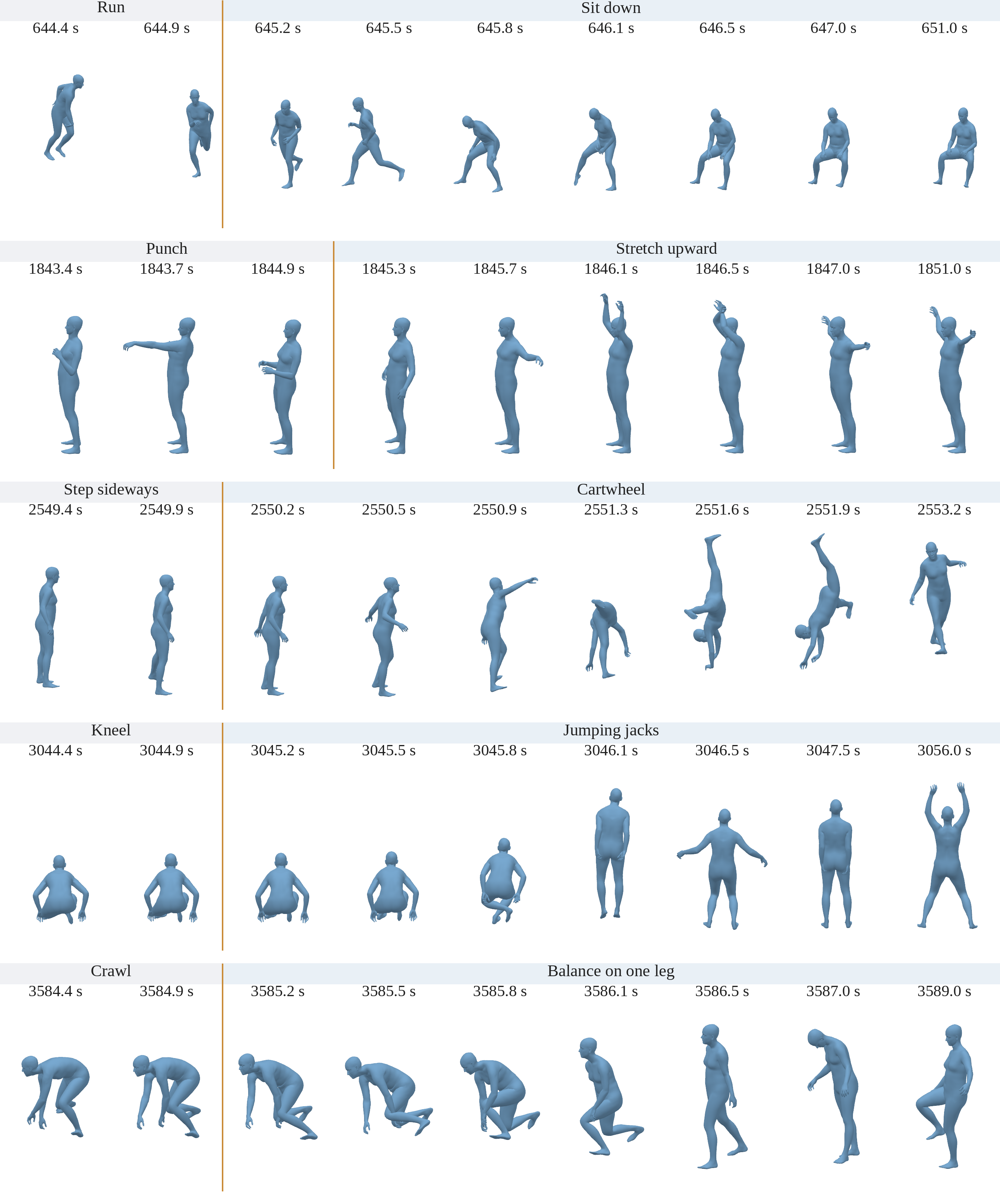}
\caption{\textbf{Visualization of long-sequence motion streaming results from FMS with continuous instruction changes over one hour.} Five rows of nine snapshots show the preceding motion, transition, and newly instructed motion. Timestamps are absolute seconds from the beginning of the stream. Orange lines mark instruction changes at 645, 1845, 2550, 3045, and 3585 seconds. The cartwheel row captures inversion and landing, and the punching row captures preparation, extension, and retraction before the instruction changes. Camera translation follows the body in the final row.}
\label{app:fig-long-transitions}
\end{figure*}

\newpage
\paragraph{Continuous instruction changes.}
Figure~\ref{app:fig-long-transitions} shows transitions from an uninterrupted hour-long stream with a new instruction every 15 seconds. Five examples span more than ten to fifty-nine minutes of generation. The snapshots follow running into sitting, punching into an upward stretch, sideways stepping into a cartwheel, kneeling into jumping jacks, and crawling into single-leg balance. Absolute timestamps and compact instruction bars locate the preceding action, transition, and ensuing action within the continuous stream.

\begin{figure*}[t]
\centering
\includegraphics[width=\textwidth]{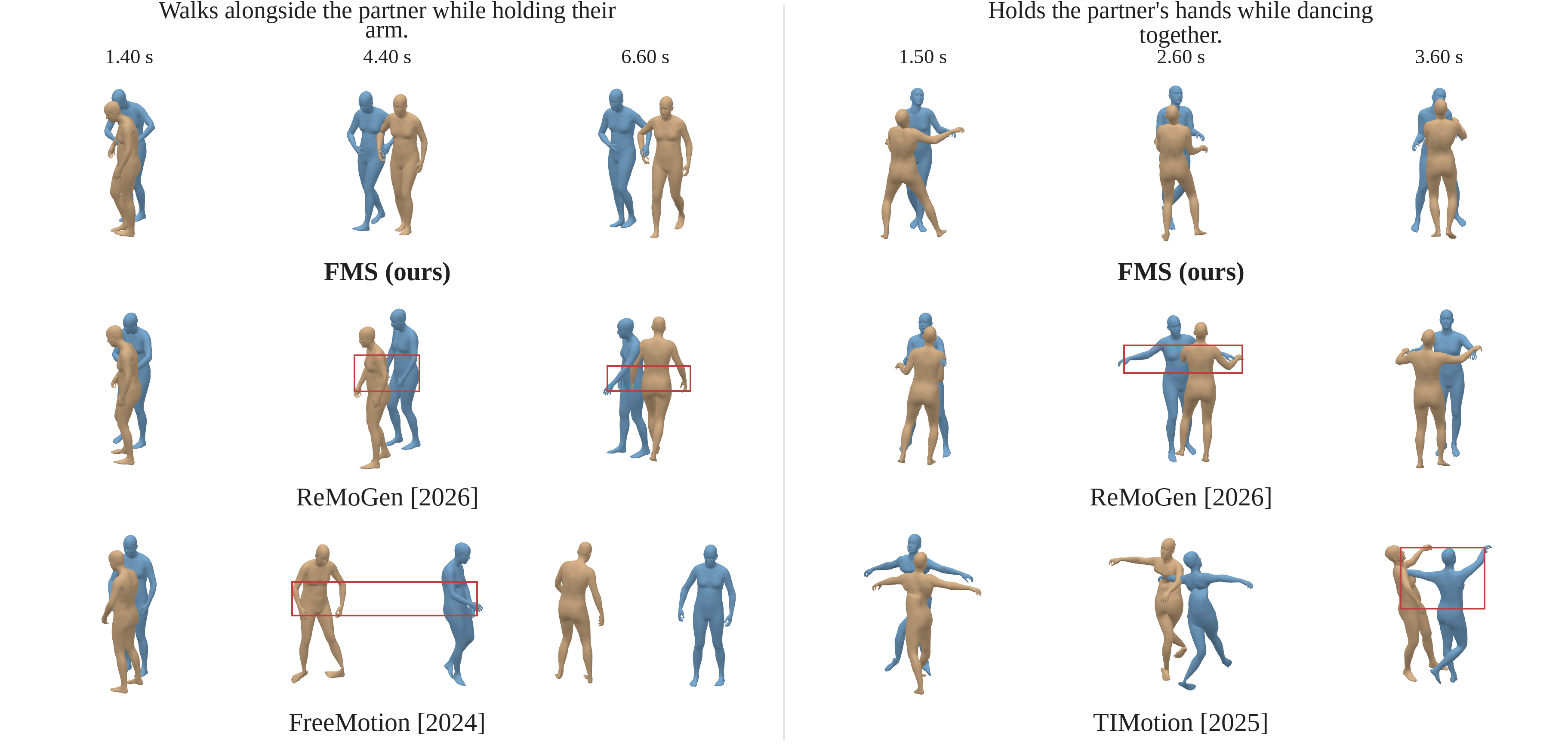}
\caption{\textbf{Visualization comparison of two-person motion generation results between FMS and other methods on Inter-X (left) and InterHuman (right).} ReMoGen~\cite{ye2026remogen} loses arm contact during walking and hand contact during dancing. FreeMotion~\cite{fan2024freemotion} separates the participants instead of maintaining the arm hold, and TIMotion~\cite{wang2025timotion} moves the arms apart during dancing, while FMS preserves arm contact during walking and hand contact during dancing. Both participants' continuations are generated after a shared observed prefix. Red boxes highlight contact errors in the other methods. Bodies use a common scale within each example.}
\label{app:fig-selected-hhi}
\end{figure*}

\paragraph{Extension to two-person generation.}
FMS extends to generating both participants with two synchronized streams. After the shared observed prefix, each stream conditions on the partner motion generated up to the current update. Figure~\ref{app:fig-selected-hhi} shows walking together while holding an arm on Inter-X and dancing while holding hands on InterHuman.

%% file: sec/G_limitations.tex
\section{Limitations and Future Work}
\label{app:limitations}

\subsection{Context Length and Data Scale}

The evolution of large language models offers an interesting perspective on long-horizon autoregressive generation. Early language models often suffered from repetitive degeneration, repeatedly generating the same characters or phrases and becoming trapped in such loops. Recent LLMs have substantially mitigated this issue, supporting much longer generation and even controlled repetition without collapsing into repetitive loops. 

This progress motivates us to investigate whether similar advances can be achieved in motion streaming through substantially longer historical contexts. Several hours of continuous motion paired with fine-grained, temporally aligned annotations would provide direct supervision for long-term action progress and transitions. Such recordings would support the study of stable autoregressive generation over extended horizons.

\subsection{Motion Quality and Multimodal Data}

Our motion VAE provides a geometric prior for motion repair, and GPT-6.1 Sol\textsuperscript{\ref{fn:gpt-6-1-sol}} supports visual inspection and annotation. The repaired motion and its annotations provide geometric and semantic supervision for interaction generation. 

Future datasets with higher-quality motion capture and synchronized multimodal recordings could enable more data-driven interaction modeling. In particular, tactile and force measurements would provide direct supervision for contact establishment or force transmission, complementing the motion supervision and geometric contact constraints used in FMS.

\newpage
\subsection{Adaptive Streaming Management}

FMS allows independent control over the guidance strengths of history and future. These controls let a streaming policy balance guidance from executed motion and retained predictions. 

Future work could explore integrating FMS with large language models (LLMs), which can reason about task objectives and progress to dynamically manage context and generation parameters. In this setting, FMS could serve as a highly controllable motion executor for an LLM, translating high-level task decisions into continuous motion and interaction while adapting its generation process to changing requirements.